%% file: main.tex
\def\icmlversion{}
\def\preprintversion{}

\documentclass{article} %

\ifdefined\icmlversion
  \makeatletter\@namedef{ver@algorithmic.sty}{2009/08/24}\makeatother
  \ifdefined\preprintversion\usepackage[preprint]{icml2027}\else\usepackage{icml2027}\fi
  \ifdefined\XeTeXrevision\usepackage[no-math]{fontspec}\fi
\else\ifdefined\iclrversion
  \usepackage{iclr2027_conference,times}
  \ifdefined\XeTeXrevision\usepackage[no-math]{fontspec}\fi
\else
  \usepackage{tmlr}
\fi\fi
\newif\ificlr
\ifdefined\iclrversion\iclrtrue\fi
\newif\ificml
\ifdefined\icmlversion\iclrtrue\icmltrue\fi
\makeatletter
\newcommand{\moveblock}[2]{\@namedef{moved@#1}{#2}\ificlr\else#2\fi}
\newcommand{\placeblock}[1]{\ificlr\@nameuse{moved@#1}\fi}
\newcommand{\icmlmoveblock}[2]{\@namedef{icmlmoved@#1}{#2}\ificml\else#2\fi}
\newcommand{\icmlplaceblock}[1]{\ificml\@nameuse{icmlmoved@#1}\fi}
\makeatother
\newcounter{iclrsavedthm}%
\ificlr
  \newcommand{\iclrbr}{\\&}\newcommand{\iclrbrq}{\\&\qquad}\newcommand{\iclrqbr}{\\&}
  \newcommand{\iclrstart}{\begin{aligned}&}\newcommand{\iclrend}{\end{aligned}}
  \newcommand{\iclrallow}{\allowbreak}
\else
  \newcommand{\iclrbr}{}\newcommand{\iclrbrq}{}\newcommand{\iclrqbr}{\qquad}
  \newcommand{\iclrstart}{}\newcommand{\iclrend}{}\newcommand{\iclrallow}{}
\fi
\ificml
  \newenvironment{widefigure}[1][t]{\begin{figure*}[#1]}{\end{figure*}}
  \newenvironment{widetable}[1][t]{\begin{table*}[#1]}{\end{table*}}
  \newcommand{\icmlstart}{\begin{aligned}&}\newcommand{\icmlend}{\end{aligned}}
  \newcommand{\icmlqbr}{\\&}\newcommand{\icmlbr}{\\&}
\else
  \newenvironment{widefigure}[1][t]{\begin{figure}[#1]}{\end{figure}}
  \newenvironment{widetable}[1][t]{\begin{table}[#1]}{\end{table}}
  \newcommand{\icmlstart}{}\newcommand{\icmlend}{}
  \newcommand{\icmlqbr}{\qquad}\newcommand{\icmlbr}{}
\fi
\usepackage{amsmath,amssymb,amsthm}
\usepackage{thmtools,thm-restate} %
\usepackage{graphicx}
\usepackage{booktabs}
\usepackage{array} %
\usepackage{caption}
\usepackage{subcaption}
\usepackage{xcolor}
\definecolor{linkblue}{rgb}{0,0.08,0.45} %
\usepackage[colorlinks=true,linkcolor=linkblue,citecolor=linkblue,urlcolor=linkblue]{hyperref}
\usepackage{algorithm,algpseudocode} %
\usepackage{framed} %
\usepackage{placeins} %
\usepackage{enumitem} %
\usepackage{titletoc} %
\ificlr\setlist{itemsep=0pt,parsep=0pt,topsep=2pt}\fi %
\usepackage{standalone} %
\usepackage{tikz}
\usetikzlibrary{positioning, arrows.meta, shapes.geometric, shapes.misc, fit, backgrounds, calc,
  decorations.markings}
\definecolor{otblue}{HTML}{0072B2}
\definecolor{otorange}{HTML}{E69F00}
\definecolor{otteal}{HTML}{009E73}
\definecolor{otpurple}{HTML}{CC79A7}
\definecolor{otgray}{HTML}{5A5A5A}
\definecolor{otverm}{HTML}{D55E00}

\makeatletter
\@ifpackageloaded{fontspec}%
  {\newfontfamily\figsf{texgyreheros}[Extension=.otf,UprightFont=*-regular,BoldFont=*-bold,
     ItalicFont=*-italic,BoldItalicFont=*-bolditalic]}%
  {\newcommand{\figsf}{\fontfamily{qhv}\selectfont}}
\makeatother

\graphicspath{{figures/}}
\let\origemph\emph \let\origtextit\textit
\newcommand{\noitalics}{\renewcommand{\emph}[1]{##1}\renewcommand{\textit}[1]{##1}}
\newcommand{\defn}[1]{\textbf{#1}}%
\newcommand{\withitalics}{\let\emph\origemph\let\textit\origtextit}
\makeatletter
\renewenvironment{proof}[1][\proofname]{\par\pushQED{\qed}\normalfont\topsep6\p@\@plus6\p@\relax
  \trivlist\item[\hskip\labelsep\bfseries#1\@addpunct{.}]\ignorespaces}{\popQED\endtrivlist\@endpefalse}
\makeatother
\AtBeginDocument{\noitalics}

\newtheoremstyle{uprightthm}{8pt plus 2pt minus 5pt}{2pt plus 2pt minus 5pt}{\normalfont\parskip=3pt\relax}{}{\bfseries}{.}{ }{}
\newcommand{\statementskip}{\par\vskip2pt plus 2pt minus 5pt\relax}
\theoremstyle{uprightthm}
\newtheorem{theorem}{Theorem}[section]
\newtheorem{proposition}[theorem]{Proposition}
\newtheorem{lemma}[theorem]{Lemma}
\newtheorem{corollary}[theorem]{Corollary}

\newtheorem{assumption}{Assumption}

\newtheorem{remark}[theorem]{Remark}
\makeatletter
\newcommand{\pfstep}[1]{\par\ifvmode\if@newlist\else\smallskip\fi\fi\noindent\textbf{#1}\enspace\ignorespaces}
\makeatother
\newenvironment{proofsketch}{\begin{proof}[Proof sketch]}{\end{proof}}
\newif\ifproofpointer \proofpointertrue
\makeatletter
\@for\thm@env:=theorem,proposition,lemma,corollary,remark,fact,example\do{%
  \expandafter\def\csname theH\thm@env\endcsname{\ifproofpointer\else apx.\fi\thetheorem}}
\makeatother

\input{math_commands}

\title{Which Interventions Leave the Training Set? Guidance and\\
Composition in Exact Conditional Flow Matching}

\author{Anonymous authors}

\ificml
\icmltitlerunning{Which Interventions Leave the Training Set?}
\fi

\begin{document}
\ificml
\twocolumn[
  \icmltitle{Which Interventions Leave the Training Set? Guidance and\\
    Composition in Exact Conditional Flow Matching}
  \icmlsetsymbol{equal}{*}
  \ifdefined\preprintversion
  \input{authors}
  \else
  \begin{icmlauthorlist}
    \icmlauthor{Anonymous Author}{anon}
  \end{icmlauthorlist}
  \icmlaffiliation{anon}{Anonymous Institution, Anonymous City, Anonymous Country}
  \icmlcorrespondingauthor{Anonymous Author}{anon.email@domain.com}
  \fi
  \icmlkeywords{flow matching, memorisation, classifier-free guidance, compositional generation}
  \vskip 0.3in
]
\ifdefined\preprintversion
\printAffiliationsAndNotice{\icmlEqualContribution}
\else
\printAffiliationsAndNotice{}
\fi
\else
\maketitle
\fi
\raggedbottom

\begin{abstract}
\ificlr
For a finite training set, the exact field of conditional flow matching, which networks approximate, memorises: its
deterministic flow returns training examples almost surely. Which modifications of this field, by label noise,
classifier-free guidance or compositional generation, move its endpoints off the training set? If every combined field
gives all training examples positive weight, as under Gaussian label noise, then fixed positive mixtures and fixed affine
combinations of two fields, guidance included, only change how often each example is returned; if a trained sampler
copies less under them, the endpoint law of the exact flow does not account for it. Leaving the training set at constant
coefficients then takes three or more fields, some subtracted. The conjunction of two conditions averages their fields
and subtracts the unconditional one. If they favour one example each with log-odds $2B$, and no third example is as near
to the midpoint of the two, it ends at this midpoint, a blend, with positive probability exactly when the guidance
weight exceeds $1/\sinh^2B$. Without label noise, two classes that share no example can blend at every nonnegative
weight; for guidance at one class this is open. Our standard velocity networks trained in at most two dimensions with
label noise do not reproduce the threshold, and whether deployed compositional samplers reach blends is open.
\else
Which sampling interventions can move the endpoints of an exact conditional flow-matching sampler
off a finite training set? We answer this for the exact field, the regression target that a
network is fitted to, not for trained networks. For priors strictly positive on a common support,
as under Gaussian label noise on identifying labels, positive mixtures of fields, guidance with a
bounded nonnegative schedule of bounded variation, and fixed affine combinations of two fields only
reweight the training examples as $t\to1$: from almost every initial point they end on one. Among
combinations of exact fields of the unmodified data with constant coefficients and no added noise,
leaving the training set needs three or more fields, some of them subtracted, and at a tie of two
examples, a point to which they are the nearest, some subtracted field must have prior log-odds
between them strictly inside the range of the other fields. The conjunction of compositional
generation qualifies and sends positive probability to the midpoint of two examples above an
explicit threshold; a negative prompt on an unconditional base qualifies only if it favours the
positive prompt's example less, and only for a bounded interval of negative scales. In any
dimension, a spectral test decides at each hyperbolic profile whether an open set of initial points
approaches the blend there, and, if every profile is hyperbolic and a face condition holds, whether
the blend has positive probability. Under hard conditioning, the training regime of classifier-free guidance, a fixed
average of two fields already blends, and so does the conjunction (Appendix~\ref{apx:pf-hardconj}). A network with integrable Lipschitz bounds has
an atomless endpoint law, and in $d\le2$ our trained networks reproduce such a blend in more than one seed only
when given an input centred at a tie known in advance, and even then not in every seed; whether trained compositional samplers reach
such blends is open.
\fi
\end{abstract}

\section{Introduction}
\label{sec:intro}

\begin{figure}[t]
\centering
\includegraphics[width=\columnwidth]{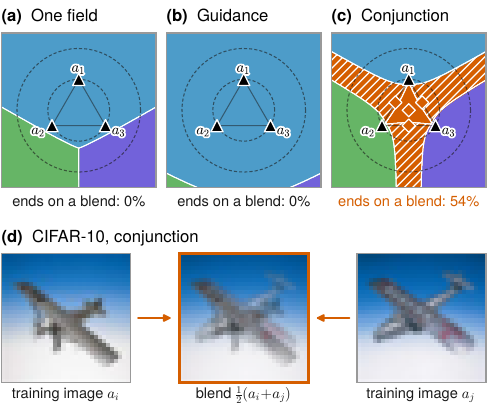}
\caption{\textbf{One field and guidance send almost every initial point to a training example; the conjunction also reaches
blends.} (a)--(c): each pixel is an initial point, coloured by its endpoint: a training example $a_1,a_2,a_3$ (blue, green,
violet) or a blend (vermillion: centre; hatched: edge midpoint). Percentages: of $32768$ Gaussian sources. (c) combines three
conditions; (b), (c) at twice the centre's threshold in (c). (d) The average of two CIFAR-10 images, a blend of the exact flow. Details: Appendix~\ref{app:figdetails}.}
\label{fig:unrolled}
\end{figure}

\begin{widefigure}[t]
\centering
\includegraphics[width=\textwidth]{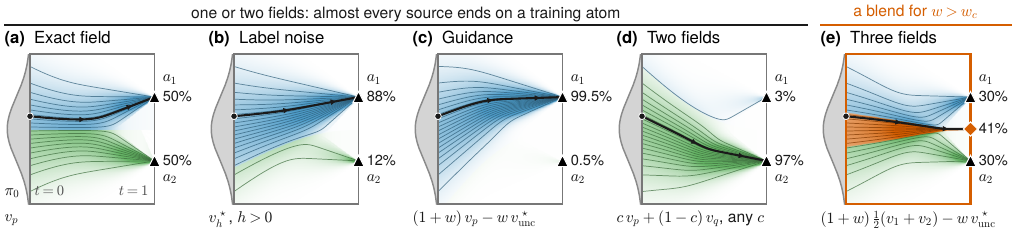}
\caption{\textbf{Of these five combinations of exact fields with positive priors, only (e), with three fields and one subtracted, leaves the training set.}
Exact flows from a Gaussian source to two training examples (atoms), coloured by endpoint, with the endpoint probabilities; black: the
same initial point in all panels. In (e) two conditional fields, one favouring each example, are averaged and guided against
the unconditional field at $w=2w_c$ (Corollary~\ref{cor:wc-exact}). Details: Appendix~\ref{app:figdetails}.}
\label{fig:overview}
\end{widefigure}

\ificlr
Flow matching and stochastic-interpolant models
\citep{lipman2023flow,albergo2023building,liu2023rectified,albergo2023stochastic}
regress a velocity field on a path from noise to data. For the empirical law of a fixed training
set, the exact field is explicit and memorises~\citep{gao2024flow,gu2023memorization,bertrand2025closed}:
its flow returns training examples almost surely (\citealp[Theorem~5.3]{wan2025elucidating};
\citealp[Theorem~3.7]{liu2025pde}). In practice this field is modified: training can noise the conditioning
input~\citep{ho2022cascaded}, sampling adds classifier-free guidance~\citep{ho2022classifier}, often varying
in time, and compositional generation adds the guidance terms of several conditions, their
\defn{conjunction}~\citep{liu2022composable}. Deployed models replicate training
data~\citep{carlini2023extracting,somepalli2023diffusion}. We ask:
\begin{center}
\textbf{Which of these interventions, alone or combined, move\\ the endpoints of the exact flow off the training set?}
\end{center}

\paragraph{The answer depends on the number and signs of the fields.} We combine exact fields of the unmodified training
data, with coefficients that sum to one. The field at a condition weights the training examples by how well their labels
match it; these weights are its \defn{prior}. A prior is \defn{positive} if every example has positive weight, as when
labels are noised with a Gaussian of bandwidth $h>0$ during training, whether or not examples share labels.
With positive priors, almost every initial point ends on a training example
under one field, every fixed positive mixture, every fixed combination of two fields, such as guidance, and guidance with a
bounded nonnegative schedule of bounded variation. With constant coefficients, leaving the training set then needs
three or more fields, some subtracted; without label noise, an average of two class-conditional fields can suffice
(Proposition~\ref{prop:shared-tie}). The conjunction averages two or more conditional fields and, with guidance
weight $w$, subtracts the unconditional one. Above an explicit weight it can end at the midpoint of two examples, a
\defn{blend}, with positive probability (Figures~\ref{fig:unrolled}, \ref{fig:overview}, Table~\ref{tab:answer}).

\paragraph{What this rules out.} The exact flow is what a perfect fit would return, a null model of a trained
sampler; little of our answer transfers to networks, a limitation
(Sections~\ref{sec:regular-learned}, \ref{sec:intervention-tests}). With positive
priors, label noise, fixed positive mixtures and guidance of fixed strength only reweight: they change how often each example is
returned, while the share of copies tends to one as $t\to1$. So if a trained sampler copies less under one
of them, the reason is not the endpoint law of the exact flow; it may be the fit, a stop before $t=1$, the discretisation
or the noise of a stochastic sampler. Appendix~\ref{app:practice} treats the published practices that come closest.
We know of no deployed pipeline that combines noised labels of different records, so the sign rule and the threshold
concern the exact flow only; we study them because plain class labels are the limit $h\to0$, where the threshold falls to zero.

\paragraph{Contributions.} All concern the deterministic exact flow.\nopagebreak[4]
\ificml\begin{enumerate}[leftmargin=1.5em,itemsep=1pt,beginpenalty=10000]\else
\begin{enumerate}[leftmargin=1.5em,itemsep=1pt]\fi
\item \textbf{An exact threshold.} The conjunction of two conditions with log-odds $\pm2B$ between two training
  examples ends at their midpoint with positive probability exactly when $w>w_c=1/\sinh^2B$, in every training
  set where no third example is as near to it (Corollary~\ref{cor:wc-exact}). At a point with
  more nearest examples, outside degenerate cases, the signs of the eigenvalues of a signed covariance decide whether an
  open set of initial points ends there (Theorem~\ref{thm:spectral}).
\item \textbf{A sign rule.} With positive priors and constant coefficients, leaving the training set needs
  three or more fields, some subtracted. Blending two examples with no third as near to their midpoint needs a
  subtracted field with log-odds strictly between two others' (Prop.~\ref{prop:twoatom}).
\item \textbf{No threshold for class labels.} Without label noise, the conjunction of two classes that share no
  example blends one example of each at every $w\ge0$ if no third example is as near to their midpoint; the
  other endpoints are open (Proposition~\ref{prop:shared-tie}). On $2000$ CIFAR-10 images, at the four $w$ we ran, at least $92\%$ of
  $1080$ initial points end at such a midpoint and none at an image.
\item \textbf{Interventions that only reweight.} With positive priors, fixed positive mixtures, fixed two-field
  combinations and guidance with the schedules above end on a training example almost surely
  (Theorems~\ref{thm:posmix} and~\ref{thm:twofields}). For guidance with fixed $w\ge0$ this follows from
  \citet{jiang2026guidance} with \citet{liu2026geometric}; new are positive
  mixtures, not fields of a mixed prior, and nonnegative schedules of bounded variation that settle slowly
  (Theorem~\ref{thm:twofields}(c); Appendix~\ref{apx:comparison} compares, also for absolutely continuous schedules). These results are limits $t\to1$ at fixed $h$: at a
  cutoff $t=1-\eps$ some mass stays between examples, and no bound uniform in $h$ is small; for instance, at $\eps=10^{-3}$, label averaging at
  $h=0.05$ on two atoms leaves $0.32$ of the sources within $0.05$ of their midpoint (Appendix~\ref{apx:finite-cutoff}).
\end{enumerate}

\begin{widetable}[t]
\caption{\textbf{Where the exact flow ends depends on the number and signs of the combined fields.} Coefficients sum to one; above the
middle line all priors are positive. Signs: the fields sorted by how strongly they favour the first of two examples with no
third as near to their midpoint; in $+\,-\,+$ the middle one is subtracted ($w>0$). ``a.s.'': from almost every initial
point. ``Midpoint'': with positive probability (last row: of one example of each class). Row 3 also covers the schedules of Theorem~\ref{thm:twofields}(c). Further recipes: Tables~\ref{tab:interventions}, \ref{tab:signrule}.}
\label{tab:answer}
\centering\footnotesize\setlength{\tabcolsep}{5pt}
\begin{tabular}{@{}llll@{}}
\toprule
Combination of exact fields & Fields: signs & Where the exact flow ends & Result\\
\midrule
One field, e.g., with label noise (known) & $1$: $+$ & a training example, a.s. & Thm.~\ref{thm:endpoint}\\
Fixed positive mixture, e.g., label averaging & any: all $+$ & a training example, a.s. & Thm.~\ref{thm:posmix}\\
Guidance; any two fields with fixed coefficients & $2$: any & a training example, a.s. & Thm.~\ref{thm:twofields}\\
Conjunction of two conditions, log-odds $\pm2B$ & $3$: $+\,-\,+$ & also the \textcolor{otverm}{midpoint}, if and only if $w>1/\sinh^2B$ & Cor.~\ref{cor:wc-exact}\\
\midrule
Guidance at one class, no label noise & $2$: $+\,-$ & an example or a tie of the class; mass at ties open & App.~\ref{apx:comparison}\\
Conjunction of disjoint classes, no label noise & $3$: $+\,-\,+$ & the \textcolor{otverm}{midpoint}, at every $w\ge0$; other endpoints open & Prop.~\ref{prop:shared-tie}\\
\bottomrule
\end{tabular}
\end{widetable}
\else
Flow matching and stochastic-interpolant models
\citep{lipman2023flow,albergo2023building,liu2023rectified,albergo2023stochastic}
regress a velocity field on a path from noise to data. For the empirical law of a fixed training
set, the exact field is explicit and memorises~\citep{gao2024flow,gu2023memorization,bertrand2025closed}:
its flow returns training examples almost surely (\citealp[Theorem~5.3]{wan2025elucidating};
\citealp[Theorem~3.7]{liu2025pde}). This exact field
specifies what a trained network approximates. Several interventions change it. Training can
add noise to the labels~\citep{ho2022cascaded}, and samplers can noise them at
inference~\citep{sadat2024cads}. At the population optimum, a network that sees only a coarse label uses
the field for the prior conditional on that label (Proposition~\ref{prop:bottleneck}). A sampler
can also query several labels and average their velocity fields. Sampling adds classifier-free guidance~\citep{ho2022classifier}, often with a
strength that varies in time~\citep{kynkaanniemi2024interval} or is withheld or reversed early to
reduce memorisation~\citep{jain2025attraction}. Compositional generation adds the guidance terms
of several conditions~\citep{liu2022composable}. Randomising the conditioning reduces copying in
trained text-to-image models~\citep{somepalli2023copying}.

We call each of these modifications an \emph{intervention} and ask which of them, alone or combined
with another, move the endpoints of the exact field off the training set. This is a question about
the regression target, not about a trained model; replication by deployed models has been
documented \citep{carlini2023extracting,somepalli2023diffusion}. Two groups need the answer. A
practitioner who uses label noise, guidance schedules or negative prompts against copying needs to
know whether the knob moves the endpoints of the exact flow as $t\to1$, or whether any
reduction needs another source: the error of the learned field, the finite cutoff or the
discretisation. A data holder, who alone can evaluate the exact field, can
read the probability $p_i^{(h)}(y)$ that it returns record $i$ for the query $y$ as the true-positive
rate, at zero false-positive rate, of a one-query membership test by an adversary who holds the
record and tests for an exact match; this concerns the exact field only, and no result here orders
the leakage of a trained sampler below it. An intervention can reduce the probability of
returning a particular training record even if the sampler still returns some training record with
probability one. Little of the answer transfers to learned fields: a network with integrable
Lipschitz bounds has an atomless endpoint law (Proposition~\ref{prop:regular}), and we give no
bound for fields near the exact one (Section~\ref{sec:regular-learned}).

When every combined field has a \emph{positive prior}, strictly positive on the same finite
support, as under any label noise $h>0$ on identifying labels, the answer depends on how many exact
fields are combined, and with which signs (Figure~\ref{fig:overview},
Table~\ref{tab:interventions}). Every fixed affine combination of two exact fields returns a
training example from Lebesgue-almost every initial point. Three fields can give a \emph{blend},
a point off the training set, positive probability (Figure~\ref{fig:unrolled}). When exactly
two examples tie for nearest to the blend, a point equally close to both and closer to them than to
any other example, this requires subtracting a field whose prior log-odds for the pair lie strictly
between the two extremes. Such priors arise when a label that identifies each example is noised
with a Gaussian during training, as in our CIFAR-10 inpainting, whose label is the top half of the
image; per-example labels are known to raise memorisation in trained
models~\citep{gu2023memorization}. Noise augmentation~\citep{ho2022cascaded} noises a per-record
conditioning signal with a known bandwidth, but we know of no deployed pipeline that then averages,
guides or composes such labels across records, so the log-odds that set our thresholds have no
measured deployed value; we study the regime because every trajectory of a fixed combination ends in
a known finite set there. Such
priors do not arise for classifier-free guidance trained with condition dropout on class or
text labels shared by many examples. Table~\ref{tab:interventions} sets each intervention against
the positive-prior, hard identifying-label and hard shared-label regimes. Positivity is essential: under hard conditioning ($h=0$) a
fixed average of two conditional fields already sends every source to a weighted average of their
training examples (Section~\ref{sec:posmix}), so there a blend needs no composition, and the
conjunction of fields with different supports is covered only by local results
(Theorem~\ref{thm:hardconj-class}).

\paragraph{Contributions.} All concern the deterministic flow.\nopagebreak[4]
\begin{enumerate}[leftmargin=1.5em,itemsep=1pt]
\item \textbf{A sign rule for leaving the training set.} With positive priors, among combinations
  of exact fields of the unmodified data with constant coefficients and no added noise, leaving the
  training set needs three or more fields, some of them subtracted; at a two-atom tie some subtracted
  field must have intermediate prior log-odds, which a negative prompt against the other atom lacks
  (Prop.~\ref{prop:twoatom}). The conjunction of compositional generation qualifies; a negative
  prompt on an unconditional base qualifies only if it favours the positive prompt's example less,
  and then for a bounded interval of negative scales (Section~\ref{sec:conjunction}). Under hard
  conditioning a two-field average already blends.
\item \textbf{Thresholds.} For two training examples that are the nearest neighbours of their
  midpoint, the conjunction gives the midpoint positive probability exactly above a threshold $w_c$
  set by the conditions' log-odds between them, in every training set (Thm.~\ref{thm:composition},
  Cor.~\ref{cor:wc-exact}); at a hyperbolic profile a spectral test decides whether a blend
  attracts an open set in any dimension (Thm.~\ref{thm:spectral}). In symmetric configurations its
  matrix threshold is exact for the central profile $\xi=0$, which need not be the only profile;
  elsewhere it is sufficient, not exact.
\item \textbf{By contrast, mixtures and fixed two-field combinations only reweight as $t\to1$.} Label noise weights
  example $i$ by $p_i^{(h)}(y)$ (Thm.~\ref{thm:endpoint}); positive mixtures, bounded nonnegative guidance
  schedules of bounded variation and fixed combinations of two fields end on an atom a.s.\ (Thms.~\ref{thm:posmix},
  \ref{thm:twofields}). For guidance of fixed strength $w\ge0$ this follows from \citet{jiang2026guidance} with
  \citet[version~2]{liu2026geometric}; together they also cover absolutely continuous schedules of
  finite variation whose deviation from the limit is square integrable in logarithmic time; new are positive mixtures, from two fields to arbitrary mixing measures, and nonnegative schedules of bounded variation with jumps or arbitrarily slow approach to their limit.
\item \textbf{What transfers to a learned field.} A network with integrable Lipschitz bounds has an
  atomless endpoint law, a standard property of Lipschitz flows, so it puts no mass on a blend or on
  a training example (Prop.~\ref{prop:regular}(a)); in one dimension a data predictor ends at the
  fixed points of its prediction, and the attracting ones carry mass (Prop.~\ref{prop:regular}(b)); in $d\le2$ our networks reproduce the basin in more than one seed only with an oracle
  input centred at a tie known in advance, and even then not in every seed
  (Sec.~\ref{sec:intervention-tests}).
\end{enumerate}
\fi

\moveblock{practice}{%
\paragraph{What this means in practice.}\label{par:practice} Every statement below concerns the exact field, not a
trained model. Our trained image networks do not reach it: their samples do not follow the
label-noise reference, and a sizeable fraction fails the nearest-neighbour ratio test of
\citet{yoon2023memorization}, although most of those remain copies of one training image under self-supervised copy
detection (SSCD, \citealp{pizzi2022self}) at cosine $0.5$ and under the extraction criterion of \citet[Section~5.1]{carlini2023extracting}
(Section~\ref{sec:intervention-tests}; Table~\ref{tab:criteria}).
\begin{itemize}[leftmargin=1.5em,itemsep=2pt]
\ificlr\else
\item \textbf{What transfers to trained samplers, and what does not.} An intervention that only
    reweights the exact field as $t\uparrow1$, with positive priors, leaves the limiting regression
  target on the training set: the share of outputs that copy some training record stays one in that
  limit, so a reduction of that share in a trained sampler, measured at a threshold
  (Table~\ref{tab:criteria}), comes from the fit, the finite cutoff, the discretisation or a
  stochastic sampler's noise, the first three of which we separate only for our own networks
  (Section~\ref{sec:intervention-tests}; Appendix~\ref{app:kernel-protocol}), while how often each record is returned is set by
  the endpoint weights, which the intervention does change. The
  atom-versus-blend dichotomy does not transfer: a learned field with integrable Lipschitz bounds
  has an atomless endpoint law (Proposition~\ref{prop:regular}), the exact blend lives in a boundary
  layer of width $O(\eps^2)$ that needs a data predictor with Lipschitz constant of order $\eps^{-2}$, our standard
  velocity MLPs in $d\le2$ miss it, and networks reach it in more than one seed only with an input
  centred at a known tie, and even then not in every seed (Table~\ref{tab:learned-main}).
  Conversely, trained label-noise networks put $0.168$ to $0.276$ of their CIFAR-10 samples outside
  the nearest-neighbour ratio test, where the exact field from the same sources puts none;
  most of those remain SSCD copies of one image, and about one in six of those ratio-test failures
  has SSCD cosine above $0.5$ to a pair average and higher than to either image, but among samples
  and held-out test images that clear that floor similar shares are nearer the pair average, so this
  does not show composites of two records (Section~\ref{sec:intervention-tests}).
  The theorems neither predict nor bound what a trained sampler returns.
\fi
\item \textbf{Under the exact field, these knobs carry no guarantee against replication.} With label
  noise, label averaging, guidance with $w\in[-1,0)$ and bounded nonnegative guidance schedules of bounded
  variation, the exact field only reweights the training examples in the limit $t\uparrow1$, with positive
  priors: the share of outputs that copy some training record is one in that limit, and only the
  endpoint weights, which set how often each record is returned, change. Randomising the
  conditioning reduces copying in trained text-to-image models~\citep{somepalli2023copying}, and
  withholding guidance early reduces memorisation~\citep{jain2025attraction}; both report a
  percentile of an SSCD similarity, not the copy share. Both use variance-preserving latent
  diffusion, not the linear interpolant. The bridge is a change of variables
  (Appendix~\ref{apx:comparison}): for $x_t=\alpha_tx_0+\sigma_tz$, the probability-flow ODE in
  $y=x/\alpha_t$ and the noise-to-signal ratio $\varsigma=\sigma_t/\alpha_t$ is the heat-flow ODE
  into which our field also changes, and classifier-free guidance combines noise predictions with
  coefficients $1+w$ and $-w$, which sum to one, so it is the same combination of scores. The bridge
  covers the exact fields of the latent codes of the training images, one fixed code per image, and
  deterministic integrators of that ODE; the atoms are then these codes, not the images. \citet{jain2025attraction}
  sample with the multistep DPM-Solver~\citep{lu2022dpm} in $50$ steps, a deterministic integrator;
  \citet{somepalli2023copying} sample in $50$ steps at guidance $7.5$ with the default settings of
  their library and do not name the sampler, so for them what follows holds only if it is
  deterministic, and only for fixed codes: their released training script draws a new latent at every step
  (Appendix~\ref{apx:comparison}). \citet{somepalli2023copying} fine-tune on
  LAION-10k with each image's own caption and prompt with the training captions; their arm that
  adds Gaussian noise to the text embedding during training is label noise and gives positive
  priors, whereas random caption replacement gives them only at prompts its replacement law can
  produce, which we do not check. \citet{jain2025attraction} sample unconditionally up to a fixed
  time $t_0$ and guide with a fixed weight after it, at LAION training captions and at an
  Imagenette template shared by every image of a class. On $[0,t_0]$ the exact fields are
  Lipschitz, so the flow map to $t_0$ preserves null sets (Appendix~\ref{apx:delayed-guidance}), and from $t_0$ the schedule is one of
  Theorem~\ref{thm:twofields}(c); the same argument covers their opposite guidance before $t_0$, a
  fixed combination of exact fields, but not a transition time that depends on the trajectory.
  It also covers condition annealing~\citep{sadat2024cads} and guidance limited to an interval of noise
  levels~\citep{kynkaanniemi2024interval}.
  So with positive priors, or at a prompt that identifies one training image under hard
  conditioning (Theorem~\ref{thm:twofields}(b), whose time-dependent extension in
  Appendix~\ref{apx:pf-cfgatom} starts at any $t_0$), the endpoint law of the exact flow does not
  account for a reduction of the copy share. With fixed codes this covers the
  Gaussian-noise arm, and the runs at LAION training captions if those captions identify one image,
  which we have not checked; for a template shared by several images we prove only local results
  (last column of Table~\ref{tab:interventions}). We know of no published study that is confirmed to meet
  all these conditions, and we do not test where any reported reduction comes
  from. For
  label averaging and guidance with $w\in[-1,0)$ we know of no such evidence. Moving the support needs a mechanism
  such as endpoint noise (Proposition~\ref{prop:tgtnoise}), a smoothed bootstrap whose source record
  $M$ repeated queries recover to Euclidean error of order $\rho\sqrt{d/M}$ (under label noise,
  after the queries are clustered by record); formal guarantees come from private
  training~\citep{dwork2014algorithmic,dockhorn2023differentially}.
\item \textbf{Which record is returned is computable from the labels.} Under label noise the record
  and its probability $p_i^{(h)}(y)$ follow from the training labels, $h$ and the query, so anyone
  who holds the labels can rank the records the exact field returns for any label. Labels are
  public when they are released with a model or a dataset, as captions or class names are, and when
  they are part of the record, as in inpainting, where the label is the observed part of an image.
  The adversary of \citet[Section~5.3]{carlini2023extracting} holds the observed half of a
  CIFAR-10 training image, not the image, and asks the sampler to complete it; our CIFAR-10 design
  instantiates it, with $y^i$ the top half of $a_i$. Under the exact field its one-query success
  probability is the self-weight $p_i^{(h)}(y^i)$. We call the probability that a query returns a
  record its exposure at that query (Table~\ref{tab:criteria}); it is not the canary exposure
  of \citet{carlini2019secret}. Over the $48$ conditions of
  Table~\ref{tab:cifar-kernel} the self-weight has minimum, median and maximum $0.194$, $0.930$ and
  $1.000$ at $h=4$, $0.057$, $0.497$ and $0.998$ at $h=5$, and $0.024$, $0.148$ and $0.934$ at
  $h=6$, and at every condition and bandwidth the largest weight $\max_jp_j^{(h)}(y^i)$ is the
  self-weight, so its distribution is the same. With $M$ queries at $y$, whose sources are
  independent, record $i$ is returned at least once with probability $1-(1-p_i^{(h)}(y))^M$; for
  probability $\tfrac12$ the median condition needs $1$ query at $h=4$ and $5$ at $h=6$, and the
  worst $4$ and $29$. An adversary who holds all the labels and chooses the query does better: if
  $y^i$ is a vertex of the convex hull of the labels, as all $2000$ labels of our CIFAR-10 draw are
  (Appendix~\ref{app:kernel-protocol}), the query $y^i+\lambda u$ with $\langle u,y^j-y^i\rangle<0$
  for every $j\ne i$ sends $p_i^{(h)}$ to $1$ as $\lambda\to\infty$, for every $h>0$. In privacy terms,
  $p_i^{(h)}(y)$ is also the true-positive rate, at zero false-positive rate, of a one-query
  membership test by an adversary who holds $a_i$ and tests for an exact match, since the exact
  field never returns a non-member exactly unless it duplicates a member. An
  $(\varepsilon,\delta)$-differentially private sampler bounds that rate by
  $e^{\varepsilon}\cdot0+\delta$, so for distinct records the exact field is differentially private
  only with $\delta\ge\max_ip_i^{(h)}(y)\ge1/N$. The effective
  number of records $n_{\mathrm{eff}}=1/\sum_i(p_i^{(h)}(y))^2$ summarises the exposure at a query:
  the most exposed record is returned with probability at least $1/n_{\mathrm{eff}}$, and on
  CIFAR-10 the mean of $n_{\mathrm{eff}}$ over the $48$ conditions
  is $2.6$ at $h=4$ and $74.9$ at $h=6$. This is an idealised reference: no result orders the leakage of a trained sampler below it, and trained
  networks put samples outside the nearest-neighbour ratio test where the exact field puts
  none (Appendix~\ref{app:kernel-protocol}). Under guidance the support is the same, but the weights have no closed
  form, and neither ranking transfers to our trained image networks; an external auditor with
  black-box access cannot use it.
\item \textbf{A sign rule marks the boundary.} With positive priors, among fixed positive mixtures, fixed
  combinations of two fields and bounded nonnegative guidance schedules of bounded variation none changes the support
  without added noise; a signed combination of three or more fields can, and at a two-example tie
  a combination with constant coefficients does so only when an intermediate field is subtracted.
  The conjunction is one such combination, and there the blend arises for conditions that conflict
  at a tie, favouring different examples; a positive prompt with a milder negative prompt that
  favours the same example is another, and it blends only for a bounded interval of negative scales
  (Section~\ref{sec:conjunction}). The two-atom conjunction threshold is exponentially
  small in the confidence $B$ of each condition, and $w>w_c$ exactly when $B>\operatorname{asinh}(1/\sqrt w)$;
  whether the guidance strengths of a deployed sampler exceed it depends on its $B$, which we do not
  estimate, and which has no direct analogue for class or text conditioning. Fixed-step explicit
  samplers are not a reliable mitigation: in our positive control, fixed-step RK4 ends at the blend when the
  field is coded through logits, a rounding effect, and leaves the attracting tie for the training
  atoms when it is coded in the blow-up coordinate (Appendix~\ref{app:intervention-protocol}).
\item \textbf{Whether a blend leaks depends on the criterion.} These remarks concern exact blends of
  the exact field. We say that a record leaks when the sampler returns it, a copy, or a point from
  which it can be reconstructed. An exact midpoint is equidistant from its two records, so the ratio
  criterion of \citet[Section~5.1]{carlini2023extracting}, the $\ell_2$ distance to a record over
  $0.5$ times the mean distance to the $50$ nearest training images, flags it as a copy of both
  records or of neither. A pixelwise average of two images may reveal both to a perceptual test or a copy-detection
  descriptor~\citep{pizzi2022self}, and an exact midpoint $z$ of $a_i$ and $a_j$ gives
  $a_j=2z-a_i$ to an adversary who holds $a_i$ and knows the pairing. Blends alone can suffice. If
  the pairs whose midpoints are returned contain an odd cycle $i_1,\dots,i_{2r+1}$, the alternating
  sum of its midpoints $m_{jk}=(a_j+a_k)/2$ gives a record,
  $a_{i_1}=\sum_{s=1}^{2r+1}(-1)^{s+1}m_{i_si_{s+1}}$ with $i_{2r+2}=i_1$, so on a triangle
  $a_i=m_{ij}+m_{ik}-m_{jk}$, and the centroid $c$ and one midpoint give the third vertex,
  $a_k=3c-2m_{ij}$; along an even cycle the alternating sum vanishes and gives nothing. Three conditions
  limit this. The errors of the outputs add up along the cycle, as an error in $z$ doubles in $2z-a_i$. The
  adversary has to know which outputs share a record: the inner product of two mixtures can tell whether they share
  an image~\citep[Section~2.1]{huang2020instahide}, and attacks recover private images even from mixtures with
  random sign flips~\citep{carlini2021private,huang2020sample}, but we have not tested this step on blends. With class labels
  a midpoint joins records of two different classes, so an odd cycle needs at least three classes. For a latent model the identities hold for the latent codes, so the outputs have
  to be encoded first. Duplicated records add their
  weights to one atom, and a blend of two near-duplicates is a copy of both. At two CIFAR-10
  near-duplicate pairs, each completed by adding one image to a training draw, the exact composite sends $0.125$ and $0.357$ of
  its sources to the midpoint at $2w_c$; the midpoint has SSCD cosine above $0.94$ to both images,
  and the ratio test of Appendix~\ref{app:kernel-protocol} fails it, but at
  $32\times32$ the descriptor also calls the midpoints of six of our eight distinct pairs copies of
  both, at cosine at most $0.81$ to the farther image (Appendix~\ref{app:cifar-composition}).
\item \textbf{The statements concern support at fixed $N$.} The floor in~\eqref{eq:w2floor} is the
  mean squared distance from the posterior to the nearest training atom, which typically decreases
  like $N^{-2/d}$~\citep{graf2000quantization}, so atomic support is compatible with a small
  distance to the posterior at large $N$.
\end{itemize}
}%

\ificlr\else
\paragraph{Organisation.} Section~\ref{sec:related} places the results in the literature.
Section~\ref{sec:setup} fixes notation, and Section~\ref{sec:theory} describes the exact field and
its label-noise law. Section~\ref{sec:intervention-atomicity} opens with the two-step proof template
that all intervention results share and then treats the interventions, from
positive mixtures to the spectral criterion and the composition of conditions.
Section~\ref{sec:regular-learned} says what a learned field needs to reach a blend, and
Section~\ref{sec:intervention-tests} gives the numerical evidence. All proofs are in the
appendices.
\fi

\section{Related work}
\label{sec:related}

\ificlr
\ificml
\paragraph{Memorisation and other routes off the training set.} The empirical minimiser memorises
\citep{biroli2024dynamical,gu2023memorization,bertrand2025closed}, as does a stochastic sampler whose
score error stays bounded \citep[Theorem~2]{pidstrigach2022manifolds}; generalisation departs from it
through inductive biases and training dynamics
\citep{kadkhodaie2024generalization,bonnaire2025why}, a smoothed score
\citep{scarvelis2025closedform,chen2026scoresmoothing}, locality
\citep{niedoba2024mechanistic}, also with equivariance \citep{kamb2024creativity}, or smooth learned
scores that interpolate between modes, as the true score does not \citep{aithal2024hallucinations}.
Each replaces the exact field; we keep it and change only how fields are combined.

\paragraph{Convergence of the flow.} \citet[Theorem~2.5, version~2]{liu2026geometric} show that
every trajectory of a fixed combination of the scores of two finite atomic laws converges and leave open which
limits are reached (their Section~7); with the cutoff density of
\citet[Theorem~4.2, version~2]{jiang2026guidance} this gives, for positive priors, atomic endpoints almost surely at fixed $w\ge0$
(Appendix~\ref{apx:comparison}, Table~\ref{tab:comparison}). \citet[Theorem~3]{azangulov2026adaptive} treat the stochastic
sampler, and \citet[Theorem~3.1]{cao2026robustness} disjoint convex supports, which excludes finite
data.

\paragraph{Guidance and composition.} Guidance does not sample the guided target
law~\citep{chidambaram2024guidance,bradley2024cfg}, but it recovers the class-conditional law in the
high-dimensional limit of \citet{pavasovic2025cfg}. It is linked to memorisation
empirically~\citep{wen2024detecting,jain2025attraction} and in theory~\citep{kim2025how}. Composition adds
guidance terms~\citep{liu2022composable}. The sum samples the product of experts if the
conditions are independent given the noised sample~\citep{alesiani2026logical}, not in
general~\citep{du2023reduce}: trained models~\citep{gaudi2025coind} and classes that share no example
violate this. \citet{garipov2023sculpting} and the AND operator of
\citet{skreta2025superposition} use state-dependent coefficients. We ask where the exact flow ends,
for finite data and coefficients that do not depend on the state. Our blends come from the sum of scores, not the product: a
product of positive priors is again a positive prior, so its exact field ends on an atom
(Theorem~\ref{thm:posmix}; Appendix~\ref{app:moved-related}).
\else
\paragraph{Memorisation and other routes off the training set.} The empirical minimiser memorises
\citep{biroli2024dynamical,gu2023memorization,bertrand2025closed}, and trained denoisers
generalise through inductive biases and training dynamics \citep{kadkhodaie2024generalization,bonnaire2025why}. Two
closed-form routes leave the training set by changing the field itself, score smoothing
\citep{scarvelis2025closedform,chen2026scoresmoothing} and locality with equivariance \citep{kamb2024creativity,niedoba2024mechanistic}; both are outside our scope, as is the interpolation between modes by trained networks \citep{aithal2024hallucinations}.

\paragraph{Convergence of the flow.} For two finite atomic laws with a constant weight, every trajectory converges \citep[Theorem~2.5, version~2]{liu2026geometric}, for guidance between nested supports to an atom or a tie of atoms, and which limits are reached is left open there (their Section~7); with the cutoff density of
\citet[Theorem~4.2, version~2]{jiang2026guidance} this gives atomic endpoints at fixed $w\ge0$
(Appendix~\ref{apx:comparison}). \citet[Theorem~3]{azangulov2026adaptive} treat the stochastic
sampler, and \citet[Theorem~3.1]{cao2026robustness} disjoint convex supports, which excludes finite
data.

\paragraph{Guidance and composition.} Guidance does not sample the guided target
law~\citep{chidambaram2024guidance,bradley2024cfg}; \citet{pavasovic2025cfg} analyse it in a
high-dimensional limit, whereas we fix finite data. Compositional generation adds guidance terms
\citep{liu2022composable,garipov2023sculpting}; \citet{du2023reduce} show that the summed scores are not the
scores of the noised product of the conditional laws. Over strictly positive priors on the atoms
this product-of-experts~\citep{hinton2002training} target is again a strictly positive prior, whose exact field ends on an atom
almost surely (Theorem~\ref{thm:posmix}): our blends belong to the score-sum conjunction, not to
the product, and arise because the conjunction does not sample its product target.{} The AND operator of \citet{skreta2025superposition} steers with state-dependent
weights towards points of equal density, the ties at which our blends form; we cover
constant weights only. Appendix~\ref{app:moved-related} gives more related work.
\fi
\fi
\moveblock{relatedfull}{%
\paragraph{Memorisation by the empirical optimum.} That the empirical minimiser memorises is well
established
\citep{pidstrigach2022manifolds,biroli2024dynamical,gao2024flow,gu2023memorization,buchanan2025edge,bertrand2025closed,li2026memory}.
For the stochastic sampler this survives approximation: with a score that stays at a bounded distance from
the empirical score, the sampler still returns training examples only, so a model that generalises has
an unbounded error \citep[Theorem~2]{pidstrigach2022manifolds}.
Trained denoisers generalise through inductive biases or training dynamics that keep them away
from it \citep{kadkhodaie2024generalization,kamb2024creativity,niedoba2024mechanistic,bonnaire2025why}. \citet{vastola2025generalization} attributes part of this to the noise in the regression target; \citet{bertrand2025closed} dispute this for flow matching, finding on image data that training against the closed-form target generalises as well. For the exact empirical score, \citet{biroli2024dynamical}
separate a speciation time, when the class is chosen, from a collapse time, when the trajectory is
captured by one training point, and \citet{raya2023ssb} describe the choice as a symmetry
breaking. Basins of attraction around training points and spurious states, attractors that blend training samples, are studied by \citet{pham2025memorization} and \citet{pham2026thesis}. For the unconditional exact field from a Gaussian source to equally weighted atoms, \citet[Theorems~5 and~7]{pierret2026tessellations} show that the initial points sent to each atom form an open set homeomorphic to a ball, and that these cells are not Laguerre cells; they do not treat conditioning or guidance.
Classical Hopfield networks also exhibit mixed-pattern (spurious)
states: symmetric mixtures of an odd number of stored patterns can
become locally stable below a temperature threshold, whereas
even-sized mixtures remain unstable in the finite-pattern model
studied by \citet{amit1985spinglass}. Dense associative memories
provide a modern energy-based extension of this perspective
\citep{krotov2016dense}, and diffusion models trained on discrete
patterns have been connected to modern Hopfield energies by
\citet{ambrogioni2024dispersed}. With a uniform prior and atoms of
equal norm, the posterior mean $\sum_jq_{p,j}a_j$ in \eqref{eq:prior-field}
is one update of a modern Hopfield network with inverse temperature
$t/\eps^2$ \citep{ramsauer2021hopfield}. There, metastable states
average several stored patterns after a single retrieval at low
inverse temperature; here the inverse temperature grows without
bound along the flow, a single field ends on one training point, and
a blend needs a subtracted field. The analogy with our sign rule
is spectral rather than mechanism-level: in both settings, the
stability of a mixed state is determined by the spectrum of its
linearized stability operator, but here the transition is driven
specifically by the signed covariance correction
$\Gamma_w=C_{\mathrm{av}}-w(C_{\mathrm u}-C_{\mathrm{av}})$
(Theorem~\ref{thm:spectral}(d)).
Samples interpolating between modes of the data are studied by
\citet{aithal2024hallucinations}, who attribute them to the smoothness of learned scores rather
than to the exact field. We ask instead which modifications of the exact field change where it
ends.

\paragraph{Label noise and kernel readings.} Kernel readings of finite-support flows are not new
\citep{scarvelis2025closedform,chen2026scoresmoothing,smola2026support}. \citet[Theorem~5.1]{scarvelis2025closedform} smooth the closed-form score with $M$ noise draws; as the step size goes to zero their samples converge to barycentres of $M$-tuples of training points, convex combinations with weights in multiples of $1/M$. They change a single field; our blends come from a signed combination of exact fields.
\citet[Definition~6.2 and Theorem~6.4]{baptista2025memorization} give the empirical law on the
samples sharing an observed label and the corresponding optimal score.
\citet{physicscfm2026} derive the collapse of \eqref{eq:hard-average} for partition-of-unity weights over the training labels (their Section~3.2) and analyse cell-conditioned flows (Section~3.3); for overtrained one-dimensional networks they report a conditional standard deviation that shrinks towards zero at every label (Section~3.4). The
Nadaraya--Watson endpoint law of Section~\ref{sec:theory} is therefore a reference, not a new
identity. Gaussian noise on a conditioning signal is the conditioning augmentation
of~\citet{ho2022cascaded}, which \citet{sadat2024cads} anneal at inference. Randomised
conditioning reduces copying in trained models~\citep{somepalli2023copying}, as the random-token
baseline of \citet{wen2024detecting} also shows.
\citet[Theorems~2--3]{pfrommer2025conditional} derive label-smoothness interpolants that need not
be positive averages.

\paragraph{Guidance.} Guidance does not sample the guided target law in general \citep[Theorems~1--2]{chidambaram2024guidance}, as \citet[Theorem~2]{bradley2024cfg} also show for classifier-free guidance with DDIM and DDPM samplers. For Gaussian mixtures, \citet[Theorems~3.3 and~4.2]{wu2024theoretical} show that a guided deterministic sampler never has lower classification confidence (under conditions on the centres) or higher differential entropy than the unguided one. \citet{pavasovic2025cfg} show that
classifier-free guidance recovers the class-conditional law in a high-dimensional limit and propose generalised guidance forms; we instead fix a finite training set and ask where the exact flow ends. For a two-component Gaussian mixture with exact scores, \citet[Theorem~3.3]{jin2026stagewise} show that under deterministic classifier-free guidance the weaker mode keeps a basin that does not depend on the guidance strength. For high-dimensional Gaussian mixtures with exact scores, \citet{ventura2026distortions} argue by mean-field methods that guidance distorts the conditional law when the number of classes grows exponentially with the dimension, and that a window in which the guidance strength is negative restores diversity; Theorem~\ref{thm:twofields}(c) covers nonnegative schedules only. For the stochastic sampler with exact denoisers, in the SDE limit, it equals a DDIM predictor followed by a Langevin corrector \citep[Theorem~3]{bradley2024cfg}; the deterministic sampler, which we study, they leave open. Guidance can be applied with a bad version of the model as the unconditional term~\citep{karras2024autoguidance}, and \citet{jain2025attraction} link it to memorisation in trained models. \citet[Theorems~3 and~6]{kim2025how} analyse guided reproduction by Bayes-optimal predictors: guidance amplifies the first-step prediction of a training image, and the final error is bounded by posterior probabilities of the two branches, which they do not show are close to one. Theorem~\ref{thm:twofields}(b) shows that under hard conditioning at an identifying label every trajectory of the exact flow ends at that training example, for every $w\ge0$. \citet{chen2024memorizationfree} steer trained samplers away from memorised images with guidance that switches on when the predicted image is close to its nearest training image, with scales that grow with that similarity and a negative prompt taken from that image's caption; its coefficients depend on the state, so Theorem~\ref{thm:twofields} does not cover it. \citet{zheng2023guided} apply
classifier-free guidance to flow matching, the setting of our fields. Negative prompts are studied
empirically by \citet{ban2024negative}; Perp-Neg~\citep{armandpour2023reimagine} projects the
negative term, and dynamic negative guidance~\citep{koulischer2025dynamic} lets its weight depend
on time and state, so neither has the constant or time-only coefficients treated here.

\paragraph{Convergence of the flow.} \citet[Theorem~3.7, version~3]{liu2025pde} prove that almost
every trajectory of a single score flow converges to the compact data support.
\citet[Theorem~5.3]{wan2025elucidating} prove for flow-matching ODEs from a Gaussian source, finite data included, that
almost every trajectory converges and that the endpoint law is the data law.
\citet[Theorem~2.5, version~2]{liu2026geometric} prove that for a mixture or guidance of the scores
of exactly two finite atomic laws, with weights $\lambda$ and $1-\lambda$ for a constant
$\lambda\ge0$, every trajectory converges to one of finitely
many nearest-support equilibria, which for a mixture are the critical points of a distance
potential. In their Remark~2.7 a trajectory stays at the midpoint of two atoms, so the limit need
not be a local minimiser, and which equilibria are reached is left open (their
Section~7).\moveblock{caiflow}{ For the flow-matching field itself, \citet{cai2026particle} follow
single trajectories of the exact field under classifier-free guidance of fixed strength, for a
conditional law that restricts the data law to a subset: trajectories are attracted to a ball
around an extrapolated mean and absorbed by an inflated convex hull of the conditional support, and
near a separated conditional cluster they approach a neighbourhood of it at rate $O(1-t)$; these
statements locate the trajectory in sets and do not identify its limit.} For the stochastic sampler
with exact scores, compactly supported data and a class of positive probability,
\citet[Theorem~3 and Remark~4]{azangulov2026adaptive} prove that bounded guidance whose strength stays uniformly above $-1/2$
and may depend on time and state ends in the support of the conditional law almost surely. The proof compares
path laws through Girsanov's theorem. For deterministic guidance, \citet[Theorem~4.2, version~2]{jiang2026guidance}
give the density at a positive noise cutoff. For two positive priors on a common finite support,
their formula bounds the mass away from the atoms uniformly as the cutoff decreases. Combined with
the pathwise convergence of \citet{liu2026geometric}, it gives atomic endpoints for almost every
initial point at fixed guidance strength $w\ge0$ (Appendix~\ref{apx:comparison}). Our direct
trajectory argument treats arbitrary fixed probability mixtures of positive-prior fields and
bounded nonnegative guidance schedules of bounded variation near the endpoint. We also identify
three-field conjunctions that send positive mass to a point between training atoms.

\paragraph{Composition.} Compositional generation adds the guidance terms of several conditions
\citep{liu2022composable}. \citet{du2023reduce} show that the summed scores are not the scores of
the noised product of the conditional laws, so reverse diffusion with them does not sample the
product of experts~\citep{hinton2002training}, and replace it by annealed MCMC.\ificml{} Over strictly
positive priors on the atoms this product target is again a strictly positive prior, whose exact
field ends on an atom almost surely (Theorem~\ref{thm:posmix}): our blends belong to the score-sum
conjunction, not to the product, and arise because the conjunction does not sample its product target. \citet[Proposition~3.3]{skreta2025feynman} correct the summed-score sampler with Feynman--Kac weights and sequential Monte Carlo resampling so that it samples the product of experts; our blends arise in the uncorrected deterministic flow.\fi{}
The sum is exact if the conditions are independent given the noised sample, since their guidance terms
then add up to the guidance term of the conjunction \citep[Proposition~3.1 in arXiv
version~2]{alesiani2026logical}. \citet{gaudi2025coind} find that trained conditional models violate the
independence of the conditions given the image, even when every combination is seen in training, and
enforce it with an added loss. Two classes that share no example never have this property: no example
carries both labels, while at every noised sample each class has positive posterior probability. This is
the case in which we find blends without a threshold (Proposition~\ref{prop:shared-tie}).
\citet{golatkar2024cpr} average the score of a model of public data with that of a model that also draws
on private data, to bound what the output reveals about the private data in the sense of near
access-freeness~\citep{vyas2023provable}. The exact fields of two disjoint data sets have disjoint
supports, a case for which we have only a local result (Theorem~\ref{thm:hardconj-class}).
\citet{garipov2023sculpting} compose iterative generative processes, including diffusion models,
through classifier guidance, so with weights that depend on the state. \citet{bradley2025mechanisms} characterise when linear
score composition achieves a meaningful projective composition, \citet{skreta2025superposition}
define AND and OR operators for diffusion and flow fields, and \citet{miglior2026compflow} compose
velocity fields for multi-condition generation. These works ask whether composition samples the
intended law. We ask where it ends on the exact empirical field, and we are not aware of an
analysis of that question.

\paragraph{Replication, membership and privacy.} Trained diffusion models can return training
images \citep{carlini2023extracting,somepalli2023diffusion}, and membership can be inferred from
their losses or trajectories \citep{duan2023are,matsumoto2023membership}, also for flow
matching \citep{sesmat2026leaks}. Formal protection comes from private training
\citep{dockhorn2023differentially}. Our results concern the exact field, not a trained model:
they say which sampler settings can return a training record there. They are not an attack on any
deployed model, nor a defence.
}%

\section{Setup and notation}
\label{sec:setup}

\ificlr\else This section fixes the training set, the objective and the notation used by every later result.
\fi For vectors, $|\cdot|$ is the Euclidean norm; for a random vector, $\Var$ is the total
variance $\tr\Cov$.

\paragraph{Sampling law.} Fix a training set~$\D=\{(x^i,y^i)\}_{i=1}^N$ with $x^i\in\R^d$ and
$y^i\in\R^k$, call $a_i:=x^i$ the \defn{atoms}, and write $\rhohat_X=N^{-1}\sum_i\delta_{a_i}$. Draw independently
\begin{equation}
\icmlstart I\sim\mathrm{Unif}\{1,\dots,N\},\qquad t\sim\mathrm{Unif}(0,1),\icmlqbr X_0\sim\pi_0=\N(0,I_d),\icmlend
\label{eq:sampling}
\end{equation}
and put $X_1=a_I$ and $Y=y^I$. The interpolant is $X_t=(1-t)X_0+tX_1$, with target $U=X_1-X_0$.
The data end is $t=1$, and $\eps:=1-t$ is the remaining time.

\paragraph{Conditioning and objective.} For $h>0$ we minimise
\begin{equation}
L_h(v)=\E\big[\,|U-v(X_t,t,\widetilde Y)|^2\,\big]
\label{eq:objective}
\end{equation}
over square-integrable vector fields, where $\widetilde Y=Y+h\omega$ with $\omega\sim\N(0,I_k)$ drawn
independently at every step (\emph{label noise}, not wrong labels as in \citealp{na2024labelnoise}), and $h$ is the bandwidth of the label kernel
$K_h(u)=(2\pi h^2)^{-k/2}\exp(-|u|^2/2h^2)$. Hard conditioning is $h=0$, with $\widetilde Y=Y$; the
unconditional objective omits the label. We write $p_1^{(h)}(\cdot\mid y)$ for the endpoint law
of the minimiser's flow from~$\pi_0$ at a fixed condition~$y$, a weak limit as $t\uparrow1$,
and $p_1^{\mathrm{unc}}$ for the unconditional one. At $h=0$ the objective constrains the field
only at observed labels \citep[cf.][]{baptista2025memorization}, so hard-conditioning
statements concern training labels; at $h>0$ the reference is defined at every label.

\begin{assumption}[Standing]
\label{as:standing}
\emph{(i)} $\D$ is fixed: the expectation in \eqref{eq:objective} is over
$(I,X_0,t,\omega)$ only. \emph{(ii)} The interpolant is the linear one above.
\emph{(iii)} Labels identify: $y^i\neq y^j$ for $i\neq j$.
\end{assumption}

\noindent\textbf{Terms} (Table~\ref{tab:notation})\textbf{.} Training example, atom and record mean the same. A field's prior is its weights
on the atoms, not an adversary's belief, and its log-odds between two atoms are those of the prior. A \defn{tie} is a
point with two or more nearest atoms. A source is an initial point; an ``absolutely continuous source'' is its law. In $\Pr(X_1=z)$, $X_1$ is the endpoint of the flow. An \defn{intervention} modifies the exact field (not causal); a
\defn{blend} is an off-atom point with positive endpoint mass\ificml\else, analogous to a spurious
state~\citep{pham2025memorization} but of the exact field and only under a signed combination of
fields\fi; it is a function of training records, so leaving the training set
is not a privacy guarantee (\ificml Impact Statement\else\ificlr Ethics statement\else Broader impact statement\fi\fi). A \defn{copy} is an output
equal to a record or, for a trained network, close to one record by a test of Table~\ref{tab:criteria}.

\moveblock{lineargauss}{In the linear-Gaussian experiment, $y=Ax+\eta$ with $\eta\sim\N(0,\sigma_{\mathrm{obs}}^2I_k)$,
and the analytic posterior has covariance~$\Sigmapost$; $\Xhat$ denotes the covariance of
$\rhohat_X$.
}%

\section{Exact fields under interventions}
\label{sec:main-results}

\subsection{The exact reference}
\label{sec:theory}

\ificlr
The exact field minimises \eqref{eq:objective} under Assumption~\ref{as:standing}. It is described by two known results,
Fact~\ref{fact:exact} and Theorem~\ref{thm:endpoint}. By the $L^2$ projection, the
minimiser is the conditional mean $\vstar(x,t,y)=\E[U\mid X_t=x,t,\widetilde Y=y]$.

Under hard
conditioning ($h=0$) it is $(a_i-x)/\eps$ at the label $y^i$, whose flow sends every source to
$a_i$. Under label noise ($h>0$) it is a Nadaraya--Watson regression over the
atoms~\citep{nadaraya1964estimating,watson1964smooth}, and its endpoint law at a query $y$ is
$p_1^{(h)}(\cdot\mid y)=\sum_ip_i^{(h)}(y)\,\delta_{a_i}$, with label weights
$p_i^{(h)}(y)=K_h(y-y^i)/\sum_jK_h(y-y^j)$ (Theorem~\ref{thm:endpoint},
cf.~\citealp[Theorem~5.3]{wan2025elucidating}): label noise redistributes weight over the atoms
and puts none off them.
\else
This subsection describes the exact field that the rest of the paper modifies. Under hard
conditioning it sends every source to one training example; under label noise it returns the
training examples with weights computable from the labels (Theorem~\ref{thm:endpoint}). These two
facts are the reference against which Section~\ref{sec:intervention-atomicity} measures every
intervention, and the variance of the label-noise law is the reference against which
Section~\ref{sec:intervention-tests} measures trained networks. Everything concerns the exact
field, the minimiser of \eqref{eq:objective} under Assumption~\ref{as:standing}; proofs are in
Appendix~\ref{app:proofs}. Part~(a) of the first statement is the standard $L^2$ decomposition
behind flow-matching objectives \citep{lipman2023flow,albergo2023building,liu2023rectified};
part~(b) is known \citep[Theorem~6.4]{baptista2025memorization}, and part~(c) is a
Nadaraya--Watson regression over the atoms~\citep{nadaraya1964estimating,watson1964smooth}.
We collect them as a fact, not as a contribution.
\fi

\moveblock{factexactblk}{%
\begin{restatable}[{Exact field; (b) cf.\ \citealp[Theorem~6.4]{baptista2025memorization}}]{fact}{factexact}
\label{fact:exact}
\begin{enumerate}[label=(\alph*),leftmargin=2em]
\item \emph{($L^2$ projection.)} For every square-integrable $v$,
  \begin{equation}
  L_h(v)=\E\bigl[\Var(U\mid X_t,t,\widetilde Y)\bigr]
  +\E\,\bigl|v-\E[U\mid X_t,t,\widetilde Y]\bigr|^2 .
  \label{eq:projection}
  \end{equation}
  So the a.e.-unique minimiser is $\vstar(x,t,y)=\E[U\mid X_t=x,t,\widetilde Y=y]$, with
  $\inf_v L_h=\E[\Var(U\mid X_t,t,\widetilde Y)]$.
\item \emph{(Hard conditioning, $h=0$.)}
  (i) $v_0^\star(x,t,y^i)=(a_i-x)/\eps$ for $t<1$;
  (ii) $\inf_v L_0(v)=0$;
  (iii) the ODE $\dot x_t=(a_i-x_t)/\eps$ has the explicit solution $x_t=\eps x_0+ta_i$, so
  $x_t\to a_i$ for every $x_0$;
  (iv) $p_1^{(0)}(\cdot\mid y^i)=\delta_{a_i}$, hence $\Cov[p_1^{(0)}(\cdot\mid y^i)]=0$.
\item \emph{(Label noise, $h>0$.)} For $t<1$,
  \begin{equation}
  \vstar(x,t,y)=\sum_i q^{(h)}_i(x,t,y)\,\frac{a_i-x}{\eps},\qquad
  q^{(h)}_i=\frac{\pi_0\!\big(\tfrac{x-ta_i}{\eps}\big)K_h(y-y^i)}
  {\sum_j\pi_0\!\big(\tfrac{x-ta_j}{\eps}\big)K_h(y-y^j)}.
  \label{eq:kernel-field}
  \end{equation}
\end{enumerate}
\proofin{app:proofs}
\end{restatable}
}%

\moveblock{versionconvention}{%
The minimiser is unique only almost everywhere; for $h>0$ the triple $(X_t,t,\widetilde Y)$ has a
positive density, and at $h=0$ the label takes only the values $y^i$, so we always use the explicit
continuous version. All the explicit fields below are
locally Lipschitz on $\R^d\times[0,1)$, so their flows are well posed (Lemma~\ref{lem:wellposed}).
}%
\moveblock{uncond}{The unconditional minimiser instead reaches the full empirical law $\rhohat_X$
(Proposition~\ref{prop:uncond}). Both exact flows memorise; they differ in the conditional
variance, $0$ against $\tr\Xhat$.}
\moveblock{coupling}{With the label weights $p_i^{(h)}(y)=K_h(y-y^i)/\sum_jK_h(y-y^j)$,
Lemma~\ref{lem:mixture-coupling} identifies $\vstar$ with the conditional velocity of the
coupling $I\sim p^{(h)}(y)$, $X_1=a_I$; its marginals solve the flow's continuity equation and
tend to $\law(a_I)$.}

\moveblock{thmendpointblk}{%
\begin{restatable}[{Label-noise endpoint law; (a) cf.\ \citealp[Theorem~5.3]{wan2025elucidating}}]{theorem}{thmendpoint}
\label{thm:endpoint}
\textbf{Setting.} Fix a query $y$.
\begin{enumerate}[label=(\alph*),leftmargin=2em]
\item \emph{(Law.)} For every $h>0$,
  \begin{equation}
  p_1^{(h)}(\cdot\mid y)=\sum_{i=1}^N p_i^{(h)}(y)\,\delta_{a_i}.
  \label{eq:endpoint}
  \end{equation}
\item \emph{(Bandwidth limits at fixed $N$.)} As $h\to\infty$, $p_i^{(h)}(y)\to1/N$ and
  $p_1^{(h)}(\cdot\mid y)\Rightarrow p_1^{\mathrm{unc}}$. If $y$ has a unique nearest label
  $y^{i_\star}$, then as $h\to0$, $p_i^{(h)}(y)\to\ind\{i=i_\star\}$ and
  $p_1^{(h)}(\cdot\mid y)\Rightarrow\delta_{a_{i_\star}}$.
\item \emph{(Support and $W_2$ floor.)} For every $h>0$, and for $h=0$ at $y=y^i$,
  $\operatorname{supp}(p_1^{(h)}(\cdot\mid y))\subseteq\{a_1,\dots,a_N\}$. Consequently, if the
  true posterior $p(\cdot\mid y)$ puts no mass on $\{a_1,\dots,a_N\}$, then in $[0,\infty]$
  \begin{equation}
  W_2^2\big(p_1^{(h)}(\cdot\mid y),\,p(\cdot\mid y)\big)\ \ge\
  \int\operatorname{dist}\big(x,\{a_1,\dots,a_N\}\big)^2\,p(dx\mid y)\ >\ 0,
  \label{eq:w2floor}
  \end{equation}
  and this lower bound does not depend on $h$. Both sides are finite exactly when
  $p(\cdot\mid y)$ has a finite second moment.
\end{enumerate}
\proofin{apx:pf-kernel}
\end{restatable}
}%
\moveblock{covh}{%
The mean and covariance of \eqref{eq:endpoint},
\begin{equation}
\bar x_h(y)=\sum_ip_i^{(h)}(y)\,a_i,\qquad
\Covh(y)=\sum_ip_i^{(h)}(y)\,\bigl(a_i-\bar x_h(y)\bigr)\bigl(a_i-\bar x_h(y)\bigr)^\top,
\label{eq:covh}
\end{equation}
are computable from the training set and are the reference for generated moments. Matching them
does not recover a posterior.
Label noise redistributes weight over the atoms and puts none off them; that sampling with the true
score does not interpolate between modes, as smooth learned scores do, is an observation of
\citet{aithal2024hallucinations}. So matching $\tr\Covh$ to a posterior variance matches a second moment,
not the posterior.\ificlr\else{}
The floor in~\eqref{eq:w2floor} is a statement about the support: it is the mean squared distance
from the posterior to the nearest training atom, which for training atoms drawn from a law with a
positive density decreases as $N$ grows, typically like $N^{-2/d}$ for a posterior with a positive
density on a $d$-dimensional set~\citep{graf2000quantization}, and says nothing about how well
the weights $p_i^{(h)}$ match the posterior.\fi{} Section~\ref{sec:intervention-tests} compares
$\tr\Covh$ with the variance generated by networks trained with label noise.
}%

\subsection{Interventions on exact fields}
\label{sec:intervention-atomicity}

\ificlr
\else
Learners and samplers modify the exact field. Averaging it over nearby labels models a learner
that resolves labels only coarsely, and a sampler adds classifier-free guidance. This subsection asks
which of these interventions keep the endpoints on the training atoms. With positive priors,
positive mixtures (Section~\ref{sec:posmix}) and guidance, including bounded nonnegative schedules of
bounded variation and any fixed combination of two fields (Section~\ref{sec:guidance}), do. Guidance applied to an average of conditional
fields need not (Section~\ref{sec:composition}). Section~\ref{sec:spectral} gives the criterion in
any dimension, and Section~\ref{sec:conjunction} reads it as the composition of conditions.
\fi

Table~\ref{tab:answer} lists where the main interventions end, Table~\ref{tab:interventions} all of them.
Assume the atoms $a_1,\dots,a_N$ are distinct (atoms at one location can be merged by adding
their weights), and let $\Ppos$, the positive priors, be the probability vectors on
$\{1,\dots,N\}$ with all entries positive. For a probability vector $p$, let $v_p$ be the conditional velocity of the
coupling $I\sim p$, $X_1=a_I$ of Lemma~\ref{lem:mixture-coupling}:
\begin{equation}
\icmlstart v_p(x,t)=\sum_j q_{p,j}(x,t)\,\frac{a_j-x}{\eps},\icmlqbr
q_{p,j}(x,t)=\frac{p_j\,\pi_0\big(\tfrac{x-ta_j}{\eps}\big)}
{\sum_\ell p_\ell\,\pi_0\big(\tfrac{x-ta_\ell}{\eps}\big)}.\icmlend
\label{eq:prior-field}
\end{equation}
Then $\vstar(\cdot,\cdot,y)=v_{p^{(h)}(y)}$, with weights $q^{(h)}_i=q_{p^{(h)}(y),i}$. The
unconditional field is $v_{\mathrm{unc}}^\star=v_{p^{\mathrm{unc}}}$ with $p^{\mathrm{unc}}$ uniform,
and the hard field at $y^i$ is $v_{e_i}$. For $z\in\R^d$ let $\nn(z)=\{a_j:|z-a_j|=\min_\ell|z-a_\ell|\}$ be its
nearest atoms. Each affine hull $\operatorname{aff}\nn(z)$ contains at most one point
equidistant from $\nn(z)$, so the sets of candidate endpoints
\begin{equation}
\mathcal C=\{z:z\in\operatorname{conv}\nn(z)\}\ \subseteq\ \mathcal C'=\{z:z\in\operatorname{aff}\nn(z)\}
\label{eq:candidates}
\end{equation}
are finite. They consist of the atoms and of circumcentres of equidistant nearest atoms.

\ificlr
The results for positive priors follow one two-step template. Appendix~\ref{app:moved-theory} has its conditions and
Theorems~\ref{thm:posmix} and~\ref{thm:twofields} in full, Appendix~\ref{app:intervention-proofs} the proofs, in the order of the statements.
In the time $\tau=-\log\eps$ each field reads $\dot x=\bar m-x$, with $\bar m$ a combination, possibly signed, of posterior
means over the atoms, that is, of means under the weights $q_{p,j}$ of \eqref{eq:prior-field}; its divergence is $\beta\Theta-d$, with $\beta=t/\eps^2$ and $\Theta$ the same combination of posterior
covariance traces. (S1) If $\int^\infty|\dot x|^2\,d\tau<\infty$, the trajectory converges to a point of $\mathcal C'$. (S2) If every
trajectory converges and the divergence integrates to $+\infty$ along each one that ends off the atoms, their initial points form
a Lebesgue-null set. In words, only a null set of initial points can end where volume grows without bound on the way.
(S2) fails for the conjunction, where the subtracted field can make the flow contract at a tie.
\else
All results of this subsection follow one two-step template, stated below and proved once in
Appendix~\ref{apx:general-steps}. In the time $\tau=-\log\eps$ each field we consider reads
$\dot x=\bar m-x$, where $\bar m$ is a combination, possibly signed, of posterior means over the
atoms. Its divergence is $\beta\Theta-d$, where $\beta=t/\eps^2\to\infty$ and $\Theta$ is the same
combination of posterior covariance traces. Write $\mathcal A=\{a_1,\dots,a_N\}$.
\fi

\moveblock{template}{%
\begin{framed}
\noindent\textbf{Template.} Let $f=\bar m-x$ in the time $\tau$, with $|\bar m|\le\bar M$, candidate
set $\mathcal C'$ and combined posterior covariance trace $\Theta$, so that
$\operatorname{div}_xf=\beta\Theta-d$.
\begin{itemize}[leftmargin=2.6em,itemsep=2pt,topsep=3pt]
\item[(S1)] \emph{Convergence} (Lemma~\ref{lem:conv}). If $\bar m$ is measurable in $\tau$ and
  continuous in $x$, and every limit point of $\bar m(x_n,\tau_n)$ with $x_n\to z$, $\tau_n\to\infty$
  lies in $\operatorname{aff}\nn(z)$, then
  \[
  \textstyle\int^\infty|\dot x|^2\,d\tau<\infty\;\Longrightarrow\;x(\tau)\to z\in\mathcal C' .
  \]
\item[(S2)] \emph{Null off-support basins} (Lemma~\ref{lem:volume}). If every trajectory converges
  and $\int^n\operatorname{div}_xf\,d\tau\to+\infty$ along every trajectory with a limit
  $z\notin\mathcal A=\{a_1,\dots,a_N\}$ (for instance because $\liminf\Theta>0$ there), then the initial points with
  such a limit form a Lebesgue-null set.
\item[] If both hold and the flow from time $0$ to $\tau_0$ is a $C^1$ diffeomorphism, then
  the endpoint is in $\mathcal A$ almost surely under every absolutely continuous source.
\end{itemize}
\end{framed}
}%
\moveblock{templatetab}{%
\noindent In (S2), the condition holds if $\liminf\Theta>0$, or if $\Theta\ge0$ and $\Theta\ge c>0$ on a subset of each late unit interval of $\tau$ whose measure is at least $\delta>0$ (Appendix~\ref{apx:pf-posmix}). The
interventions differ only in how (S1) and (S2) are verified (Table~\ref{tab:template}), and
the conjunction is where (S2) fails. For a single field the null set
also follows from the known marginals of the flow \citep[cf.][Theorem~5.3]{wan2025elucidating}.
For mixtures and guided fields the marginals are not known, and the volume argument does not use
them. Table~\ref{tab:roadmap} in the appendix lists where each step is proved.

\begin{table}[t]
\caption{The interventions differ only in how the two steps of the template are verified.}
\label{tab:template}
\centering\small
\begin{tabular}{@{}>{\raggedright\arraybackslash}p{0.17\textwidth}>{\raggedright\arraybackslash}p{0.29\textwidth}>{\raggedright\arraybackslash}p{0.29\textwidth}>{\raggedright\arraybackslash}p{0.17\textwidth}@{}}
\toprule
Result & (S1) verified by & (S2) verified by & Outcome\\
\midrule
Thm.~\ref{thm:posmix} (positive mixtures) & averaged log-partition energy plus $\tfrac12\eps R^2$, decreasing and nonnegative & $\Theta\ge0$ an averaged covariance trace, bounded below on half of each late unit interval near off-support limits & atom a.s.\\
Thm.~\ref{thm:twofields} (two fields) & integration by parts against $w$ (Lemma~\ref{lem:signedconv}); relative entropy to a positive prior, as in \citet[Lemma~5.5]{liu2026geometric} & $\Theta=r^2-|m_w|^2+w(1+w)|m_c-m_u|^2+o(1)$, last term $\ge0$ for $w\ge0$ \eqref{eq:guided-trace} & atom a.s.\\
Thm.~\ref{thm:composition} (conjunction) & Lemma~\ref{lem:signedconv} & fails: $\Theta=F_w'(0)<0$ at the tie when $w>w_c$ & blend with positive probability\\
Thm.~\ref{thm:spectral} (spectral) & Lemma~\ref{lem:signedconv} & replaced by the signs of the eigenvalues of $\Gamma$ at a profile & open basin if $\Gamma\prec0$, null if an eigenvalue is $>0$\\
\bottomrule
\end{tabular}
\end{table}
}%

\subsection{Positive field mixtures keep the atoms}
\label{sec:posmix}
\ificlr

\statementskip\noindent\textbf{Theorem~\ref{thm:posmix}} (Positive mixtures keep the atoms)\textbf{.} \emph{For a probability
measure $\Pi$ on $\Ppos$, every trajectory of the field mixture $v_\Pi=\int v_p\,\Pi(dp)$
converges to a point of $\mathcal C$, the initial points whose limit is not an atom form a
Lebesgue-null set, and under every absolutely continuous source the endpoint is a training atom
almost surely.}\statementskip
In words, averaging any number of such fields still returns a training example from almost every initial
point. This covers label averaging, $v_\varphi(x,t,y)=\int\vstar(x,t,y-u)\,\varphi(du)$,
and guidance with $w\in[-1,0)$. A field mixture is not the field of a mixed prior, because the
posterior weights are not linear in the prior. For (S1) the flow is the gradient flow of $|x|^2/2$ minus an averaged log-partition function, which with $\eps\max_j|a_j|^2/2$ added decreases and stays nonnegative; for (S2), positivity of the priors bounds the averaged covariance trace $\Theta$ below near off-support limits on half of each late unit interval of $\tau$.
\xdef\iclrthmsec{\arabic{section}}\xdef\iclrthmbase{\arabic{theorem}}\addtocounter{theorem}{1}%
\fi

\moveblock{thmposmixblk}{%
\begin{restatable}[Positive mixtures keep the atoms]{theorem}{thmposmix}
\label{thm:posmix}
\textbf{Setting.} Let $\Pi$ be a probability measure on $\Ppos$ and
\begin{equation}
v_\Pi(x,t)=\int v_p(x,t)\,\Pi(dp).
\label{eq:mixture}
\end{equation}
\textbf{Conclusion.} The flow of $v_\Pi$ is well posed on $[0,1)$, and:
\begin{enumerate}[label=(\alph*),leftmargin=2em]
\item every trajectory converges to a point of $\mathcal C$;
\item the initial points whose limit is not an atom form a Lebesgue-null set;
\item under every absolutely continuous source law, in particular $\pi_0$, the endpoint is a
  training atom almost surely, and the endpoint law is $\sum_j\tilde q_j\delta_{a_j}$ for
  some probability vector $\tilde q$.
\end{enumerate}
\emph{In particular:}
\begin{enumerate}[label=(\alph*),leftmargin=2em,resume]
\item \emph{(Label averaging.)} Let $h>0$, $\varphi$ a probability measure on $\R^k$ and
  $v_\varphi(x,t,y)=\int\vstar(x,t,y-u)\,\varphi(du)$. Then
  \begin{equation}
  v_\varphi=\sum_iq^\varphi_i(x,t,y)\,\frac{a_i-x}{\eps},\qquad
  q^\varphi_i\ge0,\quad \sum_iq^\varphi_i=1,\quad
  q^\varphi_i(x,0,y)=q_i(y):=\int p_i^{(h)}(y-u)\,\varphi(du).
  \label{eq:label-average}
  \end{equation}
  Every trajectory of $v_\varphi$ converges to a point $z\in\operatorname{conv}\nn(z)$. For any
  absolutely continuous source, including $\pi_0$, the limit is a training atom almost surely.
  Thus the endpoint law is $\sum_i\tilde q_i(y)\delta_{a_i}$ for some probability weights
  $\tilde q(y)$.
\item \emph{(Guidance scale below one.)} Let $h>0$ and $-1\le w<0$, and merge coincident atoms. Then the
  guided field $v_w=(1+w)\vstar-wv_{\mathrm{unc}}^\star$ equals $v_\Pi$ with
  $\Pi=(1+w)\delta_{p^{(h)}(y)}+|w|\delta_{p^{\mathrm{unc}}}$, so (a)--(c) hold for $v_w$. With
  Theorem~\ref{thm:twofields}(a), every fixed $w\ge-1$ gives atomic endpoints almost surely when
  $h>0$.
\end{enumerate}
\proofin{apx:pf-posmix}
\end{restatable}
}%

\moveblock{sketchposmix}{%
\begin{proofsketch}
Here $\bar m=m_\Pi$ averages the posterior means $m_p=\sum_jq_{p,j}a_j$. For (S1), the flow is
the gradient flow of $\tfrac12|x|^2$ minus an averaged log-partition function; with $\tfrac12\eps R^2$ added, this energy decreases along trajectories and stays nonnegative, so the kinetic energy is finite. For (S2), $\Theta\ge0$ is an averaged posterior covariance trace, and near an off-support limit positivity of the priors bounds $\Theta$ below at the times where $|\dot x|$ is small, which fill at least half of each late unit interval.
\end{proofsketch}
}%

\moveblock{posmixafter}{The field $v_\Pi$ is a mixture of prior-indexed exact fields, not the field of a mixed prior: in
general $\int v_p\,\Pi(dp)\neq v_{\int p\,\Pi(dp)}$, because the posterior weights $q_{p,j}$ are
not linear in $p$, and Appendix~\ref{app:intervention-protocol} finds that the two give different
atom assignments. Label averaging, part~(d), is the case where $\Pi$ is the law of $p^{(h)}(y-U)$
for $U\sim\varphi$. No moment condition is imposed on $\varphi$, and the endpoint weights
$\tilde q$ are not identified.

By Fact~\ref{fact:exact}(b)(i), the hard-conditioning field at $y^i$ is $(a_i-x)/\eps$. Hence, for
fixed weights $\lambda_i\ge0$ summing to one,
\begin{equation}
\sum_i\lambda_iv_{e_i}=\frac{z-x}{\eps},\qquad z=\sum_i\lambda_ia_i .
\label{eq:hard-average}
\end{equation}
Its flow sends every source to $z$ \citep[as in][Section~3.2]{physicscfm2026}.}Strictly positive priors are essential. Under hard conditioning at identifying labels, averaging
fields with fixed weights $\lambda_i$ sends every source to $\sum_i\lambda_ia_i$
\ificlr \citep[cf.][Sec.~3.2]{physicscfm2026}, so an average of two fields
already blends; the hard conjunction sends every
source to one point, at a two-atom tie the midpoint, for every $w\ge0$ (Theorem~\ref{thm:hardconj}).\ificml\else{} The null set\fi\else Its flow sends every source to $z$ \citep[as in][Section~3.2]{physicscfm2026}, in every geometry
of the atoms, and $z$ is a training example only if a single $\lambda_i$ is nonzero. Under hard conditioning,
an average of two fields therefore already blends. Our results on guidance and on three or more
fields assume strictly positive priors. Under hard conditioning the conjunction of identifying
labels needs no threshold: for every $w\ge0$ it sends every source to a single point, which is $z$
exactly when $z\in\mathcal C$, so at a two-atom tie it is the midpoint
(Theorem~\ref{thm:hardconj}). With labels shared by several examples we show only that ties and
certain off-support points attract open sets of sources (Theorem~\ref{thm:hardconj-class}), not
where every source ends. The null set\fi{}\ificml\else{}
in Theorem~\ref{thm:posmix}\ificlr\else(b)\fi{} cannot be removed, and it need not be small in dimension\ificlr{}:
for two atoms it is a hyperplane (Example~\ref{ex:hyperplane} in
Appendix~\ref{app:moved-theory})\fi.\fi

\moveblock{hyperplane}{%
\begin{restatable}[The exceptional set can be a hyperplane]{example}{exhyperplane}
\label{ex:hyperplane}
Let $N=2$, $\nu=(a_1-a_2)/2\neq0$, and $p=(\tfrac12,\tfrac12)$. The trajectory of $v_p$ from
$x_0$ converges to $a_1$ if $\nu\cdot x_0>0$, to $a_2$ if $\nu\cdot x_0<0$, and to the midpoint
$(a_1+a_2)/2$ if $\nu\cdot x_0=0$. The exceptional set of Theorem~\ref{thm:posmix}(b) is
therefore the hyperplane $\{x_0:\nu\cdot x_0=0\}$, of Hausdorff dimension $d-1$.
\proofin{apx:pf-hyperplane}
\end{restatable}
The hyperplane passes through the source mean, and through the midpoint only when $|a_1|=|a_2|$; it splits $\pi_0$
into the endpoint weights $\tfrac12$. \citet[Example~4.4]{baptista2025memorization} give this
example for the variance-exploding probability-flow ODE with two points in the plane, \citet[Remark~3.6 and Figure~3, version~3]{liu2025pde} for the heat-flow ODE in the plane, and Remark~2.7 of \citet{liu2026geometric} in one dimension; the change of variables of Appendix~\ref{apx:comparison} relates these flows to this one.
}%

\subsection{Guidance and any two fields keep the atoms}
\label{sec:guidance}

For a guidance strength $w$ the guided field is
\begin{equation}
v_w=(1+w)\vstar-wv_{\mathrm{unc}}^\star .
\label{eq:guided}
\end{equation}
For $w>0$ its coefficients have opposite signs, so Theorem~\ref{thm:posmix} does not apply.
Nothing in the argument depends on the unconditional field being unconditional, so we state the
result for any two exact fields\ificlr. Part (a) follows for $c\ge1$ and, with $p$ and $q$ swapped,
$c\le0$ from \citet{jiang2026guidance} with \citet{liu2026geometric}, and for $0\le c\le1$ from
Theorem~\ref{thm:posmix}; (c) is new in this generality
(Appendix~\ref{apx:comparison}).

\statementskip\noindent\textbf{Theorem~\ref{thm:twofields}} (Any two fields keep the atoms)\textbf{.} \emph{(a) For
$p,q\in\Ppos$ and every $c\in\R$, the field $c\,v_p+(1-c)\,v_q$ has unique Carath\'eodory
trajectories on $[0,1)$, every trajectory converges to a point of $\mathcal C'$, and the initial
points whose limit is not an atom form a Lebesgue-null set. (b) Under hard conditioning at an
identifying label $y^i$, guidance with a fixed $w\ge0$ sends every initial point to $a_i$. (c) For
$p,q$ as in (a), the conclusion of (a) holds for $(1+w(t))\,v_p-w(t)\,v_q$ with $w:[0,1)\to[0,\bar w]$ measurable and of
bounded variation on some $[t_0,1)$.}\statementskip
\textbf{Proof idea.} For (S1), the relative entropy of a posterior to a fixed
positive prior is bounded, and integration by parts against $w$ absorbs its time dependence
(Lemma~\ref{lem:signedconv}); for (S2), near an off-support limit at distance $r$ from its nearest atoms, $\Theta=r^2-|m_w|^2+w(1+w)|m_c-m_u|^2+o(1)$ with the conditional, unconditional and guided
posterior means relative to the limit, and the last term is nonnegative for ${w\ge0}$.
\addtocounter{theorem}{1}%
\else.\fi

\moveblock{thmtwofieldsblk}{%
\begin{restatable}[Any two fields keep the atoms]{theorem}{thmtwofields}
\label{thm:twofields}
\textbf{Setting.} The atoms $a_1,\dots,a_N$ are distinct. In (a) and (c), $p,q\in\Ppos$.

\textbf{Conclusion.}
\begin{enumerate}[label=(\alph*),leftmargin=2em]
\item \emph{(Fixed combinations.)} For every $c\in\R$, the field $c\,v_p+(1-c)\,v_q$ has unique
  Carath\'eodory trajectories on $[0,1)$, every trajectory converges to a point of $\mathcal C'$,
  and the initial points whose limit is not an atom form a Lebesgue-null set.
  In particular, let $h>0$ and fix a finite $w\ge0$. The guided field $v_w$ of
  \eqref{eq:guided} has a unique trajectory on $[0,1)$ from every finite initial point, and every
  trajectory converges to a point $z\in\operatorname{aff}\nn(z)$, where $\nn(z)$ is its set of
  nearest atoms. For an absolutely continuous source, the endpoint is a training atom almost
  surely.
\item \emph{(Hard conditioning.)} Let $h=0$ at an identifying label $y^i$ and fix a finite
  $w\ge0$. The guided field $v_w$ has a unique trajectory on $[0,1)$ from every finite initial
  point, and every trajectory converges to $a_i$, without an exceptional set of initial points.
\item[(b$'$)] \emph{(Hard conditioning, growing schedules.)} Let $h=0$ at an identifying label $y^i$, and let $w:[0,1)\to[0,\infty)$ be measurable and locally bounded, with $w(t)\le W_0(1-t)^{-\gamma}$ on some $[t_0,1)$, where $W_0<\infty$ and $0<\gamma<2$. Every trajectory of $(1+w(t))\vstar-w(t)v_{\mathrm{unc}}^\star$ converges to $a_i$.
\item \emph{(Schedules.)} Let $\bar w<\infty$, and let $w:[0,1)\to[0,\bar w]$ be measurable and
  of bounded variation on $[t_0,1)$ for some $t_0\in(0,1)$. The field
  $(1+w(t))\,v_p-w(t)\,v_q$ has unique Carath\'eodory trajectories on $[0,1)$, every trajectory
  converges to a point of $\mathcal C'$, and the initial points whose limit is not an atom form a
  Lebesgue-null set.
  In particular, let $h>0$ and fix $y$. Then the field
  $(1+w(t))\vstar-w(t)v_{\mathrm{unc}}^\star$ has unique Carath\'eodory trajectories on $[0,1)$,
  every trajectory converges to a point of $\mathcal C'$, and the initial points whose limit is
  not an atom form a Lebesgue-null set; the endpoint is an atom almost surely under every
  absolutely continuous source.
\end{enumerate}
\proofin{apx:pf-guidance}
\end{restatable}
}%

\moveblock{sketchcfg}{%
\begin{proof}[Proof sketch of Theorem~\ref{thm:twofields}]
For (a), (S1) survives the negative coefficient because the relative entropy of a posterior to
a fixed positive prior is bounded. For (S2), near an off-support limit at distance $r$ from its
nearest atoms the guided covariance trace is
\begin{equation}
\Theta=r^2-|m_w|^2+w(1+w)|m_c-m_u|^2+o(1),
\label{eq:guided-trace}
\end{equation}
where $m_c,m_u,m_w$ are the conditional, unconditional and guided posterior means relative
to the limit; the third term is nonnegative for $w\ge0$, and $m_w$ is small in mean square, so
the volume again expands. For (b), a Gibbs inequality gives
$|x_t-ta_i|^2\le\eps^2[C+2w\log N\log\tfrac1{\eps}]$.
\end{proof}
}%

\ificlr In words, with positive priors, guidance of any fixed strength, or with a bounded nonnegative
schedule of bounded variation, returns a training example from almost every initial point, whatever the prior of the second field. Guidance is the case $q=p^{\mathrm{unc}}$ of (a) and (c); other cases are guidance towards one
condition with another as base and negative prompting by substitution,
$v_{\mathrm{neg}}+s\,(v_{\mathrm{pos}}-v_{\mathrm{neg}})$.\ificml\else{} With positive priors ($h>0$) none
moves the endpoints off the training atoms, except from a null set; three fields can.\fi
\else Guidance is the case $q=p^{\mathrm{unc}}$ of (a) and (c). Guidance towards one condition with
another as the base is also a combination of two exact fields. So is negative prompting
implemented by substituting the negative-prompt field for the unconditional one,
$v_{\mathrm{neg}}+s\,(v_{\mathrm{pos}}-v_{\mathrm{neg}})$ with a constant $s$.
With positive priors (any $h>0$), none of them moves the endpoints off the training atoms, except
from a null set of initial points; under hard conditioning they can. Three fields can (Sections~\ref{sec:composition} and~\ref{sec:conjunction}).\fi

\moveblock{twofieldsrate}{%
Under hard conditioning, part~(b) says that guidance does not prevent collapse. Our bound exceeds
the rate $\eps$ of the unguided field only by a factor of order $\sqrt{\log(1/\eps)}$; for a
fixed $w>0$, \citet[Theorem~2.5(ii) and Corollary~3.7]{liu2026geometric} give the rate $O(\eps)$
after the change of variables of Appendix~\ref{apx:comparison}, with a constant that depends on
the initial point.
\ificlr Samplers often vary guidance in time~\citep{kynkaanniemi2024interval,jain2025attraction};
part~(c) covers bounded nonnegative schedules of bounded variation near the endpoint. Under hard
conditioning, schedules $w(t)=O(\eps^{-\gamma})$ with $\gamma<2$ still collapse
(Appendix~\ref{apx:pf-cfgatom}).\else Samplers often vary guidance in time:
\citet{kynkaanniemi2024interval} apply it on an interval of noise levels, and
\citet{jain2025attraction} withhold or reverse it early in sampling to reduce memorisation. Part~(c)
covers every bounded nonnegative schedule of bounded variation near the endpoint. The change of the
energy with $w$ is controlled by the total variation of $w$ and by the relative entropy of a
posterior to a fixed positive prior, at most $\log(1/\min_jp_j)$. Under hard conditioning,
schedules $w(t)=O(\eps^{-\gamma})$ with $\gamma<2$ still collapse (Appendix~\ref{apx:pf-cfgatom});
this is sufficient, not sharp.\fi
}%
\begin{widefigure}[t]
\centering
\includegraphics{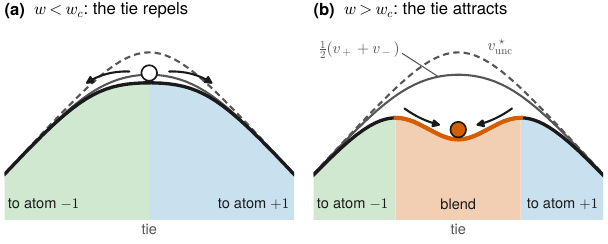}\hfill
\includegraphics{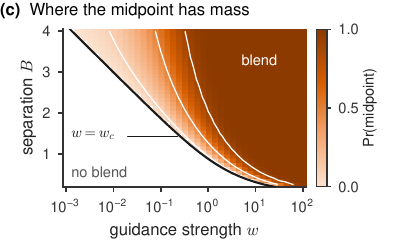}
\caption{\textbf{Subtracting the intermediate unconditional field turns the tie of two atoms from repelling into attracting} (Theorem~\ref{thm:composition}). (a), (b) The rescaled position
$\zeta$ descends the potential $-\int F_w$ (thick; $B=1$, $w=w_c/2$ and $4w_c$): $1+w$ times that of the
average of the conditional fields $v_\pm$ favouring the atoms $\pm1$ (thin), minus $w$ times that of $v^\star_{\mathrm{unc}}$ (dashed), which is
higher at the tie $0$. Above $w_c$ this digs a valley there. (c) Midpoint probability $P_0$ under $\pi_0$
over $w$ and the label separation $B$ (zero below $w_c$); white: $0.1,0.5,0.9$.}
\label{fig:tie-mechanism}
\end{widefigure}

\subsection{The conjunction can leave the atoms}
\label{sec:composition}

Compositional generation adds the guidance terms of $K$ conditions with fields $v_k$. Written for velocities, which enter linearly,
the conjunction of \citet{liu2022composable} with equal weights $w_k=(1+w)/K$ integrates
\begin{equation}
v_{\mathrm{unc}}+\sum_{k=1}^Kw_k\,(v_k-v_{\mathrm{unc}})
=\frac{1+w}K\sum_{k=1}^Kv_k-w\,v_{\mathrm{unc}} ,
\label{eq:conjunction}
\end{equation}
guidance applied to an average of conditional fields. Theorem~\ref{thm:posmix} needs nonnegative coefficients and
Theorem~\ref{thm:twofields} combines only two fields, so neither covers it. It can leave the atoms already for
two atoms and two conditions that favour one atom each, with log-odds $2B$; in Theorem~\ref{thm:composition} they are the labels
$\pm u_0$, and $v_\varphi$ is the average of their fields.

\begin{restatable}[Three fields can blend: the conjunction]{theorem}{thmcomposition}
\label{thm:composition}
\textbf{Setting of (a) and (b).} Let $d=k=1$ and $\D=\{(-1,-\ell),(1,\ell)\}$ with $\ell>0$. Fix
$h>0$, the query $y=0$, the averaging measure $\varphi=\tfrac12(\delta_{u_0}+\delta_{-u_0})$ with
$u_0>0$, and put $B=u_0\ell/h^2$ and
\begin{equation}
w_c=\frac1{\sinh^2B}.
\label{eq:wc}
\end{equation}
For $w\ge0$ let $v_{\varphi,w}=(1+w)v_\varphi-wv_{\mathrm{unc}}^\star$.

\textbf{Conclusion.} Every trajectory of $v_{\varphi,w}$ converges to $-1$, $0$ or $1$, and:
\begin{enumerate}[label=(\alph*),leftmargin=1.5em,labelsep=3pt]
\item if $w>w_c$, the initial points converging to $0$ contain an open interval around
  $0$, so the endpoint law from $\pi_0$ has an atom at $0$, which is not a training atom;
\item if $w\le w_c$, only the initial point $0$ converges to $0$, and the endpoint is a
  training atom almost surely;
\item \emph{(Persistence.)} On the atoms $\{-1,1\}\subset\R$, average the fields of finitely many
  conditional priors with log-odds $2B_k$ (atom $1$ against atom $-1$) with weights $\lambda_k>0$
  summing to one, let the unconditional prior have log-odds $2B_u$, and fix $w$. The composite field is
  $(F(\zeta)-x)/\eps$ with $\zeta=tx/\eps^2$ and
  \begin{equation}\postdisplaypenalty=10000 %
  \icmlstart F(\zeta)=(1+w){\textstyle\sum_k}\lambda_k\tanh(\zeta+B_k)\icmlbr\ificml\qquad\fi-w\tanh(\zeta+B_u).\icmlend
  \label{eq:composition-general}
  \end{equation}
  If $F(\zeta_\star)=0$ and $F'(\zeta_\star)<0$ for some $\zeta_\star$, the initial points
  converging to $0$ contain a nonempty open interval. With two conditional priors, this
  hypothesis holds on an open set of parameters $(\lambda_1,B_1,B_2,B_u,w)$, with
  $\lambda_2=1-\lambda_1$ and $\lambda_1\in(0,1)$, containing every configuration of~(a).
\end{enumerate}
\end{restatable}

\newcommand{\compositioneq}{%
\begin{equation}
F_w(\zeta)=\tfrac{1+w}2\big[\tanh(\zeta+B)+\tanh(\zeta-B)\big]-w\tanh \zeta
=\frac{2\tanh(\zeta)\,\big(\cosh^2\zeta-w\sinh^2B\big)}{\cosh2\zeta+\cosh2B}.
\label{eq:composition-mean}
\end{equation}}
\ificlr
\moveblock{compeq}{With $\zeta=tx/\eps^2$, in the time $\tau$ the composite flow is $\dot x=F_w(\zeta)-x$ with
\compositioneq}%
In words, up to $w_c$ almost every initial point ends on one of the two examples; above it an interval of them ends
halfway between the two, also after small parameter changes (part (c)). The more confidently
each condition identifies its example, the smaller the guidance at which they blend: $w_c\approx4e^{-2B}$ for large $B$. The product form of
\citet{liu2022composable}, $w_k=1$, is $w=1$ for two conditions, above $w_c$ once $\sinh B>1$ ($B>0.88$).

\textbf{Proof idea.} With $\zeta=tx/\eps^2$, in the time $\tau$
the flow is $\dot x=F_w(\zeta)-x$, where $F_w$ is \eqref{eq:composition-general}
at $\lambda_k=\tfrac12$, $B_k=\pm B$ and $B_u=0$. The tie attracts when the guided covariance trace of (S2)
there, $F_w'(0)=(1+w)\operatorname{sech}^2B-w$, is negative, that is, when $w>1/\sinh^2B$
(Figure~\ref{fig:tie-mechanism}).
\else
\begin{proofsketch}
With $\zeta=tx/\eps^2$, the averaged posterior means are $\tanh(\zeta\pm B)$ and the unconditional one
is $\tanh \zeta$, so in the time $\tau$ the composite flow is $\dot x=F_w(\zeta)-x$ with
\compositioneq
Near the tie each averaged component is confident in a different atom, so their average has the
small slope $\operatorname{sech}^2B$, while the unconditional mean has slope $1$. Guidance
subtracts $w$ times this unconditional repulsion, and for $w>w_c$ \eqref{eq:wc} the composite attracts:
the guided covariance trace at the tie, $F_w'(0)=(1+w)\operatorname{sech}^2B-w$, turns negative
(Figure~\ref{fig:tie-mechanism}),
because averaging adds $-(1+w)$ times the variance of the component means. In (a) a barrier
$|x|<\varkappa\eps^2/t$ then traps an open interval of sources around the tie; in (b) a lower
barrier keeps every positive source away from $0$.
\end{proofsketch}
\fi
\ificlr\par\else
For labels far apart relative to $h$, e.g., $u_0=\ell\gg h$, the threshold $1/\sinh^2(\ell^2/h^2)$
is exponentially small (over $(w,B)$, Figure~\ref{fig:tie-mechanism}(c)).\fi{} At $w=w_c$ the
equation $F_w=0$ has a pitchfork bifurcation at the tie (Figure~\ref{fig:composition}(a)): the tie
turns attracting and the repelling roots $\pm\zeta_u$, $\cosh\zeta_u=\sqrt{w/w_c}$, appear. For the exact score of one field the
tie is the symmetric point whose instability~\citet{raya2023ssb} and~\citet{biroli2024dynamical}
describe as symmetry breaking; new is that a signed combination of three fields reverses it, which
no fixed combination of two positive-prior fields does.\ificlr\else{} The effect does not rely on exact symmetry: by
Theorem~\ref{thm:composition}(c) it persists under
perturbation of the priors, the mixture weights and the guidance strength. We read the
theorem as an existence result at the boundary of Theorems~\ref{thm:posmix}
and~\ref{thm:twofields}, and Section~\ref{sec:conjunction} identifies it with the conjunction of
compositional generation.\fi

\moveblock{compopen}{%
The conjunction adds no candidate: the limit $0$ already lies in $\mathcal C'$, and averaging lowers
$\Theta$ of (S2) there by $(1+w)$ times the spread of the component posterior means. Part~(c)
perturbs only priors, weights and $w$ ($B_u\neq0$ extends standard guidance); the atom geometry is
fixed. Section~\ref{sec:spectral} extends the mechanism to any dimension.
}%

\begin{widefigure}[t]
\centering
\ificml\includegraphics[width=\textwidth]{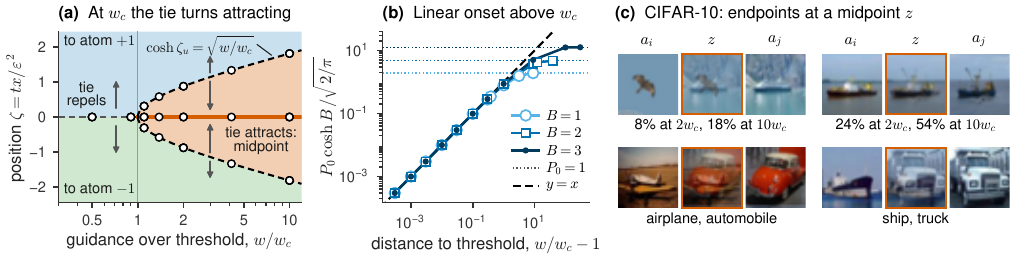}\else
\includegraphics[width=0.98\textwidth]{fig_composition.pdf}\fi
\caption{\textbf{With label noise, the conjunction sends positive probability to the midpoint of two training
atoms exactly above $w_c$} (Theorem~\ref{thm:composition}).\ificlr{} (a) Zeros of $F_w$;
circles: computed, $B=1,2,3$. (b) Midpoint probability $P_0$
under $\pi_0$ over the prefactor of the formal near-threshold law, against $w/w_c-1$:
near $w_c$ exact-flow computations (Table~\ref{tab:threshold-scaling}) collapse on that law,
$P_0\simeq\sqrt{2/\pi}\,(w/w_c-1)/\cosh B$ (dashed). (c) CIFAR-10 (Appendix~\ref{app:cifar-composition}, $d=3072$): images $a_i,a_j$ and their pixelwise
midpoint $z$ (framed). Top: label noise, $B=1$, two of the eight selected pairs, with the fraction of $512$
sources that end at $z$ at $2w_c$ and $10w_c$; none below $w_c$. Paths for the top right pair: Figure~\ref{fig:flow-cifar}.
Bottom: two classes, no label noise; $z$ has positive probability at every $w\ge0$ (Prop.~\ref{prop:shared-tie}).\else{} (a) The
profiles, zeros of $F_w$ in \eqref{eq:composition-mean}, against $w/w_c$, with $w_c$ of \eqref{eq:wc}. The tie
$\zeta=0$ repels below $w_c$ and attracts above it, as $F_w'(0)=\operatorname{sech}^2B\,(1-w/w_c)$. Above
$w_c$ the repelling profiles $\pm \zeta_u$, $\cosh \zeta_u=\sqrt{w/w_c}$ (dashed), bound the basin of zero
for the limiting profile equation (shaded). Arrows give the sign of $F_w$. The finite-time
separating trajectories also depend on time. In the coordinate $\zeta$ the
profiles depend on $B$ only through $w/w_c$; circles are the zeros computed numerically for
$B=1,2,3$. (b) Probability $P_0$ under $\pi_0$ that the trajectory ends at the midpoint, divided by
the prefactor of the formal near-threshold law of Appendix~\ref{apx:threshold-scaling}, against $w/w_c-1$,
for $B=1$ (circles), $2$ (squares) and $3$ (dots), light to dark blue: exact-flow computations with stopping criteria
justified by the proof, and bisection (Table~\ref{tab:composition} and
Appendix~\ref{apx:threshold-scaling}). Near the threshold the three curves collapse on the law
$P_0\simeq\sqrt{2/\pi}\,(w/w_c-1)/\cosh B$ (dashed); far from it the computed probabilities approach $1$ (dotted).
Below the threshold only the source $x_0=0$ reaches the midpoint.\fi}
\label{fig:composition}
\end{widefigure}

\subsection{A spectral criterion in any dimension}
\label{sec:spectral}

\ificlr In higher dimensions a negative trace can hide an expanding direction, so we examine each
eigenvalue along the span of the tied atoms. Fix\else
On the line, the sign of $F'_w$ at a simple root distinguishes attraction from repulsion.
In higher dimensions a negative trace can hide an expanding direction. For example, the
rectangle in Table~\ref{tab:spectral} has a saddle with negative trace. To decide whether
a hyperbolic profile attracts an open set, we examine each eigenvalue along the span of the
tied atoms. Fix\fi{} an off-support candidate $z\in\mathcal C'$ with tied
nearest atoms $S=\nn(z)$, so $|S|\ge2$ and $z\in\operatorname{aff}S$, and let
$L=\operatorname{span}\{a-z:a\in S\}$. Consider a field $\sum_kc_kv_{p_k}$ with finitely many
$p_k\in\Ppos$ and constant coefficients summing to one; this covers guidance, label averaging
over finitely many labels, and the conjunction. For $\xi\in L$ let $\pi_k(\xi)$ be
$p_k$ restricted to $S$ and tilted by $e^{\langle\xi,a\rangle}$, and put
\begin{equation}
\icmlstart M(\xi)=\sum_kc_k\,\E_{\pi_k(\xi)}[a],\icmlqbr
\Gamma(\xi)=D_LM(\xi)=\sum_kc_k\Cov_{\pi_k(\xi)}(P_La).\icmlend
\label{eq:profile-mean}
\end{equation}
The rescaled position $\xi=\beta P_L(x-tz)$ ($P_L$: projection onto $L$) generalises $\zeta$ of Section~\ref{sec:composition}. A
\defn{profile} is a root of $M(\xi)=z$, and it is \defn{hyperbolic} (nondegenerate) if $\Gamma$ is invertible
there.

\begin{widefigure}[t]
\centering
\input{figures/tikz/spectral_basins.tex}
\caption{\textbf{The signs of the eigenvalues of $\Gamma$ at a hyperbolic profile $\xi_\star$ decide whether its basin has positive measure}
(Theorem~\ref{thm:spectral}(a),(b)). Plane: tie span $L$, with the flow of the rescaled position; vertical: $L^\perp$, in which
$x-z$ decays; vermillion: the basin.}
\label{fig:spectral-basins}
\end{widefigure}

\begin{restatable}[Spectral criterion]{theorem}{thmspectral}
\label{thm:spectral}
\textbf{Setting.} $z$, $S$, $L$, the field $\sum_kc_kv_{p_k}$, $M$ and $\Gamma$ are as above. In (a)
and (b), $\xi_\star$ is a hyperbolic profile, and its \emph{basin} is the set of initial points
with $x_t\to z$ and $\beta P_L(x_t-tz)\to\xi_\star$.

\textbf{Conclusion.}
\begin{enumerate}[label=(\alph*),leftmargin=1.5em,labelsep=3pt]
\item If $\Gamma(\xi_\star)\prec0$ on $L$, the basin contains a nonempty open set, so the endpoint
  law from $\pi_0$ has an atom at $z$, which is not a training atom.
\item If $\Gamma(\xi_\star)$ has a positive eigenvalue, the basin is Lebesgue-null.
\item If every profile is hyperbolic and $P_Lz\notin\operatorname{aff}F$ for every proper face $F$
  of $\operatorname{conv}P_LS$, the rescaled position $\xi$ converges to one of finitely many
  profiles along every trajectory converging to $z$. Then $\Pr(X_1=z)>0$ exactly when some profile has
  $\Gamma(\xi_\star)\prec0$ on $L$.
\item \emph{(Matrix threshold for guided label averaging.)} Let $M_{\mathrm{av}}$ average the
  restricted means of finitely many conditional priors in $\Ppos$ and $M_{\mathrm u}$ be that of
  the unconditional prior, and suppose $M_{\mathrm{av}}(\xi_\star)=M_{\mathrm u}(\xi_\star)=z$ for
  some $\xi_\star\in L$. Let $C_{\mathrm{av}}$, $C_{\mathrm u}$ be their derivatives on $L$ at
  $\xi_\star$, and assume $D=C_{\mathrm u}-C_{\mathrm{av}}\succ0$ on $L$. For
  \begin{equation}
  w>w_c=\lambda_{\max}\big(D^{-1/2}C_{\mathrm{av}}D^{-1/2}\big),
  \label{eq:wc-matrix}
  \end{equation}
  the guided label average puts positive probability on $z$. For the two atoms of
  Theorem~\ref{thm:composition}, $w_c=1/\sinh^2B$, as in \eqref{eq:wc}.
\end{enumerate}
\end{restatable}

\moveblock{sketchspectral}{%
\begin{proofsketch}
In the time $\tilde\tau$ with $d\tilde\tau=\beta\,d\tau$ the rescaled position obeys
$d\xi/d\tilde\tau=M(\xi)-z+o(1)$, while the normal part $P_{L^\perp}(x-z)$ decays at the slow rate
$e^{-\tau}$. A Lyapunov--Perron argument for this fast--slow system shows that the trajectories
converging to a hyperbolic profile form a Lipschitz graph of codimension equal to the number of
positive eigenvalues of $\Gamma$, which gives (a) and (b) (Figure~\ref{fig:spectral-basins}). For (c), $M-z$ is the gradient of a
potential that grows linearly away from the profiles, whereas convergence to $z$ forces
$\xi=o(\tilde\tau)$; so $\xi$ cannot escape to infinity.
\end{proofsketch}
}%

\moveblock{spectralafter}{%
Lemma~\ref{lem:volume}, in its form for a measurable set of initial points, uses only
$\Theta=\tr\Gamma$: along the basin of a profile with $\tr\Gamma>0$, $\Theta\to\tr\Gamma>0$, so
that basin is already null. Theorem~\ref{thm:spectral}(b) also covers saddles with $\tr\Gamma\le0$, and (a) gives
the positive-measure counterpart in any dimension. In one dimension trace and eigenvalue
coincide, and the roots $0$ and $\pm \zeta_u$ of $F_w$ recover Theorem~\ref{thm:composition}, except
at the nonhyperbolic threshold $w=w_c$, which its proof treats separately.
}%
\moveblock{simplex}{The common equilibrium of Theorem~\ref{thm:spectral}(d) holds in symmetric configurations, such as a regular simplex with one
conditional prior favouring each vertex, where $w_c=(1-m^2)/m^2$ with
$m=(e^\kappa-1)/(e^\kappa+N-1)$ and $\kappa$ the prior log-weight of the favoured vertex; Section~\ref{sec:intervention-tests} checks the classification
numerically. }\ificlr
In words, a tie collects a positive share of the initial points if at one of its hyperbolic profiles the rescaled flow contracts in
every direction of $L$; a hyperbolic profile with an expanding direction collects a null set. Part (d) gives a weight above which the
conjunction \eqref{eq:conjunction} blends, if its averaged field and $v_{\mathrm{unc}}$ share a profile at which $D\succ0$.

\textbf{Proof idea.} In the fast time $d\tilde\tau=\beta\,d\tau$
the rescaled position $\xi$ obeys $d\xi/d\tilde\tau=M(\xi)-z+o(1)$ in $C^1$, while $P_{L^\perp}(x-z)$ decays like
$e^{-\tau}$; a Lyapunov--Perron argument makes the basin of a hyperbolic profile a Lipschitz graph
of codimension equal to the number of positive eigenvalues of $\Gamma$ (Figure~\ref{fig:spectral-basins}), which gives (a) and (b).
For (d), $\Gamma=C_{\mathrm{av}}-wD$.

The eigenvalues matter: a profile can be a saddle with negative trace, which (S2) alone cannot
exclude (appendix Table~\ref{tab:spectral-main}). In every configuration that (d) covers, $w_c$ is exactly where the common profile $\xi_\star$
becomes a sink (Steps 1--2 of the proof); as a threshold for $\Pr(X_1=z)>0$ it is sufficient, and
exact when no other profile at $z$ is a sink. \fi
Nonhyperbolic profiles and faces whose affine hull contains $P_Lz$ are not covered.
Nonhyperbolic profiles are non-generic in the priors, but along $w$ they occur at the thresholds
themselves\ificlr{} (Section~\ref{sec:conjunction})\else; at
$w=w_c$ the conjunction at a two-atom tie has probability $0$ in every dataset
(Theorem~\ref{thm:wc})\fi. The face condition holds when $|S|=2$ or
when $z$ lies in the relative interior of $\operatorname{conv}S$, which covers all our
configurations (Remark~\ref{rem:generic} in Appendix~\ref{apx:pf-spectral}).

\subsection{Which combinations blend two examples}
\label{sec:conjunction}

For exact fields with strictly positive priors, \eqref{eq:conjunction} is the composite of
Theorems~\ref{thm:composition} and~\ref{thm:spectral}(d), averaged over conditions instead of nearby labels. \moveblock{conjconditions}{With positive priors, a single condition, with fixed
$w\ge0$ or a bounded nonnegative schedule of bounded variation near the endpoint, gives a
training example almost surely from an absolutely continuous source
(Theorem~\ref{thm:twofields}). A conjunction gives its circumcentre positive mass above $w_c$ of
\eqref{eq:wc-matrix} under three conditions: the circumcentre is a candidate; the averaged
conditional and the unconditional restricted means equal it at the same tilt; and
$C_{\mathrm u}-C_{\mathrm{av}}\succ0$ on the tie span (Theorem~\ref{thm:spectral}(d)).}

\moveblock{opposing}{%
Opposing preferences alone can leave the midpoint repelling for every $w\ge0$. Take two atoms,
conditional odds $3$ and $4/5$ with equal weights, and unconditional odds $1$. Set
$x=e^{2\zeta}$. The profile mean then has a positive denominator and the numerator
\[
P(x)=\tfrac{12}{5}x^3+(\tfrac{12}{5}+w)x^2+(-1+\tfrac95 w)x-1 .
\]
For $w\ge0$ there is exactly one sign change. By Descartes' rule and the signs at $0$ and
infinity, there is one simple positive root, crossing upwards. Hence
Theorem~\ref{thm:spectral}(c) gives the midpoint probability zero for every strength.
}%

A conjunction blends two examples only if its conditions conflict at a tie,
favouring different examples: if both favour the same example, the subtracted unconditional field
is not intermediate, and Proposition~\ref{prop:twoatom}(a) gives the midpoint probability zero at
every $w\ge0$. Projective composition~\citep{bradley2025mechanisms} aims at off-support
combinations on purpose; ours arise from fixed guidance on finite data.\ificlr{} Opposing preferences alone do not suffice (Appendix~\ref{app:moved-theory}).\else{} The regular simplex after Theorem~\ref{thm:spectral}(d) is the conjunction of
$K=N$ conditions. Section~\ref{sec:regular-learned} asks what a learned field needs to reach these
blends, and Section~\ref{sec:intervention-tests} answers it numerically for networks trained by
flow matching.\fi

\newcommand{\learnedmaintable}{%
\begin{widetable}[t]
\caption{Learned fields rarely reach the blend. Learned guided label averages reproduce it in more than one seed only with the input
$\operatorname{asinh}(tx/\eps^2)$ centred at the tie, and even then not in every seed.\ificlr{} Fraction of
$2048$ shared sources within $0.05$ of the target at $\eps=10^{-5}$, mean $\pm$ population s.d.\
over five seeds (Tables~\ref{tab:radius-cutoff}, \ref{tab:learned-composition}, \ref{tab:learned-perseed}); $0$: none in any seed. S.e.: s.d.$/2$ for the mean;
$\le0.011$ for one seed's fraction (binomial). Exact: probability under $\pi_0$; on the triangle, fractions of $4096$ sources (s.e.\ at most $0.008$),
classified in the same way as the $32768$ other sources of Figure~\ref{fig:unrolled}(c), which give $0.131$ for the centre and $0.409$ for the
edge midpoints at $2w_c$.
Velocity: standard network (its mass at $B=3$ is mostly one seed's and as large at $w=0$); data: predicts $X_1$ (one seed blends at $B=1$, $2w_c$); oracle:
adds this input. Triangle: log-weight $\kappa=2$ on each prior's vertex, $m=(e^\kappa-1)/(e^\kappa+2)$. --: not counted.\else{} Fraction of $2048$ shared sources within
$0.05$ of the target at $\eps=10^{-5}$, mean $\pm$ population standard deviation over five seeds; $0$ means
no source in any seed, and Table~\ref{tab:learned-perseed} gives the counts per seed. The standard error of a
mean over the seeds is half the standard deviation shown; one seed's fraction of its $2048$ sources has binomial
standard error at most $0.011$. In the rows at $w=0$ and $0.9w_c$, controls, the exact field ends no source at the
target. Exact: probability under $\pi_0$ for two
atoms; for the triangle, fractions of the first $4096$ sources (standard error at most $0.008$;
with $32768$ sources the centre and the edge midpoints take $0.131$ at $2w_c$, and $0.409$ and
$0.294$ at $2w_c$ and $5w_c$).
``Velocity'' is the standard network and ``data'' predicts $X_1$ (one seed reaches the midpoint
at $B=1$, $2w_c$ without the tie-centred input). For two atoms $B$ is that of Theorem~\ref{thm:composition}. On the triangle each conditional prior puts weight $e^\kappa$ on its favoured vertex, so the half log-odds at an edge is $\kappa/2$, and $w_c=(1-m^2)/m^2$ with $m=(e^\kappa-1)/(e^\kappa+2)$. The ``oracle'' columns
are positive controls, not model variants: they add the rescaled coordinate centred at the tie
known in advance. Figure~\ref{fig:learned-composition} shows the single seeds. --: not counted (edge midpoints were counted only in the stored final states of
the standard, the data-predicting and the distillation networks). At the edge midpoints no seed of these three networks
exceeds $3/2048$ at any guidance strength. Table~\ref{tab:learned-composition} gives the full grid.\fi}
\label{tab:learned-main}
\centering\fontsize{8}{9}\selectfont\setlength{\tabcolsep}{2.4pt}\renewcommand{\arraystretch}{0.95}
\newcommand{\learnedmainbody}{%
\begin{tabular}{@{}llccccc@{\hspace{10pt}}lccccc@{}}
\toprule
\multicolumn{7}{@{}c@{\hspace{10pt}}}{two atoms: midpoint, $w_c=1/\sinh^2B$} & \multicolumn{6}{c@{}}{triangle, $\kappa=2$, $w_c=(1-m^2)/m^2=1.160$}\\
\cmidrule(r{10pt}){1-7}\cmidrule{8-13}
$B$ & $w/w_c$ & exact & velocity & $+$ oracle & data & $+$ oracle & $w/w_c$ & exact & velocity & $+$ oracle & data & $+$ oracle\\
\midrule
$1$ & $0$ & $0$ & $0$ & $0.000{\pm}0.000$ & $0$ & $0$ & \multicolumn{6}{l@{}}{\emph{centre}}\\
 & $0.9$ & $0$ & $0$ & $0.007{\pm}0.009$ & $0.001{\pm}0.002$ & $0$ & $0$ & $0$ & $0$ & $0$ & $0$ & $0$\\
 & $2$ & $0.406$ & $0$ & $0.294{\pm}0.152$ & $0.083{\pm}0.166$ & $0.401{\pm}0.006$ & $0.9$ & $0$ & $0$ & $0.006{\pm}0.006$ & $0$ & $0$\\
 & $5$ & $0.878$ & $0$ & $0.881{\pm}0.003$ & $0$ & $0.878{\pm}0.001$ & $2$ & $0.133$ & $0$ & $0.146{\pm}0.077$ & $0$ & $0.143{\pm}0.004$\\
$2$ & $0$ & $0$ & $0.001{\pm}0.001$ & $0.009{\pm}0.018$ & $0.000{\pm}0.001$ & $0$ & $5$ & $0.673$ & $0$ & $0.579{\pm}0.262$ & $0$ & $0.692{\pm}0.023$\\
 & $0.9$ & $0$ & $0.000{\pm}0.001$ & $0.018{\pm}0.032$ & $0.000{\pm}0.000$ & $0.001{\pm}0.002$ & $10$ & $0.952$ & $0$ & $0.769{\pm}0.378$ & $0$ & $0.962{\pm}0.005$\\
 & $2$ & $0.182$ & $0.001{\pm}0.001$ & $0.038{\pm}0.066$ & $0$ & $0.177{\pm}0.007$ & \multicolumn{6}{l@{}}{\emph{edge midpoints}}\\
$3$ & $0$ & $0$ & $0.048{\pm}0.083$ & $0.034{\pm}0.067$ & $0$ & $0$ & $0$ & $0$ & $0$ & -- & -- & $0$\\
 & $0.9$ & $0$ & $0.048{\pm}0.086$ & $0.036{\pm}0.071$ & $0$ & $0.005{\pm}0.010$ & $0.9$ & $0$ & $0$ & -- & -- & $0$\\
 & $2$ & $0.069$ & $0.049{\pm}0.088$ & $0.038{\pm}0.076$ & $0$ & $0.056{\pm}0.030$ & $2$ & $0.426$ & $0.000{\pm}0.001$ & -- & -- & $0$\\
 & $5$ & $0.221$ & $0.051{\pm}0.094$ & $0.044{\pm}0.087$ & $0$ & $0.167{\pm}0.084$ & $5$ & $0.306$ & $0$ & -- & -- & $0$\\
\bottomrule
\end{tabular}}%
\ificml\learnedmainbody\else\resizebox{\textwidth}{!}{\learnedmainbody}\fi
\end{widetable}
}%
\begin{widefigure}[t]
\centering
\includegraphics[width=0.78\textwidth]{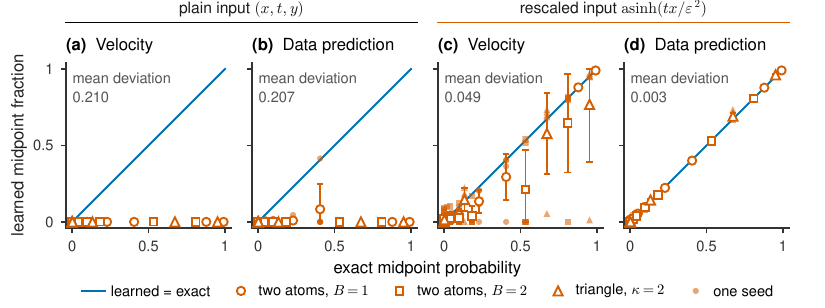}
\caption{\textbf{With the plain input, networks miss the blend; with an input centred at the tie, data predictors reach it, velocity networks only in part.}
Fraction of $2048$ sources within $0.05$ of the target (midpoint; triangle: centre, prior log-weight $\kappa$) at $\eps=10^{-5}$ against its exact probability. (a), (b) Plain input;
one seed of (b) blends at $B=1$, $2w_c$. (c), (d) With
$\operatorname{asinh}(tx/\eps^2)$, centred at the known tie. Markers: mean $\pm$ s.d.\ over five seeds (bars clipped to $[0,1]$), one per
guidance strength; small: single seeds; grey: mean $|\text{marker}-\text{exact}|$. Appendix Table~\ref{tab:learned-main} adds $B=3$ and the triangle's edge midpoints; the networks counted there miss the latter.}
\label{fig:learned-composition}
\end{widefigure}

Theorem~\ref{thm:twofields} rules out every
fixed combination of two fields with positive priors; at a tie of two atoms the answer for three or more
fields is short. Let $z$ be the midpoint of atoms $a,b$ with $\nn(z)=\{a,b\}$, in any dimension.
For $p\in\Ppos$ define its half log-odds at the tie,
\begin{equation}
B(p)=\tfrac12\log\frac{p(a)}{p(b)} .
\label{eq:tie-logodds}
\end{equation}
The two averaged priors of Theorem~\ref{thm:composition} have $B(p_\pm)=\pm B$ with $B=u_0\ell/h^2$,
so both uses of $B$ agree. Only $B(p)$ enters $M$ and $\Gamma$ of \eqref{eq:profile-mean}, so priors with equal
$B$ act identically at this tie, and we add their coefficients. In the coordinate
$\zeta=\langle\xi,(a-b)/2\rangle$ the profile equation reads
\begin{equation}
F(\zeta)=\sum_kc_k\tanh\bigl(\zeta+B(p_k)\bigr)=0,
\label{eq:tie-profile}
\end{equation}
and $\Gamma$ has the sign of $F'(\zeta)$.

\begin{restatable}[Blending two examples needs a subtracted intermediate field]{proposition}{proptwoatom}
\label{prop:twoatom}
\textbf{Setting.} Consider $\sum_kc_kv_{p_k}$ with finitely many $p_k\in\Ppos$ and constant coefficients summing to
one, at the midpoint $z$ of two atoms $a,b$ with $\nn(z)=\{a,b\}$, with priors of equal $B(p_k)$
grouped; $B$ and $F$ are as in \eqref{eq:tie-logodds} and \eqref{eq:tie-profile}.

\textbf{Conclusion.}
\begin{enumerate}[label=(\alph*),leftmargin=1.5em,labelsep=3pt]
\item At a profile $\zeta_\star$, $F'(\zeta_\star)=1-\sum_kc_k\tanh^2\bigl(\zeta_\star+B(p_k)\bigr)$.
  If every prior whose $B(p_k)$ lies strictly between $\min_kB(p_k)$ and $\max_kB(p_k)$ has a
  nonnegative coefficient, then $F'>0$ at every profile, and $\Pr(X_1=z)=0$.
\item With three distinct values $B(p_1)>B(p_2)>B(p_3)$, if $c_2\ge0$, or $c_1\le0$, or $c_3\le0$,
  then $F'>0$ at every profile, and $\Pr(X_1=z)=0$.
\item The conjunction, $c_1=c_3=\tfrac{1+w}2$, $c_2=-w$, $B(p_1)=-B(p_3)=B>0$, $B(p_2)=0$, has a
  profile with $F'<0$ exactly when $w>1/\sinh^2B$.
\end{enumerate}
\end{restatable}
\ificlr In words, the sign rule: a blend of the pair needs a subtracted field with intermediate log-odds, so three fields need the signs
\mbox{$+\,-\,+$}, and a conjunction whose conditions favour the same example never blends the pair. The rule is necessary, not sufficient (Figure~\ref{fig:signed}): for conditional odds $3$ and $4/5$ the
midpoint repels at every $w\ge0$ (Appendix~\ref{app:moved-theory}).\else
A blend of two examples thus needs a subtracted intermediate field: its value of $B$ lies strictly
between the smallest and the largest value among all the combined fields. Table~\ref{tab:signrule}
reads this rule for the usual recipes. Violating the hypotheses of (a) and (b) is necessary for a
blend, not sufficient; Figure~\ref{fig:signed} shows how much of the allowed region blends.\fi{}
\begin{restatable}[The exact threshold in every training set]{corollary}{corwcexact}
\label{cor:wc-exact}
Let $z$ be the midpoint of two atoms with $\nn(z)=\{a,b\}$, in any finite training set and
dimension, let the field be the conjunction of Proposition~\ref{prop:twoatom}(c), whatever its
priors are off $\{a,b\}$, and let $w_c=1/\sinh^2B$. (a) If $w\le w_c$, the initial points with
$x_t\to z$ form a Lebesgue-null set, so $\Pr(X_1=z)=0$ under every absolutely continuous source.
(b) If $w>w_c$, they contain a nonempty open set. (c) Hence, under an absolutely continuous source
that charges every nonempty open set, such as $\N(0,I_d)$, $\Pr(X_1=z)>0$ exactly when $w>w_c$.
\end{restatable}
In words, with no third example as near to the midpoint, the two-example threshold decides whether it has
positive probability, but not how much: on CIFAR-10 other images reduce it
(Section~\ref{sec:intervention-tests}).

Now let examples share class labels, without label noise, which lifts Assumption~\ref{as:standing}(iii): the exact field at a class
has a uniform prior on the class.
\begin{proposition}[Shared labels leave no threshold; local]
\label{prop:shared-tie}
Let the two conditions be disjoint classes $S_1\ni a$ and $S_2\ni b$ under hard conditioning, let
the unconditional prior be any $p_u\in\Ppos$, and let $z=(a+b)/2$ with $\nn(z)=\{a,b\}$. For every $w\ge0$ the initial points that
the conjunction sends to $z$ contain a nonempty open set, so $\Pr(X_1=z)>0$ under $\pi_0$. Where the
other sources end is open. [Theorem~\ref{thm:hardconj-class}(c)]
\end{proposition}
In words, without label noise the conjunction of two disjoint classes reaches such a midpoint at every $w\ge0$: there is no
threshold (Figure~\ref{fig:composition}(c), bottom). Among $2000$ CIFAR-10 images, $27\%$ of the cross-class pairs meet the condition on $z$, a share that
falls on average as the training set grows. For $w\in\{0,1,2,6.5\}$ the conjunction sends at least $92\%$ of
$1080$ sources to a midpoint $(a+b)/2$ and none to an image (Appendix~\ref{app:cifar-composition}).

\ificlr
\paragraph{Negative prompts.} Here the negative prompt is the subtracted field. The recipe
$v_{\mathrm{unc}}+s(v_{\mathrm{pos}}-v_{\mathrm{unc}})-s_{\mathrm{neg}}(v_{\mathrm{neg}}-v_{\mathrm{unc}})$ can give a blend only
if the negative prompt favours the same example as the positive one, but less. For each $s$, the scales $s_{\mathrm{neg}}$ that blend
form one bounded, possibly empty interval, up to at most two degenerate scales
(Proposition~\ref{prop:negprompt}).
\else
\paragraph{Negative prompts.} A negative prompt on an unconditional base,
$v_{\mathrm{unc}}+s(v_{\mathrm{pos}}-v_{\mathrm{unc}})-s_{\mathrm{neg}}(v_{\mathrm{neg}}-v_{\mathrm{unc}})$
with $s,s_{\mathrm{neg}}>0$ and a positive prompt favouring $a$, can blend only if
$0<B(p_{\mathrm{neg}})<B(p_{\mathrm{pos}})$ and its unconditional coefficient $1-s+s_{\mathrm{neg}}$ is positive, by Proposition~\ref{prop:twoatom}(b). Then
$F=H+s_{\mathrm{neg}}\Delta$ with $H(\zeta)=(1-s)\tanh\zeta+s\tanh(\zeta+B(p_{\mathrm{pos}}))$ and
$\Delta(\zeta)=\tanh\zeta-\tanh(\zeta+B(p_{\mathrm{neg}}))<0$, so $\zeta$ is
a profile exactly when $s_{\mathrm{neg}}=G(\zeta):=-H(\zeta)/\Delta(\zeta)$, and there $F'=-\Delta G'$. The recipe
has a sink profile, and blends, exactly for the values that $G$ takes where it decreases. These
form the interval $I_s$ of Proposition~\ref{prop:negprompt}. At
$B(p_{\mathrm{pos}})=2$, $B(p_{\mathrm{neg}})=\tfrac14$ this set is $(3.41,6.06)$ at $s=0.91$, which
contains the recipe that sends $0.316$ to the midpoint, and $(11.3,88.3)$ at $s=3$; equal scales
$s_{\mathrm{neg}}=s$ never blend there at any $s>0$, but they do at $B(p_{\mathrm{pos}}),B(p_{\mathrm{neg}})=3,2$
for $s\in(1.07,5.70)$ (Appendix~\ref{apx:negprompt}).
\fi
\ificlr At $B(p_{\mathrm{pos}})=2$, $B(p_{\mathrm{neg}})=\tfrac14$, this interval is $(3.41,6.06)$ at
$s=0.91$\ificml{} (Table~\ref{tab:negprompt})\else, which contains a recipe with midpoint probability
$0.316$; equal scales $s_{\mathrm{neg}}=s$ never blend there at any $s>0$, but they do at
$B(p_{\mathrm{pos}}),B(p_{\mathrm{neg}})=3,2$ for $s\in(1.07,5.70)$
(Appendix~\ref{apx:negprompt})\fi.\fi

\moveblock{signruletab}{%
\begin{table}[t]
\caption{The sign rule of Proposition~\ref{prop:twoatom} for common recipes. A blend of two
examples needs a subtracted field whose half log-odds $B$ lie strictly between those of the
other fields. Negative prompts are studied empirically by \citet{ban2024negative}; the
unconditional-base rows include the negation of \citet[Eq.~15]{liu2022composable}, which has
$s_{\mathrm{neg}}=s$. In their conjunction with equal weights each of $K$ conditions has the weight $(1+w)/K$, so a
threshold $w_c$ is a weight of $(1+w_c)/K$ per condition. Projected
\citep{armandpour2023reimagine} and time- and state-dependent \citep{koulischer2025dynamic}
negative guidance have no constant coefficients and are not covered.}
\label{tab:signrule}
\centering\ificlr\footnotesize\else\small\fi
\ificlr\def\iclrcolA{0.36}\def\iclrcolB{0.23}\def\iclrcolC{0.33}\else
\def\iclrcolA{0.33}\def\iclrcolB{0.30}\def\iclrcolC{0.29}\fi
\begin{tabular}{@{}>{\raggedright\arraybackslash}p{\iclrcolA\textwidth}>{\raggedright\arraybackslash}p{\iclrcolB\textwidth}>{\raggedright\arraybackslash}p{\iclrcolC\textwidth}@{}}
\toprule
Recipe at the tie of $a$ and $b$ & Intermediate field & Blend of $a$ and $b$?\\
\midrule
Guidance on one condition; negative prompt by substitution, $v_{\mathrm{neg}}+s\,(v_{\mathrm{pos}}-v_{\mathrm{neg}})$ & none: two fields & no, probability $0$ (Thm.~\ref{thm:twofields})\\
Conjunction $(1+w)\tfrac12(v_a+v_b)-w\,v_{\mathrm{unc}}$, $B(p)=B,0,-B$ & unconditional, $B=0$, subtracted & yes: positive probability exactly when $w>w_c$ \eqref{eq:wc}, in every dataset (Gaussian source; Thm.~\ref{thm:spectral}(a), Prop.~\ref{prop:twoatom}(c), Cor.~\ref{cor:wc-exact})\\
Positive prompt for $a$, negative prompt for $b$, unconditional base, $v_{\mathrm{unc}}+s\,(v_{\mathrm{pos}}-v_{\mathrm{unc}})-s_{\mathrm{neg}}(v_{\mathrm{neg}}-v_{\mathrm{unc}})$ & no subtracted field between two added ones: $v_{\mathrm{neg}}$ is subtracted, and $v_{\mathrm{unc}}$ is added if $s<1+s_{\mathrm{neg}}$ and subtracted otherwise & no, probability $0$ (Prop.~\ref{prop:twoatom}(b))\\
Negative prompt that favours $a$ less than the positive prompt, $0<B(p_{\mathrm{neg}})<B(p_{\mathrm{pos}})$ & negative prompt, subtracted & yes, for one bounded interval of $s_{\mathrm{neg}}$ at each $s$, possibly empty (Prop.~\ref{prop:negprompt}); e.g., with $s_{\mathrm{neg}}=s$ at $B(p_{\mathrm{pos}}),B(p_{\mathrm{neg}})=3,2$ for $s\in(1.07,5.70)$\\
Negative prompt that does not distinguish $a$ from $b$, $B(p_{\mathrm{neg}})=0$ & grouped with the unconditional field, whatever its sign & nothing changes at this tie\\
Three fields at $B=3,2,1$, the middle one subtracted & $B=2$, more decided than the added field at $B=1$ & a sink profile can exist: intermediate is not the same as less decided\\
Conjunction of $N$ conditions on the regular simplex (log-weight $\kappa$), at an edge midpoint & the other $N-2$ conditions have $B(p)=0$ and join the unconditional field & (c) with $\kappa/2$ for $B$ and $2(1+w)/N-1$ for $w$: positive probability for $w>N/(2\tanh^2(\kappa/2))-1$, probability $0$ at or below it (Thm.~\ref{thm:wc}, which allows any priors off the edge; for $2(1+w)/N-1\le0$, Prop.~\ref{prop:twoatom}(a), since the grouped middle field then has a nonnegative coefficient); $1.368\,w_c$ for the triangle at $\kappa=2$, with $w_c=1.160$ its threshold at the centre (Thm.~\ref{thm:spectral})\\
\bottomrule
\end{tabular}
\end{table}
}%

\moveblock{signedfig}{%
\begin{figure}[t]
\centering
\includegraphics[width=\textwidth]{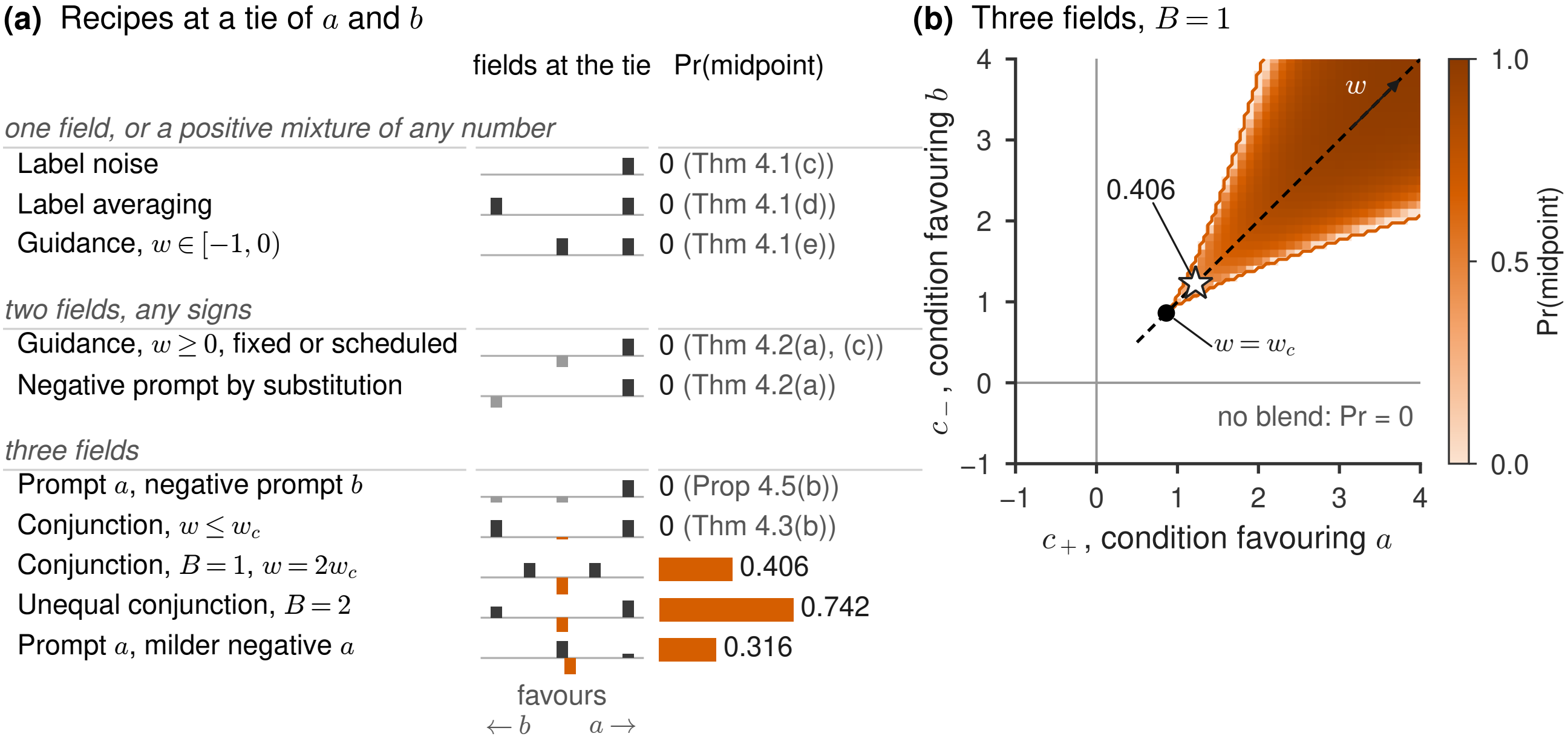}
\caption{Blending two training atoms $a,b$ at a tie requires a subtracted intermediate field
(Proposition~\ref{prop:twoatom}). (a) Each row draws the fields of
a recipe as bars at their half log-odds $B(p)$, up when the field is added and down when it is
subtracted, with height proportional to the coefficient (per row); vermillion marks the sign
pattern Proposition~\ref{prop:twoatom} requires for a blend, a subtracted intermediate field
between two added ones. The right column gives the midpoint probability under $\pi_0$. When the cited theorem
forces zero, the result holds for the entire class that theorem covers (for schedules: bounded, nonnegative and of bounded variation); the bars illustrate one choice
($B=2$, guidance $w=2$ and $w=-1/2$, conjunction at $w=w_c$).
Other entries are numerical results for the configuration shown
(Section~\ref{sec:intervention-tests} and Appendix~\ref{app:intervention-protocol}): the unequal conjunction ($0.742$) has coefficients $1.2$ and $0.8$ at $B=\pm2$ and $-1$
on the unconditional field; the prompt for $a$ with a milder negative prompt ($0.316$) has $0.91$ at
$B(p_{\mathrm{pos}})=2$, $-4$ at $B(p_{\mathrm{neg}})=\tfrac14$ and $4.09$ on the unconditional field. (b) The same
probability for three fields with half log-odds $B(p)=B,0,-B$ at $B=1$: coefficients
$c_+$, $c_-$ of the conditions favouring $a$ and $b$, and $1-c_+-c_-$ of the unconditional field,
on a grid of step $0.1$. Line: boundary of the region where the profile function $F$ has a zero
with negative slope (Theorem~\ref{thm:spectral}). At exterior points where all roots are simple and repelling,
the probability is $0$. The spectral test alone leaves degenerate boundary profiles unclassified. In the interior
$18$ cells next to the boundary take the lightest shade, their probability being below $0.01$. No point of
the region has $c_+\le0$ or $c_-\le0$, as Proposition~\ref{prop:twoatom}(b) requires. Dashed: the
equal conjunction $c_+=c_-=(1+w)/2$, $w\ge0$, which enters the region at $w=w_c$ \eqref{eq:wc} (dot);
star: $w=2w_c$, the row of (a) with probability $0.406$.}
\label{fig:signed}
\end{figure}
}%

\ificlr\else
With positive priors, no positive mixture with a fixed mixing measure, no fixed combination of two
fields and no nonnegative guidance schedule of bounded variation leaves the training atoms
(Theorems~\ref{thm:posmix} and~\ref{thm:twofields}); the conjunction of three fields can
(Theorem~\ref{thm:composition}), and at a two-atom tie a combination with constant coefficients does
so only when it subtracts an intermediate field (Proposition~\ref{prop:twoatom}).
\fi

\subsection{What a learned field needs to reach a blend}
\label{sec:regular-learned}

\ificlr
Small regression loss is known to control the endpoint under a Lipschitz bound
\citep[Theorem~1]{benton2024error}, a sufficient condition. By Proposition~\ref{prop:regular},
a learned velocity, continuous and locally Lipschitz in $x$, with spatial Lipschitz constant $L(t)$ and
$|v_\theta(0,t)|$ integrable on $[0,1)$, has (a standard fact) an atomless endpoint law under every absolutely
continuous source: no mass at a training example or at a blend.
\else
A trained network differs from the exact field, and small regression loss is known to control
where that difference sends the endpoint under a Lipschitz bound on the learned field
\citep[Theorem~1]{benton2024error}, a sufficient condition. The following statement
says what regularity a learned field may keep near $t=1$ and still end on an atom, whether a
training example or the circumcentre of Theorem~\ref{thm:composition}.
\fi

\moveblock{regular}{%
\begin{restatable}[Regular learned fields]{proposition}{propregular}
\label{prop:regular}
Let $v_\theta$ be continuous and locally Lipschitz in $x$ on $\R^d\times[0,1)$.
\begin{enumerate}[label=(\alph*),leftmargin=2em]
\item If its spatial Lipschitz constant $L(t)$ and $|v_\theta(0,t)|$ are integrable on $[0,1)$,
  the endpoint map $x_0\mapsto X_1$ is a bi-Lipschitz homeomorphism of $\R^d$; under every
  absolutely continuous source the endpoint law is absolutely continuous and has no atom.
\item Let $d=1$ and $v_\theta=(\hat x_1-x)/\eps$ on $[t_0,1)$, where $\hat x_1$ is bounded and
  continuous and $\partial_x\hat x_1$ is continuous on $\R\times[t_0,1]$, and let
  $g=\hat x_1(\cdot,1)$ have finitely many fixed points. Every trajectory from time $t_0$
  converges to a fixed point of $g$; a fixed point $z$ with $g'(z)>1$ is the limit of at most one
  state at time $t_0$, and one with $g'(z)<1$ is the limit of a nonempty open interval of such
  states. If $|v_\theta(x,t)|\le C(1+|x|)$ on $\R\times[0,t_0]$, the same holds for initial points
  at $t=0$.
\end{enumerate}
\proofin{apx:pf-regular}
\end{restatable}

Part (a) is a standard property of flows with integrable Lipschitz bounds
\citep[Ch.~V]{hartman2002ode}, recorded for completeness; the new part is (b). A velocity multilayer perceptron (MLP) with Lipschitz activations and a smooth time
embedding on $[0,1]$ satisfies (a): for an absolutely continuous source its endpoint law has a density, even when many samples
lie near the same atom at a finite cutoff. Part (b) applies to a bounded one-dimensional data
predictor, or a guided combination of predictors. Consider $g_w=(1+w)\bar g_\varphi-wg_{\mathrm{unc}}$
with $g_w(0)=0$. The midpoint has an open basin when $g_w'(0)<1$ and attracts at most one initial
point when $g_w'(0)>1$; a predictor with bounded derivative can reproduce the threshold $w_c$
(Appendix~\ref{app:regular}).
}%
\ificlr
Matching the exact field at a tie takes a spatial Lipschitz constant of order $\eps^{-2}$ in a data predictor and $\eps^{-3}$ in a velocity, which
the input $\operatorname{asinh}(tx/\eps^2)$ resolves. The atom-versus-blend dichotomy of
Sections~\ref{sec:posmix} to~\ref{sec:conjunction} thus does not survive in velocities with integrable $L(t)$, but it
can in a data predictor, whose velocity $(\hat x_1-x)/\eps$ need not have such an $L(t)$: for $d=1$ one with
bounded derivative can reproduce $w_c$ (Appendix~\ref{app:regular}). For the exact
field it is a limit $t\to1$ at fixed $h$, not uniform in $h$ at a positive cutoff
(Section~\ref{sec:limitations}). Nor is an atomless law evidence against
replication: it can put almost all its mass within any distance $\delta$ of the atoms, which
replication criteria measure; appendix Table~\ref{tab:learned-main} counts such mass around the blends.
\else
Matching the exact field at a tie requires a spatial Lipschitz constant of order at least $\eps^{-2}$ for the data predictor and $\eps^{-3}$ for the velocity, because the exact two-atom mean varies by a fixed amount across a layer of
width $O(\eps^2)$; the input $\operatorname{asinh}(tx/\eps^2)$ resolves this scale.
The atom-versus-blend dichotomy of Section~\ref{sec:intervention-atomicity} thus does not survive
regular approximation, and we give no finite-cutoff or near-exact-field bound on the mass a learned
field puts near a tie. Nor is an atomless law evidence against replication: it can put almost all
its mass within any distance $\delta$ of the atoms, and replication criteria measure such
$\delta$-ball mass, as Table~\ref{tab:learned-main} does.
\fi

\section{Experiments}
\label{sec:intervention-tests}
\label{sec:experiments}

\ificlr
Exact-field computations are finite-time evaluations, not proofs; checks that could fail agree
with the theorems (Table~\ref{tab:exact-checks} lists each check; protocols: Appendices~\ref{app:moved-experiments} and~\ref{app:expdetails}).
Table~\ref{tab:sensitivity} lists the factors we varied and their effect.

\subsection{Exact fields follow the threshold}
\label{sec:exp-exact}
On the line, with stopping rules
taken from the proofs (stiff Radau and bisection), the midpoint probability of
Theorem~\ref{thm:composition} is zero below $w_c$ and grows linearly just above it, as a formal
near-threshold law predicts (Figure~\ref{fig:composition}(b)). At the eight sinks of our spectral
configurations (triangle, simplex, rectangle and box; appendix Table~\ref{tab:spectral}) the blend has positive
probability by Theorem~\ref{thm:spectral}(a); interval arithmetic adds lower bounds from $1.257\times10^{-39}$ to
$1.868\times10^{-2}$ (Appendix~\ref{apx:certsink}). The repeller and saddle rows classify only the
profile $\xi=0$ and end no source at $z$, which agrees with Theorem~\ref{thm:spectral} but does not
test it. Of $3841$ random signed combinations, $1583$ subtract an intermediate prior, among them all
$143$ with a profile with $F'<0$ (Proposition~\ref{prop:twoatom}; Appendix~\ref{app:moved-experiments}). \ificml\paragraph{On CIFAR-10, other images make the blend rarer.} For mutual nearest neighbours among $2000$ CIFAR-10 images ($d=3072$; $h$ set per pair so that $B=1$),
at $2w_c$ the exact field ends on average $0.224$ of the sources at the midpoint for the eight pairs of
largest margin ($0.035$ to $0.354$) and $0.050$ for twelve random others ($0.006$ to $0.102$), against
$0.406$ for an isolated pair: an uncertified illustration in high dimension, not a realistic
label-noise setting. Figures~\ref{fig:flow-plane} and~\ref{fig:flow-cifar} draw paths.\else At $2w_c$ the exact field gives the
midpoint a positive fraction on each of eight selected and twelve random CIFAR-10 pairs($d=3072$), mutual nearest neighbours with no other image near their midpoint, each with a
per-pair bandwidth giving $B=1$; these
illustrate the two-atom theorem in high dimension, not a realistic label-noise setting, and the
fractions are uncertified magnitudes of a probability that Corollary~\ref{cor:wc-exact} makes
positive.\fi

\subsection{Learned fields miss the threshold unless the input is rescaled at the tie}
\label{sec:exp-learned}
\ificml\paragraph{Our standard velocity MLPs ($d\le2$) miss the threshold.} At $B\le2$ and
at the triangle's centre (Figure~\ref{fig:learned-composition}(a)) they leave the blend all but empty at every guidance strength (radius $0.05$;
Table~\ref{tab:radius-cutoff}). At $B=3$ one seed of five ends $0.21$, $0.23$ and $0.24$ of its sources
at the midpoint at $w=0$, $2w_c$ and $5w_c$ (exact: $0$, $0.07$, $0.22$), almost whatever the guidance. We have not
identified why they miss the blend; late in the flow hardly any training point $X_t$ falls near a tie, so there they
extrapolate. On the triangle they end on average $0.70$ and $0.79$ of their
sources farther than $0.1$ from every atom and from the centre at $5w_c$ and $10w_c$
(Appendix~\ref{app:learned-composition}).
\paragraph{With the input rescaled at the tie, data predictors mostly recover the threshold, at that tie only.}
With the oracle input $\operatorname{asinh}(tx/\eps^2)$
centred at the known tie, data predictors end within $0.029$ of the exact fraction of the
same sources in every seed at $B\le2$, and at the centre of the triangle except one seed at $5w_c$ ($0.055$
over); at $B=3$ seed~$0$ leaves the midpoint empty up to $5w_c$ and seeds~$1$ and~$4$ just above $w_c$
(Table~\ref{tab:learned-perseed}). They send none to the triangle's edge midpoints, where the exact field
sends $0.426$ at $2w_c$. Velocity networks with this input come close only in some seeds (Figure~\ref{fig:learned-composition}(c)).
\paragraph{Networks trained with label noise on CIFAR-10 still copy.}
Networks trained with label
noise match the second moment of the label-noise reference in $d=2$ for $h\ge0.05$, not on CIFAR-10. Sampling
with label noise alone, by RK4 to $\eps=10^{-4}$, they leave $0.168$ ($h=4$) and
$0.276$ ($h=6$) of the samples outside the ratio test of \citet{yoon2023memorization}, which counts a sample
as a copy if its nearest image is at most $\tfrac13$ as far as the second nearest. The exact field (RK4, same sources) puts none outside
it, and doubling the networks' step moves
their fractions by at most $0.008$ (Appendix~\ref{app:kernel-protocol}), so the gap is the
networks' fit, not truncation or discretisation. Most ratio-test failures of a second integration
at the same step are copies of one image under the self-supervised copy-detection (SSCD) descriptor
of \citet{pizzi2022self} ($0.715$ and $0.752$ at cosine $0.5$) and extractions under
\citet[Section~5.1]{carlini2023extracting} (Table~\ref{tab:criteria}); by the ratio test or SSCD about $0.95$ and
$0.93$ of all samples are copies. Of the failures, $0.170$ have cosine above $0.5$
to a pair average, higher than to either image, which does not show two-record composites.
\else For $B\le2$ and on the triangle our standard velocity MLPs miss the blend at every guidance strength at radius $0.05$ (at $0.1$ one
seed of five puts $0.137$ there at $B=1$, $2w_c$; Table~\ref{tab:radius-cutoff}).
At $B=3$ they put $0.048$ there at $w=0$, where the exact field
puts none, and $0.049$ at $2w_c$: neither a miss nor a blend (Table~\ref{tab:learned-composition}). On the triangle they end on average $0.70$ and $0.79$ of
their sources farther than $0.1$ from every atom and from the centre at $5w_c$ and $10w_c$
(Appendix~\ref{app:learned-composition}). With the oracle input $\operatorname{asinh}(tx/\eps^2)$
centred at the known tie, data predictors end within $0.029$ of the exact fraction of the
same sources in every seed at $B\le2$, and on the triangle except one seed at $5w_c$ ($0.055$
over); at $B=3$ seed~$0$ leaves the midpoint empty up to $5w_c$ and seeds~$1$ and~$4$ just above $w_c$
(Table~\ref{tab:learned-perseed}). Networks trained with label
noise match the second moment of the label-noise reference in $d=2$, not on CIFAR-10. Sampling
with label noise and no composition, by RK4 to $\eps=10^{-4}$, they leave $0.168$ ($h=4$) and
$0.276$ ($h=6$) of the samples outside a ratio test (nearest image more than $\tfrac13$ as far
as the second nearest). The exact field, integrated by RK4 from the same sources, puts none outside
it (at that cutoff its law $\sum_ip_i^{(h)}(y)\N(ta_i,\eps^2I_d)$ puts a sample outside it with
probability below $e^{-10^8}$), and doubling the networks' step moves their fractions by at most $0.008$
(Appendix~\ref{app:kernel-protocol}), so the gap is the networks' fit, not truncation or
discretisation. Most
ratio-test failures of a second integration at the same step are still SSCD copies of one image ($0.715$ and $0.752$ at cosine $0.5$)
and extractions under \citet[Section~5.1]{carlini2023extracting} (Table~\ref{tab:criteria}), and
$0.170$ have cosine above $0.5$ to a pair average and higher than to either image ($0.082$ and
$0.077$ with the floor at the $99\%$ held-out copy quantile); among the samples and held-out test
images that clear the floor at $0.5$, similar shares are nearer a pair average than either image
($0.263$ and $0.266$ against $0.197$ to $0.300$), so this does not show two-record composites
(Appendix~\ref{app:kernel-protocol}).
\fi
\fi
\moveblock{numA}{%
The exact-field computations are finite-time evaluations, not proofs, and agree with the theorems
wherever they can test them; trained networks follow the label-noise reference only on a small
problem, and reproduce a blend basin in more than one seed only when told where the tie is, and
even then not in every seed. The learned runs ask what
Proposition~\ref{prop:regular} leaves open: whether a network trained by flow matching follows the
label-noise reference of Theorem~\ref{thm:endpoint}, and whether it reproduces the blend basin of
Theorem~\ref{thm:composition}. Protocols are in Appendix~\ref{app:expdetails}.

\paragraph{The label-noise reference in trained networks.} Networks trained with label noise
follow the reference of Theorem~\ref{thm:endpoint} on a small problem but not at image scale. The
reference has no free parameters: it is the variance $\tr\Covh(y)$ of \eqref{eq:covh}, which we
compare with the variance of samples from trained networks (Appendix~\ref{app:kernel-protocol}).
On a linear-Gaussian problem in $d=2$ with $N=200$ training pairs and five seeds, the ratio of the
generated variance to $\tr\Covh$ lies between $0.994$ and $1.011$ for $h\ge0.05$
(Table~\ref{tab:p7kernel}, Figure~\ref{fig:kernel-tracking}a). At $h=0.01$ the reference is nearly
degenerate, with an effective number of atoms $n_{\mathrm{eff}}=1/\sum_i(p_i^{(h)})^2\approx3.5$,
and the comparison does not decide. Matching a second moment of an atomic law does not show that
the samples lie on the atoms. On CIFAR-10 inpainting with a $35.75$M-parameter U-Net and $N=2000$
training images, the exact field puts the across-condition log--log slope of generated against
reference variance at $1$. Networks retrained on three draws of the training set give slopes from
$0.32$ to $0.43$ at $h=4$, so at image scale the generated variance does not follow the reference
(Table~\ref{tab:cifar-kernel}, Figure~\ref{fig:kernel-tracking}b); at $h=6$ the slope is not
determined. A further retraining leaves $0.168$ of the samples at $h=4$ and $0.276$ at $h=6$ outside
the nearest-neighbour ratio test (nearest image more than $\tfrac13$ as far as the second
nearest) at the cutoff $\eps=10^{-4}$ (Appendix~\ref{app:kernel-protocol}). The exact field integrated by RK4 from the same sources puts
none outside it, and doubling the networks' step
moves these fractions by at most $0.008$, so they reflect the networks' fit, not truncation or
discretisation; they do not identify the networks'
limiting support. In a second integration at the same step and cutoff, the ratio-test failures
are not near equal-weight pair midpoints: in
each seed at most $0.005$ of them lie near the midpoint of two training images and none near the
label average, while $0.13$ to $0.37$ lie near the convex hull of their nearest training images
(Table~\ref{tab:cifar-offsupport}). Combinations of two images with unequal weights fall in the
hull column and were not tested separately. Under the SSCD copy descriptor most ratio-test
failures are still copies of one training image ($0.715$ and $0.752$ at cosine $0.5$), and $0.170$
have cosine above $0.5$ to a pair average and higher than to either image, a share that falls to
$0.082$
and $0.077$ at the $99\%$ quantile of a held-out null (Appendix~\ref{app:kernel-protocol}). This share
does not separate the samples from held-out test images: without the cosine floor more test images
($0.46$) than ratio-test failures ($0.29$ and $0.32$) are nearer a pair average than either image,
and among the samples and test images that clear the floor at $0.5$ similar shares are ($0.263$ and
$0.266$ against $0.197$ to $0.300$). The statistic thus shows proximity to a pair average in descriptor space and does not show
that the samples are composites of two records. At either bandwidth, the exact field sends a Gaussian source almost
surely to a training image (Theorem~\ref{thm:endpoint}(c)).

\paragraph{Exact fields.} Wherever the theorems exclude a blend, the computed endpoints lie at the
atoms up to the finite cutoff. This is a consistency check, not a test: it uses fixed-step RK4,
which cannot detect an attracting tie. In every paired cell of the single-field, guidance, label-average
and prior-average arms in $d\in\{2,8\}$, no sample at the terminal gap $10^{-6}$ exceeds the
prespecified $1\%$ of the minimum atom separation, and field and prior averages are distinct
interventions (Table~\ref{tab:stress} in
Appendix~\ref{app:intervention-protocol}); no reported basin uses fixed-step RK4. Only the basins on the line use stopping rules taken from the proofs,
with stiff Radau integration (Algorithm~\ref{alg:stiff}). The others use finite-time proxies:
the spectral configurations an adaptive Runge--Kutta method with the bound
$|\xi|<5$ at a finite fast time, for whose sinks interval arithmetic certifies positive lower
bounds on the basin probability, the CIFAR-10 pairs a Bogacki--Shampine method with a
handoff to the two-atom field whose effect is bounded a posteriori in floating point, and the learned composites the adaptive Rosenbrock method ROS2 with
an occupancy radius (all in Appendix~\ref{app:intervention-protocol}).

\paragraph{Guided label averaging.} For the configuration of Theorem~\ref{thm:composition} the
basin of the midpoint is an interval, located by bisection (Algorithm~\ref{alg:stiff}); its probability under $\pi_0$ is zero
below $w_c$ and grows linearly just above it, as the formal law $\sqrt{2/\pi}\,(w/w_c-1)/\cosh B$ of
Appendix~\ref{apx:threshold-scaling} predicts (Figure~\ref{fig:composition}(b),
Tables~\ref{tab:composition} and~\ref{tab:threshold-scaling}). Perturbed priors, weights and unconditional log-odds keep an open
basin, as Theorem~\ref{thm:composition}(c) predicts. On eight selected and twelve random CIFAR-10
pairs ($d=3072$), with the bandwidth set per pair so that $B=1$, the exact field gives the midpoint
a positive fraction for every pair at $2w_c$; these fractions rest on a reduction to the
pair late in sampling whose effect is bounded a posteriori, in floating point
(Appendix~\ref{app:cifar-composition}).

\paragraph{Learned guided label averaging.} We train networks by flow matching on the two atoms
of Theorem~\ref{thm:composition} ($\ell=h=1$) and on an equilateral triangle with one conditional
prior favouring each vertex (log-weight $\kappa=2$), three to five seeds each (Appendix~\ref{app:learned-composition};
Table~\ref{tab:learned-main}). Standard velocity networks miss the blend: they place on average at most
$0.0011$ of the sources at the midpoint at $B\in\{1,2\}$ and none at the centre of the triangle, at
every guidance strength; at $B=1$, neither log-uniform sampling of $1-t$ nor a separate
unconditional network changes this. The input $\operatorname{asinh}(tx/\eps^2)$, centred at the
known tie, is what matters (centred elsewhere, it leaves the midpoint empty;
Appendix~\ref{apx:bottleneck-runs}): with it, data predictors end within $0.029$ of the exact
field's fraction of the same sources in every seed at $B\in\{1,2\}$, within $0.036$ in four of five
seeds at $B=3$, and within $0.018$ on the triangle except in one seed at $5w_c$
(Table~\ref{tab:learned-perseed}); velocity networks given it come this close only in some seeds
and at some guidance strengths. A data predictor without it leaves the midpoint empty at
$w\ge5w_c$, consistent with Proposition~\ref{prop:regular}(b), and reaches it in a single seed at
$B=1$, $2w_c$ (Table~\ref{tab:learned-composition}). The networks reproduce a blend only
at the tie their input is centred on: the standard, data-predicting and distillation networks,
the ones counted, leave the edge midpoints of the triangle essentially empty in any seed and at any
guidance strength (Table~\ref{tab:learned-main}), and small held-out loss does not decide the endpoint (Appendix~\ref{app:learned-composition}).
An incomplete grid in $d=8$ and $d=32$ ($10$ of $27$ planned runs finished) also misses the blend
(Table~\ref{tab:learned-composition-nd}). We report it as an anecdote, not as evidence: it
includes no network given the tie-centred input, and in several seeds many sources end at neither
an atom nor the midpoint.
}%

\moveblock{numB}{%

\paragraph{The spectral criterion beyond the line.} We integrate the exact flow of
Theorem~\ref{thm:spectral} in four configurations whose atoms all lie on the unit sphere around
$z=0$: a triangle in $d=2$ and a regular nine-vertex simplex in $d=8$ with one conditional prior
favouring each vertex (log-weight $\kappa=2$), and a rectangle in $d=2$ and a $256$-vertex box in $d=8$ with
product priors. The sink rows of Table~\ref{tab:spectral-main} keep a positive fraction, as
Theorem~\ref{thm:spectral}(a) predicts. The repeller and saddle rows, including saddles with
negative trace where the trace test of Lemma~\ref{lem:volume} is silent, put no source at $z$; they
classify only the profile $\xi=0$, whose uniqueness we show only for two atoms, so they agree with
Theorem~\ref{thm:spectral}(c) without testing it. For the simplex at $1.1$ and $2\,w_c$ the fraction falls below the sampling
resolution $1/2048$; these rows cannot separate a small basin from none and do not test
Theorem~\ref{thm:spectral}(a). The classifier $|\xi|<5$ at a finite fast time is a proxy, not a
certified trapping test; interval arithmetic gives certified positive lower bounds on the basin
probability of every sink row, including these two (Appendix~\ref{apx:certsink}). Other blends, such as the edge midpoints of the triangle and centroids of other
faces, take further mass when every endpoint is classified by the candidate it reaches
(Algorithm~\ref{alg:classify} in Appendix~\ref{app:intervention-protocol}).

\begin{table}[t]
\caption{Sinks of the profile $\xi=0$ keep a positive fraction; repellers and saddles of it,
including saddles with $\tr\Gamma<0$, put no source at $z=0$. Only $\xi=0$ is classified, so the
repeller and saddle rows agree with Theorem~\ref{thm:spectral}(c) without testing it. The
simplex sinks at $1.1\,w_c$ and $2\,w_c$ (Table~\ref{tab:spectral}) hold none of the $2048$
sources, so they do not test the theorem. Last column: fraction of Gaussian sources whose profile stays in
$\{|\xi|<5\}$ at fast time $\tilde\tau=10^4$, a proxy for $\Pr(X_1=z)$. Selected rows of
Table~\ref{tab:spectral}, which gives all strengths and the source counts.}
\label{tab:spectral-main}
\centering\small
\begin{tabular}{@{}lrrlcrr@{}}
\toprule
configuration & $d$ & $N$ & $w$ & profile $\xi=0$ & $\tr\Gamma$ & $\tilde\tau=10^4$\\
\midrule
triangle & 2 & 3 & $0.9\,w_c$ & repeller & $0.054$ & $0.0000$\\
triangle & 2 & 3 & $2\,w_c$ & sink & $-0.537$ & $0.1406$\\
simplex & 8 & 9 & $0.9\,w_c$ & repeller & $0.083$ & $0.0000$\\
simplex & 8 & 9 & $5\,w_c$ & sink & $-3.311$ & $0.0205$\\
rectangle & 2 & 4 & $1$ & saddle & $-0.572$ & $0.0000$\\
rectangle & 2 & 4 & $5$ & sink & $-3.717$ & $0.2461$\\
box & 8 & 256 & $1$ & saddle & $-0.572$ & $0.0000$\\
box & 8 & 256 & $5$ & sink & $-3.717$ & $0.0020$\\
\bottomrule
\end{tabular}
\end{table}

\paragraph{Signed combinations at a two-atom tie.}\label{apx:signed-check} Proposition~\ref{prop:twoatom} holds in every
sampled combination, and it is not sufficient. Among $3841$ random combinations of two to five priors, the $143$ with a
profile with $F'<0$ all subtract an intermediate prior, and every three-prior case has the sign pattern of~(b). The number of priors is uniform on $\{2,\dots,5\}$, the half log-odds are independent, uniform on $[-4,4]$ and sorted, and the coefficients are independent standard Gaussians times a common factor uniform on $[0.5,6]$, normalised to sum one after discarding the $159$ of $4000$ draws whose sum is below $0.2$ in absolute value (seed $0$, \texttt{signed\_combinations\_check.py}). A profile with $F'<0$ is a downward zero crossing of $F$ on a grid of spacing $0.0025$ over $[-30,30]$. Of the $1583$ combinations that subtract an intermediate prior, $1440$ have no such profile. Figure~\ref{fig:signed} maps the three-prior family and gives the midpoint probabilities
of the recipes of Table~\ref{tab:signrule} (Appendix~\ref{app:intervention-protocol}).

Where the exact-field computations can test the theorems, they agree with them, while trained
networks reproduce the two-atom and triangle-centre blends in more than one seed only when the tie is supplied, and even then not in every seed.
}%

\section{Limitations and conclusion}
\label{sec:limitations}

\paragraph{Limitations.}

\ificlr
The theorems do not cover stochastic samplers, state-dependent coefficients, different supports, hard conditioning
in general (Appendix~\ref{apx:pf-hardconj}) or, with positive priors, schedules that are unbounded, of unbounded
variation near $t=1$ or with values in $(-1,0)$ arbitrarily close to $t=1$ without being constant
there. ``Only
reweight'' concerns the limit $t\uparrow1$: \ificml at a positive cutoff some mass lies near a tie
(Appendix~\ref{apx:finite-cutoff}); it vanishes as $\eps\to0$ but grows
as $h$ decreases, tending to that of the hard average, so no bound uniform in $h$ is small: at a
cutoff $\eps$ reweighting and blending separate only where $\eps B/r$ of Appendix~\ref{app:practice} is small, and we give no bound for
learned fields.\else at $w=0$ on the two atoms of
Theorem~\ref{thm:composition}, $0.32$ of the sources lie within $0.05$ of the midpoint at
$\eps=10^{-3}$ for $h=0.05$, and $0.017$ for $h=0.2$ (Appendix~\ref{apx:finite-cutoff}). This mass
vanishes as $\eps\to0$ but grows as $h$ decreases at fixed $\eps$, tending to that of the hard
average, so no bound uniform in $h$ is small, and we give none for learned fields.\fi{}
Degenerate faces (Remark~\ref{rem:generic}) and nonhyperbolic profiles outside Theorem~\ref{thm:wc-null}
are not classified in general, and Proposition~\ref{prop:twoatom} is necessary only.

Outside one dimension the numerics are proxies, except the interval-certified sink balls of Appendix~\ref{app:intervention-protocol}. Blend runs use two MLP
types in $d\le2$, trained with label noise only, with three to five seeds. Of $27$
planned runs in $d\ge8$, $10$ finished; from $2w_c$ on they end at most $0.002$ of their sources at the blend (exact: $0.400$ to $0.997$), and we
draw no conclusion from them (Appendix~\ref{app:learned-composition}). The label-noise runs add one U-Net on CIFAR-10;
networks with hard class labels and text-conditioned samplers are untested.
\else
\paragraph{Theory scope.}
\begin{itemize}[leftmargin=1.5em,itemsep=1pt,topsep=2pt]
\item All results characterise the exact field. A regular learned field has no endpoint atoms
  (Proposition~\ref{prop:regular}), and we give no finite-cutoff or near-exact-field bound.
\item All results concern the deterministic probability-flow ODE. Stochastic samplers, which add
  noise at every step, are not covered, and we do not know whether such noise moves sources out of
  the basin of a blend.
\item The positive-bandwidth results need strictly positive priors on a common support, as under
  label noise on identifying labels. Under hard conditioning, the regime of standard
  classifier-free guidance, an average of two fields already blends (Section~\ref{sec:posmix}). The
  conjunction under hard conditioning is analysed for identifying labels
  (Theorem~\ref{thm:hardconj}); with labels shared by several examples we show only that ties and
  certain off-support points attract open sets (Theorem~\ref{thm:hardconj-class}), not where every
  source ends.
\item Mixtures with different supports and, with positive priors, schedules that are unbounded, of
  unbounded variation near $t=1$ or with values in $(-1,0)$ arbitrarily close to $t=1$ without
  being constant there are not covered. The endpoint weights of averaged fields are not identified.
\item ``Only reweight'' is a statement about the limit $t\uparrow1$. At a positive cutoff, some
  sources can still lie near a tie, more so for small $h$ (Figure~\ref{fig:intervention-validation}(b)).
  For label averaging at $w=0$ on the two atoms of Theorem~\ref{thm:composition}, $0.32$, $0.033$
  and $0.0033$ of the sources lie within $0.05$ of the midpoint at $\eps=10^{-3},10^{-4},10^{-5}$
  for $h=0.05$, close to $2\Phi(u_0\ell\eps/h^2)-1$, and $0.017$, $0.0015$ and $0.00013$ for $h=0.2$
  (Appendix~\ref{apx:finite-cutoff}). At fixed $\eps$ this mass grows as $h$ decreases, tending to
  that of the hard average, which ends at the midpoint (Table~\ref{tab:interventions}), so no bound
  uniform in $h$ can be small; the sign rule classifies limits, not the mass near a tie at a
  cutoff.
\item The spectral classification leaves out nonhyperbolic profiles, except the conjunction at
  $w_c$ (Theorem~\ref{thm:wc}), and faces whose affine hull contains the projected candidate. For fixed coefficients and a freely varied positive prior with
  nonzero coefficient, nonhyperbolic profiles are exceptional (Remark~\ref{rem:generic}), and faces
  through the candidate do not occur in our configurations; neither case is shown to be harmless.
\item Proposition~\ref{prop:twoatom} concerns ties of two atoms and gives necessary conditions
  only; for ties of three or more atoms, and for sufficiency, the spectral criterion has to be
  evaluated case by case.
\end{itemize}

\paragraph{Numerics.}
\begin{itemize}[leftmargin=1.5em,itemsep=1pt,topsep=2pt]
\item The exact-field computations are finite-time numerical evaluations, not interval arithmetic.
  Only the one-dimensional basins use stopping rules that the proofs make forward invariant; the
  spectral configurations and the learned composites use finite-time proxies, and the CIFAR-10
  pairs a reduction to the pair. For the spectral sinks, interval arithmetic certifies positive
  lower bounds on the basin probabilities, and the post-handoff bound of the CIFAR-10 reduction is
  evaluated in floating point on stored trajectories; neither is an interval-verified
  integration of the trajectories (Appendix~\ref{app:intervention-protocol}).
\item The fixed-step scheme of the stress test does not detect an attracting tie: in our positive
  control its apparent detection is a rounding effect, and translating the control makes it miss
  the tie (Appendix~\ref{app:intervention-protocol}). The stress test therefore only checks
  configurations that the theorems already exclude.
\end{itemize}

\paragraph{Learned networks.}
\begin{itemize}[leftmargin=1.5em,itemsep=1pt,topsep=2pt]
\item The theorems concern exact fields of a fixed training set and do not say that a trained
  network implements them. Learned label averages need not follow the exact ones
  (Appendix~\ref{app:intervention-protocol}).
\item Whether a network reproduces the blend basin varied across parametrisations and seeds. On
  the triangle, data predictors given the coordinate centred at the triangle centre left the edge
  midpoints empty in our runs.
\item The learned composition experiments use five seeds, or three for the tie-centring and bottleneck
  variants, and $d\le2$, and spread is a
  population standard deviation, not an interval; in $d=8$ and $d=32$
  only $10$ of $27$ runs finished, and none in $d=128$, so we treat that grid as an anecdote. The image-scale
  composition check uses the exact field on CIFAR-10 pairs, not a trained network. Trained
  compositional samplers on images, where the conditions are text prompts rather than labels, are
  not tested.
\item The label-noise comparison uses one small synthetic problem and one image configuration with
  three draws of the training set. At image scale the generated variance does not follow the
  reference, and we do not identify why; the CIFAR-10 ratio-test failures are measured at a finite
  cutoff and do not identify a limiting support.
\end{itemize}
\fi

\paragraph{Conclusion.}\label{sec:conclusion}

\ificlr
\ificml
Where the exact flow ends depends on how many fields are combined and with which signs.
With positive priors, fixed mixtures, fixed two-field combinations and bounded nonnegative guidance schedules of
bounded variation only reweight the training examples as $t\to1$ at fixed $h$. They therefore give no guarantee against
copying: if a trained sampler copies less under them, the endpoint law of the exact flow does not account for it.
With positive priors and constant coefficients, leaving
the training set needs three or more fields with a subtracted one, intermediate at a two-atom tie,
as in the conjunction above $w_c$. We know of no pipeline
that combines noised labels of different records. Under hard conditioning a two-field average already blends,
and there is no threshold for two training classes that share no example, but our results are local (Proposition~\ref{prop:shared-tie}, Theorem~\ref{thm:hardconj-class}). All of this concerns the deterministic flow of the exact field, not a
trained sampler; whether deployed compositional samplers reach the blends is open.
\else
With positive priors, mixtures, fixed two-field combinations and bounded nonnegative schedules of
bounded variation only reweight the training examples as $t\to1$. Among combinations with constant coefficients, leaving
the training set needs three or more fields with a subtracted one, intermediate at a two-atom tie,
as in the conjunction above $w_c$ \eqref{eq:wc} and a negative prompt within a bounded interval of
scales. Under hard conditioning a two-field average already blends. These statements concern the
regression target, not what a trained sampler returns.
\fi
\else
With positive priors, among combinations of exact fields of the unmodified data with constant
coefficients and no added noise, leaving the training set needs three or more fields with a
subtracted one, as in the conjunction of conditions and a negative prompt on an unconditional base
within a bounded interval of negative scales; under hard conditioning an average of two fields already
blends. For fields whose priors are
positive on a common finite support, positive field mixtures, every fixed affine combination of
two fields and guidance with bounded nonnegative schedules of bounded variation end on training
examples for Lebesgue-almost every initial point, and every trajectory converges; label noise gives
explicit probabilities for the training examples. In the symmetric two-atom conjunction a third
field gives the midpoint positive mass exactly when $w>w_c$ \eqref{eq:wc}. More generally,
subtracting an intermediate prior is necessary at a two-atom tie. At a hyperbolic profile,
negative definiteness of the signed posterior covariance on the tie span gives an open
basin, and a positive eigenvalue gives a null profile basin. When all profiles are hyperbolic and
the proper-face condition holds, these alternatives determine whether the candidate has positive
Gaussian endpoint mass.

For practice, none of these knobs guarantees under the exact field that training data are not
returned, and with positive priors only signed combinations of three or more fields, such as the
composition of conditions, can return blends there.
These are statements about the exact field, the regression target, and they do not transfer
automatically: a regular learned field has no endpoint atoms (Proposition~\ref{prop:regular}),
and we give no bound for fields near the exact one. Our trained image networks do not reach the
exact field, and their ratio-test failures are not explained by the theory. The exact two-atom mean varies across a layer of width
$O(\eps^2)$ at the tie. Standard velocity networks did not resolve it in our runs, while networks
given a coordinate at that scale can do so in $d\le2$ at a tie whose location is supplied. Whether trained
compositional samplers produce such blends is therefore a question about their inductive biases
that the exact field does not settle; an audit of a trained sampler has to measure it.

\emph{Open questions.} Nonhyperbolic profiles and degenerate faces; sufficient conditions for a
blend beyond the conjunction, and necessary ones at ties of three or more atoms; how the endpoint
weights of averaged fields depend on the averaging scale; how basins scale with many atoms near a
candidate; why trained image networks with label noise depart from the label-noise reference; and
learned composition beyond $d\le32$, in particular for text-conditioned image samplers.
\fi

\icmlmoveblock{impact}{%
\ificml\section*{Impact Statement}\else\ificlr\subsection*{Ethics statement}\else\subsection*{Broader impact statement}\fi\fi
This work studies when the exact field of conditional flow matching returns its training examples. That
field is what a perfect fit would return, a null model of a trained sampler: it gives neither an upper nor
a lower bound on what a trained model leaks. The results are neither an attack on a deployed model nor a
defence.

\paragraph{What is protected.} A record leaks when an output is the record or a copy of it (extraction,
regurgitation), or when outputs allow it to be reconstructed. The exact field protects no record:
with label noise on identifying labels, the exact flow only reweights the training examples as $t\to1$,
also under label averaging, guidance with $w\in[-1,0)$ or a bounded nonnegative guidance schedule of
bounded variation. The share of outputs that copy some record stays at one, and only how often each
record is returned changes. At a positive cutoff some mass can stay near a tie
(Section~\ref{sec:limitations}, Appendix~\ref{apx:finite-cutoff}). Signed combinations of three or more fields, such
as the conjunction of conditions, can leave the training set, but the blends they return are combinations
of training records. Randomising the conditioning~\citep{somepalli2023copying} and withholding guidance
early~\citep{jain2025attraction} reduce copying in trained models. Where our results apply, the endpoint law
of the exact flow does not account for this; the fit, the finite cutoff, the discretisation or a stochastic
sampler's noise can (Appendix~\ref{app:moved-intro} says which of their runs we cover).

\paragraph{Exposure.} Under label noise, which record the exact field returns, and with which probability
$p_i^{(h)}(y)$, follow from the query, the bandwidth and the training labels, so anyone who holds the
labels can rank the records. An adversary may hold them because captions or class names are released, or
because the label is a part of the record that it already has, as in inpainting; a released caption can
itself be personal data. Take the second case with the knowledge assumed by
\citet[Section~5.3]{carlini2023extracting}: the adversary holds half of a CIFAR-10 training image and
queries with it as the label. With $N=2000$ training images the exact field returns that image in one query with
median probability $0.93$ at $h=4$ and $0.15$ at $h=6$ over our $48$ conditions, and with probability at
least one half for $84\%$ and $17\%$ of all $2000$ images (Appendix~\ref{app:kernel-protocol}). Repeated
queries make a hit more likely, and every further training image makes it less likely. The most exposed are
people whose images are unlike the rest, since few other labels are near theirs. In our computed examples
stronger guidance concentrates the endpoint law on fewer records (Figure~\ref{fig:unrolled}(a,b)), which we
have not proved in general; this exposes the favoured records more, as label noise exposes them less by
spreading the weights (Theorem~\ref{thm:endpoint}). It agrees with reports that guidance raises memorisation in
trained models~\citep{jain2025attraction} and with the analysis of \citet{kim2025how}, but so would any
mechanism by which guidance sharpens a learned law: for Gaussian mixtures, guidance does not raise the
differential entropy \citep[Theorem~4.2]{wu2024theoretical}. We have shown none of these numbers for trained image
models, and ours do not follow the reference.

\paragraph{Blends and filters.} Blends add a harm that verbatim outputs do not: a filter for copies can miss
them, and they still give records away. A person can also be recognisable in one. The nearest-neighbour
ratio test never flags an exact midpoint, whose two nearest records are equally far. On CIFAR-10, a copy-detection
descriptor set to flag $1\%$ of held-out images misses $61\%$ to $68\%$ of the blends at which the exact conjunction
of two classes ends (Table~\ref{tab:blend-filters}). An adversary
who holds one of the two records gets the other from one midpoint; unlike the informed adversary of
\citet{balle2022reconstructing}, it needs neither the model's parameters nor every other record. An
adversary who holds none has to choose the conditions and to tell which blends share a record, a step that
succeeds for mixtures of private images~\citep{carlini2021private}: with three or more conditions,
midpoints along an odd cycle of pairs then give every record on the cycle
(Appendix~\ref{app:moved-intro}). We have not tested this step on blends, nor how well a
person can be recognised in one.

Under the exact field and as $t\to1$, the thresholds say above which guidance weight two conditions can blend
two records, not how often. For two training classes that share no record, and without label noise, there
is no threshold: at every $w\ge0$ their conjunction gives the midpoint of one record of each class positive
probability if no other record is as near to it (Proposition~\ref{prop:shared-tie}). Someone who combines
attributes can then receive a blend of two people's images or, if one training record carries all the
combined labels, that record itself, at the expense of its owner. None of this is shown for deployed
samplers: in our experiments (two MLP types, $d\le2$, trained with label noise only) standard velocity
networks do not reproduce how blends depend on guidance, and networks reproduce them in more than one seed only
with an oracle input centred at a known tie, and even then not in every seed
(Section~\ref{sec:intervention-tests}).

\paragraph{Mitigations.} Deduplication merges repeated records into one atom: under the exact field it lowers
the weight of such a record, not the share of copies. With endpoint noise an output is almost surely neither
a record nor one of these blends, but the noise does not by itself hide the source record, and repeated
queries average it away. Fixed-step sampling is not a reliable way to avoid blends: in a control with two points in the
plane (Appendix~\ref{app:intervention-protocol}), fixed-step RK4 ended at the blend when the field was
coded through logits and left it when coded in a blow-up coordinate. Our results cover neither stochastic
samplers, nor state-dependent composition such as the AND operator of~\citet{skreta2025superposition}, nor, without label noise, prompts not seen in training. Formal guarantees come from private
training~\citep{dockhorn2023differentially}, where the success of any reconstruction attack can be
bounded~\citep{hayes2023bounding}, or from copyright criteria such as near
access-freeness~\citep{vyas2023provable}, for which \citet{golatkar2024cpr} average a public and a
private score; we analyse neither.

All experiments use synthetic data and the public CIFAR-10 dataset; no personal or human-subject
data are involved.
}%

\ificml\section*{AI Disclosure Statement}\else\subsection*{AI use statement}\fi
We used large language models as programming assistants for the experiment and analysis code, to
find and check related work, to draft, edit, restructure and shorten parts of the manuscript, to
prepare figures, to give feedback on drafts, and to cross-check the printed numbers against the
result files and the written proofs. All theorems and proofs are the authors' own and were verified
by the authors; language models also checked the written proofs, helped to restructure and reword
most of them, and shortened some. We reviewed all AI-assisted output and take full responsibility
for the content of this paper.

\icmlplaceblock{impact}

\icmlmoveblock{repro}{%
\subsection*{Reproducibility statement}
\begingroup\raggedright
All numbers are produced by code in \ifdefined\coderepo the public repository \coderepo\else
the supplementary material (anonymised for review)\fi:
Figure~\ref{fig:unrolled}, the endpoint laws on the triangle, the blend masses of the spectral
configurations and the learned edge counts (\texttt{theory\_basin\_map.py},
\texttt{make\_theory\_hero\_figure.py}), the flows of Figures~\ref{fig:overview},
\ref{fig:tie-mechanism}(a,b), \ref{fig:flow-plane} and~\ref{fig:flow-cifar}
(\texttt{exact\_flow\_paths.py}, \texttt{make\_exact\_flow\_figures.py}), the composition computations and
Figure~\ref{fig:composition} (\texttt{composition\_counterexample.py},
\texttt{composition\_threshold\_scaling.py}, \texttt{make\_composition\_figure.py}), the phase diagram of
Figure~\ref{fig:tie-mechanism}(c) (\texttt{make\_phase\_diagram\_figure.py}), the checks of Theorems~\ref{thm:hardconj}
and~\ref{thm:hardconj-class}, Remark~\ref{rem:two-atom-reduction} and Theorem~\ref{thm:wc}
(\texttt{paperA\_hard\_conjunction\_check.py}, \texttt{two\_atom\_reduction\_check.py},
\texttt{critical\_tie\_embedded\_backward.py}), the spectral
checks (\texttt{spectral\_criterion\_check.py}),
the intervention stress tests and Figure~\ref{fig:intervention-validation}
(\texttt{novelty\_interventions.py}, \texttt{novelty\_ties\_refined.py},
\texttt{summarize\_novelty\_interventions.py}, \texttt{make\_intervention\_validation\_figure.py},
and the positive control \texttt{stress\_positive\_control.py}), the signed combinations and
Figure~\ref{fig:signed} (\texttt{signed\_combinations\_check.py},
\texttt{signed\_combinations\_probability.py}, \texttt{make\_signed\_combinations\_figure.py}), the
learned composition and Figure~\ref{fig:learned-composition} (\texttt{learned\_composition.py},
\texttt{learned\_composition\_2d.py}, \texttt{learned\_composition\_exact.py},
\texttt{summarize\_learned\_composition.py}, \texttt{make\_learned\_composition\_figure.py}), the
CIFAR-10 pairs and
Figure~\ref{fig:cifar-composition} (\texttt{cifar\_mutual\_pairs.py}, \texttt{cifar\_composition\_exact.py},
\texttt{cifar\_midpoint\_pairs.py}, \texttt{replay\_cifar\_composition.py},
\texttt{make\_theory\_cifar\_composition\_figure.py}; the near-duplicate pairs:
\texttt{cifar\_neardup\_composition.py}, \texttt{neardup\_handoff\_bound.py}), the label-noise comparisons of
Tables~\ref{tab:p7kernel} and~\ref{tab:cifar-kernel} and Figures~\ref{fig:kernel-tracking}
and~\ref{fig:network-samples} (\texttt{analyze\_p7\_kernel.py}, \texttt{make\_theory\_kernel\_tracking\_figure.py},
\texttt{make\_network\_samples\_figure.py},
\texttt{reeval\_exp3\_cifar\_ddpm.py}, \texttt{kernel\_tracking\_uncertainty.py},
\texttt{summarize\_s10\_cifar.py}) and the kernel and endpoint-noise checks
(\texttt{test\_kernel\_theory.py}, \texttt{verify\_kernel\_theory.py},
\texttt{verify\_target\_noise.py}). \texttt{table2\_per\_seed.py}, \texttt{table2\_radius\_cutoff.py},
\texttt{finite\_cutoff\_midpoint.py} and \texttt{negative\_prompt\_region.py} give
Tables~\ref{tab:learned-perseed}, \ref{tab:radius-cutoff}, \ref{tab:finite-cutoff}
and~\ref{tab:negprompt}. Two analysis scripts of earlier passes were not
kept and were rebuilt: \texttt{paperA\_table9\_offsupport\_targets.py} for the targets of the CIFAR-10
ratio-test failures in Table~\ref{tab:cifar-offsupport}, and \texttt{paperA\_e7\_learned\_composition\_nd.py}
with \texttt{paperA\_e7\_summarize\_nd.py} for the $d=8$ and $d=32$ grid of
Table~\ref{tab:learned-composition-nd} (Appendix~\ref{app:expdetails}). Both read only files stored
with the code: the stored CIFAR-10 samples, with each network's training draw regenerated from
the public CIFAR-10 by its seed, and the summaries and final states of the archived runs; the
trained weights of that grid are not kept. \emph{Compute.} Each learned composite trains in $11$
to $63$ minutes on one GPU, an NVIDIA A30 where the run records the device, with Python~3.12 and
PyTorch~2.11 with CUDA~12.8, or PyTorch~2.13 with CUDA~12.9 for the ablations; the CIFAR-10
evaluations record PyTorch~2.13 with CUDA~13.0. The new one-dimensional computations run on a CPU
with NumPy and SciPy. The seed of every run is stored with its results. The archive includes
\texttt{pyproject.toml} and the lock file \texttt{uv.lock} of the CPU environment in which the
checks and these computations run; the GPU runs record their versions as above. Every assumption is stated where it is used, and all results are
proved in the appendices.\par\endgroup
}%

\ifdefined\icmlversion
  \bibliographystyle{icml2027}
\else\ifdefined\iclrversion
  \bibliographystyle{iclr2027_conference}
\else
  \bibliographystyle{tmlr}
\fi\fi
{\withitalics\bibliography{refs}}

\ificml\newpage\fi
\appendix
\ificml\onecolumn\fi
\proofpointerfalse

\section*{Organization of the appendix}
\addcontentsline{toc}{section}{Organization of the appendix}

\ificlr Appendix~\ref{app:moved} collects the discussion, figures and tables that the main text
of this version moves out, in the order of the main-text sections; it also says where the answer applies in practice
(Appendix~\ref{app:practice}) and gives the details of Figures~\ref{fig:unrolled} and~\ref{fig:overview} (Appendix~\ref{app:figdetails}). \fi
Appendix~\ref{app:proofs} proves the statements of Section~\ref{sec:theory} on the exact
reference. Appendix~\ref{app:intervention-proofs} proves the intervention results of
Sections~\ref{sec:posmix} to~\ref{sec:conjunction}: it first isolates two general lemmas that every
intervention proof uses, then treats positive mixtures, guidance and the conjunction, and ends
with the spectral classification, two-atom ties and the conjunction at the critical guidance. Appendix~\ref{app:regular} proves
Proposition~\ref{prop:regular}, Appendix~\ref{app:noise} treats endpoint noise, and
Appendix~\ref{app:expdetails} gives the numerical protocols, including the label-noise
comparison with trained networks (Appendix~\ref{app:kernel-protocol}), a certified sink test for
the spectral configurations (Appendix~\ref{apx:certsink}) and a bound after the two-atom handoff on
CIFAR-10 (Appendix~\ref{apx:pf-handoff}). Each main-text result is restated,
with its original number, before the proof of its first part, except Proposition~\ref{prop:shared-tie},
which is part of Theorem~\ref{thm:hardconj-class}(c); the proofs of the other parts follow
under headers that name the part. Table~\ref{tab:notation} collects the
notation and Table~\ref{tab:roadmap} shows where each result is proved and what it uses.

\startcontents[apx]
\medskip\noindent\textbf{Contents of the appendix}\par
\printcontents[apx]{}{1}{\setcounter{tocdepth}{2}}

\ificml%
\paragraph{Numbering of the submitted paper.} This extended version numbers some results, appendices, equations, tables and figures differently from the submitted paper. In the submitted paper's numbering: Fact~B.4 is A.1; Proposition~B.5 is B.4; Theorem~B.6 is B.5; Theorem~B.8 is A.2; Remark~C.5 is C.7; Proposition~C.6 is F.1; Lemma~C.7 is F.7; Appendix~A.1 is A.3; Appendix~A.2 is A.1; Appendix~A.3 is A.5; Appendix~E is F; Appendix~E.1 is F.1; Appendix~E.2 is F.2; Equation~(13) is (21); Equation~(15) is (14); Equation~(16) is (22); Equation~(17) is (23); Equation~(18) is (15); Equation~(19) is (16); Equation~(20) is (17); Equation~(22) is (25); Equation~(24) is (19); Equation~(25) is (20); Equation~(26) is (27); Equation~(27) is (28); Equation~(28) is (30); Equation~(29) is (31); Equation~(30) is (32); Equation~(31) is (33); Equation~(32) is (34); Equation~(33) is (35); Table~7 is 9; Table~8 is 10; Figure~9 is 10; Table~9 is 25; Figure~10 is 11; Table~10 is 23; Table~11 is 27; Table~12 is 29; the certified sink test of Appendix~C.7 is in Appendix~F.2; the negative-prompt paragraph of Appendix~C.8 is in Appendix~F.2; the paragraph on guided label averages on CIFAR-10 pairs of Appendix~E.2 is in Appendix~F.2; the paragraph on learned guided label averages of Appendix~E.2 is in Appendix~F.2; the paragraph on published copying studies of Appendix~C.1 is in Appendix~A.1; the paragraph on records from blends of Appendix~E.2 is in Appendix~A.1; the paragraph on the mass near a tie at a positive cutoff of Appendix~C.6 is in Appendix~F.2. Every other number cited in the submitted paper names the same item here.
\fi

\begin{table}[!htb]
\caption{Notation.}
\label{tab:notation}
\centering\small
\begin{tabular}{@{}p{0.29\textwidth}p{0.64\textwidth}@{}}
\toprule
Symbol & Meaning\\
\midrule
$\D=\{(x^i,y^i)\}_{i=1}^N$, $d$, $k$ & training set, data dimension, label dimension\\
$\rhohat_X=N^{-1}\sum_i\delta_{a_i}$ & empirical law of the training inputs (the atoms)\\
$\pi_0=\N(0,I_d)$ & source law\\
$X_t=\eps X_0+tX_1$, $U=X_1-X_0$ & linear interpolant and regression target\\
$h$, $K_h$, $\widetilde Y=Y+h\omega$ & label bandwidth, Gaussian label kernel, noised label\\
$\vstar$, $v_{\mathrm{unc}}^\star$ & exact conditional and unconditional minimisers of \eqref{eq:objective}\\
$p^{(h)}(y)$, $p_1^{(h)}(\cdot\mid y)$ & label weights $p_i^{(h)}(y)\propto K_h(y-y^i)$; endpoint law at query $y$\\
$\Ppos$ & probability vectors on $\{1,\dots,N\}$ with all entries positive\\
$v_p$, $q_{p,j}$, $m_p$ & field of prior $p$ \eqref{eq:prior-field}, its posterior weights, posterior mean\\
$v_\Pi$, $v_\varphi$, $v_w$, $v_{\varphi,w}$ & field mixture, label average, guided field, guided label average\\
$\nn(z)$; $\mathcal C\subseteq\mathcal C'$ & nearest atoms of $z$; candidate limits $z\in\operatorname{conv}\nn(z)$, resp.\ $\operatorname{aff}\nn(z)$\\
$a_j=x^j$, $A$, $R=\max_j|a_j|$ & atoms, atom set, atom radius (Section~\ref{sec:setup})\\
$\eps=1-t$, $\tau=-\log\eps$ & time to the end; logarithmic time, in which $\dot x=\bar m-x$\\
$\beta=t/\eps^2$, $\alpha=1/\beta$ & inverse temperature of the posterior over atoms, and its inverse\\
$b_j$, $H_p$ & linear scores $x\cdot a_j-\tfrac t2|a_j|^2$; log-partition function of prior $p$\\
$w$, $w_c$ & guidance strength; threshold of the configuration at hand: $1/\sinh^2B$ for two atoms (Theorem~\ref{thm:composition}), $w_c=(1-m^2)/m^2$ for the regular simplex and the triangle (Theorem~\ref{thm:spectral}(d))\\
$M$, $\Gamma$, $\xi$ & restricted posterior mean, signed posterior covariance, rescaled position (Section~\ref{sec:spectral})\\
$\tilde\tau$ & fast time, $d\tilde\tau=\beta\,d\tau$ (Appendix~\ref{apx:pf-spectral})\\
$B$, $B(p)$ & half the prior log-odds of the two tied atoms: $B(p)=\tfrac12\log(p(a)/p(b))$ \eqref{eq:tie-logodds}; in Theorem~\ref{thm:composition}, $B=u_0\ell/h^2=B(p_+)=-B(p_-)$ for the two averaged priors, the confidence of each condition\\
$\kappa$, $m$ & on the triangle and the regular simplex, the prior log-weight of the favoured vertex, $p_{k,j}\propto e^{\kappa\ind\{j=k\}}$, so half log-odds $\kappa/2$ at an edge; $m=(e^\kappa-1)/(e^\kappa+N-1)$\\
\midrule
\multicolumn{2}{@{}l}{\emph{Terms and their usual names}}\\
training example, atom, record & the same; with data augmentation, every augmented version of an example is an atom of its own\\
exact field & the minimiser of \eqref{eq:objective} on $\D$, which a perfect fit would return: a null model of a trained sampler. The regression target is the variable $U$, not this field\\
prior of a field & the weights $p_j$ that the field gives the atoms; not an adversary's belief\\
label noise & fresh Gaussian noise $h\omega$ on the label vector at every training step; not examples with wrong labels \citep{na2024labelnoise}\\
conditional & given the label: the exact conditional field $\vstar$ is the minimiser given $\widetilde Y=y$; in conditional flow matching~\citep{lipman2023flow} the word refers to paths conditioned on the data point $X_1$\\
intervention & a modification of the exact field by a learner or a sampler (label noise, averaging, guidance, composition of conditions); no causal meaning\\
blend & an off-support point that the endpoint law charges with positive probability: a weighted average of whole training records, like a double exposure, not one image that merges two concepts. Related are the spurious states that \citet{pham2025memorization} define for the exact energy of the stored examples \citep[see also][]{pham2026thesis}, which concern one field at a positive noise level, whereas with positive priors a blend needs a signed combination of fields; and the mode interpolation of smooth learned scores~\citep{aithal2024hallucinations}\\
copy; leak & an output equal to a record, or one that a stated test attributes to a record (Appendix~\ref{app:kernel-protocol}); an output that is a record or a copy of it (extraction, regurgitation), or outputs from which a record can be reconstructed\\
profile & a rescaled equilibrium $\xi_\star$ at a tie, root of $M(\xi)=z$; in some appendix passages also the rescaled position $\xi$ along a trajectory, or the function $F$ of \eqref{eq:tie-profile}; the term is from blow-up analysis\\
label averaging; guided label averaging & averaging exact conditional fields over nearby labels (a sampler querying several labels); guidance applied to that average, which is the conjunction of compositional generation \eqref{eq:conjunction}\\
guidance with $w\in[-1,0)$ & guidance scale $1+w$ below one, not a negative prompt: a convex combination of the conditional and the unconditional field, covered by Theorem~\ref{thm:posmix} with positive priors; under hard conditioning it is open (Appendix~\ref{apx:pf-hardconj})\\
\bottomrule
\end{tabular}
\end{table}

\begin{table}[h]
\caption{Proof roadmap. The intervention results all rest on Lemmas~\ref{lem:conv}
and~\ref{lem:volume}; they differ in how the energy and the divergence are controlled.}
\label{tab:roadmap}
\centering\small
\begin{tabular}{@{}p{0.30\textwidth}p{0.10\textwidth}p{0.53\textwidth}@{}}
\toprule
Result & Proof & Main ingredients\\
\midrule
Fact~\ref{fact:exact}(a),(b) & \ref{apx:pf-hard} & $L^2$ decomposition; Lemma~\ref{lem:cov}\\
Fact~\ref{fact:exact}(c), Thm.~\ref{thm:endpoint} & \ref{apx:pf-kernel} & Lemmas~\ref{lem:cov}--\ref{lem:mixture-coupling}: Bayes' rule, uniqueness for the continuity equation\\
Thms.~\ref{thm:hardconj}, \ref{thm:hardconj-class}, Prop.~\ref{prop:shared-tie} (hard conjunction) & \ref{apx:pf-hardconj} & a proximal point of $g$; uniform log-sum-exp bound and one-sided monotonicity; local trapping balls\\
\addlinespace
Lemmas~\ref{lem:conv}, \ref{lem:volume} & \ref{apx:general-steps} & the shared template: finite kinetic energy $\Rightarrow$ convergence; volume expansion $\Rightarrow$ null off-support basins\\
Thm.~\ref{thm:posmix} & \ref{apx:pf-posmix} & Lemmas~\ref{lem:basic}--\ref{lem:volume}; averaged log-partition energy\\
Thm.~\ref{thm:posmix}(d),(e); Ex.~\ref{ex:hyperplane} & \ref{apx:pf-posmix}, Sec.~\ref{sec:posmix} & special cases of Thm.~\ref{thm:posmix}; a scalar reduction for the hyperplane\\
Thm.~\ref{thm:twofields}(a)--(c), guidance & \ref{apx:pf-guidance} & Lemma~\ref{lem:signedconv} (integration by parts against $w$), Lemma~\ref{lem:volume}; a Gibbs inequality at $h=0$\\
Thm.~\ref{thm:twofields}(a),(c), any $p,q$ & \ref{apx:pf-twofields} & Thm.~\ref{thm:posmix}; the proof of Thm.~\ref{thm:twofields}(c) with arbitrary priors in $\Ppos$\\
Thm.~\ref{thm:composition} & \ref{apx:pf-composition} & Lemma~\ref{lem:signedconv}; moving barriers; implicit function theorem\\
Rem.~\ref{rem:two-atom-reduction} (two atoms in $\R^d$) & \ref{apx:pf-composition} & the normal part decays like $e^{-\tau}$; the profile solves the scalar equation\\
Thm.~\ref{thm:spectral} & \ref{apx:pf-spectral} & blow-up coordinates, off-tie bound, Lyapunov--Perron graph; profile potential and face condition\\
Rem.~\ref{rem:generic} & \ref{apx:pf-spectral} & parametric transversality\\
Prop.~\ref{prop:twoatom} & \ref{apx:pf-twoatom} & Thm.~\ref{thm:spectral} on a line; the identity $F'=1-\sum_kc_km_k^2$ and a quadratic vanishing at the extreme means\\
Prop.~\ref{prop:negprompt} (negative prompts) & \ref{apx:negprompt} & profiles as level sets of $G=-H/\Delta$; Descartes' rule for a quartic; Step~1 of Prop.~\ref{prop:twoatom}, Thm.~\ref{thm:spectral}(a)\\
Thms.~\ref{thm:wc-null}, \ref{thm:wc}, Cor.~\ref{cor:wc-exact} ($w=w_c$) & \ref{apx:pf-wc} & Steps~3 of Thm.~\ref{thm:spectral} and~7 of Thm.~\ref{thm:composition} pin the profile; a cone estimate gives a Lipschitz graph\\
Props.~\ref{prop:certsink}, \ref{prop:certbasin} (certified sinks) & \ref{apx:certsink} & a ball on which $\Gamma\prec0$, made invariant by $|\mathcal R|$ alone; Lemma~\ref{lem:gamma-lip}\\
Prop.~\ref{prop:handoff}, Cor.~\ref{cor:handoff}, Prop.~\ref{prop:retention} (handoff) & \ref{apx:pf-handoff} & logit dynamics (Lemma~\ref{lem:logit-dynamics}); a comparison envelope; barriers in the profile\\
\addlinespace
Prop.~\ref{prop:regular} & \ref{apx:pf-regular} & Gr\"onwall in both time directions; crossing and trapping arguments in one dimension\\
Prop.~\ref{prop:tgtnoise} & \ref{app:noise} & Gaussian conditioning; Lemma~\ref{lem:wellposed}\\
\bottomrule
\end{tabular}
\end{table}

\ificlr
\section{Material moved from the main text}
\label{app:moved}

This appendix holds discussion, figures and tables that the conference version moves out of the
main text. Fact~\ref{fact:exact} and Theorem~\ref{thm:endpoint}, which are known, are stated here, and so are
Theorems~\ref{thm:posmix} and~\ref{thm:twofields}, with their main-text numbers. Both have cases that
follow from prior work: Theorem~\ref{thm:posmix} for a single field \citep[cf.][Theorem~5.3]{wan2025elucidating}, and
Theorem~\ref{thm:twofields} in (a) for $c\ge1$ and $c\le0$, in (b) for a fixed $w>0$ and in (c) for some schedules
(Appendix~\ref{apx:comparison}). Sections~\ref{sec:theory},
\ref{sec:posmix} and~\ref{sec:guidance} summarise these statements; every other theorem and proposition
statement of the main text, with its hypotheses, stays there. The subsections below, except the last, follow the order of the main-text sections they
belong to.
\icmlplaceblock{repro}

\subsection{Introduction}
\label{app:moved-intro}\label{app:practice}\label{apx:published-studies}\label{apx:blend-records}

Figure~\ref{fig:overview} draws on two atoms the flows of the interventions whose endpoints
Figure~\ref{fig:unrolled} maps on the triangle; Figures~\ref{fig:flow-plane} and~\ref{fig:flow-cifar} draw them on the
triangle and on images.

\paragraph{What the answer rules out in practice.} With positive priors and as $t\to1$, the exact flow
under label noise, guidance of any fixed strength or with a bounded nonnegative schedule of bounded
variation, or a negative prompt in place of the unconditional field ends on a training example from
Lebesgue-almost every initial point. These interventions change how often each training record is
returned, not the share of outputs that copy some record, which tends to one. So if a trained sampler copies less
under one of them, measured at a threshold (Table~\ref{tab:criteria}),
the endpoint law of the exact flow does not account for it; the fit (through which
label noise can still act), the finite cutoff, the discretisation or a stochastic sampler's noise can. We separate
the first three only for our own networks (Section~\ref{sec:intervention-tests}; Appendix~\ref{app:kernel-protocol}).
With label averaging even the exact flow copies less at a cutoff $\eps=1-t$ unless $\eps B/r$ is small, for two
tied examples $2r$ apart and averaged priors of log-odds $\pm2B$ (Appendix~\ref{apx:finite-cutoff}). The closest convergence results leave open which atoms or ties
of atoms are reached~\citep[Section~7]{liu2026geometric}; for these interventions we say which carry
positive probability.

Four practices come closest; we assume a deterministic sampler.
(i) Noise augmentation~\citep{ho2022cascaded} and the text-embedding-noise arm of
\citet{somepalli2023copying} noise a per-record signal during training. The priors are then positive
and the result above applies, for latent models if each image keeps one latent code. The script released with
that study draws a new code at every step and so falls outside: one exact field then returns a
training code up to the encoder's noise. The study reports the 95th percentile of a similarity score,
not a share of copies, and we know of no published study confirmed to meet the condition
(Appendix~\ref{apx:comparison}).
(ii) Classifier-free guidance at one label, also when it is withheld~\citep{jain2025attraction} or its
condition is noised~\citep[condition annealing,][]{sadat2024cads} up to a fixed time, only reweights
with positive priors (Appendix~\ref{apx:delayed-guidance}). Without label noise, a prompt that
identifies one training image returns that image. At a class label, or a caption shared by several
images, the endpoint is one of these images or a point where several of them tie for
nearest~\citep{liu2026geometric}; whether such points carry mass is open, so we do not claim that
guidance only reweights there.
(iii) Guidance limited to a middle interval of noise levels~\citep{kynkaanniemi2024interval} leaves one
conditional field at the end, so even without label noise it ends on a training example almost surely
(Appendix~\ref{apx:delayed-guidance}).
(iv) Composition~\citep{liu2022composable} is deployed with shared labels and no label noise. For two
training labels with no common example, the
conjunction gives positive probability, for every $w\ge0$, to a midpoint whose only nearest examples
are one of each class (Proposition~\ref{prop:shared-tie}, Theorem~\ref{thm:hardconj-class}), a local
result; we have no global one. New prompts and coordinates are not covered (Section~\ref{sec:setup}).

\paragraph{What leaves the training set.} With positive priors, three fields, one of them subtracted,
can give a \emph{blend} of training examples positive probability; without label noise, an average of
two fields already does. We know of no deployed pipeline that combines noised labels of different
records, so the sign rule, the threshold and the spectral test (Theorem~\ref{thm:spectral}) concern the exact flow in this
regime, not deployed samplers (Appendix~\ref{app:moved-theory}). We
study it because hard class labels are its limit as $h\to0$, where the threshold falls to $0$
(Appendix~\ref{apx:pf-hardconj}), and because every trajectory of a fixed combination ends in a known finite set
(Lemma~\ref{lem:signedconv}), though which of its points carry probability is settled only in part.

The following list expands the paragraph ``What the answer rules out in practice''.
\placeblock{practice}

\subsection{Extended related work}
\label{app:moved-related}

This subsection is the full version of Section~\ref{sec:related}.
\placeblock{relatedfull}

\subsection{The exact reference and the interventions}
\label{app:moved-theory}

Table~\ref{tab:interventions} sets each intervention against the three regimes, and Table~\ref{tab:learned-main} gives the values behind Figure~\ref{fig:learned-composition}.
Table~\ref{tab:signrule} and Figure~\ref{fig:signed} read the sign rule of Section~\ref{sec:conjunction} for common recipes.

\begin{table}[!htb]
\caption{Endpoints of the exact flow in three regimes. Positive priors: label noise $h>0$ on
identifying labels, priors positive on a common finite support. The results of this column also hold when several
records share a label, since $p_i^{(h)}(y)\propto K_h(y-y^i)>0$; Assumption~\ref{as:standing}(iii) is needed only for hard
conditioning. Hard: $h=0$, at identifying labels
or at class labels shared by several. a.s.: for every absolutely continuous
source, with an exceptional set that can be a hyperplane (Example~\ref{ex:hyperplane}); --: not
covered by this paper or the cited results.\ificlr{} Also not covered: autoguidance as
practised~\citep{karras2024autoguidance} and the other methods of Section~\ref{sec:related}. Condition
annealing~\citep{sadat2024cads} is guidance at one label once its noise is off
(Appendix~\ref{apx:delayed-guidance}).\fi}
\label{tab:interventions}
\centering\footnotesize
\def\iclrcolA{0.24}\def\iclrcolB{0.29}\def\iclrcolC{0.21}\def\iclrcolD{0.18}%
\ificlr\ificml\else\def\iclrcolA{0.235}\def\iclrcolB{0.28}\def\iclrcolC{0.205}\fi\fi%
\begin{tabular}{@{}>{\raggedright\arraybackslash}p{\iclrcolA\textwidth}>{\raggedright\arraybackslash}p{\iclrcolB\textwidth}>{\raggedright\arraybackslash}p{\iclrcolC\textwidth}>{\raggedright\arraybackslash}p{\iclrcolD\textwidth}@{}}
\toprule
Intervention on the exact field & Positive priors ($h>0$) & Hard, identifying labels & Hard, shared labels\\
\midrule
One conditional field & atoms, reweighted (Thm.~\ref{thm:endpoint}) & the identified atom, every source (Fact~\ref{fact:exact}(b)) & atoms of the class, a.s.\ (Thm.~\ref{thm:posmix} on the class)\\
Fixed positive field mixtures, e.g., label averaging, guidance $w\in[-1,0)$ & atoms, a.s.\ (Thm.~\ref{thm:posmix}) & label averaging: the weighted average of the atoms, every source \eqref{eq:hard-average} & class-label averaging ($w=0$ below) charges a midpoint whose only nearest atoms are one of each class (Thm.~\ref{thm:hardconj-class}(c))\\
Guidance $w\ge0$, fixed or a bounded nonnegative schedule of bounded variation & atoms, a.s.\ (Thm.~\ref{thm:twofields}) & the identified atom (Thm.~\ref{thm:twofields}(b,\,b$'$); cf.\ \citealp{liu2026geometric}) & fixed $w>0$: a class atom or a tie of class atoms \citep{liu2026geometric}; mass at ties open\\
Any fixed affine combination of two fields, e.g., negative prompt by substitution & atoms, a.s.\ (Thm.~\ref{thm:twofields}(a)) & of two identifying fields: that combination of their atoms, every source & finitely many endpoints \citep{liu2026geometric}; which carry mass open\\
Conjunction: guidance applied to an average of conditional fields & at a two-atom tie with half log-odds $\pm B$, the midpoint, positive probability exactly for $w>w_c$ (Thm.~\ref{thm:composition}, Cor.~\ref{cor:wc-exact}); otherwise Prop.~\ref{prop:twoatom} and a matrix test (Thm.~\ref{thm:spectral}) & one point, every source; the midpoint at a two-atom tie, every $w\ge0$ (Thm.~\ref{thm:hardconj}; convergence: \citealp{liu2026geometric}) & it charges a midpoint whose only nearest atoms are one of each class, for every $w\ge0$, and some virtual atoms (part (b)); no global result for $w>0$ (Thm.~\ref{thm:hardconj-class})\\
Three or more fields, constant coefficients & at a two-atom tie, a blend only if an intermediate field is subtracted (Prop.~\ref{prop:twoatom}) & without the unconditional field: one point, every source; with it, at a coefficient other than $1$: finitely many endpoints \citep{liu2026geometric}, which carry mass open & --\\
\ificlr\else
Guidance against another exact field, e.g., autoguidance~\citep{karras2024autoguidance} with an exact field in place of the weaker model (not autoguidance as practised) & atoms, a.s.\ (Thm.~\ref{thm:twofields}(a)) & of two identifying fields: that combination of their atoms, every source & finitely many endpoints \citep{liu2026geometric}; which carry mass open\\
Condition annealing at inference~\citep{sadat2024cads}, noise off from a fixed time on & as guidance at that label (App.~\ref{apx:delayed-guidance}) & the identified atom (App.~\ref{apx:delayed-guidance}) & as guidance at that label\\
State-dependent weights, e.g., the AND operator~\citep{skreta2025superposition} & -- & -- & --\\
\fi
\midrule
Outside the class: endpoint noise $\rho>0$ & atoms convolved with $\N(0,\rho^2I_d)$ (Prop.~\ref{prop:tgtnoise}) & -- & --\\
\bottomrule
\end{tabular}
\end{table}
\learnedmaintable
\placeblock{signruletab}
\placeblock{signedfig}

\noindent\textbf{What the answer changes for guidance and composition.} As $t\to1$ at fixed
$h$ and with positive priors, a conjunction of two conditions with half
log-odds $\pm B$ at a tie blends them above $w_c\approx4e^{-2B}$, which our trained networks
reproduce in more than one seed only with an input centred at the known tie (Table~\ref{tab:learned-main}). For other
constant-coefficient recipes with positive priors, the
eigenvalue signs of Theorem~\ref{thm:spectral} decide, in any dimension, whether an open set
approaches a blend at each nondegenerate profile, and, if every profile is nondegenerate and a face
condition holds, whether the blend has positive probability. Under hard conditioning the
conjunction blends such a tie at every $w\ge0$, for shared labels if the two examples are in disjoint classes and then locally
(Theorems~\ref{thm:hardconj} and~\ref{thm:hardconj-class}; Table~\ref{tab:interventions}).

Section~\ref{sec:theory} summarises
Fact~\ref{fact:exact} and Theorem~\ref{thm:endpoint}, which are stated here, each followed by its
discussion.

\placeblock{lineargauss}

\ificlr
\begingroup
\proofpointertrue
\placeblock{factexactblk}

\placeblock{uncond}

\placeblock{thmendpointblk}
\endgroup
\fi

\placeblock{covh}

The following material belongs to Sections~\ref{sec:intervention-atomicity} to~\ref{sec:conjunction}: the proof template
and how each result verifies its steps, the statements of Theorems~\ref{thm:posmix}
and~\ref{thm:twofields}, the discussion after Theorem~\ref{thm:posmix} with
Example~\ref{ex:hyperplane}, the rates after Theorem~\ref{thm:twofields}, the profile of
Section~\ref{sec:composition}, and the examples of Section~\ref{sec:conjunction}.

\placeblock{template}
\placeblock{templatetab}

\ificlr
\setcounter{iclrsavedthm}{\value{theorem}}%
\begingroup
\setcounter{theorem}{\iclrthmbase}%
\renewcommand{\thetheorem}{\iclrthmsec.\arabic{theorem}}%
\proofpointertrue
\placeblock{thmposmixblk}

\placeblock{thmtwofieldsblk}
\endgroup
\setcounter{theorem}{\value{iclrsavedthm}}%
\fi

\placeblock{posmixafter}

\placeblock{hyperplane}

\placeblock{twofieldsrate}

\placeblock{compeq}
\placeblock{simplex}

\placeblock{conjconditions}

\placeblock{opposing}

\subsection{Experiments}
\label{app:moved-experiments}

This subsection is the full version of Section~\ref{sec:intervention-tests}; Table~\ref{tab:learned-main}
gives the values behind Figure~\ref{fig:learned-composition}.

\placeblock{numA}

\placeblock{numB}
\FloatBarrier
\fi

\subsection{Details of Figures~\ref{fig:unrolled} and~\ref{fig:overview}}
\label{app:figdetails}

Figure~\ref{fig:unrolled}: the dashed circles have radii $1$ and $2$. The field in (a) favours $a_1$ (prior log-weight $\kappa=2$).
In (b) and (c) $w=2.32$, twice the threshold $w_c$ of (c), which combines three such fields (Theorem~\ref{thm:spectral}(d)). In (d)
$B=1$ (Appendix~\ref{app:cifar-composition}).

Figure~\ref{fig:overview}: $B=1$, $w=2w_c$ and $c=-\tfrac12$; $p$ is uniform in (a) and favours $a_1$ with log-odds $2B$ in (c) and (d), as $\vstar$ does in (b),
and $q$ favours $a_2$ likewise; the density is that of $x_t$, split by endpoint. The flows in (a)--(d) end on
an atom almost surely (Theorems~\ref{thm:endpoint}, \ref{thm:posmix}, \ref{thm:twofields}). In (e) the priors of $v_1$ and $v_2$ favour
$a_1$ and $a_2$, and the flow ends at their midpoint with positive probability for $w>w_c$ (Corollary~\ref{cor:wc-exact}).

\section{Proofs for Section~\ref{sec:theory}}
\label{app:proofs}

Throughout, $t<1$.

\subsection{Three lemmas}
\label{apx:lemmas}

\begin{lemma}[Change of variables]
\label{lem:cov}
Given $I=i$, the map $X_0\mapsto X_t=\eps X_0+ta_i$ is an affine bijection of $\R^d$, and $X_t$
has the density
\[
p(x\mid I=i,t)=\eps^{-d}\src{i}>0 .
\]
The factor $\eps^{-d}$ does not depend on $i$, so it cancels in every posterior over $I$.
\end{lemma}
\begin{proof}
Given $I=i$, $X_t=T_{i,t}(X_0)$ with $T_{i,t}(x_0)=\eps x_0+ta_i$, an affine bijection with
\[
T_{i,t}^{-1}(x)=\frac{x-ta_i}{\eps},\qquad DT_{i,t}^{-1}=\eps^{-1}I_d .
\]
Since $X_0\perp I$ has the density $\pi_0$, the change-of-variables formula gives
\begin{align*}
p(x\mid I=i,t)
&=\pi_0\bigl(T_{i,t}^{-1}(x)\bigr)\,\bigl|\det DT_{i,t}^{-1}(x)\bigr|
\iclrbr=\src{i}\,\Bigl|\det\Bigl(\frac{I_d}{\eps}\Bigr)\Bigr|
=\eps^{-d}\src{i},
\end{align*}
which is positive because $\pi_0>0$. The factor $\eps^{-d}$ is the same for every $i$.
\end{proof}

\begin{lemma}[Well-posedness]
\label{lem:wellposed}
Let $q_1,\dots,q_N:\R^d\times[0,1)\to[0,1]$ be $C^\infty$ with $\sum_iq_i\equiv1$, and set
\[
v(x,t)=\sum_iq_i(x,t)\,\frac{a_i-x}{\eps},\qquad M=\max_i|a_i| .
\]
Then:
\begin{enumerate}[label=(\alph*),leftmargin=2em]
\item $v$ is $C^\infty$;
\item for every $x_0$ the equation $\dot x_t=v(x_t,t)$ has a unique solution on $[0,1)$, with
  \[
  |x_t|+M\le\frac{|x_0|+M}{\eps};
  \]
\item for every probability measure $\mu_0$, the curve $\mu_t=(\Phi_t)_\#\mu_0$ pushed forward by
  the flow $\Phi_t$ is the unique narrowly continuous solution of
  $\partial_t\mu_t+\nabla\!\cdot(v\mu_t)=0$ on $[0,1)$ with initial datum $\mu_0$.
\end{enumerate}
\end{lemma}
\begin{proof}
\pfstep{Setup.} $\Phi_{s,r}$ is the flow of $v$ from time $s$ to time $r$, $\Phi_t=\Phi_{0,t}$,
and $\varphi\in C_c^\infty$ is a test function.

\pfstep{Step 1 ($v$ is $C^\infty$; this is (a)).} The weights are $C^\infty$ by assumption and
$(x,t)\mapsto(a_i-x)/\eps$ is $C^\infty$ on $\R^d\times[0,1)$.

\pfstep{Step 2 (no blow-up before $t=1$; this is (b)).} By Step 1, $v$ is locally Lipschitz,
so local solutions exist and are unique \citep[Ch.~II]{hartman2002ode}. Since the weights are
nonnegative and sum to one,
\[
|v(x,t)|\le\sum_iq_i(x,t)\,\frac{|a_i|+|x|}{\eps}\le\frac{M+|x|}{\eps}.
\]
Set $g(t)=|x_t|+M$. Then
\[
g(t)\le|x_0|+M+\int_0^t|v(x_s,s)|\,ds\le g(0)+\int_0^t\frac{g(s)}{1-s}\,ds,
\]
and Gr\"onwall's inequality yields
\[
g(t)\le g(0)\exp\Bigl(\int_0^t\frac{ds}{1-s}\Bigr)=\frac{g(0)}{\eps}.
\]
Hence $|x_t|+M\le(|x_0|+M)/\eps$, and the solution exists on all of $[0,1)$.

\pfstep{Step 3 (the push-forward is a narrowly continuous weak solution).} Fix $t<1$. The
integrand below vanishes unless $\Phi_t(x)\in\supp\varphi$, so, $v$ being continuous, it is bounded
uniformly in $x$ and in the time variable on $[0,t]$. Hence
\[
\frac{d}{dt}\int\varphi\,d\mu_t=\frac{d}{dt}\int\varphi(\Phi_t(x))\,\mu_0(dx)
=\int\nabla\varphi(\Phi_t(x))\cdot v(\Phi_t(x),t)\,\mu_0(dx)=\int\nabla\varphi\cdot v\,d\mu_t .
\]

\pfstep{Step 4 (uniqueness).} Let $(\mu_t)_{t\le T}$, $T<1$, be any narrowly continuous solution
with initial datum $\mu_0$, and set
\[
\psi(x,s)=\varphi(\Phi_{s,T}(x)),\qquad s\in[0,T].
\]
The backward flow exists on $[0,T]$: the Gr\"onwall argument of Step 2, run backward from $T$, gives
\[
|x_s|+M\le(|x_T|+M)\,\frac{1-s}{1-T}\qquad\forall\,s\le T .
\]
So $\psi$ is $C^1$, and $\psi(\cdot,s)$ is supported in the compact set
$\Phi_{T,s}(\operatorname{supp}\varphi)$, which stays in a fixed ball for $s\in[0,T]$. Since
$s\mapsto\psi(\Phi_{0,s}(x),s)=\varphi(\Phi_{0,T}(x))$ is constant, differentiation in $s$ gives
\[
\partial_s\psi+v\cdot\nabla\psi=0,\qquad\psi(\cdot,T)=\varphi .
\]
The weak form extends to such test functions by mollification in time
\citep[Ch.~8]{ambrosio2008gradient}. Therefore
\[
\frac{d}{ds}\int\psi(\cdot,s)\,d\mu_s=\int\bigl(\partial_s\psi+v\cdot\nabla\psi\bigr)(\cdot,s)\,d\mu_s=0 .
\]
Evaluating at $s=T$ and $s=0$ yields
\[
\int\varphi\,d\mu_T=\int\psi(\cdot,0)\,d\mu_0=\int\varphi\circ\Phi_{0,T}\,d\mu_0 .
\]

\pfstep{Conclusion.} Steps 1 and 2 are (a) and (b). By Step 3 the push-forward is a solution,
and by Step 4, as $\varphi$ is arbitrary, every solution satisfies $\mu_T=(\Phi_T)_\#\mu_0$; this
is (c).
\end{proof}

\begin{lemma}[Equivalent mixture coupling]
\label{lem:mixture-coupling}
Fix a probability vector $p$ and let $I\sim p$, $X_0\sim\pi_0$ independent, $X_1=a_I$ and
$X_t=\eps X_0+tX_1$. Then
\[
\Pr(I=i\mid X_t=x,t)\propto p_i\,\src{i},\qquad
\E[X_1-X_0\mid X_t=x,t]=\sum_i\Pr(I=i\mid X_t=x,t)\,\frac{a_i-x}{\eps}.
\]
For $p=p^{(h)}(y)$ this is $\vstar(x,t,y)$ of \eqref{eq:kernel-field}.
\end{lemma}
\begin{proof}
\pfstep{Step 1 (posterior over $I$).} By Bayes' rule and Lemma~\ref{lem:cov}, in which the factor
$\eps^{-d}$ cancels,
\[
\Pr(I=i\mid X_t=x,t)=\frac{p_i\,p(x\mid I=i,t)}{\sum_jp_j\,p(x\mid I=j,t)}
=\frac{p_i\,\src{i}}{\sum_jp_j\,\src{j}} .
\]

\pfstep{Step 2 ($X_1-X_0=(a_i-x)/\eps$ on $\{I=i,\ X_t=x\}$).} On this event
$X_0=(x-ta_i)/\eps$ and $X_1=a_i$, so
\[
X_1-X_0=a_i-\frac{x-ta_i}{\eps}=\frac{\eps a_i-x+ta_i}{\eps}=\frac{a_i-x}{\eps}.
\]

\pfstep{Step 3 (conditional velocity).} Conditioning on $I$ and using Step 2,
\begin{align*}
\E[X_1-X_0\mid X_t=x,t]
&=\sum_i\Pr(I=i\mid X_t=x,t)\,\E[X_1-X_0\mid I=i,X_t=x,t]\\
&=\sum_i\Pr(I=i\mid X_t=x,t)\,\frac{a_i-x}{\eps}.
\end{align*}

\pfstep{Step 4 (the case $p=p^{(h)}(y)$).} The normalisation $\sum_jK_h(y-y^j)$ of the label
weights cancels in the posterior of Step 1, which becomes
\[
\frac{\src{i}\KK{i}}{\sum_j\src{j}\KK{j}}=q^{(h)}_i(x,t,y).
\]
By Step 3 the conditional velocity is then $\vstar(x,t,y)$ of \eqref{eq:kernel-field}.
\end{proof}

\subsection{Hard conditioning}
\label{apx:pf-hard}

\phantomsection\label{apx:pf-projection}
\factexact*
\begin{proof}[Proof of Fact~\ref{fact:exact}(a)]
\pfstep{Setup.} $\mathcal G=\sigma(X_t,t,\widetilde Y)$, $m=\E[U\mid\mathcal G]$, and
$v=v(X_t,t,\widetilde Y)$.

\pfstep{Step 1 (all terms are square integrable).} Since $X_1$ is bounded and $X_0$ is Gaussian,
$\E|U|^2<\infty$, so $m$ is square integrable. The field $v$ is $\mathcal G$-measurable and square
integrable by assumption.

\pfstep{Step 2 (the cross term vanishes).} Expanding the square,
\begin{align*}
L_h(v)
&=\E|U-m|^2+\E|m-v|^2+2\,\E\langle U-m,\,m-v\rangle\\
&=\E\bigl[\E\bigl[|U-m|^2\bigm|\mathcal G\bigr]\bigr]+\E|m-v|^2
+2\,\E\bigl\langle\E[U-m\mid\mathcal G],\,m-v\bigr\rangle\\
&=\E\bigl[\Var(U\mid\mathcal G)\bigr]+\E|v-m|^2 .
\end{align*}
Here the cross term is integrable by Cauchy--Schwarz (Step 1), $m-v$ is taken out of the inner
conditional expectation because it is $\mathcal G$-measurable, and $\E[U-m\mid\mathcal G]=0$.

\pfstep{Conclusion.} The first term does not depend on $v$, so $L_h$ is minimised exactly when
$v=m$ almost everywhere, with minimum $\E[\Var(U\mid\mathcal G)]$.
\end{proof}
\placeblock{versionconvention}

\phantomsection\label{apx:pf-collapse}
\begin{proof}[Proof of Fact~\ref{fact:exact}(b)]
\pfstep{Setup.} By Assumption~\ref{as:standing}(iii) the event $\{Y=y^i\}$ equals $\{I=i\}$.

\pfstep{Step 1 ($U$ is a function of $(X_t,t,Y)$; this gives (i) and (ii)).} Given $X_t=x$ on
$\{I=i\}$, Lemma~\ref{lem:cov} gives $X_0=(x-ta_i)/\eps$. Hence
\[
U=a_i-X_0=a_i-\frac{x-ta_i}{\eps}=\frac{a_i-x}{\eps},
\]
and therefore
\[
v_0^\star(x,t,y^i)=\E[U\mid X_t=x,t,Y=y^i]=\frac{a_i-x}{\eps},
\]
which is (i). Then $U=v_0^\star(X_t,t,Y)$ almost surely, so $L_0(v_0^\star)=0$; as $L_0\ge0$,
this is (ii).

\pfstep{Step 2 (explicit trajectories; this is (iii)).} The field is Lipschitz in $x$ on $[0,T]$
for each $T<1$, so the solution is unique, and along it
\[
\frac{d}{dt}\,\frac{x_t-a_i}{\eps}=\frac{\dot x_t}{\eps}+\frac{x_t-a_i}{\eps^2}
=\frac{a_i-x_t}{\eps^2}+\frac{x_t-a_i}{\eps^2}=0 .
\]
Hence $(x_t-a_i)/\eps=x_0-a_i$, that is,
\[
x_t=\eps x_0+ta_i,\qquad |x_t-a_i|=\eps|x_0-a_i|\to0\quad\forall\,x_0 .
\]

\pfstep{Step 3 (endpoint law; this is (iv)).} By Step 2, the time-$t$ marginal of the flow from
$\pi_0$ is the law of $\eps X_0+ta_i$, which converges weakly to $\delta_{a_i}$ as $t\uparrow1$;
its covariance is $0$.
\end{proof}

\begin{proposition}[Unconditional endpoint]
\label{prop:uncond}
The unconditional minimiser is
\[
v_{\mathrm{unc}}^\star(x,t)=\sum_iq_i(x,t)\,\frac{a_i-x}{\eps},\qquad q_i\propto\src{i},
\]
and $p_1^{\mathrm{unc}}=\rhohat_X$. Its loss is positive whenever two atoms differ.
\end{proposition}
\begin{proof}
\label{apx:pf-uncond}
\pfstep{Setup.} Given $X_t=x$, set $u_i=(a_i-x)/\eps$ and $\bar u=\sum_jq_ju_j$.

\pfstep{Step 1 (the minimiser).} The unconditional objective is \eqref{eq:objective} without
the label, and Fact~\ref{fact:exact}(a) applies verbatim with $\mathcal G=\sigma(X_t,t)$. Its
minimiser $\E[U\mid X_t=x,t]$ is given by Lemma~\ref{lem:mixture-coupling} with $p$ uniform, which
yields the weights $q_i\propto\src{i}$.

\pfstep{Step 2 (the endpoint law).} The endpoint law follows as in the proof of
Theorem~\ref{thm:endpoint} with $p^{(h)}(y)$ replaced by the uniform vector, so
\[
p_1^{\mathrm{unc}}=N^{-1}\sum_i\delta_{a_i}=\rhohat_X .
\]

\pfstep{Step 3 (positive loss).} Given $X_t=x$, $U$ takes the value $u_i$ with probability
$q_i>0$, so
\[
\Var(U\mid X_t=x,t)=\sum_iq_i\,|u_i-\bar u|^2 ,
\]
which vanishes only if all $u_i$ coincide, that is, only if all atoms coincide. When two atoms
differ, the conditional variance is therefore positive for every $(x,t)$.

\pfstep{Conclusion.} Steps 1 and 2 give the minimiser and $p_1^{\mathrm{unc}}$. By Step 3,
Fact~\ref{fact:exact}(a) gives the positive minimal loss $\E[\Var(U\mid X_t,t)]$.
\end{proof}

\subsection{The conjunction under hard conditioning}
\label{apx:pf-hardconj}

The results of Sections~\ref{sec:posmix} to~\ref{sec:conjunction} assume priors in $\Ppos$. Here the
conditional priors are hard, so they vanish off the examples that carry the label. We use the
notation of Section~\ref{sec:intervention-atomicity} and Appendix~\ref{apx:intervention-notation}:
$\tau=-\log\eps$, $\beta=t/\eps^2$, $R=\max_j|a_j|$, and for any probability vector $p$ (zero
entries allowed) the posterior weights $q_{p,j}\propto p_je^{\beta b_j}$ and mean $m_p$, so that a field
$\sum_kc_kv_{p_k}$ with $\sum_kc_k=1$ reads $\dot x=\sum_kc_km_{p_k}-x$ in the time $\tau$. Put
\[
g(x)=\max_j\bigl(\langle x,a_j\rangle-\tfrac12|a_j|^2\bigr),\qquad
G^p_t(x)=\beta^{-1}\log\sum_jp_je^{\beta b_j(x,t)} .
\]
The maximisers in $g$ are the nearest atoms, so $\partial g(x)=\operatorname{conv}\nn(x)$; $G^p_t$ is
convex in $x$ with $\nabla_xG^p_t=m_p$ (Lemma~\ref{lem:basic}(a), whose proof does not use $p\in\Ppos$).
Conditions $k=1,\dots,K$ have hard priors $p_k$ supported on $S_k\subseteq\{1,\dots,N\}$: at $h=0$ the
exact field at the $k$-th label is $v_{p_k}$ with $p_k$ uniform on the set $S_k$ of examples that carry it
(Lemma~\ref{lem:mixture-coupling}). With an unconditional prior $p_u\in\Ppos$ (uniform for the exact
unconditional field), weights $\lambda_k>0$ summing to one and $w\ge0$, the generalised conjunction is
\begin{equation}
v=(1+w)\sum_k\lambda_kv_{p_k}-w\,v_{p_u},\qquad
\frac{dx}{d\tau}=(1+w)\sum_k\lambda_km_{p_k}-w\,m_{p_u}-x ;
\label{eq:hard-conjunction}
\end{equation}
equal weights $\lambda_k=1/K$ give \eqref{eq:conjunction} with hard conditional fields. The combined mean
$\bar m$ is $C^\infty$ on $\R^d\times[0,1)$ with $|\bar m|\le(1+2w)R$ and $|D_x\bar m|\le(1+2w)\beta(2R)^2$,
so on every $[0,t_1]$, $t_1<1$, the field is globally Lipschitz in $x$: trajectories exist and are
unique, and the flow maps $\Phi_{0,t_1}$ are $C^1$ diffeomorphisms of $\R^d$. This replaces
Lemma~\ref{lem:signedconv}, which assumes positive priors. With \emph{identifying labels},
$S_k=\{i_k\}$, Fact~\ref{fact:exact}(b)(i) gives $v_{p_k}=(a_{i_k}-x)/\eps$, and with
$z=\sum_k\lambda_ka_{i_k}$ and $m_u=m_{p_u}$,
\begin{equation}
\frac{dx}{d\tau}=(1+w)z-w\,m_u(x,t)-x .
\label{eq:hard-conjunction-id}
\end{equation}

\begin{theorem}[Hard conjunction at identifying labels]
\label{thm:hardconj}
\textbf{Setting.} \eqref{eq:hard-conjunction-id} with $w\ge0$ and $p_u\in\Ppos$, with least entry
$p_{u,\min}$; let
\[
x^\star_w=\operatorname*{argmin}_x\ \tfrac12|x-(1+w)z|^2+w\,g(x)=\operatorname{prox}_{wg}\bigl((1+w)z\bigr).
\]
\textbf{Conclusion.}
\begin{enumerate}[label=(\alph*),leftmargin=2em]
\item $x^\star_w$ is the unique point with $(1+w)z-x^\star_w\in w\operatorname{conv}\nn(x^\star_w)$.
\item Every trajectory converges to $x^\star_w$; for $t\ge\tfrac12$,
  \[
  |x_t-x^\star_w|^2\le4\eps^2\max\{|x_0-x^\star_w|,2wR\}^2+wR^2\eps
  +4w\log\tfrac1{p_{u,\min}}\,\eps^2\log\tfrac1{2\eps}.
  \]
  Hence the endpoint law from every source law is $\delta_{x^\star_w}$.
\item The following are equivalent: (i) there is $w_0>0$ with $x^\star_{w_0}=z$; (ii) $x^\star_w=z$ for
  every $w\ge0$; (iii) $z\in\operatorname{conv}\nn(z)$, that is, $z\in\mathcal C$. (At $w=0$,
  $x^\star_0=z$ always, so $w=0$ alone does not imply (iii).)
\item $x^\star_w$ is a training atom if and only if $z$ is a training atom.
\item \emph{(Two-atom tie.)} If $K=2$, $\lambda=(\tfrac12,\tfrac12)$, $z=(a+b)/2$ and $\nn(z)=\{a,b\}$
  (in any training set containing $a,b$), every source converges to the midpoint $z$, for every
  $w\ge0$: $\Pr(X_1=z)=1$. If $N=2$ and $p_u$ is uniform (the exact unconditional field), then
  $|x_t-tz|\le\eps|x_0|$, as for $w=0$.
\end{enumerate}
\end{theorem}
\noindent Convergence of every trajectory to a point of
$\{x:(1+w)z-x\in w\operatorname{conv}\nn(x)\}$ already follows from
\citet[Theorem~2.5(i), version~2]{liu2026geometric}. Indeed $\sum_k\lambda_kv_{p_k}=(z-x)/\eps$ is the
exact field of the one-atom law $\delta_z$, so \eqref{eq:hard-conjunction-id} is the combination
$(1+w)v_{\delta_z}-w\,v_{p_u}$ of the fields of two finite atomic laws with positive weights. After the
change of variables of Appendix~\ref{apx:comparison} it is their score mixing with $\lambda=1+w$, and
their equilibrium set $E_\lambda$ is the set in (a). Theorem~\ref{thm:hardconj} adds three things:
this set is the single point $x^\star_w=\operatorname{prox}_{wg}((1+w)z)$; the bound in (b) is explicit
and holds for every source, also when $x^\star_w$ is a tie, whereas their rate (2.21) assumes that
$x^\star_w$ has a single nearest training atom; and parts (c)--(e).
\begin{proof}
\pfstep{Setup.} Put $c=(1+w)z$ and $\phi_w(x)=\tfrac12|x-c|^2+wg(x)$, which is $1$-strongly convex and
continuous, so it has a unique minimiser $x^\star=x^\star_w$, and
$0\in\partial\phi_w(x^\star)=x^\star-c+w\,\partial g(x^\star)$. For $w=0$, $x^\star=z$ and
\eqref{eq:hard-conjunction-id} is $\dot x=z-x$, so all claims follow from
$x_t=\eps x_0+tz$~\eqref{eq:hard-average}. Assume $w>0$, write
$m^\star=(c-x^\star)/w\in\partial g(x^\star)=\operatorname{conv}\nn(x^\star)$, $D(\tau)=|x(\tau)-x^\star|$ and
\[
\eta(t)=\tfrac\eps2R^2+\tfrac{\eps^2}t\log\tfrac1{p_{u,\min}} .
\]

\pfstep{Step 1 (part (a)).} By convexity, $x$ minimises $\phi_w$ iff $0\in\partial\phi_w(x)$ iff
$c-x\in w\,\partial g(x)=w\operatorname{conv}\nn(x)$, and the minimiser is unique.

\pfstep{Step 2 (the soft maximum is uniformly close to $g$).} With $h_j(x)=\langle x,a_j\rangle-\tfrac12|a_j|^2$
and $-\tfrac t2|a_j|^2=-\tfrac12|a_j|^2+\tfrac\eps2|a_j|^2$,
$G^{p_u}_t(x)=\beta^{-1}\log\sum_jp_{u,j}e^{\beta(h_j(x)+\eps|a_j|^2/2)}$. A weighted log-sum-exp lies between
$\max_j(h_j+\eps|a_j|^2/2)+\beta^{-1}\log p_{u,\min}$ and $\max_j(h_j+\eps|a_j|^2/2)$, hence
\[
-\beta^{-1}\log\tfrac1{p_{u,\min}}\ \le\ G^{p_u}_t(x)-g(x)\ \le\ \tfrac\eps2R^2\qquad\forall x ,
\]
and the oscillation of $G^{p_u}_t-g$ over $\R^d$ is at most $\eta(t)$, as $\beta^{-1}=\eps^2/t$.

\pfstep{Step 3 (a one-sided monotonicity inequality).} For every $x$,
$\langle x-x^\star,m_u(x,t)-m^\star\rangle\ge-\eta(t)$. Indeed, convexity of $G^{p_u}_t$ gives
$\langle m_u(x,t),x-x^\star\rangle\ge G^{p_u}_t(x)-G^{p_u}_t(x^\star)$, and $m^\star\in\partial g(x^\star)$ gives
$-\langle m^\star,x-x^\star\rangle\ge g(x^\star)-g(x)$. Adding, the left side is at least
$(G^{p_u}_t-g)(x)-(G^{p_u}_t-g)(x^\star)\ge-\eta(t)$ by Step 2.

\pfstep{Step 4 (energy inequality).} By \eqref{eq:hard-conjunction-id} and $c=x^\star+wm^\star$,
$\dot x=-(x-x^\star)-w(m_u-m^\star)$, so by Step 3
\[
\tfrac12\tfrac{d}{d\tau}D^2=-D^2-w\langle x-x^\star,m_u-m^\star\rangle\le-D^2+w\,\eta(t).
\]
For $\tau\le\tau_0:=\log2$ use instead $|m_u-m^\star|\le2R$ (both lie in $\operatorname{conv}\{a_j\}$):
$\dot D\le-D+2wR$, so $D(\tau_0)\le\max\{D(0),2wR\}$.

\pfstep{Step 5 (integration; part (b)).} For $\tau\ge\tau_0$, $t\ge\tfrac12$, so at time $s$,
$\eta\le\tfrac12R^2e^{-s}+2\log\tfrac1{p_{u,\min}}\,e^{-2s}$, and
\[
D^2(\tau)\le e^{-2(\tau-\tau_0)}D^2(\tau_0)+2w\int_{\tau_0}^\tau e^{-2(\tau-s)}\eta(s)\,ds .
\]
With $e^{-2(\tau-\tau_0)}=4\eps^2$, $\int_{\tau_0}^\tau e^{-2(\tau-s)}e^{-s}ds\le e^{-\tau}=\eps$ and
$\int_{\tau_0}^\tau e^{-2(\tau-s)}e^{-2s}ds=\eps^2(\tau-\tau_0)=\eps^2\log\tfrac1{2\eps}$ this is the bound of (b).
Its right side tends to $0$, so $x_t\to x^\star$ for every $x_0$.

\pfstep{Step 6 (part (c)).} Fix $w>0$. By Step 1, $x^\star_w=z$ iff $c-z=wz\in w\operatorname{conv}\nn(z)$ iff
$z\in\operatorname{conv}\nn(z)$, a condition that does not involve $w$. Hence (i)$\Rightarrow$(iii) (take
$w=w_0$), (iii) gives $x^\star_w=z$ for every $w>0$, and $x^\star_0=z$ always, which is (ii);
(ii)$\Rightarrow$(i) is immediate.

\pfstep{Step 7 (part (d)).} The atoms are distinct, so $\nn(a_j)=\{a_j\}$. If $x^\star=a_j$, Step 1 gives
$(1+w)z-a_j=wa_j$, that is, $z=a_j$. Conversely, if $z=a_j$, then $z\in\operatorname{conv}\nn(z)$ and
$x^\star=z$ by (c).

\pfstep{Step 8 (part (e)).} $z=(a+b)/2\in\operatorname{conv}\{a,b\}=\operatorname{conv}\nn(z)$, so
$x^\star_w=z$ by (c), and (b) applies. For $N=2$ put $\nu=(a-b)/2$. As in Step~1 of the proof of
Example~\ref{ex:hyperplane}, $m_u=z+\nu\tanh(\beta\langle x-tz,\nu\rangle+B_u)$ with
$B_u=\tfrac12\log(p_{u,a}/p_{u,b})$. With $\varsigma=\langle x-tz,\nu/|\nu|\rangle$,
$\dot\varsigma=-\varsigma-w|\nu|\tanh(\beta|\nu|\varsigma+B_u)$, and $P_{\nu^\perp}(x-tz)$ has derivative
$-P_{\nu^\perp}(x-tz)$. For $B_u=0$, $\varsigma\dot\varsigma\le-\varsigma^2$, so $|x_t-tz|\le\eps|x_0|$, since $x-tz=x_0$
at $t=0$.

\pfstep{Conclusion.} Steps 1, 5, 6, 7 and 8 are (a)--(e).
\end{proof}

At a two-atom tie with $N=2$ the hard conjunction has the tie profile \eqref{eq:tie-profile} with
$B(p_{1,2})=\pm\infty$, that is, $F(\zeta)=-w\tanh(\zeta+B_u)$, of slope $-w<0$ at its only zero $\zeta=-B_u$: the
tie attracts for every $w>0$, consistent with $w_c=1/\sinh^2B\to0$ as $B\to\infty$ in
\eqref{eq:wc}, and Theorem~\ref{thm:hardconj}(e) makes this global, with no exceptional set. For
$w\in[-1,0)$ the field is a positive combination, but the priors are not positive; we do not
analyse it.

\begin{remark}[Under hard conditioning the limit need not be a candidate]
\label{rem:hard-noncandidate}
The template (S1) of Section~\ref{sec:intervention-atomicity}, whose limits lie in $\mathcal C'$, is
specific to positive priors. Take the atoms $0,1.5,2$ on the line and the conjunction of $0$ and
$2$, so $z=1$ and $\nn(1)=\{1.5\}$. By Theorem~\ref{thm:hardconj}(a), $x^\star_w=1-w/2$ for
$0\le w<\tfrac12$ (the point $(1+w)z-1.5w$, inside the Voronoi cell $(0.75,1.75)$ of $1.5$), and
$x^\star_w=0.75$, the tie of $0$ and $1.5$, for $w\ge\tfrac12$. For $0<w<\tfrac12$ every source
therefore ends at a point that is neither an atom nor in $\mathcal C'=\{0,0.75,1.5,1.75,2\}$.
\end{remark}

For class labels, which cover several examples, we have only a local result.

\begin{theorem}[Hard conjunction with labels covering several examples; local]
\label{thm:hardconj-class}
\textbf{Setting.} \eqref{eq:hard-conjunction} with pairwise disjoint supports $S_k$ (as for class
labels), $p_u\in\Ppos$, $w\ge0$, and a source law $\pi_0$ that gives positive mass to every nonempty
open set (true for $\pi_0=\N(0,I_d)$). The theorem identifies limits that attract open sets of sources;
it does not classify the endpoint law.

\textbf{Conclusion.}
\begin{enumerate}[label=(\alph*),leftmargin=2em]
\item \emph{(Gradient structure.)} $\frac{dx}{d\tau}=-\nabla\Psi_t(x)$ with
  $\Psi_t=\tfrac12|x|^2+wG^{p_u}_t-(1+w)\sum_k\lambda_kG^{p_k}_t$, a difference of convex functions that
  converges uniformly to $\tfrac12|x|^2+wg-(1+w)\sum_k\lambda_kg_k$, where $g_k(x)=\max_{j\in S_k}
  \bigl(\langle x,a_j\rangle-\tfrac12|a_j|^2\bigr)$.
\item \emph{(Virtual atoms.)} For $J=(j_1,\dots,j_K,j_u)$ with $j_k\in S_k$, let $\Omega_J$ be the open
  set of points whose nearest atom in $\{a_j:j\in S_k\}$ is $a_{j_k}$, uniquely, for every $k$, and whose
  nearest atom in $\mathcal A$ is $a_{j_u}$, uniquely, and put $v_J=(1+w)\sum_k\lambda_ka_{j_k}-wa_{j_u}$.
  If $v_J\in\Omega_J$, the initial points converging to $v_J$ contain a nonempty open set, so
  $\Pr(X_1=v_J)>0$ under $\pi_0$.
\item \emph{(Ties.)} Let $j_k\in S_k$ and $z=\sum_k\lambda_ka_{j_k}$, suppose that $a_{j_k}$ is the unique
  nearest atom of $\{a_j:j\in S_k\}$ to $z$ for each $k$, and that $z\in\operatorname{conv}\nn(z)$ (nearest
  atoms in $\mathcal A$). Then the initial points converging to $z$ contain a nonempty open set, for
  every $w\ge0$. In particular, a two-class conjunction ($\lambda=(\tfrac12,\tfrac12)$) at a tie
  $z=(a+b)/2$ with $a\in S_1$, $b\in S_2$ and $\nn(z)=\{a,b\}$ has $\Pr(X_1=z)>0$ for every $w\ge0$.
\end{enumerate}
\end{theorem}
\begin{proof}
\pfstep{Setup.} $\nabla G^p_t=m_p$ for every prior, which gives (a); the uniform convergence
$G^{p_k}_t\to g_k$ is Step 2 of the proof of Theorem~\ref{thm:hardconj} with $p_{u,\min}$ replaced by the
least positive entry of $p_k$. For (b) and (c) fix a centre $\bar x$ ($v_J$ or $z$) and $\rho>0$, and
let $U=B(\bar x,2\rho)$. The gap $\Delta_S$ below is defined only for supports with $|S|\ge2$; for
$|S|=1$ the posterior of the prior is its single atom and no gap is needed.

\pfstep{Step 1 (concentration of the class posteriors).} Let $p$ be supported on $S$, and let
$a_{j^\star}$, $j^\star\in S$, be the unique nearest atom of $\{a_j:j\in S\}$ to $\bar x$. For $j\in S$,
$q_{p,j}/q_{p,j^\star}=(p_j/p_{j^\star})\exp\{-\tfrac{t^2}{2\eps^2}(|x/t-a_j|^2-|x/t-a_{j^\star}|^2)\}$. If $|S|=1$,
$m_p=a_{j^\star}$. If $|S|\ge2$, so $\operatorname{diam}S:=\max_{j,j'\in S}|a_j-a_{j'}|>0$, let
$\Delta_{S,j}=|\bar x-a_j|^2-|\bar x-a_{j^\star}|^2$ and $\Delta_S=\min_{j\in S\setminus\{j^\star\}}\Delta_{S,j}>0$. For
$y\in U$, $|y-a_j|^2-|y-a_{j^\star}|^2=\Delta_{S,j}+2\langle\bar x-y,a_j-a_{j^\star}\rangle$ with
$|\langle\bar x-y,a_j-a_{j^\star}\rangle|\le2\rho\operatorname{diam}S$, so $\rho\le\Delta_S/(8\operatorname{diam}S)$ gives
\[
\gamma:=\inf_{y\in U}\min_{j\in S\setminus\{j^\star\}}\bigl(|y-a_j|^2-|y-a_{j^\star}|^2\bigr)\ge\Delta_S-4\rho\operatorname{diam}S\ge\Delta_S/2 .
\]
Then, for $x/t\in U$,
\[
|m_p-a_{j^\star}|\le\operatorname{diam}(S)\,|S|\,\max_j\frac{p_j}{p_{j^\star}}\,e^{-t^2\gamma/2\eps^2}=:e_S(t),
\]
which is nonincreasing for $t\ge\tfrac12$ and tends to $0$.

\pfstep{Step 2 (part (b)).} On $\{x/t\in U\}$, $\dot x=v_J-x+r(x,t)$ with
$|r|\le(1+w)\sum_k\lambda_ke_{S_k}(t)+w\,e_{\mathcal A}(t)=:e(t)$, so $\frac{d}{d\tau}|x-v_J|\le-|x-v_J|+e(t)$.
Choose $t_1\ge\tfrac12$ with $e(t)<\rho/2$ and $(\rho+\eps|v_J|)/t\le2\rho$ for $t\ge t_1$; the latter gives
$x/t\in U$ when $|x-v_J|\le\rho$. Then $B(v_J,\rho)$ is forward invariant after $t_1$, and
$|x-v_J|\le e^{-(\tau-\tau_1)}\rho+\int_{\tau_1}^\tau e^{-(\tau-s)}e(s)\,ds\to0$.

\pfstep{Step 3 (part (c)).} On $\{x/t\in U\}$, $\dot x=(1+w)z-wm_u-x+r$ with
$|r|\le(1+w)\sum_k\lambda_ke_{S_k}(t)=:e(t)$. Steps 2 and 3 of the proof of Theorem~\ref{thm:hardconj} with
$x^\star=m^\star=z$, valid because $z\in\partial g(z)$, give $\langle x-z,m_u-z\rangle\ge-\eta(t)$ for all $x$,
hence $\tfrac12\tfrac{d}{d\tau}|x-z|^2\le-|x-z|^2+w\eta(t)+|x-z|e(t)$. Choose $t_1$ with
$w\eta(t)+\rho e(t)<\rho^2/2$ and $(\rho+\eps|z|)/t\le2\rho$ for $t\ge t_1$. At $|x-z|=\rho$ the right side is
negative, so $B(z,\rho)$ is forward invariant after $t_1$, and $|x-z|^2\to0$ as in Step 5 of that proof.
For the two-class tie, $\nn(z)=\{a,b\}$ and disjoint classes make $a$ (resp.\ $b$) the unique nearest
atom of $S_1$ (resp.\ $S_2$) to $z$, and $z\in\operatorname{conv}\{a,b\}$.

\pfstep{Conclusion.} In (b) and (c), the states at time $t_1$ in the open ball $B(\bar x,\rho)$ converge
to the centre. The flow map $\Phi_{0,t_1}$ is a diffeomorphism of $\R^d$, so the set of initial points
$\Phi_{0,t_1}^{-1}(B(\bar x,\rho))$ is open and nonempty, and by the hypothesis on $\pi_0$ it has positive
$\pi_0$-probability.
\end{proof}

Theorem~\ref{thm:hardconj-class} does not show that every trajectory converges, nor that the endpoint
law is carried by virtual atoms and ties: $\Psi_t$ is not convex, and
Lemma~\ref{lem:signedconv} is stated for priors in $\Ppos$. For example, let $S_1=\{0,10\}$, $S_2=\{4\}$ on the
line, the unconditional prior uniform on $\{0,4,10\}$ and $\lambda=(\tfrac12,\tfrac12)$. The ties $2$ and $7$
of the two classes have $\nn(2)=\{0,4\}$ and $\nn(7)=\{4,10\}$, so by part (c) both have positive
probability for every $w\ge0$. With $S_1=\{0,6\}$, $S_2=\{2\}$,
an unlabelled atom $1.4$ and $w=\tfrac12$, the virtual atom $v_J=1-0.4w=0.8$ lies in the Voronoi cell
of $1.4$ (part (b)), and $4=(2+6)/2$ is a tie (part (c)). \texttt{paperA\_hard\_conjunction\_check.py}
integrates both examples from $81$ sources in $[-6,14]$ to $\tau=12$: at each $w\in\{0,0.5,2\}$ the first ends
$25$ sources at $2$ and $56$ at $7$, so that no computed endpoint is a training example, and the
second, run at $w=\tfrac12$ only, ends $25$ at $0.8$ and $56$ at $4$; that every source ends at one of these points is a
numerical observation, not a theorem. The same script checks
Theorem~\ref{thm:hardconj} on $16$ random instances ($d\le4$, $N\le7$, $K\ge2$ conditions,
$w\in\{0,0.3,1,3,10\}$, $6$ sources each; Radau, relative tolerance $10^{-10}$): every endpoint at
$\tau=12$ lies within $2.6\times10^{-4}$ of $x^\star_w$ computed independently from the dual problem, the
squared error is at most $0.2501$ times the bound of (b) at $120$ checkpoints per trajectory (the
factor $\tfrac14$ is attained at $w=0$, where the error is $\eps|x_0-z|$), and
$x^\star_w=z$ exactly when $z\in\mathcal C$, by an independent nonnegative least-squares test; on the
atoms $0,1.5,2$ it gives $x^\star_w=0.9,0.8,0.75,0.75,0.75$ at $w=0.2,0.4,0.5,1,3$, as in
Remark~\ref{rem:hard-noncandidate}.

\paragraph{Hard class labels as the limit of noised ones.}\label{apx:class-limit} Let $a=a_1$ and $b=a_2$ be
examples of two classes with labels $y^1\ne y^2$, and suppose $\nn(z)=\{a,b\}$ for their midpoint $z$. With label noise of bandwidth $h>0$ the prior at the query $y$ is
$p_i^{(h)}(y)\propto K_h(y-y^i)>0$, also when several examples share a label. At $y=y^1$ its log-odds between
$a$ and $b$ are $\log\{K_h(0)/K_h(y^1-y^2)\}=|y^1-y^2|^2/(2h^2)$, at $y=y^2$ they are minus that, and
the unconditional prior is uniform. So Corollary~\ref{cor:wc-exact} applies to the conjunction of the two
class labels with
\[
B=\frac{|y^1-y^2|^2}{4h^2},\qquad w_c=\frac1{\sinh^2\bigl(|y^1-y^2|^2/(4h^2)\bigr)}\longrightarrow0
\quad\text{as }h\to0 .
\]
For one-hot labels, where $|y^1-y^2|^2=2$, $w_c$ is $3.68$ at $h=1$ and $0.076$ at $h=0.5$. At $h=0$, for
disjoint classes, Theorem~\ref{thm:hardconj-class}(c) gives $z$ positive probability at every $w\ge0$; at
$w=0$ this differs from every $h>0$, where the average only reweights (Theorem~\ref{thm:posmix}).

\subsection{Label noise}
\label{apx:pf-kernel}

\phantomsection\label{apx:pf-kernel-field}
\begin{proof}[Proof of Fact~\ref{fact:exact}(c)]
\pfstep{Step 1 (posterior over $I$ is $q^{(h)}$).} Given $I=i$, the variables
$X_t=\eps X_0+ta_i$ and $\widetilde Y=y^i+h\omega$ are independent, with the density of
Lemma~\ref{lem:cov} and the density $K_h(\cdot-y^i)$ of $\N(y^i,h^2I_k)$ respectively. Since
$\Pr(I=i)=1/N$, Bayes' rule gives
\[
\Pr(I=i\mid X_t=x,t,\widetilde Y=y)
=\frac{N^{-1}\eps^{-d}\src{i}\,\KK{i}}{\sum_jN^{-1}\eps^{-d}\src{j}\,\KK{j}}
=q^{(h)}_i(x,t,y).
\]

\pfstep{Step 2 (conditional expectation of $U$).} On $\{I=i,\ X_t=x\}$ we have
$U=(a_i-x)/\eps$, as in Step 2 of the proof of Lemma~\ref{lem:mixture-coupling}, and conditioning
additionally on $\widetilde Y$ does not change this value. Therefore, by Step 1,
\[
\E[U\mid X_t=x,t,\widetilde Y=y]
=\sum_i\Pr(I=i\mid X_t=x,t,\widetilde Y=y)\,\frac{a_i-x}{\eps}
=\sum_iq^{(h)}_i(x,t,y)\,\frac{a_i-x}{\eps}.
\]

\pfstep{Conclusion.} Fact~\ref{fact:exact}(a) identifies this conditional expectation with the
minimiser, which is \eqref{eq:kernel-field}.
\end{proof}
\placeblock{coupling}

\phantomsection\label{apx:pf-endpoint}
\thmendpoint*
\begin{proof}[Proof of Theorem~\ref{thm:endpoint}(a)]
\pfstep{Setup.} $\Phi_t$ is the flow of $\vstar(\cdot,\cdot,y)$, which is well posed by
Lemma~\ref{lem:wellposed} since the weights $q^{(h)}_i$ are smooth, positive and sum to one.
$(I,X_0,X_1,X_t)$ is the coupling of Lemma~\ref{lem:mixture-coupling} with $p=p^{(h)}(y)$, in which
the time $t$ is deterministic, and $p_t=\law(X_t)$.

\pfstep{Step 1 ($p_t$ solves the continuity equation of $\vstar(\cdot,\cdot,y)$).} For
$\varphi\in C_c^\infty$, the derivative $\frac{d}{dt}\varphi(X_t)=\langle\nabla\varphi(X_t),X_1-X_0\rangle$
is dominated by the integrable variable $\|\nabla\varphi\|_\infty(|X_0|+|X_1|)$. Hence
\begin{align*}
\frac{d}{dt}\E\varphi(X_t)
&=\E\langle\nabla\varphi(X_t),\,X_1-X_0\rangle
=\E\bigl\langle\nabla\varphi(X_t),\,\E[X_1-X_0\mid X_t]\bigr\rangle
\iclrbr=\E\langle\nabla\varphi(X_t),\,\vstar(X_t,t,y)\rangle ,
\end{align*}
where the second equality conditions on $X_t$ and the third is Lemma~\ref{lem:mixture-coupling}.
So $(p_t)$ is a weak solution with $p_0=\pi_0$, and it is narrowly continuous because
$t\mapsto X_t$ is continuous.

\pfstep{Step 2 ($p_t=(\Phi_t)_\#\pi_0$).} By Step 1 and Lemma~\ref{lem:wellposed}(c),
$p_t=(\Phi_t)_\#\pi_0$ for every $t<1$.

\pfstep{Step 3 (limit $t\uparrow1$).} $X_t=\eps X_0+ta_I\to a_I$ almost surely as $t\uparrow1$.
For bounded continuous $\varphi$, Step 2 and dominated convergence give
\[
\int\varphi\,d(\Phi_t)_\#\pi_0=\E\varphi(X_t)\longrightarrow\E\varphi(a_I)
=\sum_ip_i^{(h)}(y)\,\varphi(a_i).
\]

\pfstep{Conclusion.} By Step 3, $(\Phi_t)_\#\pi_0$ converges weakly to
$\sum_ip_i^{(h)}(y)\delta_{a_i}$, which is \eqref{eq:endpoint}.
\end{proof}

\phantomsection\label{apx:pf-zerobw}
\begin{proof}[Proof of Theorem~\ref{thm:endpoint}(b)]
\pfstep{Setup.} The normalising constant $(2\pi h^2)^{-k/2}$ of $K_h$ cancels in the label
weights, so
\[
p_i^{(h)}(y)=\frac{\exp\bigl(-|y-y^i|^2/2h^2\bigr)}{\sum_j\exp\bigl(-|y-y^j|^2/2h^2\bigr)} .
\]

\pfstep{Step 1 ($h\to\infty$).} Every exponential tends to $1$, so $p_i^{(h)}(y)\to1/N$. By
Theorem~\ref{thm:endpoint}(a), $p_1^{(h)}(\cdot\mid y)=\sum_ip_i^{(h)}(y)\delta_{a_i}$ has fixed atoms
and converging weights. Hence, for bounded continuous $\varphi$,
\[
\int\varphi\,dp_1^{(h)}(\cdot\mid y)=\sum_ip_i^{(h)}(y)\varphi(a_i)\to N^{-1}\sum_i\varphi(a_i),
\]
that is, $p_1^{(h)}(\cdot\mid y)\Rightarrow\rhohat_X=p_1^{\mathrm{unc}}$ by
Proposition~\ref{prop:uncond}.

\pfstep{Step 2 ($h\to0$).} Let $i\ne i_\star$ and set
\[
g_i=|y-y^i|^2-|y-y^{i_\star}|^2>0,
\]
which is positive because $y^{i_\star}$ is the unique nearest label. Then
\[
p_i^{(h)}(y)\le\frac{p_i^{(h)}(y)}{p_{i_\star}^{(h)}(y)}
=\frac{K_h(y-y^i)}{K_h(y-y^{i_\star})}=\exp\Bigl(-\frac{g_i}{2h^2}\Bigr)\longrightarrow0,
\]
and $p_{i_\star}^{(h)}(y)=1-\sum_{i\ne i_\star}p_i^{(h)}(y)\to1$. As in Step 1,
Theorem~\ref{thm:endpoint}(a) gives $p_1^{(h)}(\cdot\mid y)\Rightarrow\delta_{a_{i_\star}}$.
\end{proof}

\phantomsection\label{apx:pf-atomicity}
\begin{proof}[Proof of Theorem~\ref{thm:endpoint}(c)]
\pfstep{Setup.} $\mathcal X=\{a_1,\dots,a_N\}$, $M=\max_i|a_i|$, and $(X,X')$ is any coupling of
$p_1^{(h)}(\cdot\mid y)$ and $p(\cdot\mid y)$.

\pfstep{Step 1 (support).} By Theorem~\ref{thm:endpoint}(a) for $h>0$ and
Fact~\ref{fact:exact}(b)(iv) at $h=0$, $\supp p_1^{(h)}(\cdot\mid y)\subseteq\mathcal X$.

\pfstep{Step 2 (the floor).} By Step 1, $X\in\mathcal X$ almost surely, so
$|X-X'|\ge\dist(X',\mathcal X)$. Therefore, with $+\infty$ allowed,
\[
\E|X-X'|^2\ \ge\ \E\dist(X',\mathcal X)^2\ =\ \int\dist(x,\mathcal X)^2\,p(dx\mid y).
\]
Taking the infimum over couplings gives \eqref{eq:w2floor}; the right side does not involve $h$.

\pfstep{Step 3 (the floor is positive).} $\dist(x,\mathcal X)>0$ for $x\notin\mathcal X$ and
$\mathcal X$ is $p(\cdot\mid y)$-null, so the integrand is positive $p(\cdot\mid y)$-almost
everywhere.

\pfstep{Step 4 (finiteness).} The triangle inequality gives $|x|-M\le|x-a_i|\le|x|+M$ for every
$i$. Hence
\[
\bigl((|x|-M)_+\bigr)^2\ \le\ \dist(x,\mathcal X)^2\ \le\ (|x|+M)^2 ,
\]
and since $((|x|-M)_+)^2\ge\tfrac12|x|^2-M^2$, the right side of \eqref{eq:w2floor} is finite exactly
when $p(\cdot\mid y)$ has a finite second moment. In that case the product coupling bounds the left
side by $2M^2+2\int|x|^2p(dx\mid y)<\infty$; otherwise both sides are $+\infty$.

\pfstep{Conclusion.} Steps 2--4 give \eqref{eq:w2floor}, its independence of $h$, its
positivity, and the finiteness claim.
\end{proof}

\section{Proofs for Sections~\ref{sec:posmix} to~\ref{sec:conjunction}}
\label{app:intervention-proofs}

\subsection{Relation to the closest convergence theorems}
\label{apx:comparison}

Table~\ref{tab:comparison} sets the positive results of Sections~\ref{sec:posmix} and~\ref{sec:guidance}
beside the closest convergence theorems for the deterministic flow and the closest support theorem
for the stochastic sampler. The probability-flow ODE of the heat flow, which
\citet{liu2025pde,liu2026geometric} integrate, and the flow-matching field of the linear
interpolant, which we integrate, are related by an exact change of variables \citep[Propositions~2.1--2.2]{wan2025elucidating}. Set
\[
 y=x/t,\qquad \varsigma=\eps/t .
\]
Then the law of $X_t/t$ is $\mu*\N(0,\varsigma^2I_d)$ for the data law $\mu$, and Tweedie's formula gives
\[
 \nabla\log p_\varsigma(y)=\frac{\E[X_1\mid X_t/t=y]-y}{\varsigma^2}.
\]
Hence $\dot x=(\E[X_1\mid X_t=x]-x)/\eps$ becomes
\[
 \frac{dy}{d\varsigma}=-\varsigma\nabla\log p_\varsigma(y),
\]
the probability-flow ODE of the heat flow. This holds for every weighted empirical law, hence for each
prior-indexed field, and combinations of fields with weights summing to one become the same
combinations of scores. Heat time $\varsigma^2/2$ decreases to zero as $t$ increases to one,
and $dy/d(\varsigma^2/2)$ equals minus the combined score. \citet[Proposition~2.2]{wan2025elucidating} state this change of variables for general schedules and analyse the flow-matching ODE through it; we apply it to combinations of prior-indexed fields.
The variance-preserving process $x_t=\alpha_tx_0+\sigma_tz$ of latent diffusion reduces to the same
equation: in $y=x/\alpha_t$ and $\varsigma=\sigma_t/\alpha_t$ its probability-flow ODE is
$dy/d\varsigma=-\varsigma\nabla\log p_\varsigma(y)$ \citep[Section~2]{karras2022elucidating}, so a
deterministic integrator of it integrates the heat-flow ODE of the law of the latent codes.
Our theorems need a finite support, so for latent diffusion we assume one fixed latent code per training image,
for example the encoder's mean without augmentation; the atoms are then these codes, and copies are judged after
decoding, on the images. Common training scripts, including the one released by \citet{somepalli2023copying},
instead draw a new latent from the encoder's Gaussian at every step. The endpoint law of one exact field is then a
mixture of these Gaussians with the weights of the prior, which has a density, as in
Proposition~\ref{prop:tgtnoise} for isotropic noise, and our statements about atoms do not apply as they stand.
What remains is that every output of this field is a training code up to the encoder's noise.
Classifier-free guidance forms $(1+w)\hat\epsilon_c-w\hat\epsilon_u$ from noise predictions, which
are $-\sigma_t$ times scores, so its coefficients sum to one and it is the same combination of
scores as the guided field $(1+w)\vstar-wv_{\mathrm{unc}}^\star$.

\paragraph{Hard conjunction at identifying labels.} The same change of variables places
\eqref{eq:hard-conjunction-id} in the setting of \citet[Theorem~2.5, version~2]{liu2026geometric},
which gives its convergence; the remark after Theorem~\ref{thm:hardconj} states what that theorem
adds.

\paragraph{Fixed guidance on a common finite support.}
For guidance of fixed strength $w\ge0$, the atomicity claim of Theorem~\ref{thm:twofields}(a) can also be deduced from \citet{jiang2026guidance} and \citet{liu2026geometric}, as follows. The deduction needs $w_+=1+w\ge1$, or $w_+\le0$ after the two priors are swapped; for $0<w_+<1$ the comparison below fails, and that range is Theorem~\ref{thm:posmix} with two priors.
Write $\mu^p_s,\mu^q_s$ for the heat densities at heat time $s=\varsigma^2/2$ of two priors with
positive weights $p_j,q_j$ on $A$. For $w_+=1+w\ge1$, set
\[
 H_s=(\mu^p_s)^{w_+} (\mu^q_s)^{1-w_+},\qquad b_s=-\nabla\log H_s .
\]
Fix a finite heat time $T>0$. Start the guided flow at $T$ with density $H_T/Z_T$, where
$Z_T=\int H_T$, and denote its density at $0<s<T$ by $\mu^w_s$.
\citet[Theorem~4.2, Eq.~(16), version~2]{jiang2026guidance} give a characteristic formula for this density.
The Gaussian mixtures are smooth and positive on every cutoff interval $[s,T]$. Their scores have
bounded spatial derivatives there, and their score difference is bounded, so the characteristics
and integrals in that formula exist. To track its normalisation, use the heat equation
$\partial_s \mu^p_s=\Delta \mu^p_s$ and the same equation for $\mu^q_s$. The unnormalised product satisfies
\[
 \partial_s H_s+\nabla\!\cdot(H_s b_s)
 =-w_+(w_+-1)H_s\,|\nabla\log(\mu^p_s/\mu^q_s)|^2 .
\]
The continuity equation for $\mu^w_s$ then gives, along $dY_u/du=b_u(Y_u)$,
\[
 \frac{\mu^w_s(Y_s)}{H_s(Y_s)}
 =\frac{1}{Z_T}\exp\!\left[-w_+(w_+-1)
 \int_s^T |\nabla\log(\mu^p_u/\mu^q_u)(Y_u)|^2\,du\right].
\]
Since $\mu^p_s/\mu^q_s$ is a weighted average of $p_j/q_j$, it lies between the smallest and largest
prior ratios, independently of $s$ and $y$. Writing $M=\max_j p_j/q_j$, Jensen's inequality
gives $1\le Z_T\le M^{w_+}$. Thus, uniformly down to zero heat time,
\[
 \mu^w_s\le M^{w_+} \mu^q_s .
\]

For $f(y)=\min\{1,\operatorname{dist}(y,A)\}$ this implies
\[
 \int f\mu^w_s\le M^{w_+}\int f \mu^q_s\to0,
\]
since $\mu^q_s$ tends weakly to its atomic prior.
\citet[Theorem~2.5]{liu2026geometric} give a limit $Y_0$ for every trajectory. Bounded
convergence now gives $\E f(Y_0)=0$. The reference density $H_T/Z_T$ is everywhere positive,
so the exceptional starting points at $T$ form a Lebesgue-null set. The finite-time flow from
CFM time zero to $t_T=(1+\sqrt{2T})^{-1}$, followed by $x\mapsto x/t_T$, is a diffeomorphism.
Its inverse carries that null set back to a null set for every absolutely continuous source,
including our Gaussian initialisation. Since $x=t y$, the two coordinates have the same
endpoint, which completes the deduction. Exceptional paths can occur, as the midpoint example of
\citet[Remark~2.7]{liu2026geometric} shows.

\paragraph{Other combinations and supports.}
Beyond fixed strength, the cited results cover some guidance schedules, and ours cover all
bounded nonnegative schedules of finite variation near the endpoint.
\citet[Theorem~4.3]{jiang2026guidance} also give a positive-cutoff density formula for
absolutely continuous guidance schedules. For an absolutely continuous $w_+\ge1$, the
logarithm of the density ratio above acquires the term
\[
 \int_s^T \log(\mu^p_u/\mu^q_u)(Y_u)\,w_+'(u)\,du .
\]
The prior-ratio bounds control its absolute
value by $\max_j|\log(p_j/q_j)|$ times the total variation of $w_+$. This still controls
the cutoff marginals when that variation is finite down to $s=0$. To infer an endpoint law
one also needs convergence along trajectories. The perturbation estimate of
\citet[Proposition~3.1 and Remark~3.2]{liu2026geometric} gives pathwise convergence when the
deviation of the weight from its limit is square integrable in logarithmic time. This covers,
for example, schedules that are constant near the endpoint. Theorem~\ref{thm:twofields}(c) gives
convergence of every trajectory and almost-everywhere atomicity for bounded nonnegative
schedules of finite variation near the endpoint, including schedules with jumps and arbitrarily
slow approach to their limiting strength. Theorem~\ref{thm:posmix} averages over any probability
measure on positive priors.

Different supports enter here only
through hard conditioning: for guidance under hard conditioning with a fixed $w>0$, the convergence of every
trajectory to the labelled atom in Theorem~\ref{thm:twofields}(b) also follows from their
Theorem~2.5 and Corollary~3.7. With class labels the class support is nested in the full one, and
for a fixed $w>0$ the same results place every endpoint at an atom of the class or at a tie of
atoms of the class (Table~\ref{tab:interventions}); we do not decide whether such ties carry
positive probability. The same reduction covers any number of fields at hard identifying labels. Let
$\sum_kc_k(a_k-x)/\eps+(1-C)v_{\mathrm{unc}}$ be a constant combination with $C=\sum_kc_k\ne0$. Its first
part is $C$ times the exact field of the one-atom law at $\sum_kc_ka_k/C$, so it combines the fields of
two finite atomic laws with weights $C$ and $1-C$, one of which is nonnegative, and every trajectory
converges to one of finitely many points by their Theorem~2.5(i). For $C=1$ every source ends at
$\sum_kc_ka_k$; the case $C=0$ is not covered. Every trajectory of a fixed affine combination of two hard-conditioned
fields converges, by their Theorem~2.5(i), to one of the finitely many nearest-support equilibria
of the two class supports, so for every source the endpoint law is finitely supported (their
Corollary~3.5). These equilibria need not be atoms; which of them are reached, and with what
probability, we do not decide. General pairs of supports, compact supports that are not finite, and
the stochastic sampler, which \citet{liu2026geometric} treat, are not considered here. For the
stochastic sampler, \citet[Theorem~3 and Remark~4]{azangulov2026adaptive} prove that bounded guidance whose
strength stays uniformly above $-1/2$ and may depend on time and state ends in the support of the conditional law almost
surely, for any compactly supported data law and any class of positive probability. Their proof
bounds the relative entropy between the
guided and the unguided path laws by Girsanov's theorem, which needs the Brownian noise;
Theorem~\ref{thm:twofields}(a) and~(c) are the deterministic counterpart
for finite data, with almost every initial point in place of almost every sample path.
Also by Girsanov's theorem, \citet[Theorem~2]{pidstrigach2022manifolds} shows for a single field that a
stochastic sampler whose score stays at a bounded distance from the empirical score still ends on the
training set, so a model that generalises has an unbounded error; for the deterministic flow we have no
such result on approximate fields. We do not know
whether the noise of a guided stochastic sampler moves sources out of the basin of a blend above $w_c$. For the
deterministic flow with a fixed $w\ge0$, \citet[Theorem~3.1]{cao2026robustness} prove that the
trajectory from every initial point approaches the support of the target component when the
components have disjoint convex supports with interior points and the target density is bounded
below; finite data are excluded, and for them an exceptional set can exist
(Example~\ref{ex:hyperplane}; Remark~2.7 of \citealp{liu2026geometric}).\placeblock{caiflow}

\begin{table}[htb]
\caption{Prior results and endpoint claims on finite data. Heat time $\varsigma^2/2=\eps^2/(2t^2)$ gives
$\varsigma=O(\eps)$ in flow-matching time. Theorem~\ref{thm:twofields}(a) is not in the last row: for $w_+\ge1$
or $w_+\le0$ it is the deduction two rows above it, and for $0<w_+<1$ it is Theorem~\ref{thm:posmix} with two
priors.}
\label{tab:comparison}
\centering\footnotesize\setlength{\tabcolsep}{3pt}
\def\cmpcell{\raggedright\hspace{0pt}}
\begin{tabular}{@{}p{0.24\textwidth}p{0.29\textwidth}p{0.42\textwidth}@{}}
\toprule
Source & Dynamics and assumptions & Conclusion\tabularnewline
\midrule
\cmpcell\citet[Def.~6.2, Thm.~6.4]{baptista2025memorization} &
\cmpcell Empirical score matching at an observed label &
\cmpcell The conditional empirical law gives equal weight to samples sharing the label. Its Gaussian smoothing determines the optimal score.\tabularnewline
\cmpcell\citet[Thm.~5.3]{wan2025elucidating} &
\cmpcell One FM field, Gaussian source, positive reach and a local mass bound &
\cmpcell Almost every trajectory has a limit. Its law is the prescribed data law, including for finite data.\tabularnewline
\cmpcell\citet[Thm.~3.7]{liu2025pde} &
\cmpcell One heat score, compact data support &
\cmpcell Almost every initial point gives a limit on the support. For finite data the error is $O(\varsigma)$ in heat time $\varsigma^2/2$.\tabularnewline
\cmpcell\citet[Thm.~2.5]{liu2026geometric} &
\cmpcell Two finite atomic laws, possibly different supports, fixed weight &
\cmpcell Every trajectory converges to a nearest-support equilibrium. A strict-cell limit has error $O(\varsigma)$. A tie can be an endpoint.\tabularnewline
\cmpcell\citet[Thms.~4.2--4.3]{jiang2026guidance} &
\cmpcell Two smooth positive noised densities, guided ODE, positive cutoff &
\cmpcell Characteristic formulas give the cutoff density for fixed or absolutely continuous guidance strength.\tabularnewline
\cmpcell Deduction above from the two preceding results &
\cmpcell Two strictly positive priors on one finite support, fixed $w\ge0$ &
\cmpcell Every path has a limit and the off-support initial set has Lebesgue measure zero.\tabularnewline
\cmpcell\citet[Thm.~3, Rem.~4]{azangulov2026adaptive} &
\cmpcell Reverse SDE, compact support, class of positive probability &
\cmpcell The endpoint belongs to the conditional support almost surely for bounded guidance uniformly above $-\tfrac12$, allowing state and time dependence.\tabularnewline
\cmpcell This paper (Thms.~\ref{thm:posmix}, \ref{thm:twofields}(c), \ref{thm:composition}, \ref{thm:spectral}) &
\cmpcell Common finite support, positive priors, deterministic exact fields &
\cmpcell Arbitrary fixed probability mixtures and bounded nonnegative guidance of bounded variation near the endpoint give atomic limits almost everywhere. A signed combination of three fields can attract positive mass to a tie.\tabularnewline
\bottomrule
\end{tabular}
\end{table}

\subsection{Notation and basic facts}
\label{apx:intervention-notation}

Write $A=\{a_1,\dots,a_N\}$ for the atoms (distinct), $R=\max_j|a_j|$, $\eps=1-t$ and, for $t>0$,
\[
\tau=-\log\eps,\qquad \alpha=\frac{\eps^2}{t},\qquad \beta=\frac1\alpha=\frac{t}{\eps^2},
\qquad b_j(x,t)=x\cdot a_j-\frac t2|a_j|^2 .
\]
Since $-|x-ta_j|^2/(2\eps^2)=-|x|^2/(2\eps^2)+\beta b_j$, the weights of \eqref{eq:prior-field}
and their mean are
\[
q_{p,j}=\frac{p_je^{\beta b_j}}{\sum_\ell p_\ell e^{\beta b_\ell}},\qquad
m_p=\sum_jq_{p,j}a_j,\qquad v_p=\frac{m_p-x}{\eps}.
\]
Dots denote derivatives in $\tau$ unless stated otherwise. Then
\[
t=1-e^{-\tau},\quad \dot t=\eps,\quad \dot\eps=-\eps,\quad
\dot\alpha=-\frac{2\eps^2t+\eps^3}{t^2}<0,\quad \beta(\tau)=e^{2\tau}-e^\tau\ \text{increases}.
\]
A field $(m-x)/\eps$ in the time $t$ becomes $\dot x=m-x$ in the time $\tau$. For $p\in\Ppos$ let
\[
H_p(x,t,\alpha)=\alpha\log\sum_jp_je^{b_j/\alpha}.
\]

\begin{lemma}[Basic facts]
\label{lem:basic}
Let $p\in\Ppos$.
\begin{enumerate}[label=(\alph*),leftmargin=2em]
\item \emph{Derivatives.} $D_xm_p=\beta\Cov_{q_p}(a)$, with $0\le\tr\Cov_{q_p}(a)\le R^2$; and,
  treating $x,t,\alpha$ as independent variables, $\nabla_xH_p=m_p$,
  $\partial_tH_p=-\tfrac12\sum_jq_{p,j}|a_j|^2$ and $\partial_\alpha H_p=-D_{\rm KL}(q_p\Vert p)$.
\item \emph{Bounds.} $\min_jb_j\le H_p\le\max_jb_j$, and
  $0\le D_{\rm KL}(q_p\Vert p)\le\min\{(\max_jb_j-\min_jb_j)/\alpha,\ \log(1/\min_jp_j)\}$.
  The first bound does not depend on $p$.
\item \emph{Concentration.} If $x_n\to z$ and $t_n\to1$, then $q_{p,j}(x_n,t_n)\to0$ for every
  $j$ with $a_j\notin\nn(z)$.
\item \emph{Candidates.} For each set $S$ of atoms, $\operatorname{aff}S$ contains at most one
  point equidistant from $S$; hence $\mathcal C\subseteq\mathcal C'$ are finite.
\end{enumerate}
\end{lemma}
\begin{proof}
\pfstep{Setup.} Put
\[
Z=\sum_jp_je^{b_j/\alpha},\qquad\text{so that}\qquad H_p=\alpha\log Z,\qquad q_{p,j}=\frac{p_je^{b_j/\alpha}}{Z}.
\]
Throughout, $x,t,\alpha$ are treated as independent variables.

\pfstep{Step 1 (part (a): $D_xm_p=\beta\Cov_{q_p}(a)$).}
Since $\nabla_xb_j=a_j$,
\[
\nabla_x\log q_{p,j}=\beta a_j-\beta\sum_\ell q_{p,\ell}a_\ell=\beta(a_j-m_p).
\]
Hence
\[
\iclrstart D_xm_p=\sum_ja_j\,(\nabla_xq_{p,j})^\top=\beta\sum_jq_{p,j}\,a_j(a_j-m_p)^\top
\iclrbrq=\beta\Bigl(\sum_jq_{p,j}a_ja_j^\top-m_pm_p^\top\Bigr)=\beta\Cov_{q_p}(a).\iclrend
\]
Its trace is a variance, so
\[
0\le\tr\Cov_{q_p}(a)=\sum_jq_{p,j}|a_j|^2-|m_p|^2\le\sum_jq_{p,j}|a_j|^2\le R^2 .
\]

\pfstep{Step 2 (part (a): derivatives of $H_p$).}
Differentiating $H_p=\alpha\log Z$,
\begin{align*}
\nabla_xH_p&=\alpha\sum_jq_{p,j}\,\frac{\nabla_xb_j}{\alpha}=m_p,\qquad
\partial_tH_p=\sum_jq_{p,j}\,\partial_tb_j=-\frac12\sum_jq_{p,j}|a_j|^2,\\
\partial_\alpha H_p&=\log Z+\alpha\sum_jq_{p,j}\Bigl(-\frac{b_j}{\alpha^2}\Bigr)
=\log Z-\frac1\alpha\sum_jq_{p,j}b_j .
\end{align*}
On the other hand $\log(q_{p,j}/p_j)=b_j/\alpha-\log Z$, so
\[
D_{\rm KL}(q_p\Vert p)=\frac1\alpha\sum_jq_{p,j}b_j-\log Z=-\partial_\alpha H_p .
\]

\pfstep{Step 3 (part (b): bounds).}
As $\sum_jp_j=1$,
\[
e^{\min_jb_j/\alpha}\le Z\le e^{\max_jb_j/\alpha}
\ \Rightarrow\ \min_jb_j\le H_p\le\max_jb_j ,
\]
a bound free of $p$. The relative entropy is nonnegative, and
\begin{align*}
D_{\rm KL}(q_p\Vert p)&=\frac1\alpha\sum_jq_{p,j}b_j-\log Z
\le\frac{\max_jb_j}{\alpha}-\frac{\min_jb_j}{\alpha},\\
D_{\rm KL}(q_p\Vert p)&=\sum_jq_{p,j}\log\frac{q_{p,j}}{p_j}
\le\sum_jq_{p,j}\log\frac1{p_j}\le\log\frac1{\min_jp_j},
\end{align*}
where the first uses $\log Z\ge\min_jb_j/\alpha$ and the second uses $q_{p,j}\le1$.

\pfstep{Step 4 (part (c): weights of non-nearest atoms vanish).}
Take $a_i\in\nn(z)$ and $a_j\notin\nn(z)$. As $n\to\infty$,
\[
|x_n-t_na_j|^2-|x_n-t_na_i|^2\longrightarrow|z-a_j|^2-|z-a_i|^2>0,
\]
so this difference exceeds some $g>0$ for all large $n$. Since
$q_{p,j}\propto p_j\exp(-|x-ta_j|^2/2\eps^2)$, for such $n$
\begin{equation}
q_{p,j}(x_n,t_n)\le\frac{q_{p,j}}{q_{p,i}}(x_n,t_n)
=\frac{p_j}{p_i}\exp\Bigl(-\frac{|x_n-t_na_j|^2-|x_n-t_na_i|^2}{2\eps_n^2}\Bigr)
\le\frac{p_j}{p_i}\,e^{-g/(2\eps_n^2)}\to0 .
\label{eq:pf:int:conc}
\end{equation}

\pfstep{Step 5 (part (d): at most one equidistant point in $\operatorname{aff}S$).}
Let $z,z'\in\operatorname{aff}S$ both be equidistant from $S$, and let $a_i,a_j\in S$. Then
\[
|z-a_i|^2=|z-a_j|^2\ \Rightarrow\ 2z\cdot(a_j-a_i)=|a_j|^2-|a_i|^2,
\]
and the same identity holds for $z'$. Subtracting,
\[
(z-z')\cdot(a_i-a_j)=0\qquad\forall\,a_i,a_j\in S .
\]
Since $z-z'$ lies in the span of these differences, $|z-z'|^2=0$.

\pfstep{Conclusion.}
Steps 1--4 give (a)--(c). For (d), each point $z\in\mathcal C'$ is the equidistant point of
$\operatorname{aff}\nn(z)$, which by Step 5 is determined by the subset $\nn(z)\subseteq A$;
there are finitely many such subsets, so $\mathcal C\subseteq\mathcal C'$ are finite.
\end{proof}

\emph{Solutions.} The fields below are measurable in time, $C^1$ in space with locally bounded
derivative, and of linear growth. Each depends on time only through $\pi(t)=(t,c(t))$, where
$c(t)$ collects the coefficients that multiply the exact fields: $f(x,t)=\tilde f(\pi(t),x)$
with $\tilde f$ and $D_x\tilde f$ continuous and $\pi$ measurable and locally bounded, which is a
right-hand side in the sense of \citet[Definition~2.6.1]{sontag1998mathematical}. Carath\'eodory
solutions (absolutely continuous, satisfying the equation for almost every time) therefore exist
and are unique \citep[Theorem~54]{sontag1998mathematical}; linear growth and Gr\"onwall's
inequality keep them in a compact set, so they extend to every time below $1$
\citep[Proposition~C.3.6]{sontag1998mathematical}. The flow map $\Phi$ between two times below $1$
is $C^1$, and its derivative $D\Phi$ solves the variational equation
$\tfrac{d}{dt}D\Phi=D_xf\,D\Phi$ \citep[Theorem~1 and Remark~2.8.1]{sontag1998mathematical}; the
same holds backwards in time, so $\Phi$ is a $C^1$ diffeomorphism. As $D_xf$ is locally bounded
along a trajectory, \citet[Lemma/Exercise~C.4.1(f)]{sontag1998mathematical} gives
Liouville's formula for the Jacobian,
\[
J=\det D\Phi=\exp\int\operatorname{tr}D_xf=\exp\int\operatorname{div}_xf .
\]
When the field is continuous in time, solutions are
classical. The change of time $t\mapsto\tau$ is smooth and increasing on $(0,1)$, so all of this
holds in either time.

\subsection{Two general steps}
\label{apx:general-steps}

All intervention proofs follow the same two steps: finite kinetic energy gives convergence, and
volume expansion near off-support limits makes their basins null.

\begin{lemma}[Convergence from finite kinetic energy]
\label{lem:conv}
Let $\bar m(x,\tau)$ be measurable in $\tau$, continuous in $x$ and bounded by $\bar M$, and let
$x$ solve $\dot x=\bar m(x,\tau)-x$ on $[\tau_0,\infty)$ with $\int_{\tau_0}^\infty|\dot x|^2\,d\tau
<\infty$. Suppose that whenever $x_n\to z$ and $\tau_n\to\infty$, every limit point of
$\bar m(x_n,\tau_n)$ lies in $\operatorname{aff}\nn(z)$. Then $x(\tau)$ converges to a point of
$\mathcal C'$. If ``$\operatorname{aff}$'' is replaced by ``$\operatorname{conv}$'' in the
hypothesis, the limit lies in $\mathcal C$.
\end{lemma}
\begin{proof}
\pfstep{Setup.} Put
\[
X:=\max\{|x(\tau_0)|,\bar M\},\qquad V_{\max}:=X+\bar M ,
\]
and let $\Omega$ be the $\omega$-limit set of the trajectory.

\pfstep{Step 1 (position and speed are bounded: $|x|\le X$, $|\dot x|\le V_{\max}$).}
By variation of constants,
\[
\iclrstart x(\tau)=e^{-(\tau-\tau_0)}x(\tau_0)+\int_{\tau_0}^\tau e^{-(\tau-s)}\,\bar m(x(s),s)\,ds,
\iclrqbr
|x(\tau)|\le e^{-(\tau-\tau_0)}|x(\tau_0)|+\bigl(1-e^{-(\tau-\tau_0)}\bigr)\bar M,\iclrend
\]
so $|x(\tau)|\le X$ and $|\dot x|\le|\bar m|+|x|\le V_{\max}$.

\pfstep{Step 2 (the speed is bounded below away from the candidates).}
Let $K$ be a compact set disjoint from $\mathcal C'$. We claim
\[
\exists\,\eta_K>0,\ \tau_K:\qquad |\bar m(x,\tau)-x|\ge\eta_K\quad\forall\,x\in K,\ \tau\ge\tau_K .
\]
Otherwise there are $x_n\in K$ and $\tau_n\to\infty$ with $\bar m(x_n,\tau_n)-x_n\to0$. Along a
subsequence $x_n\to z\in K$, so $\bar m(x_n,\tau_n)\to z$. The hypothesis gives
$z\in\operatorname{aff}\nn(z)$, that is $z\in\mathcal C'$, a contradiction.

\pfstep{Step 3 ($\Omega\subseteq\mathcal C'$).}
$\Omega$ is nonempty, compact and connected, as the intersection of the nested compact connected
sets $\overline{\{x(\tau):\tau\ge T\}}$. Suppose that $z\in\Omega\setminus\mathcal C'$, and take
$r>0$ such that $K=\overline{B_r(z)}$ is disjoint from the finite set $\mathcal C'$.
\begin{itemize}
\item If $x$ eventually stays in $K$, then $|\dot x|\ge\eta_K$ for almost every late time, and
  $\int|\dot x|^2\,d\tau=\infty$.
\item Otherwise, since $z\in\Omega$, the trajectory enters $B_{r/2}(z)$ and then leaves $K$ at
  arbitrarily late times. Each such passage covers a distance at least $r/2$ at speed at most
  $V_{\max}$, so it spends a time at least $r/(2V_{\max})$ in $K$. After $\tau_K$ it costs
  kinetic energy at least $\eta_K^2r/(2V_{\max})$; infinitely many disjoint passages again give
  infinite energy.
\end{itemize}
Both cases contradict the hypothesis, so $\Omega\subseteq\mathcal C'$.

\pfstep{Conclusion.}
As $\mathcal C'$ is finite and $\Omega$ is connected, $\Omega$ is a single point, which is the
limit of $x(\tau)$. The same argument with $\mathcal C$ in place of $\mathcal C'$ proves the last
claim.
\end{proof}

\begin{lemma}[Volume expansion makes off-support basins null]
\label{lem:volume}
Let $f=\bar m-x$ be a field on $\R^d\times[\tau_0,\infty)$ as in the paragraph on solutions,
with $|\bar m|\le\bar M$, along which every trajectory converges. Suppose that along every
trajectory whose limit is not an atom,
\begin{equation}
\int_{\tau_0}^n\operatorname{div}_xf(x(s),s)\,ds\longrightarrow+\infty\qquad(n\to\infty).
\label{eq:pf:divinfinity}
\end{equation}
Then the initial points at time $\tau_0$ whose limit is not an atom form a Lebesgue-null set. If
the flow from time $0$ to $\tau_0$ is a $C^1$ diffeomorphism, the same holds at time $0$, and
under every absolutely continuous source the endpoint is an atom almost surely, with endpoint law
$\sum_j\tilde q_j\delta_{a_j}$ for some probability vector $\tilde q$.
More generally, if $E$ is a measurable set of initial points at time $\tau_0$ along whose
trajectories \eqref{eq:pf:divinfinity} holds, then $E$ is Lebesgue-null; convergence is not needed.
\end{lemma}
\begin{proof}
\pfstep{Setup.} Let $\Phi_\tau$ be the flow map from $\tau_0$ to $\tau$ and
$J_\tau=\det D\Phi_\tau>0$. Fix a ball $K_0=B_L$ and let $E\subseteq K_0$ be the set of initial
points $\xi$ whose trajectory has an off-support limit.
For the general statement, let $E\subseteq K_0$ be the given measurable set instead; Steps 1 and
2 use only \eqref{eq:pf:divinfinity} along trajectories from $E$ and apply unchanged.

\pfstep{Step 1 ($J_n\to\infty$ on $E$).}
By Liouville's formula,
\[
J_n(\xi)=\exp\Bigl(\int_{\tau_0}^n\operatorname{div}_xf\bigl(\Phi_s(\xi),s\bigr)\,ds\Bigr),
\]
so \eqref{eq:pf:divinfinity} gives $J_n(\xi)\to\infty$ at every $\xi\in E$.

\pfstep{Step 2 ($\operatorname{Leb}(E)=0$).}
$E$ is Borel, because the limit map is the pointwise limit of the continuous maps $\Phi_n$ and $A$
is closed. As in Step 1 of the proof of Lemma~\ref{lem:conv}, $|\Phi_n(\xi)|\le\max\{|\xi|,\bar M\}$,
so all $\Phi_n(K_0)$ lie in the ball $B$ of radius $\max\{L,\bar M\}$. The change-of-variables
formula for the injective $C^1$ map $\Phi_n$ and Fatou's lemma give
\begin{align*}
\int_E\liminf_{n\to\infty}J_n\,d\xi
\ \le\ \liminf_{n\to\infty}\int_EJ_n\,d\xi
\ =\ \liminf_{n\to\infty}\operatorname{Leb}\bigl(\Phi_n(E)\bigr)
\ \le\ \operatorname{Leb}(B)\ <\ \infty .
\end{align*}
By Step 1 the integrand on the left equals $+\infty$ on $E$, so $\operatorname{Leb}(E)=0$. Letting
$L\to\infty$ proves the claim at time $\tau_0$.

\pfstep{Step 3 (time $0$ and the endpoint law).}
A $C^1$ diffeomorphism maps null sets to null sets, which transfers the claim to time $0$. Under an
absolutely continuous source, the limit $X_1$ of the trajectory therefore lies in $A$ almost
surely. It is a measurable function of the initial point, and $x_t\to X_1$ pointwise, so dominated
convergence gives
\[
\E\varphi(x_t)\to\E\varphi(X_1)\qquad\text{for bounded continuous }\varphi .
\]

\pfstep{Conclusion.}
Step 2 proves the claim at time $\tau_0$; Step 3 gives it at time $0$, and
the marginals converge weakly to $\law(X_1)=\sum_j\tilde q_j\delta_{a_j}$.
\end{proof}

\subsection{Positive mixtures}
\label{apx:pf-posmix}

\thmposmix*
\paragraph{Proof overview.} We verify the two hypotheses of the template of
Appendix~\ref{apx:general-steps}: the energy $W=\tfrac12|x|^2-F+\tfrac12\eps R^2$ built from the
averaged log-partition function $F$ gives finite kinetic energy (Lemma~\ref{lem:conv}), and
$\operatorname{div}_xf=\beta V-d$ with $V$ bounded below near off-support limits
(Lemma~\ref{lem:volume}).
\begin{proof}[Proof of Theorem~\ref{thm:posmix}(a)--(c)]
\pfstep{Setup.} Let
\[
m_\Pi=\int m_p\,\Pi(dp),\qquad v_\Pi=\frac{m_\Pi-x}{\eps},\qquad |m_\Pi|\le R .
\]
Further put
\[
F(x,\tau)=\int H_p\bigl(x,t(\tau),\alpha(\tau)\bigr)\,\Pi(dp),\qquad
W=\tfrac12|x|^2-F+\tfrac12\eps R^2 .
\]

\pfstep{Step 1 (well-posedness: $v_\Pi$ is globally Lipschitz in $x$ on $\R^d\times[0,T]$ for every $T<1$).}
The integrand $m_p(x,t)$ is continuous in $(p,x,t)$ and bounded by $R$, and by
Lemma~\ref{lem:basic}(a) its $x$-derivative $\beta\Cov_{q_p}(a)$ is continuous and bounded by
$\beta R^2$ in operator norm, uniformly in $p$. By dominated convergence, $v_\Pi$ and
\[
D_xv_\Pi=\frac{1}{\eps}\Bigl(\int\beta\Cov_{q_p}(a)\,\Pi(dp)-I_d\Bigr),\qquad
\|D_xv_\Pi\|_{\rm op}\le\frac{\beta_TR^2+1}{1-T}\quad\text{on }\R^d\times[0,T],
\]
with $\beta_T=T/(1-T)^2$ the value of $\beta$ at $t=T$, are continuous, so $v_\Pi$ is globally Lipschitz in $x$ on $\R^d\times[0,T]$ for every $T<1$.
Trajectories therefore exist and are unique on $[0,1)$, and the flow maps are $C^1$
diffeomorphisms. Fix $t_0>0$ and work in the time $\tau\ge\tau_0=-\log(1-t_0)$, in which
$\dot x=m_\Pi-x$.

\pfstep{Step 2 ($W$ decreases: $\dot W\le-|\dot x|^2$).}
By Lemma~\ref{lem:basic}(a,b), the derivatives of $H_p$ are bounded uniformly in $p$ on compact
subsets of $\R^d\times(0,1)\times(0,\infty)$; for $\partial_\alpha H_p$ this uses the first KL
bound, which does not involve $\min_jp_j$, as $\Pi$ may charge priors near the boundary of the
simplex. So $F$ is $C^1$, its derivatives are the integrals of those of $H_p$, and in particular
$\nabla_xF=m_\Pi$. Using $\dot t=\eps$, $\dot\eps=-\eps$ and $x-m_\Pi=-\dot x$, along a trajectory
\begin{align*}
\dot W
&=(x-\nabla_xF)\cdot\dot x-\dot t\,\partial_tF-\dot\alpha\,\partial_\alpha F+\tfrac12\dot\eps R^2\\
&=(x-m_\Pi)\cdot\dot x-\eps\,\partial_tF-\dot\alpha\,\partial_\alpha F-\tfrac12\eps R^2\\
&=-|\dot x|^2+\dot\alpha\int D_{\rm KL}(q_p\Vert p)\,\Pi(dp)
+\frac\eps2\Bigl(\int\sum_jq_{p,j}|a_j|^2\,\Pi(dp)-R^2\Bigr)\\
&\le-|\dot x|^2 ,
\end{align*}
where the third line inserts $\partial_tH_p$ and $\partial_\alpha H_p$ from
Lemma~\ref{lem:basic}(a), and the inequality uses $\dot\alpha<0$, $D_{\rm KL}\ge0$ and
$|a_j|\le R$.

\pfstep{Step 3 ($W\ge0$, hence finite kinetic energy).}
Because $H_p\le\max_jb_j$ for every $p$, also $F\le\max_jb_j$, and
\begin{align*}
W&\ge\min_j\Bigl\{\tfrac12|x|^2-x\cdot a_j+\tfrac t2|a_j|^2+\tfrac\eps2R^2\Bigr\}\\
&=\min_j\Bigl\{\tfrac12|x-a_j|^2-\tfrac{\eps}2|a_j|^2+\tfrac\eps2R^2\Bigr\}
=\min_j\Bigl\{\tfrac12|x-a_j|^2+\tfrac\eps2\bigl(R^2-|a_j|^2\bigr)\Bigr\}\ \ge\ 0 .
\end{align*}
Integrating $\dot W\le-|\dot x|^2$ over $[\tau_0,T]$ and letting $T\to\infty$ yields
\[
\int_{\tau_0}^\infty|\dot x|^2\,d\tau\le W(\tau_0)<\infty .
\]

\pfstep{Step 4 (every trajectory converges to a point of $\mathcal C$).}
Let $x_n\to z$ and $\tau_n\to\infty$. By Lemma~\ref{lem:basic}(c) and dominated convergence over
$\Pi$, the weights $\int q_{p,j}\,d\Pi$ of the atoms outside $\nn(z)$ tend to zero. Hence every
limit point of
\[
m_\Pi(x_n,t_n)=\sum_j\Bigl(\int q_{p,j}\,d\Pi\Bigr)a_j
\]
lies in $\operatorname{conv}\nn(z)$. With Step 3, Lemma~\ref{lem:conv} gives convergence of every
trajectory to a point of $\mathcal C$, which is~(a).

\pfstep{Step 5 ($\operatorname{div}_xf=\beta V-d$, with $V$ bounded below when $m_\Pi$ is away from the atoms).}
For $r$ in the closed simplex and $p\in\Ppos$ let
$Q_{p,j}(r)=p_jr_j/\sum_\ell p_\ell r_\ell$ (the denominator is positive), and
\[
M(r)=\int\sum_jQ_{p,j}(r)\,a_j\,\Pi(dp),\qquad V(r)=\int\tr\Cov_{Q_p(r)}(a)\,\Pi(dp).
\]
By dominated convergence $M$ and $V$ are continuous. Since $p_j>0$, $Q_p(r)$ has the same support as
$r$. Moreover
\[
\tr\Cov_Q(a)=\sum_jQ_j\Bigl|a_j-\sum_\ell Q_\ell a_\ell\Bigr|^2
\]
vanishes exactly when $Q$ is a vertex, the atoms being distinct; hence $V(r)=0$ exactly at the
vertices. For $\delta>0$ the compact set
\[
K_\delta=\{r:\dist(M(r),A)\ge\delta\}
\]
contains no vertex, as $M(e_j)=a_j$, so $\kappa_\delta:=\min_{K_\delta}V>0$ whenever
$K_\delta\neq\emptyset$. Set
\[
r_j(x,t)=\frac{e^{\beta b_j}}{\sum_\ell e^{\beta b_\ell}} .
\]
Then $q_{p,j}=Q_{p,j}(r)$ and $m_\Pi=M(r)$, and Lemma~\ref{lem:basic}(a) gives, for $f=m_\Pi-x$,
\[
\operatorname{div}_xf=\tr D_xm_\Pi-d=\beta\int\tr\Cov_{q_p}(a)\,\Pi(dp)-d=\beta\,V(r(x,t))-d .
\]

\pfstep{Step 6 (\eqref{eq:pf:divinfinity} holds along every trajectory with an off-support limit).}
Consider a trajectory with limit $z\notin A$ and put $r_0=\dist(z,A)>0$; eventually
$|x-z|\le r_0/4$. Call a time good if $|\dot x|\le r_0/4$. Since $m_\Pi=x+\dot x$, at a good late
time
\[
|m_\Pi-z|\le|\dot x|+|x-z|\le r_0/2\ \Rightarrow\ \dist(m_\Pi,A)\ge r_0/2\ \Rightarrow\
V\ge\kappa_{r_0/2}.
\]
By Chebyshev's inequality the other times in $[n-1,n]$ have measure at most
\[
16r_0^{-2}\int_{n-1}^\infty|\dot x|^2\,d\tau\to0,
\]
so the good times $G_n\subseteq[n-1,n]$ have measure at least $\tfrac12$ for large $n$. As $V\ge0$
and $\beta$ increases,
\begin{align*}
\iclrstart\int_{\tau_0}^n\operatorname{div}_xf\,d\tau
=\int_{\tau_0}^n\beta V\,d\tau-d(n-\tau_0)
\ \ge\ \int_{G_n}\beta V\,d\tau-d(n-\tau_0)
\iclrbrq\ \ge\ \tfrac12\kappa_{r_0/2}\,\beta(n-1)-d(n-\tau_0),\iclrend
\end{align*}
which tends to $+\infty$ because $\beta(n-1)=e^{2(n-1)}-e^{n-1}$ grows exponentially.

\pfstep{Conclusion.}
Step 4 is (a). Steps 1, 4 and 6 verify the hypotheses of Lemma~\ref{lem:volume}, which gives (b)
and (c).
\end{proof}

\phantomsection\label{apx:pf-filtered}
\begin{proof}[Proof of Theorem~\ref{thm:posmix}(d)]
\pfstep{Step 1 (the averaged field $v_\varphi$ has the weights $q^\varphi_i$).}
By Fact~\ref{fact:exact}(c) and Fubini's theorem for the finite sum,
\[
\iclrstart v_\varphi(x,t,y)=\int\sum_iq^{(h)}_i(x,t,y-u)\,\frac{a_i-x}{\eps}\,\varphi(du)
\iclrbrq=\sum_iq^\varphi_i(x,t,y)\,\frac{a_i-x}{\eps},\iclrqbr
q^\varphi_i=\int q^{(h)}_i(x,t,y-u)\,\varphi(du),\iclrend
\]
and $q^\varphi_i\ge0$, $\sum_iq^\varphi_i=1$, because the same holds for $q^{(h)}_i$. At $t=0$ every
spatial factor equals $\pi_0(x)$ and cancels, so
\[
q^{(h)}_i(x,0,y')=p_i^{(h)}(y'),\qquad
q^\varphi_i(x,0,y)=\int p_i^{(h)}(y-u)\,\varphi(du)=q_i(y).
\]

\pfstep{Step 2 (the averaged field is a positive mixture $v_\Pi$).}
Merge atoms at a common location by adding their weights; this changes neither the field nor
the positivity of the priors. By Lemma~\ref{lem:mixture-coupling},
$\vstar(\cdot,\cdot,y')=v_{p^{(h)}(y')}$, and $u\mapsto p^{(h)}(y-u)$ is continuous with values in
$\Ppos$ because $K_h>0$. With $\Pi$ the image of $\varphi$ under this map,
\[
v_\varphi(\cdot,\cdot,y)=\int v_{p^{(h)}(y-u)}\,\varphi(du)=\int v_p\,\Pi(dp)=v_\Pi .
\]

\pfstep{Conclusion.}
Step 1 proves \eqref{eq:label-average}. By Step 2, Theorem~\ref{thm:posmix}(a)--(c) gives the convergence
to a point $z\in\operatorname{conv}\nn(z)$, the almost sure atomicity under absolutely continuous
sources, and the form of the endpoint law.
\end{proof}

\phantomsection\label{apx:pf-hyperplane}
\exhyperplane*
\begin{proof}[Proof of Example~\ref{ex:hyperplane}]
\pfstep{Setup.} Let
\[
c=\frac{a_1+a_2}2\ \ \text{(so }a_{1,2}=c\pm\nu\text{)},\qquad A_0=|\nu|^2>0,\qquad
\zeta=\nu\cdot(x-tc).
\]

\pfstep{Step 1 ($\zeta$ solves $\dot\zeta=A_0\tanh(\beta\zeta)-\zeta$, uniquely in both time directions).}
We have
\[
|x-t(c-\nu)|^2-|x-t(c+\nu)|^2=|x-tc+t\nu|^2-|x-tc-t\nu|^2=4t\,\nu\cdot(x-tc)=4t\zeta .
\]
The prior is uniform, so the posterior odds are
$q_{p,1}/q_{p,2}=\exp(4t\zeta/2\eps^2)=e^{2\beta\zeta}$. Hence
\[
q_{p,1}-q_{p,2}=\tanh(\beta\zeta),\qquad m_p=c+\nu\tanh(\beta\zeta).
\]
In the time $\tau$, $\dot x=m_p-x$ and $\dot t=\eps$. By $\nu\cdot x=\zeta+t\,\nu\cdot c$ and
$t+\eps=1$,
\begin{align*}
\dot\zeta&=\nu\cdot\dot x-\dot t\,\nu\cdot c
=\nu\cdot c+A_0\tanh(\beta\zeta)-\nu\cdot x-\eps\,\nu\cdot c\\
&=A_0\tanh(\beta\zeta)-\zeta+(1-t-\eps)\,\nu\cdot c
=A_0\tanh(\beta\zeta)-\zeta,
\end{align*}
with $\zeta(0)=\nu\cdot x_0$. The right side is odd in $\zeta$ and Lipschitz in $\zeta$ with constant
$A_0\beta(\tau)+1$, so solutions are unique forward and backward in time.

\pfstep{Step 2 ($\nu\cdot x_0=0\Rightarrow x_t\to c$).}
Uniqueness gives $\zeta\equiv0$, hence $m_p\equiv c$ and, by the computation in
the proof of Fact~\ref{fact:exact}(b)(iii), $x_t=\eps x_0+tc\to c$.

\pfstep{Step 3 ($\nu\cdot x_0>0\Rightarrow\zeta\ge\underline\zeta>0$ on $[\tau_1,\infty)$).}
Let $\nu\cdot x_0>0$; the other sign follows by oddness. By uniqueness $\zeta$ never reaches the
solution $\zeta\equiv0$, so $\zeta>0$ throughout. Take $\tau_1$ with $A_0\beta(\tau)>2$ for
$\tau\ge\tau_1$. We first show
\[
\tau\ge\tau_1,\ 0<\zeta\le A_0/4\ \Rightarrow\ \dot\zeta>0 .
\]
If $\beta\zeta\le1$, concavity of $\tanh$ on $[0,1]$ and $\tanh1>\tfrac12$ give
$\tanh(\beta\zeta)\ge\beta\zeta\tanh1\ge\beta\zeta/2$, so
\[
\dot\zeta\ge\Bigl(\frac{A_0\beta}2-1\Bigr)\zeta>0 ;
\]
if $\beta\zeta>1$, then $\dot\zeta>A_0\tanh1-A_0/4>A_0/4>0$. Now let
\[
\underline\zeta=\min\{\zeta(\tau_1),A_0/4\}.
\]
If $\zeta(\tau_2)<\underline\zeta$ for some $\tau_2>\tau_1$, let
$\tau'=\sup\{\tau\in[\tau_1,\tau_2]:\zeta(\tau)\ge\underline\zeta\}$. Then
$\zeta(\tau')=\underline\zeta$ and $0<\zeta<\underline\zeta$ on $(\tau',\tau_2]$, where $\zeta$
increases, so $\zeta(\tau_2)>\underline\zeta$, a contradiction. Thus $\zeta\ge\underline\zeta>0$ on
$[\tau_1,\infty)$.

\pfstep{Step 4 ($\mathcal C=\{c-\nu,c,c+\nu\}$).}
By Theorem~\ref{thm:posmix}(a) the trajectory converges to some $z\in\mathcal C$. A point with one
nearest atom lies in $\mathcal C$ only if it is that atom, and a point equidistant from both atoms
lies on the segment between them only if it is $c$.

\pfstep{Conclusion.}
Since $\zeta\to\nu\cdot(z-c)$ and $\nu\cdot(z-c)$ equals $-A_0$, $0$, $A_0$ at the three candidates
of Step 4, Step 3 forces $z=c+\nu=a_1$ when $\nu\cdot x_0>0$. By Step 2 and since the midpoint is
not an atom, the exceptional set is exactly the hyperplane $\{\nu\cdot x_0=0\}$, of Hausdorff
dimension $d-1$.
\end{proof}

\subsection{Guidance}
\label{apx:pf-guidance}

\begin{lemma}[Signed combinations of fields]
\label{lem:signedconv}
Let $p_1,\dots,p_K\in\Ppos$, and let $c:[0,1)\to\R^K$ be bounded and measurable, with
$\sum_kc_k(t)=1$ for every $t$, and of bounded variation on $[t_0,1)$ for some
$t_0\in(0,1)$. Then $v_c(x,t)=\sum_kc_k(t)v_{p_k}(x,t)$ has unique Carath\'eodory
trajectories on $[0,1)$, and every trajectory is bounded, has
$\int_{\tau_0}^\infty|\dot x|^2\,d\tau<\infty$ with $\tau_0=-\log(1-t_0)$, and converges to a
point of $\mathcal C'$.
\end{lemma}
\begin{proof}
\pfstep{Setup.} Set
\[
\bar c=\sup_t\sum_k|c_k(t)|,\qquad p_{\min}=\min_{k,j}p_{k,j}>0,\qquad
\bar m=\sum_kc_km_{p_k},\qquad h_k(\tau)=H_{p_k}\bigl(x(\tau),t(\tau),\alpha(\tau)\bigr).
\]
In the time $\tau$ the equation reads $\dot x=\bar m-x$, and $|\bar m|\le\bar cR$.

\pfstep{Step 1 (trajectories exist, are unique and bounded).}
By Lemma~\ref{lem:basic}(a), $v_c$ is $C^1$ in $x$, and on $\R^d\times[0,T]$, for every $T<1$,
\[
\|D_xv_c\|_{\rm op}\le\frac{\bar c\beta_TR^2+1}{1-T},\qquad \beta_T=\frac{T}{(1-T)^2}.
\]
It also has linear growth, so the paragraph on solutions applies: Carath\'eodory trajectories exist
and are unique. As in the proof of Lemma~\ref{lem:conv},
\[
|x(\tau)|\le X:=\max\{|x(\tau_0)|,\bar cR\}.
\]

\pfstep{Step 2 (the time-dependence remainders $r_k$ are integrable).}
Each $h_k$ is locally absolutely continuous. By the chain rule and $\nabla_xH_{p_k}=m_{p_k}$,
\[
\dot h_k=m_{p_k}\cdot\dot x+r_k,\qquad
r_k=\eps\,\partial_tH_{p_k}+\dot\alpha\,\partial_\alpha H_{p_k}.
\]
By Lemma~\ref{lem:basic}(a) and the second KL bound of Lemma~\ref{lem:basic}(b),
\[
|r_k|\le\tfrac12R^2\eps+\log(1/p_{\min})\,|\dot\alpha| .
\]
Since $\eps=e^{-\tau}$ and $\alpha$ decreases to $0$,
\[
\int_{\tau_0}^\infty|r_k|\,d\tau\le\tfrac12R^2\eps(\tau_0)+\log(1/p_{\min})\,\alpha(\tau_0)<\infty .
\]

\pfstep{Step 3 (finite kinetic energy).}
By $\dot x=\bar m-x$, for almost every $\tau$,
\[
|\dot x|^2=\dot x\cdot(\bar m-x)=\sum_kc_k\,m_{p_k}\cdot\dot x-x\cdot\dot x
=\sum_kc_k\bigl(\dot h_k-r_k\bigr)-\frac{d}{d\tau}\,\frac12|x|^2 .
\]
On $[t_0,1)$, changing each $c_k$ on the countable set of its discontinuities there makes it
right-continuous without changing the trajectory or any Lebesgue integral, and without increasing
its variation. Since $h_k$ is continuous and of locally bounded variation, integration by parts
gives, for $\tau'>\tau_0$,
\[
\int_{\tau_0}^{\tau'}c_k\dot h_k\,d\tau=c_k(\tau')h_k(\tau')-c_k(\tau_0)h_k(\tau_0)
-\int_{(\tau_0,\tau']}h_k\,dc_k .
\]
On the trajectory, $|b_j|\le|x||a_j|+\tfrac12|a_j|^2\le XR+\tfrac12R^2=:\bar H$. By
Lemma~\ref{lem:basic}(b), $\min_jb_j\le h_k\le\max_jb_j$, so $|h_k|\le\bar H$. Integrate the
identity for $|\dot x|^2$ and use $|c_k|\le\bar c$. Then, for every $\tau'$,
\begin{align*}
\int_{\tau_0}^{\tau'}|\dot x|^2\,d\tau
&=\sum_k\int_{\tau_0}^{\tau'}c_k\dot h_k\,d\tau-\sum_k\int_{\tau_0}^{\tau'}c_kr_k\,d\tau
+\tfrac12|x(\tau_0)|^2-\tfrac12|x(\tau')|^2\\
&\le\tfrac12|x(\tau_0)|^2+\sum_k\Bigl(2\bar c\bar H+\bar H\operatorname{Var}_{[t_0,1)}c_k
+\int_{\tau_0}^\infty|c_kr_k|\,d\tau\Bigr),
\end{align*}
and the kinetic energy is finite.

\pfstep{Step 4 (limit points of $\bar m$ lie in $\operatorname{aff}\nn(z)$).}
Let $x_n\to z$ and $\tau_n\to\infty$. Write $\bar m(x_n,\tau_n)=\sum_j\gamma_{n,j}a_j$ with
\[
\gamma_{n,j}=\sum_kc_k(t_n)\,q_{p_k,j}(x_n,t_n).
\]
Then $\sum_j\gamma_{n,j}=1$ and $|\gamma_{n,j}|\le\bar c$, and $\gamma_{n,j}\to0$ for
$a_j\notin\nn(z)$ by Lemma~\ref{lem:basic}(c). Set
\[
\sigma_n=\sum_{a_j\in\nn(z)}\gamma_{n,j}\to1,\qquad
z_n=\sum_{a_j\in\nn(z)}\frac{\gamma_{n,j}}{\sigma_n}\,a_j\in\operatorname{aff}\nn(z).
\]
Then
\[
\iclrstart\bigl|\bar m(x_n,\tau_n)-z_n\bigr|
\le\Bigl|\sum_{a_j\notin\nn(z)}\gamma_{n,j}a_j\Bigr|
+\bigl|1-\sigma_n^{-1}\bigr|\,\Bigl|\sum_{a_j\in\nn(z)}\gamma_{n,j}a_j\Bigr|
\iclrbrq\le R\sum_{a_j\notin\nn(z)}|\gamma_{n,j}|+\bigl|1-\sigma_n^{-1}\bigr|N\bar cR\to0 .\iclrend
\]
Hence every limit point of $\bar m(x_n,\tau_n)$ lies in $\operatorname{aff}\nn(z)$.

\pfstep{Conclusion.} Steps 1 and 3 give unique, bounded trajectories with finite kinetic energy,
and by Step 4 Lemma~\ref{lem:conv} gives convergence to a point of $\mathcal C'$.
\end{proof}

\phantomsection\label{apx:pf-schedule}
\thmtwofields*
\paragraph{Proof overview.} With coefficients of both signs the energy of
Theorem~\ref{thm:posmix} is no longer monotone; Lemma~\ref{lem:signedconv} replaces it. For the
volume hypothesis, an exact identity writes the guided covariance trace as
$r^2-|m_w|^2+w(1+w)|m_c-m_u|^2$ plus vanishing terms; the middle term is small in mean square
along a converging trajectory, and the last is nonnegative for $w\ge0$.
\begin{proof}[Proof of the guidance case of Theorem~\ref{thm:twofields}(c): $p=p^{(h)}(y)$, $q=p^{\mathrm{unc}}$]
\pfstep{Setup.} Let $p_c=p^{(h)}(y)$ and $p_u=p^{\mathrm{unc}}$, both in $\Ppos$. For a
trajectory with limit $z\notin A$ set
\[
S=\nn(z),\qquad r=\dist(z,A)>0,\qquad
m_c=m_{p_c}-z,\qquad m_u=m_{p_u}-z,\qquad m_w=(1+w)m_c-wm_u,
\]
so that $m_w=\dot x+x-z$ along the trajectory, and set
\[
\Theta=(1+w)\tr\Cov_{q_{p_c}}(a)-w\tr\Cov_{q_{p_u}}(a),\qquad
f=(1+w)m_{p_c}-wm_{p_u}-x .
\]

\pfstep{Step 1 (trajectories are unique, have finite energy and converge to $\mathcal C'$).}
The field is $v_c$ of Lemma~\ref{lem:signedconv} with $K=2$ and $c=(1+w,-w)$. These
coefficients are bounded by $1+2\bar w$ and of bounded variation on $[t_0,1)$, so the lemma
applies. It remains to verify \eqref{eq:pf:divinfinity} for Lemma~\ref{lem:volume}.

\pfstep{Step 2 ($\Theta\ge r^2-|m_w|^2-\bar we_{p_u}$, with $e_{p_u}\to0$).}
Every atom of $S$ is at distance $r$ from $z$. Hence, for each prior $p$,
\begin{align*}
\tr\Cov_{q_p}(a)
&=\sum_jq_{p,j}|a_j-z|^2-|m_p-z|^2
=r^2\sum_{a_j\in S}q_{p,j}+\sum_{a_j\notin S}q_{p,j}|a_j-z|^2-|m_p-z|^2\\
&=r^2-|m_p-z|^2+e_p,\qquad
e_p=\sum_{a_j\notin S}q_{p,j}\bigl(|a_j-z|^2-r^2\bigr)\ge0,
\end{align*}
and $e_{p_c},e_{p_u}\to0$ along the trajectory by Lemma~\ref{lem:basic}(c). Expanding both sides
verifies, for vectors $u,v$,
\[
(1+w)|u|^2-w|v|^2=|(1+w)u-wv|^2-w(1+w)|u-v|^2 .
\]
With $u=m_c$ and $v=m_u$, and using $0\le w\le\bar w$ and $e_{p_c}\ge0$,
\begin{align*}
\Theta
&=r^2-\bigl((1+w)|m_c|^2-w|m_u|^2\bigr)+(1+w)e_{p_c}-we_{p_u}\\
&=r^2-|m_w|^2+w(1+w)|m_c-m_u|^2+(1+w)e_{p_c}-we_{p_u}
\ \ge\ r^2-|m_w|^2-\bar we_{p_u}.
\end{align*}
By Lemma~\ref{lem:basic}(a), $\operatorname{div}_xf=\beta\Theta-d$.

\pfstep{Step 3 ($m_w$ is small in mean square on unit intervals, and $\beta$ grows by a bounded factor).}
Convergence and finite energy give
\[
\int_n^{n+1}|m_w|^2\,d\tau\le2\int_n^{n+1}\bigl(|x-z|^2+|\dot x|^2\bigr)\,d\tau\longrightarrow0 .
\]
Let $\eta_n=\bar w\sup_{[n,n+1]}e_{p_u}\to0$. Since $\beta(\tau)=e^\tau(e^\tau-1)$, for $n\ge1$
\[
\frac{\beta(n+1)}{\beta(n)}=e\,\frac{e^{n+1}-1}{e^n-1}\le\frac{e^2}{1-e^{-n}}\le\frac{e^2}{1-e^{-1}}=:C_\beta .
\]

\pfstep{Step 4 ($\int_n^{n+1}\beta\Theta\,d\tau\ge\tfrac12r^2\beta(n)$ for large $n$).}
Take integers $n\ge\max\{1,\tau_0\}$ so large that
\[
\eta_n\le r^2/4,\qquad C_\beta\int_n^{n+1}|m_w|^2\,d\tau\le r^2/4 .
\]
By Step 2 and monotonicity of $\beta$, applied to the positive factor $r^2-\eta_n$ and to
$|m_w|^2\ge0$, and by Step 3,
\begin{align*}
\int_n^{n+1}\beta\Theta\,d\tau
&\ge\int_n^{n+1}\beta\,(r^2-\eta_n)\,d\tau-\int_n^{n+1}\beta|m_w|^2\,d\tau
\iclrbr\ge\beta(n)(r^2-\eta_n)-\beta(n+1)\int_n^{n+1}|m_w|^2\,d\tau\\
&\ge\beta(n)\Bigl(r^2-\frac{r^2}4\Bigr)-\beta(n)\,C_\beta\int_n^{n+1}|m_w|^2\,d\tau
\iclrbr\ \ge\ \tfrac12r^2\beta(n).
\end{align*}

\pfstep{Conclusion.} On the bounded remainder of $[\tau_0,\infty)$, $|\Theta|\le(1+2\bar w)R^2$
and $\beta$ is bounded. Summing Step 4 over the unit intervals and keeping only the last one, there
is a constant $C_0$ with
\[
\int_{\tau_0}^n\operatorname{div}_xf\,d\tau\ \ge\ -C_0+\tfrac12r^2\beta(n-1)-d(n-\tau_0)
\longrightarrow+\infty .
\]
This is \eqref{eq:pf:divinfinity}, and Lemma~\ref{lem:volume} completes the proof.
\end{proof}

\phantomsection\label{apx:pf-twofields}
\begin{proof}[Proof of Theorem~\ref{thm:twofields}(a), and of (c) for general $p,q$]
\pfstep{Step 1 (every case reduces to a schedule $(1+w(t))v_p-w(t)v_q$).}
The field $c\,v_p+(1-c)\,v_q$ is
\[
\begin{cases}
v_\Pi,\quad \Pi=c\,\delta_p+(1-c)\,\delta_q, & 0\le c\le1,\\
(1+w)v_p-wv_q,\quad w=c-1>0, & c>1,\\
(1+w)v_q-wv_p,\quad w=-c>0, & c<0.
\end{cases}
\]
In the first case Theorem~\ref{thm:posmix} applies, and its candidate set $\mathcal C$ is
contained in $\mathcal C'$. The other two cases have a constant schedule, so it suffices to treat
$(1+w(t))v_p-w(t)v_q$ with $w$ as in Theorem~\ref{thm:twofields}(c).

\pfstep{Step 2 (the guidance proof uses its priors only through $\Ppos$).}
The proof of the guidance case above uses $p^{(h)}(y)$ and $p^{\mathrm{unc}}$ only through their
membership in $\Ppos$: Lemma~\ref{lem:signedconv} needs $\min_{k,j}p_{k,j}>0$, and the identity
for $\Theta$, the bound $e_p\ge0$ and the limit $e_p\to0$ (Lemma~\ref{lem:basic}(c)) hold for
every prior in $\Ppos$.

\pfstep{Conclusion.} With $p$ and $q$ in their places, the proof applies verbatim, as it does
for Proposition~\ref{prop:bottleneck}(b).
\end{proof}

\phantomsection\label{apx:delayed-guidance}
\paragraph{Guidance that starts at a time $t_0$.} Let the field be a fixed combination of exact
fields on $[0,t_0]$, for instance the unconditional one, and a schedule of
Theorem~\ref{thm:twofields}(c) on $[t_0,1)$. For coefficients in a bounded set the fields are
Lipschitz in $x$ uniformly on $[0,t_0]$, so the flow map to $t_0$ is bi-Lipschitz and the law at
$t_0$ is absolutely continuous. On $[t_0,1)$ the field is that of the schedule $w'$ equal to $0$
on $[0,t_0)$ and to the given schedule on $[t_0,1)$, which Theorem~\ref{thm:twofields}(c) admits;
its exceptional set $E$ of initial points is null, and its flow to $t_0$ is bi-Lipschitz for the
same reason, so the set of points at $t_0$ whose trajectory does not end at an atom is the null set
it carries $E$ onto, and its preimage at time $0$ under the flow of the given field is null as
well.

\paragraph{Conditions and strengths that are fixed from a time $t_0$ on.} The argument uses only that
the field is Lipschitz in $x$ uniformly on $[0,t_0]$, with a constant that does not depend on the
priors. It therefore also covers condition annealing~\citep{sadat2024cads}: on $[0,t_0]$ the label moves
with the noise added to it, along a measurable path, and from $t_0$ on it is fixed. If the strength is
zero from $t_0$ on, as in guidance limited to a middle interval of noise
levels~\citep{kynkaanniemi2024interval}, the last field is one conditional field, and
Theorem~\ref{thm:posmix} applies to it on the atoms that its prior charges. This needs no label noise:
at a class label the endpoint is almost surely an example of the class. Under hard conditioning at an
identifying label, every trajectory that reaches $t_0$ ends at the identified atom, whatever the field
before $t_0$, because \eqref{eq:guided-hard-rate} below holds from any $t_0$ on.

\phantomsection\label{apx:pf-bottleneck}
\paragraph{A label bottleneck averages priors, not fields.} Theorem~\ref{thm:composition} averages
fields with position-independent weights. The next statement shows that the optimum of a network
that sees its label only through a coarse code is of a different kind, and that guidance on it
does not leave the atoms.

\begin{proposition}[Label bottleneck]
\label{prop:bottleneck}
Let $h>0$, let $I$ be uniform on $\{1,\dots,N\}$, let the noised label of example $I$ be $\widetilde Y=y^I+h\omega$ with density $K_h(\cdot-y^I)>0$, and let $Q$ be a measurable map
from labels into a countable set $\mathcal Q$ with $\Pr(Q(\widetilde Y)=c)>0$ for every
$c\in\mathcal Q$. Put
\[
\bar p_{c,i}=\Pr\bigl(I=i\mid Q(\widetilde Y)=c\bigr)
=\frac{\int_{Q^{-1}(c)}K_h(y-y^i)\,dy}{\sum_j\int_{Q^{-1}(c)}K_h(y-y^j)\,dy}.
\]
\begin{enumerate}[label=(\alph*),leftmargin=2em]
\item $\bar p_c\in\Ppos$ for every $c$, and among fields $u(x,t,c)$ the flow-matching risk
  $\E\,|u(X_t,t,Q(\widetilde Y))-(X_1-X_0)|^2$ is minimised by $u(\cdot,\cdot,c)=v_{\bar p_c}$,
  uniquely up to Lebesgue-null sets of $(x,t)$.
\item For every $c$ and every schedule $w$ as in Theorem~\ref{thm:twofields}(c), the field
  $(1+w(t))v_{\bar p_c}-w(t)v_{\mathrm{unc}}^\star$ has unique trajectories, every trajectory
  converges, and the initial points whose limit is not an atom form a Lebesgue-null set.
\end{enumerate}
\end{proposition}
\begin{proof}
\pfstep{Step 1 ($\bar p_c\in\Ppos$).} Since
\[
\Pr(Q(\widetilde Y)=c)=N^{-1}\sum_j\int_{Q^{-1}(c)}K_h(y-y^j)\,dy>0,
\]
the set $Q^{-1}(c)$ has positive Lebesgue measure. As $K_h>0$, every integral in the numerator of
$\bar p_{c,i}$ is positive, so $\bar p_c\in\Ppos$.

\pfstep{Step 2 (the risk is minimised cell by cell by the conditional mean).}
The risk is a sum over $c\in\mathcal Q$ of $\Pr(Q(\widetilde Y)=c)$ times the conditional risk
given $Q(\widetilde Y)=c$, and $u(\cdot,\cdot,c)$ enters only the $c$-th term. That term is
minimised by
\[
\E\bigl[X_1-X_0\mid X_t=x,t,\,Q(\widetilde Y)=c\bigr],
\]
uniquely up to null sets because $X_t$ has a positive density for $t<1$.

\pfstep{Step 3 (the conditional mean is $v_{\bar p_c}$).}
Conditionally on $Q(\widetilde Y)=c$, $I$ has law $\bar p_c$ and $X_1=a_I$. Since $X_0$ is
independent of $(I,\widetilde Y)$, $X_0\sim\pi_0$ is independent of $I$ under this conditioning.
Lemma~\ref{lem:mixture-coupling} identifies the conditional mean with $v_{\bar p_c}$.

\pfstep{Step 4 (guidance on $v_{\bar p_c}$).}
The proof of the guidance case of Theorem~\ref{thm:twofields}(c) uses the conditional prior
$p_c=p^{(h)}(y)$ only through $p_c\in\Ppos$. Replace it by $\bar p_c$, which lies in $\Ppos$ by
Step 1.

\pfstep{Conclusion.} Steps 1--3 give (a), and Step 4 gives (b).
\end{proof}

The field $v_{\bar p_c}$ is a positive field mixture $v_\Pi$ only in the trivial sense
$\Pi=\delta_{\bar p_c}$. In general it is not the field average
\[
\int v_{p^{(h)}(y)}\,\nu_c(dy)
\]
over the labels of the cell, where $\nu_c$ is the law of $\widetilde Y$ given $Q(\widetilde Y)=c$.
Indeed, $\bar p_c$ is the average of the label weights $p^{(h)}(y)$ under $\nu_c$, so
$v_{\bar p_c}$ averages the fields $v_{p^{(h)}(y)}$ under $\nu_c$ reweighted by
\[
\sum_j p^{(h)}_j(y)\,\pi_0\bigl((x-ta_j)/\eps\bigr),
\]
a factor that depends on $(x,t)$. A bottleneck therefore realises neither the hypothesis of
Theorem~\ref{thm:composition} nor its conclusion: at a single coarse query, guidance ends on an
atom almost surely. Theorem~\ref{thm:composition} averages conditional fields with weights that do
not depend on the current position; the posterior reweighting of a bottleneck removes the effect.

\phantomsection\label{apx:pf-cfgatom}
\placeblock{sketchcfg}
\begin{proof}[Proof of the guidance case of Theorem~\ref{thm:twofields}(a), and of (b)]
\pfstep{Part (a).} This is the guidance case of Theorem~\ref{thm:twofields}(c), proved above,
with the constant schedule $w(t)\equiv w$.

\pfstep{Setup for (b).} Here dots denote derivatives in the original time $t$. Set
\[
m=\sum_jq_ja_j,\qquad q_j\propto\exp\bigl(-|x-ta_j|^2/2\eps^2\bigr),\qquad
D_j=|x-ta_j|^2,\qquad u=x-ta_i,\qquad Y=|u|^2 .
\]
We show, for $0<t_0<t<1$,
\begin{equation}
|x_t-ta_i|^2\le\eps^2\left[\frac{|x_{t_0}-t_0a_i|^2}{(1-t_0)^2}
+2w\log N\log\frac{t(1-t_0)}{t_0\eps}\right].
\label{eq:guided-hard-rate}
\end{equation}

\pfstep{Step 1 (the guided field is $((1+w)a_i-wm-x)/\eps$ and is well posed).}
Under hard conditioning the conditional field is $(a_i-x)/\eps$ and the unconditional field is
$(m-x)/\eps$. Hence the guided field is
\[
\frac{(1+w)a_i-wm-x}{\eps},
\]
which is smooth with linear growth on $[0,T]$ for $T<1$, so solutions exist and are unique.

\pfstep{Step 2 (Gibbs bound: $2t\,u\cdot(a_i-m)\le2\eps^2\log N$).}
Set $Z=\sum_je^{-D_j/2\eps^2}$. Then $\log q_j=-D_j/2\eps^2-\log Z$, so the entropy
$\mathrm H(q)=-\sum_jq_j\log q_j\le\log N$ satisfies
\[
\mathrm H(q)=\sum_jq_j\frac{D_j}{2\eps^2}+\log Z .
\]
Keeping only the term $j=i$ of $Z$ gives $\log Z\ge-D_i/2\eps^2$. Hence
\[
\sum_jq_jD_j=2\eps^2\bigl(\mathrm H(q)-\log Z\bigr)\le2\eps^2\log N+D_i .
\]
Since $x-ta_j=u+t(a_i-a_j)$,
\[
D_j-D_i=2t\,u\cdot(a_i-a_j)+t^2|a_i-a_j|^2,\qquad
\sum_jq_j(D_j-D_i)=2t\,u\cdot(a_i-m)+t^2\sum_jq_j|a_i-a_j|^2,
\]
and the previous display yields
\[
2t\,u\cdot(a_i-m)\le\sum_jq_j(D_j-D_i)\le2\eps^2\log N .
\]

\pfstep{Step 3 (differential inequality for $Y/\eps^2$).}
By Step 1 and $\eps=1-t$,
\[
\dot u=\frac{(1+w)a_i-wm-x}{\eps}-a_i=\frac{ta_i-x+w(a_i-m)}{\eps}=\frac{-u+w(a_i-m)}{\eps}.
\]
By Step 2 and $w\ge0$,
\begin{align*}
\dot Y=2u\cdot\dot u&=-\frac{2Y}{\eps}+\frac{2w\,u\cdot(a_i-m)}{\eps}
\le-\frac{2Y}{\eps}+\frac{2w\eps\log N}{t},\\
\frac{d}{dt}\Bigl(\frac{Y}{\eps^2}\Bigr)&=\frac{\dot Y}{\eps^2}+\frac{2Y}{\eps^3}
\le\frac{2w\log N}{t\eps} .
\end{align*}

\pfstep{Step 4 (integration gives \eqref{eq:guided-hard-rate}).}
Integrate Step 3 from $t_0$ to $t$, use
\[
\int_{t_0}^t\frac{ds}{s(1-s)}=\log\frac{t(1-t_0)}{t_0\eps},
\]
and multiply by $\eps^2$.

\pfstep{Conclusion.} The right side of \eqref{eq:guided-hard-rate} tends to zero, since
$\eps^2\log(1/\eps)\to0$. As $|x_t-a_i|\le|x_t-ta_i|+\eps|a_i|$, $x_t\to a_i$ for every initial
point.

\pfstep{Part (b$'$): time-dependent guidance under hard conditioning.} For a measurable, locally bounded
$w:[0,1)\to[0,\infty)$ the same computation holds for almost every $t$ and gives
\[
|x_t-ta_i|^2\le\eps^2\Bigl[\frac{|x_{t_0}-t_0a_i|^2}{(1-t_0)^2}
+2\log N\int_{t_0}^t\frac{w(s)\,ds}{s(1-s)}\Bigr].
\]
If $w(s)\le W_0(1-s)^{-\gamma}$ on $[t_0,1)$ with $0<\gamma<2$, then
\[
\int_{t_0}^t\frac{w(s)\,ds}{s(1-s)}\le\frac{W_0}{t_0}\int_{t_0}^t(1-s)^{-1-\gamma}\,ds
\le\frac{W_0}{t_0\gamma}\eps^{-\gamma},
\]
so $|x_t-ta_i|^2=O(\eps^{2-\gamma})\to0$ for every initial point. This condition is sufficient
only.
\end{proof}

\subsection{The conjunction at two atoms}
\label{apx:pf-composition}

\thmcomposition*
\paragraph{Proof overview.} On the line the composite field reduces to the scalar
function $F_w$ of \eqref{eq:composition-mean}. Lemma~\ref{lem:signedconv} gives convergence to
$\{-1,0,1\}$, and flows on the line preserve order. For (a), a barrier $|x|<\varkappa\eps^2/t$ that
moves inward faster than the boundary traps an open interval of sources. For (b),
$F_w\ge c_\star\min\{\zeta^3,1\}$ on $\zeta\ge0$, and a lower barrier keeps every positive source away
from~$0$.
\begin{proof}[Proof of Theorem~\ref{thm:composition}(a) and (b)]
\pfstep{Setup.} With the Gaussian kernel $K_h$ of Section~\ref{sec:setup}, set
\[
\zeta=\frac{tx}{\eps^2},
\]
and let $p_+,p_-$ be the priors of the averaged queries $y'=u_0$ and $y'=-u_0$.

\pfstep{Step 1 (a prior with log-odds $2b$ has posterior mean $\tanh(\zeta+b)$).}
At a query $y'$ the label weights of the atoms $1$ and $-1$ have log-ratio
\[
\log\frac{K_h(y'-\ell)}{K_h(y'+\ell)}=\frac{(y'+\ell)^2-(y'-\ell)^2}{2h^2}=\frac{2y'\ell}{h^2}.
\]
Hence $p_+,p_-\in\Ppos$ have log-odds $+2B$ and $-2B$ for the atom $1$, while the unconditional
prior is uniform. For a prior with log-odds $2b$, the posterior log-odds of the atom $1$ at
$(x,t)$ is
\[
2b+\frac{|x+t|^2-|x-t|^2}{2\eps^2}=2b+\frac{2tx}{\eps^2}=2(\zeta+b),
\]
so the posterior mean is $\tanh(\zeta+b)$. Hence $v_{\varphi,w}=(F_w(\zeta)-x)/\eps$ with $F_w$
as in \eqref{eq:composition-mean}.

\pfstep{Step 2 (closed form and sign of $F_w$).}
The identities
\[
\tanh\theta+\tanh\vartheta=\frac{\sinh(\theta+\vartheta)}{\cosh\theta\cosh\vartheta},\qquad
2\cosh(\zeta+B)\cosh(\zeta-B)=\cosh2\zeta+\cosh2B
\]
give
\[
\tanh(\zeta+B)+\tanh(\zeta-B)=\frac{2\sinh2\zeta}{\cosh2\zeta+\cosh2B},\qquad
\tanh \zeta=\frac{\sinh2\zeta}{\cosh2\zeta+1}.
\]
Then, by $\cosh2\zeta+1=2\cosh^2\zeta$ and $\cosh2B-1=2\sinh^2B$,
\begin{align*}
F_w(\zeta)
&=\frac{(1+w)\sinh2\zeta}{\cosh2\zeta+\cosh2B}-\frac{w\sinh2\zeta}{\cosh2\zeta+1}
\iclrbr=\sinh2\zeta\,\frac{(1+w)(\cosh2\zeta+1)-w(\cosh2\zeta+\cosh2B)}{(\cosh2\zeta+\cosh2B)(\cosh2\zeta+1)}\\
&=\sinh2\zeta\,\frac{\cosh2\zeta+1-w(\cosh2B-1)}{(\cosh2\zeta+\cosh2B)\,2\cosh^2\zeta}
\iclrbr=\frac{\sinh2\zeta}{\cosh^2\zeta}\cdot\frac{\cosh^2\zeta-w\sinh^2B}{\cosh2\zeta+\cosh2B}\\
&=\frac{2\tanh(\zeta)\,\bigl(\cosh^2\zeta-w\sinh^2B\bigr)}{\cosh2\zeta+\cosh2B}.
\end{align*}
Thus $F_w$ is odd, and for $\zeta>0$ the sign of $F_w(\zeta)$ is that of $\cosh^2\zeta-w\sinh^2B$.

\pfstep{Step 3 (trajectories converge to $\{-1,0,1\}$, preserve order, and are odd).}
The field is $v_c$ of Lemma~\ref{lem:signedconv} with priors $p_+,p_-,p^{\mathrm{unc}}$ and
constant coefficients $(\tfrac{1+w}2,\tfrac{1+w}2,-w)$. Hence every trajectory converges to a
point of $\mathcal C'=\{-1,0,1\}$. The coefficients are constant, so trajectories are classical;
they cannot cross, and the time-$t$ flow maps are increasing homeomorphisms of $\R$. Since
$F_w(0)=0$, $x\equiv0$ is a trajectory and trajectories from $x_0>0$ stay positive. By oddness of
$F_w$, those from $-x_0$ are reflections of those from $x_0$. In the time $\tau$,
$\dot x=F_w(\beta x)-x$.

\pfstep{Step 4 (part (a): the flow at $b(t)$ moves inward faster than the barrier).}
Let $w\sinh^2B>1$. Fix
\[
\cosh \zeta_u=\sqrt w\sinh B,\qquad \varkappa\in(0,\zeta_u),\qquad
\gamma=-F_w(\varkappa)>0,\qquad b(t)=\frac{\varkappa\eps^2}{t},
\]
where $\zeta_u>0$; by Step 2, $F_w<0$ on $(0,\zeta_u)$. Then $\zeta=\varkappa$ at $x=b(t)$, and
\[
b'(t)=-\varkappa\Bigl(\frac{2\eps}t+\frac{\eps^2}{t^2}\Bigr),\qquad
v_{\varphi,w}(b(t),t)=\frac{F_w(\varkappa)-b(t)}\eps .
\]
Hence
\begin{align*}
v_{\varphi,w}(b(t),t)-b'(t)
&=-\frac\gamma\eps-\frac{\varkappa\eps}{t}+\varkappa\Bigl(\frac{2\eps}t+\frac{\eps^2}{t^2}\Bigr)
=-\frac\gamma\eps+\varkappa\Bigl(\frac{\eps}t+\frac{\eps^2}{t^2}\Bigr)\\
&=\frac1\eps\Bigl[-\gamma+\varkappa\Bigl(\frac{\eps^2}t+\frac{\eps^3}{t^2}\Bigr)\Bigr].
\end{align*}
The bracket decreases to $-\gamma$ as $t\uparrow1$, so there is $t_1\in(0,1)$ with
\begin{equation}
v_{\varphi,w}(b(t),t)<b'(t)\quad\text{and, by oddness,}\quad v_{\varphi,w}(-b(t),t)>-b'(t)
\qquad\forall\,t\in[t_1,1).
\label{eq:pc-barrier-sign}
\end{equation}

\pfstep{Step 5 (part (a): trapping, $|x(t_1)|<b(t_1)\Rightarrow x(t)\to0$).}
Let $|x(t_1)|<b(t_1)$, and suppose $|x|$ reaches $b$ after $t_1$; let $t_2$ be the first such
time, say with $x(t_2)=b(t_2)$. Then $x-b$ vanishes at $t_2$ after being negative on $[t_1,t_2)$,
so $(x-b)'(t_2)\ge0$. This contradicts
\[
(x-b)'(t_2)=v_{\varphi,w}(b(t_2),t_2)-b'(t_2)<0
\]
from \eqref{eq:pc-barrier-sign}, and the lower barrier is symmetric. Hence
\[
|x(t)|<b(t)=\frac{\varkappa\eps^2}{t}\longrightarrow0 .
\]

\pfstep{Step 6 (part (a): positive mass at $0$).}
Let $U$ be the set of initial points whose time-$t_1$ image lies in $(-b(t_1),b(t_1))$. It is the
preimage of an open interval containing $0$ under an increasing homeomorphism fixing $0$
(Step 3), so it is an open interval containing $0$ and $\pi_0(U)>0$. Every trajectory converges,
so pointwise and dominated convergence, as at the end of the proof of Lemma~\ref{lem:volume}, give
the endpoint law
\[
P_{-1}\delta_{-1}+P_0\delta_0+P_1\delta_1,\qquad P_0\ge\pi_0(U)>0 .
\]

\pfstep{Step 7 (part (b): $F_w(\zeta)\ge c_\star\min\{\zeta^3,1\}$ for $\zeta\ge0$).}
Let $w\sinh^2B\le1$. Then $\cosh^2\zeta-w\sinh^2B\ge\cosh^2\zeta-1=\sinh^2\zeta$, so for
$\zeta\ge0$
\[
F_w(\zeta)\ \ge\ \frac{2\tanh(\zeta)\sinh^2(\zeta)}{\cosh2\zeta+\cosh2B}\ \ge\ c_\star\min\{\zeta^3,1\},
\qquad c_\star=\frac1{\cosh2+\cosh2B}.
\]
\emph{On $[0,1]$:} $\tanh \zeta\ge \zeta\tanh1\ge \zeta/2$, $\sinh \zeta\ge \zeta$ and
$\cosh2\zeta\le\cosh2$ give $F_w(\zeta)\ge2(\zeta/2)\zeta^2c_\star=c_\star \zeta^3$.
\emph{On $[1,\infty)$:} $\tanh \zeta\ge\tanh1$; with $u=\sinh^2\zeta$,
\[
\frac{\sinh^2\zeta}{\cosh2\zeta+\cosh2B}=\frac{u}{1+2u+\cosh2B}
\]
increases in $\zeta$; and $2\tanh(1)\sinh^2(1)>1$ (as $\tanh1>\tfrac12$ and $\sinh1>1$). These
give $F_w(\zeta)\ge c_\star$.

\pfstep{Step 8 (part (b): below $c_\star/2$ and above $b_0$, a positive trajectory increases).}
Let $x_0>0$ and work in the time $\tau\ge\tau_0>0$. As $F_w\ge0$ on $[0,\infty)$, $\dot x\ge-x$, so
$x(\tau)\ge x(\tau_0)e^{-(\tau-\tau_0)}$. Set
\[
b_0(\tau)=\bigl(c_\star\beta(\tau)^3\bigr)^{-1/2},
\]
which decreases. Since $\beta(\tau)\ge e^{2\tau}/2$ for $\tau\ge\log2$,
\[
b_0(\tau)e^\tau\le(8/c_\star)^{1/2}e^{-2\tau}\to0 .
\]
We claim $b_0(\tau)<x\le c_\star/2\Rightarrow\dot x>0$. By Step 7, when $\beta x\le1$,
\[
\dot x=F_w(\beta x)-x\ge c_\star\beta^3x^3-x=x\bigl(c_\star\beta^3x^2-1\bigr)>0,
\]
and when $\beta x>1$, $\dot x\ge c_\star-x\ge c_\star/2$.

\pfstep{Step 9 (part (b): positive trajectories stay above a positive level).}
By Step 8, there is $\tau_2\ge\tau_0$ with $x(\tau_2)>b_0(\tau_2)$ and $b_0(\tau_2)<c_\star/2$. Set
\[
\underline x=\min\{x(\tau_2),c_\star/2\},
\]
so that $\underline x>b_0(\tau)$ for $\tau\ge\tau_2$. Suppose $x(\tau_3)<\underline x$ for some
$\tau_3>\tau_2$, and set $\tau'=\sup\{\tau\in[\tau_2,\tau_3]:x(\tau)\ge\underline x\}$. Then
$x(\tau')=\underline x>b_0(\tau')$ and $x<\underline x\le c_\star/2$ on $(\tau',\tau_3]$.
\begin{itemize}
\item If $x>b_0$ on all of $(\tau',\tau_3]$, then $x$ increases there and $x(\tau_3)>\underline x$.
\item Otherwise the first time $\tau''>\tau'$ with $x=b_0$ satisfies
  $x(\tau'')\ge\underline x>b_0(\tau'')$, because $x$ increases on $(\tau',\tau'')$.
\end{itemize}
Both are contradictions, so $x\ge\underline x>0$ on $[\tau_2,\infty)$.

\pfstep{Conclusion.} Steps 3--6 give (a). For (b), by Steps 3 and 9 the limit of $x$ in
$\{-1,0,1\}$ is $1$ for every $x_0>0$, and by oddness every $x_0<0$ converges to $-1$.
\end{proof}

\paragraph{Size of the basin just above the threshold.}\label{apx:threshold-scaling} Take the
symmetric configuration of Theorem~\ref{thm:composition} (atoms $\pm1$, priors with log-odds
$\pm2B$ averaged with equal weights, uniform unconditional prior) with the source $\N(0,1)$, and
write $w=(1+g)w_c$. The theorem gives $P_0>0$ for $g>0$ and $P_0=0$ for $g\le0$; a
formal computation gives the rate. Since $\cosh^2\zeta-w\sinh^2B=\sinh^2\zeta-g$,
\[
F_w(\zeta)=\frac{2\tanh(\zeta)\,(\sinh^2\zeta-g)}{\cosh2\zeta+\cosh2B}
=\frac{\zeta\,(\zeta^2-g)}{\cosh^2B}+O(|\zeta|^5+g|\zeta|^3).
\]
While $g\beta\ll1$ the flow in $x$ is close to $\dot x=-x$, so $x\approx x_0e^{-\tau}$ and
$\zeta\approx x_0e^\tau$. With $\psi=\zeta/\sqrt g$ and $e^{2\varpi}=g\beta/\cosh^2B$, the
equation $\dot \zeta=\beta F_w(\zeta)+(1+\eps/t)\zeta$ tends formally, as $g\downarrow0$, to
\[
\frac{d\psi}{d\varpi}=e^{2\varpi}\psi(\psi^2-1)+\psi,\qquad
\psi\sim Ce^\varpi\ (\varpi\to-\infty),\qquad C=\frac{x_0\cosh B}{g}.
\]
This is a Bernoulli equation: $z=\psi^{-2}$ solves $dz/d\varpi=2(e^{2\varpi}-1)z-2e^{2\varpi}$,
and with $u=e^{2\varpi}$ its solutions are $z=(Ke^u+u+1)/u$, where $C^{-2}=K+1$. For $K>0$,
$z\to\infty$ and $\psi\to0$; for $K<0$, $z$ vanishes at a finite $\varpi$ and $\psi$ escapes;
$K=0$ is the separatrix, with $\psi\to1$. The separatrix value is therefore $C^\ast=1$, the
basin is formally $|x_0|<g/\cosh B$, and
\[
P_0=\sqrt{2/\pi}\;\frac{w/w_c-1}{\cosh B}+o\bigl(w/w_c-1\bigr),\qquad w\downarrow w_c .
\]
We have not bounded the neglected terms, so this is a formal asymptotic law, not a theorem. The
exact computation of Appendix~\ref{app:intervention-protocol}, run at
$g\in\{0.3,0.1,0.03,0.01,0.003,0.001,0.0003\}$ by
\texttt{composition\_threshold\_scaling.py}, agrees with it: for $B=1,2,3$ the ratio of the
exact $P_0$ to the prediction is $0.928$, $0.951$ and $0.955$ at $g=0.3$, $0.9975$,
$0.9982$ and $0.9983$ at $g=0.01$, and $0.99992$, $0.99995$ and $0.99995$ at
$g=3\times10^{-4}$, and the deficit decreases in proportion to $g$. Formally and
numerically, then, the basin probability vanishes continuously, and linearly, at the threshold, so
the endpoint law does not jump at $w_c$; Theorem~\ref{thm:composition} proves neither property.

\phantomsection\label{apx:pf-composition-open}
\begin{proof}[Proof of Theorem~\ref{thm:composition}(c)]
\pfstep{Setup.} Let $\zeta_\star$ be as in the statement and $F$ as in
\eqref{eq:composition-general}. Let $\nu>0$, to be chosen in Step 2, and set
\[
c_\pm=\zeta_\star\pm\nu,\qquad b_\pm(t)=\frac{c_\pm\eps^2}{t},
\]
so that $b_-<b_+$ and $\zeta=c_\pm$ at $x=b_\pm(t)$.

\pfstep{Step 1 (the composite field is $(F(\zeta)-x)/\eps$).}
By Step 1 of the proof of Theorem~\ref{thm:composition}(a) and (b), the prior with log-odds $2B_k$
has posterior mean $\tanh(\zeta+B_k)$, and the unconditional prior has posterior mean
$\tanh(\zeta+B_u)$. The coefficients $(1+w)\lambda_k$ and $-w$ sum to one because
$\sum_k\lambda_k=1$, so the composite field is $(F(\zeta)-x)/\eps$.

\pfstep{Step 2 ($b_+$ and $b_-$ are barriers on $[t_1,1)$).}
As $F'(\zeta_\star)<0$ and $F(\zeta_\star)=0$, there is $\nu>0$ with $F(c_+)<0<F(c_-)$. Since
\[
b_\pm'(t)=-c_\pm\Bigl(\frac{2\eps}t+\frac{\eps^2}{t^2}\Bigr),\qquad
v(b_\pm(t),t)=\frac{F(c_\pm)-b_\pm(t)}\eps,
\]
the computation of Step 4 of the proof of Theorem~\ref{thm:composition}(a) gives
\[
v(b_\pm(t),t)-b_\pm'(t)
=\frac{F(c_\pm)}\eps-\frac{c_\pm\eps}{t}+c_\pm\Bigl(\frac{2\eps}t+\frac{\eps^2}{t^2}\Bigr)
=\frac1\eps\Bigl[F(c_\pm)+c_\pm\Bigl(\frac{\eps^2}t+\frac{\eps^3}{t^2}\Bigr)\Bigr],
\]
and $c_\pm$ times the parenthesis tends to $0$ as $t\uparrow1$, whatever the sign of $c_\pm$.
Choose $t_1\in(0,1)$ with
\[
|c_\pm|\Bigl(\frac{\eps^2}t+\frac{\eps^3}{t^2}\Bigr)<\min\{-F(c_+),F(c_-)\}\qquad\forall\,t\ge t_1 .
\]
Then $v(b_+,t)<b_+'$ and $v(b_-,t)>b_-'$ on $[t_1,1)$.

\pfstep{Step 3 (trapping between the barriers).}
The coefficients are constant, so trajectories are classical, and the first-crossing argument of
Step 5 of the proof of Theorem~\ref{thm:composition}(a) keeps every trajectory with
$x(t_1)\in(b_-(t_1),b_+(t_1))$ between the barriers, where
\[
|x(t)|\le\max\{|c_+|,|c_-|\}\,\frac{\eps^2}{t}\longrightarrow0 .
\]

\pfstep{Step 4 (a nonempty open interval of initial points converges to $0$).}
Since $F'$ is bounded and $t_1<1$, the field has
\[
|\partial_xv|=\frac{|F'(\zeta)\,t/\eps^2-1|}{\eps}
\]
bounded on $\R\times[0,t_1]$. Hence the flow from $0$ to $t_1$ is an increasing homeomorphism of
$\R$, and the preimage of $(b_-(t_1),b_+(t_1))$ is a nonempty open interval of initial points
converging to~$0$.

\pfstep{Step 5 (the hypothesis holds on an open set of parameters).}
Fix two components and parameters $\vartheta=(\lambda_1,B_1,B_2,B_u,w)$ with
$\lambda_2=1-\lambda_1$; the map $(\vartheta,\zeta)\mapsto F_\vartheta(\zeta)$ is smooth. At a
configuration of Theorem~\ref{thm:composition}(a), $\vartheta_0=(\tfrac12,B,-B,0,w)$ with
$w\sinh^2B>1$, we have $F_{\vartheta_0}=F_w$, so $F_{\vartheta_0}(0)=0$ and
\[
\partial_\zeta F_{\vartheta_0}(0)=(1+w)\operatorname{sech}^2B-w
=\operatorname{sech}^2B-w\tanh^2B
=\operatorname{sech}^2B\,\bigl(1-w\sinh^2B\bigr)<0 .
\]
The implicit function theorem gives a continuous root $\zeta_\star(\vartheta)$ near $\vartheta_0$
with $\zeta_\star(\vartheta_0)=0$. By continuity, $\partial_\zeta F_\vartheta(\zeta_\star(\vartheta))<0$
on a smaller neighbourhood, which we intersect with $\{\lambda_1\in(0,1)\}$.

\pfstep{Conclusion.} Steps 1--4 give the open interval of initial points converging to $0$. The
union over all such $\vartheta_0$ of the neighbourhoods of Step 5 is the required open set.
\end{proof}
\placeblock{compopen}

\begin{remark}[Two atoms in any dimension]
\label{rem:two-atom-reduction}
\textbf{Setting.} Let the training set consist of two distinct atoms $a_1,a_2\in\R^d$ with labels in
$\R^k$, put
\[
z=\frac{a_1+a_2}2,\qquad r=\frac{|a_1-a_2|}2,\qquad e=\frac{a_1-a_2}{2r},\qquad u=x-tz,\qquad q=\langle u,e\rangle,
\]
and let $P^\perp=I-ee^\top$. Consider a field $\sum_nc_nv_{p_n}$ with finitely many priors $p_n$ on
the two atoms, $p_{n,1},p_{n,2}>0$, constant coefficients summing to one, half log-odds
$B_n=\tfrac12\log(p_{n,1}/p_{n,2})$, and $F(\zeta)=\sum_nc_n\tanh(\zeta+B_n)$.

\emph{Claim.}
\begin{enumerate}[label=(\roman*),leftmargin=2em]
\item Along every trajectory, $P^\perp u(\tau)=\eps P^\perp x_0$, and $\tilde q=q/r$ solves
  \begin{equation}
  \frac{d\tilde q}{d\tau}=F\bigl(r^2\beta\,\tilde q\bigr)-\tilde q,\qquad \tilde q(0)=\langle x_0,e\rangle/r ,
  \label{eq:two-atom-reduction}
  \end{equation}
  which does not involve $P^\perp u$. The trajectory converges to $a_1$, $z$ or $a_2$ exactly when
  $\tilde q$ converges to $1$, $0$ or $-1$.
\item With the Gaussian label kernel, the labels $y^1,y^2\in\R^k$, the query $\bar y=(y^1+y^2)/2$ averaged
  over $\varphi=\tfrac12(\delta_{u_0}+\delta_{-u_0})$, $u_0\in\R^k$, and the uniform unconditional
  prior, the guided label average $v_{\varphi,w}$ has $F=F_w$ of \eqref{eq:composition-mean} with
  $B=\langle u_0,y^1-y^2\rangle/(2h^2)$; for $d=k=1$, $a_{1,2}=\pm1$ and $y^{1,2}=\pm\ell$ this is
  $B=u_0\ell/h^2$ of Theorem~\ref{thm:composition}.
\item For every $r>0$, in the variables $s=rt/\eps$ and $Y=\langle x-tz,e\rangle/\eps$,
  \eqref{eq:two-atom-reduction} becomes $dY/ds=F(sY)$ with $Y(0)=\langle x_0,e\rangle$, and
  $\tilde q=Y/(r+s)$. This equation does not involve $r$. For $r=1$, \eqref{eq:two-atom-reduction} is
  the equation $\dot x=F(\beta x)-x$ of the proof of Theorem~\ref{thm:composition}, with the initial
  value $\langle x_0,e\rangle\sim\N(0,1)$ under $\pi_0$. So, for $B\neq0$,
  Theorem~\ref{thm:composition}(a)--(c) hold for any two atoms, with the endpoints $-1,0,1$ replaced by
  $a_2,z,a_1$ and an initial set $I$ of the line replaced by the slab $\{x_0:\langle x_0,e\rangle\in I\}$,
  and the probability of $z$ is the one-dimensional one, whatever $r$ and $d$.
\end{enumerate}
\end{remark}
\begin{proof}[Proof of Remark~\ref{rem:two-atom-reduction}]
\pfstep{Step 1 (the posterior mean lies on the line).} Since $a_{1,2}=z\pm re$,
\[
|x-ta_2|^2-|x-ta_1|^2=|u+tre|^2-|u-tre|^2=4trq ,
\]
so the prior $p_n$ has posterior log-odds $2B_n+4trq/(2\eps^2)=2(B_n+r\beta q)$ for $a_1$ against $a_2$,
and posterior mean $z+r\tanh(r\beta q+B_n)\,e$. Hence $\bar m=\sum_nc_nm_{p_n}=z+rF(r\beta q)\,e$.

\pfstep{Step 2 (the normal part and the profile).} In the time $\tau$, $\dot x=\bar m-x$ and
$\dot t=\eps$, so
\[
\dot u=\bar m-x-\eps z=(\bar m-z)-u=rF(r\beta q)\,e-u .
\]
Applying $P^\perp$ gives $\frac{d}{d\tau}P^\perp u=-P^\perp u$, and $u=x_0$ at $\tau=0$, so
$P^\perp u=e^{-\tau}P^\perp x_0=\eps P^\perp x_0$. Taking the inner product with $e$ gives
$\dot q=rF(r\beta q)-q$, which is \eqref{eq:two-atom-reduction} for $\tilde q=q/r$, since
$r\beta q=r^2\beta\tilde q$.

\pfstep{Step 3 (endpoints).} $x-z=u-\eps z=r\tilde q\,e+\eps P^\perp x_0-\eps z$, and the last two
terms tend to $0$. So $x\to z+r\lim\tilde q\,e$ whenever $\tilde q$ converges, which gives the last
sentence of (i).

\pfstep{Step 4 (part (ii)).} With $K_h(v)\propto e^{-|v|^2/2h^2}$ and $\bar y\pm u_0$ the two queries,
\[
\log\frac{K_h(\bar y\pm u_0-y^1)}{K_h(\bar y\pm u_0-y^2)}
=\frac{|\bar y\pm u_0-y^2|^2-|\bar y\pm u_0-y^1|^2}{2h^2}
=\pm\frac{\langle u_0,y^1-y^2\rangle}{h^2}=\pm2B,
\]
because $|v-y^2|^2-|v-y^1|^2=2\langle v-\bar y,y^1-y^2\rangle$. The unconditional prior has $B_u=0$, and the
coefficients are $(\tfrac{1+w}2,\tfrac{1+w}2,-w)$, so $F=F_w$; $F_w$ is even in $B$.

\pfstep{Step 5 (part (iii)).} Put $\sigma=t/\eps=e^\tau-1$ and $y=\tilde q/\eps$. Since
$\beta=t/\eps^2$, $r^2\beta\tilde q=r^2\sigma y$, and \eqref{eq:two-atom-reduction} gives
$dy/d\tau=e^\tau F(r^2\sigma y)$, that is $dy/d\sigma=F(r^2\sigma y)$, with $y=\langle x_0,e\rangle/r$ at
$\sigma=0$. With $s=r\sigma=rt/\eps$ and $Y=ry$, which equals $q/\eps=\langle x-tz,e\rangle/\eps$, this is
$dY/ds=F(sY)$ with $Y(0)=\langle x_0,e\rangle$, and $\tilde q=\eps y=Y/(r(1+\sigma))=Y/(r+s)$. As $F$ is
bounded, $|Y(s)|\le|Y(0)|+s\sup|F|$, so $Y/(r+s)-Y/s\to0$, and $\lim\tilde q=\lim_{s\to\infty}Y(s)/s$
whenever either limit exists. The right side is a function of $\langle x_0,e\rangle$ alone, the same for
every $r$. For $r=1$, \eqref{eq:two-atom-reduction} is the scalar equation of Step~3 of the proof of
Theorem~\ref{thm:composition}, and under $\pi_0=\N(0,I_d)$ the initial value $\langle x_0,e\rangle$ is
$\N(0,1)$; Step 3 above translates its limits. Convergence (Step~3) follows from
Lemma~\ref{lem:signedconv} applied to the field in $\R^d$, and the flow of the scalar equation
preserves order. The open initial set of (a) and (c) is a slab, open with positive Gaussian mass,
and the exceptional set of (b) is the hyperplane $\{\langle x_0,e\rangle=0\}$.
\end{proof}
The same scalar reduction underlies Example~\ref{ex:hyperplane} ($F=\tanh$, one uniform prior) and the
positive control of Appendix~\ref{app:intervention-protocol} ($r=1$). A numerical check of the
algebra, \texttt{two\_atom\_reduction\_check.py}, takes random pairs in $d=8$ with labels in $\R^3$, one
with $r=1.99$ and one with $r=1$, at $w/w_c\in\{0.5,1.1,2,5\}$: the identity
$\bar m-x-\eps z=rF_w(r\beta q)e-u$ holds at $400$ random points per strength with $t\le1-10^{-4}$ to
relative error $1.6\times10^{-7}$ (the rounding of the logits at $\eps^2=10^{-8}$), and $12$ full
trajectories per strength (LSODA, relative tolerance $10^{-11}$) satisfy $P^\perp u=\eps P^\perp x_0$ to
$2.2\times10^{-10}$ and follow \eqref{eq:two-atom-reduction} to $3.2\times10^{-10}$ up to $\tau=6$.

\subsection{Spectral classification}
\label{apx:pf-spectral}

Throughout, $z$, $S$ and $L$ are as in Section~\ref{sec:spectral}; $P_L,P_{L^\perp}$ are the
orthogonal projections, $m=\dim L\ge1$, $n=d-m$, and the field is
$\sum_kc_kv_{p_k}$ with finitely many $p_k\in\Ppos$ and constants $\sum_kc_k=1$. By
Lemma~\ref{lem:signedconv} its trajectories exist, are unique and converge, and the flow maps
between times below $1$ are $C^1$ diffeomorphisms. Since $a_j-z\in L$ for every $a_j\in S$,
\[
P_{L^\perp}a_j=P_{L^\perp}z\quad\forall a_j\in S,\qquad
M(\xi)-z=\sum_kc_k\E_{\pi_k(\xi)}[a-z]\in L .
\]
The assumption $z\in\operatorname{aff}S$ makes $L$ the direction space of $\operatorname{aff}S$;
without it $M(\xi)=z$ would have no solution.

\paragraph{Coordinates.} For $t>0$ set
\[
\xi=\beta P_L(x-tz)\in L,\qquad \eta=P_{L^\perp}(x-z).
\]
Then $P_Lx=tP_Lz+\beta^{-1}\xi$ and $P_{L^\perp}x=P_{L^\perp}z+\eta$, that is,
\[
x=tz+\beta^{-1}\xi+\eps P_{L^\perp}z+\eta,\qquad x-z=\beta^{-1}\xi-\eps P_Lz+\eta .
\]
Introduce the fast time $\tilde\tau$ with $d\tilde\tau/d\tau=\beta$. Since $\beta=te^{2\tau}$ and
$t=1-e^{-\tau}$,
\[
\frac{d\beta}{d\tau}=2e^{2\tau}-e^\tau=\beta\,\frac{1+t}{t}.
\]
Using
\[
\frac{dx}{d\tau}=\bar m-x,\qquad \frac{dt}{d\tau}=\eps,\qquad P_L(x+\eps z)=P_Lz+\beta^{-1}\xi,
\]
we obtain
\begin{align*}
\frac{d\xi}{d\tau}
&=\frac{1}{\beta}\frac{d\beta}{d\tau}\,\xi+\beta P_L\Bigl(\frac{dx}{d\tau}-\eps z\Bigr)
=\frac{1+t}{t}\,\xi+\beta P_L(\bar m-z)-\beta P_L(x+\eps z-z)\\
&=\frac{1+t}{t}\,\xi+\beta P_L(\bar m-z)-\xi
=\frac{\xi}{t}+\beta P_L(\bar m-z).
\end{align*}
Dividing by $\beta$ and using $1/(t\beta)=\eps^2/t^2$,
\[
\frac{d\xi}{d\tilde\tau}=\frac{\eps^2}{t^2}\,\xi+P_L(\bar m-z),\qquad
\frac{d\eta}{d\tau}=P_{L^\perp}(\bar m-x)=P_{L^\perp}(\bar m-z)-\eta .
\]
Set $G=M-z$. Since $M(\xi)-z\in L$, we have $P_L(\bar m-z)=G(\xi)+P_L(\bar m-M(\xi))$. Hence
\begin{equation}
\frac{d\xi}{d\tilde\tau}=G(\xi)+\mathcal R,\qquad
\frac{d\eta}{d\tau}=-\eta+\mathcal E,\qquad
\mathcal R=\frac{\eps^2}{t^2}\xi+P_L(\bar m-M(\xi)),\quad \mathcal E=P_{L^\perp}(\bar m-z),
\label{eq:pf:spec:blowup}
\end{equation}
where $\bar m=\sum_kc_km_{p_k}$ is evaluated at $x$. Since $\beta=e^{2\tau}-e^\tau$,
\[
\tilde\tau=\tfrac12e^{2\tau}-e^\tau+O(1),\qquad\text{so}\qquad \tilde\tau\sim\beta/2 .
\]

\thmspectral*
\placeblock{sketchspectral}
\placeblock{spectralafter}
\begin{proof}[Proof of Theorem~\ref{thm:spectral}(a)--(c)]
\pfstep{Setup.} The coordinates $\xi,\eta$, the fast time $\tilde\tau$, the map $G=M-z$ and the
remainders $\mathcal R,\mathcal E$ are those of \eqref{eq:pf:spec:blowup}. For a prior $p$,
$q_{p,j}$ is its posterior weight of $a_j$ at the point $x$ above, and for $a_j\notin S$, $a_i\in S$,
\[
\delta_j=|a_j-z|^2-|a_i-z|^2>0 .
\]
Steps 1--3 control the off-tie atoms, Step 4 is a Lyapunov--Perron graph theorem, Steps 5--7 prove
(a) and (b), and Steps 8--10 prove (c).

\pfstep{Step 1 (off-tie logits; the posterior conditioned on $S$ is $\pi(\xi)$).} For every
prior $p$, $a_j\notin S$ and $a_i\in S$,
\begin{equation}
\log\frac{q_{p,j}}{q_{p,i}}=\log\frac{p_j}{p_i}-\frac{\beta t}2\delta_j
+\beta\big\langle\eps P_{L^\perp}z+\eta,\,a_j-a_i\big\rangle+\langle\xi,a_j-a_i\rangle,
\label{eq:pd-logit}
\end{equation}
and for $a_i,a_{i'}\in S$ the logit difference is $\log(p_i/p_{i'})+\langle\xi,a_i-a_{i'}\rangle$,
so the posterior conditioned on $S$ is exactly $\pi(\xi)$.

Set $u=x-tz=\beta^{-1}\xi+\eps P_{L^\perp}z+\eta$, so that $x=tz+u$. Then
\[
|x-ta_j|^2-|x-ta_i|^2=|u-t(a_j-z)|^2-|u-t(a_i-z)|^2=t^2\delta_j-2t\langle u,a_j-a_i\rangle .
\]
Since $q_{p,j}\propto p_j\exp(-|x-ta_j|^2/2\eps^2)$, $t^2/\eps^2=\beta t$ and $t/\eps^2=\beta$,
\begin{align*}
\log\frac{q_{p,j}}{q_{p,i}}
&=\log\frac{p_j}{p_i}-\frac{t^2\delta_j}{2\eps^2}+\frac{t}{\eps^2}\langle u,a_j-a_i\rangle
=\log\frac{p_j}{p_i}-\frac{\beta t}{2}\delta_j+\beta\langle u,a_j-a_i\rangle\\
&=\log\frac{p_j}{p_i}-\frac{\beta t}2\delta_j
+\beta\bigl\langle\eps P_{L^\perp}z+\eta,\,a_j-a_i\bigr\rangle+\langle\xi,a_j-a_i\rangle ,
\end{align*}
which is \eqref{eq:pd-logit}. For $a_i,a_{i'}\in S$ the vector $a_i-a_{i'}$ lies in $L$, hence is
orthogonal to $\eps P_{L^\perp}z+\eta$, and the gap $|a_i-z|^2-|a_{i'}-z|^2$ vanishes. So the logit
difference is $\log(p_i/p_{i'})+\langle\xi,a_i-a_{i'}\rangle$, and the posterior conditioned on $S$
is $\pi(\xi)$.

\pfstep{Step 2 (on compacts the off-$S$ mass is $O(e^{-c\beta})$ and $\mathcal R,\mathcal E\to0$ in $C^1$).}
For every compact $K\subset L$ there are $r,c>0$ and $\tau_0$ such that, for $\xi\in K$,
$|\eta|\le r$ and $\tau\ge\tau_0$, the posterior mass off $S$ is $O(e^{-c\beta})$, its first and
second derivatives in $(\xi,\eta)$ are $O(\beta^2e^{-c\beta})$, and therefore
$\mathcal R,\mathcal E\to0$ in $C^1$ with derivatives uniformly Lipschitz.

\emph{The case $S=A$.} If $S=A$, as for the simplex and box configurations of
Section~\ref{sec:intervention-tests}, there are no off-tie atoms: the posterior of each prior is
$\pi_k(\xi)$, so
\[
\bar m=M(\xi),\qquad \mathcal R=\frac{\eps^2}{t^2}\,\xi,\qquad \mathcal E=P_{L^\perp}(M(\xi)-z)=0 .
\]
The off-$S$ mass then vanishes identically, $\mathcal R$ has derivative $(\eps^2/t^2)I\to0$, and along
a trajectory with $x_t\to z$, $(\eps^2/t^2)\xi=o(\eps^2\beta)=o(1)$. So the claims of this step and
of Step 3 hold without the quantities below. Assume from now on that $S\subsetneq A$.

\emph{The case $S\subsetneq A$.} Over the finitely many priors set
\[
D_A=\max_{j,i}|a_j-a_i|,\qquad \delta_{\min}=\min_{a_j\notin S}\delta_j,\qquad
\Lambda=\max_{j,i}|\log(p_j/p_i)| .
\]
Choose $r$ with $r D_A\le\delta_{\min}/8$, and then $\tau_0$ so large that, for $\tau\ge\tau_0$,
\[
t\ge\tfrac12,\qquad \eps|P_{L^\perp}z|D_A\le\delta_{\min}/16 .
\]
For $\xi\in K$, $|\eta|\le r$, $\tau\ge\tau_0$, $a_j\notin S$ and $a_i\in S$, \eqref{eq:pd-logit} gives
\[
\log\frac{q_{p,j}}{q_{p,i}}
\le\Lambda-\frac{\beta}{4}\delta_{\min}+\beta\Bigl(\frac{\delta_{\min}}{16}+\frac{\delta_{\min}}{8}\Bigr)
+D_A\max_K|\xi|
=\Lambda+D_A\max_K|\xi|-\frac{\beta}{16}\delta_{\min}.
\]
The posterior mass off $S$ is at most $\sum_{a_j\notin S}q_{p,j}/q_{p,i}$, hence, with
$c=\delta_{\min}/16$,
\[
\sum_{a_j\notin S}q_{p,j}\le N\exp\bigl(\Lambda+D_A\max_K|\xi|\bigr)e^{-\beta\delta_{\min}/16}=O(e^{-c\beta}).
\]
The logits are affine in $(\xi,\eta)$, with $\eta$-gradients $\beta(a_j-a_i)$ and $\xi$-gradients
$a_j-a_i$. Each derivative of a softmax weight is that weight times a combination of logit
gradients, so the first and second derivatives of the off-$S$ weights are $O(\beta e^{-c\beta})$
and $O(\beta^2e^{-c\beta})$.

Write $\bar q_k=\sum_{a_j\notin S}q_{p_k,j}$. The restricted means have $P_{L^\perp}$-component
$P_{L^\perp}z$, and $\sum_kc_k=1$. Using $\sum_{a_j\in S}q_{p_k,j}a_j=(1-\bar q_k)\E_{\pi_k(\xi)}[a]$
and $P_{L^\perp}M(\xi)=P_{L^\perp}z$,
\begin{align*}
\bar m-M(\xi)
&=\sum_kc_k\Bigl(\sum_{a_j\in S}q_{p_k,j}a_j+\sum_{a_j\notin S}q_{p_k,j}a_j
-\E_{\pi_k(\xi)}[a]\Bigr)
\iclrbr=\sum_kc_k\Bigl(\sum_{a_j\notin S}q_{p_k,j}a_j-\bar q_k\,\E_{\pi_k(\xi)}[a]\Bigr),\\
\mathcal E&=P_{L^\perp}\bigl(\bar m-M(\xi)\bigr).
\end{align*}
Both $P_L(\bar m-M(\xi))$ and $\mathcal E$ thus consist only of off-$S$ contributions and are
$O(e^{-c\beta})$ with first and second derivatives $O(\beta^2e^{-c\beta})$. The remaining term
$(\eps^2/t^2)\xi$ of $\mathcal R$ has derivative $(\eps^2/t^2)I\to0$. Hence $\mathcal R,\mathcal E\to0$
in $C^1$ on $K\times\{|\eta|\le r\}$, with derivatives uniformly Lipschitz.

\pfstep{Step 3 (along a trajectory with $x_t\to z$ the off-$S$ mass is $O(e^{-c\beta})$ and $\mathcal R\to0$).}
No bound on $\xi$ is needed. For $S=A$ this was shown in Step 2; let $S\subsetneq A$. Along such a
trajectory $\beta\eps=t/\eps$ and
\[
\eta\to0,\qquad \xi/\beta=P_L(x-tz)\to0,\qquad \beta\eps/\beta=\eps\to0,
\]
so the last two terms of \eqref{eq:pd-logit} are $o(\beta)$, and
\[
\log\frac{q_{p,j}}{q_{p,i}}\le\Lambda-\frac{\beta t}{2}\delta_{\min}+o(\beta).
\]
The off-$S$ mass is therefore $O(e^{-c\beta})$ without any bound on $\xi$. Then
$P_L(\bar m-M(\xi))\to0$ by the decomposition of Step 2, and $(\eps^2/t^2)\xi=o(\eps^2\beta)=o(1)$
because $\eps^2\beta=t$. Hence $\mathcal R\to0$.

\pfstep{Step 4 (Lyapunov--Perron graph).} \emph{Claim.} Let $\Gamma$ be symmetric and
invertible on $L$ with $n_+$ positive eigenvalues and least eigenvalue modulus $\lambda_0>0$, and let
$\beta>0$ with $\int^\infty\beta\,d\tau=\infty$. Consider near $(0,0)\in L\times\R^n$
\begin{equation}
\dot y=\beta(\tau)\{\Gamma y+f(y,\eta,\tau)\},\qquad \dot\eta=-\eta+g(y,\eta,\tau),
\label{eq:pd-lp}
\end{equation}
with $f,g$ continuous, $C^1$ in $(y,\eta)$ with derivatives uniformly continuous uniformly in
$\tau$, and $f(0,0,\tau),g(0,0,\tau)\to0$. Suppose that for every $\delta>0$ there are
$\varrho_\delta>0$ and $T_\delta$ with
\[
|D_{(y,\eta)}f|+|D_{(y,\eta)}g|\le\delta\quad\text{on }
\{|y|,|\eta|\le\varrho_\delta\}\times[T_\delta,\infty).
\]
Then there are $\varrho>0$ and $T$ such that, for every $T'\ge T$, the states at time $T'$ in the
$\varrho$-ball whose trajectories stay in it and converge to $(0,0)$ lie on a Lipschitz graph of
codimension $n_+$ over the stable and normal coordinates, and every state on this graph close
enough to $(0,0)$ has such a trajectory. In particular, if $n_+=0$, every state close enough to
$(0,0)$ does.

\emph{Kernel bounds.} Split $L=L^s\oplus L^u$ into the negative and positive eigenspaces of
$\Gamma$, with projections $P_s,P_u$ and restrictions $\Gamma_s,\Gamma_u$, and use the norm
$\max\{|y_s|,|y_u|,|\eta|\}$. Since $\Gamma_s\preceq-\lambda_0$ and $\Gamma_u\succeq \lambda_0$,
\[
\bigl|e^{\Gamma_s\int_s^{\hat\tau}\beta}\bigr|\le e^{-\lambda_0\int_s^{\hat\tau}\beta}\quad(\hat\tau\ge s),\qquad
\bigl|e^{-\Gamma_u\int_{\hat\tau}^s\beta}\bigr|\le e^{-\lambda_0\int_{\hat\tau}^s\beta}\quad(\hat\tau\le s).
\]
Since $\frac{d}{ds}e^{-\lambda_0\int_s^{\hat\tau}\beta}=\lambda_0\beta(s)e^{-\lambda_0\int_s^{\hat\tau}\beta}$ and $\int^\infty\beta=\infty$,
\begin{align*}
\int_T^{\hat\tau}e^{-\lambda_0\int_s^{\hat\tau}\beta}\beta(s)\,ds&=\frac{1-e^{-\lambda_0\int_T^{\hat\tau}\beta}}{\lambda_0}\le \lambda_0^{-1},\qquad
\int_{\hat\tau}^\infty e^{-\lambda_0\int_{\hat\tau}^s\beta}\beta(s)\,ds=\lambda_0^{-1},\iclrqbr
\int_T^{\hat\tau}e^{-(\hat\tau-s)}\,ds\le1 .
\end{align*}

\emph{Constants and cutoff.}
Put
\[
K_0=\max\{\lambda_0^{-1},1\},
\qquad
\|(y,\eta)\|_*=\max\{|y_s|,|y_u|,|\eta|\}.
\]
Let \(C_N\ge1\) be a fixed norm-equivalence constant accounting for
the projections and the use of this max norm. It depends only on
the splitting and the chosen norms, not on \(\delta,\varrho\), or \(T\).

Choose a smooth cutoff \(\chi(y/\varrho,\eta/\varrho)\), equal to
one on the \(\varrho/2\)-ball and supported in the \(\varrho\)-ball,
and put
\[
C_\chi=\sup\|D\chi\|,\qquad C_{\mathrm{cut}}=1+2C_\chi.
\]
All derivative norms here are understood with respect to the
corresponding fixed product norms.

Choose \(\delta>0\) once and for all so that
\[
\boxed{
\delta\le
\frac{1}{16C_N C_{\mathrm{cut}}K_0}.
}
\]
Now take \(\varrho=\varrho_{\delta/C_N}/C_N\) from the hypothesis and
increase \(T\ge T_{\delta/C_N}\), if necessary, so that
\[
\sup_{\tau\ge T}
\bigl(|f(0,0,\tau)|+|g(0,0,\tau)|\bigr)
\le\delta\varrho.
\]
These choices are fixed for every starting time \(T'\ge T\).
Taking \(C_N\ge2\), as we may, the \(\|\cdot\|_*\)-ball of radius \(\varrho\) lies in
\(\{|y|,|\eta|\le\varrho_{\delta/C_N}\}\), and there the derivatives of \(f,g\) with respect to
\(\|\cdot\|_*\) are at most \(\delta\), because \(|(y,\eta)|\le\sqrt3\,\|(y,\eta)\|_*\).

Write \(\widehat f=\chi f\) and \(\widehat g=\chi g\).
On the \(\varrho\)-ball,
\[
|f(y,\eta,\tau)|
\le |f(0,0,\tau)|+\delta\|(y,\eta)\|_*
\le 2\delta\varrho,
\]
and likewise for \(g\). The product rule therefore gives
\[
\begin{aligned}
\|D\widehat f\|
&\le \|Df\|+\bigl\|D[\chi(\cdot/\varrho)]\bigr\|\,|f|\\
&\le \delta+C_\chi\varrho^{-1}\cdot2\delta\varrho
=C_{\mathrm{cut}}\delta,
\end{aligned}
\]
and the same estimate holds for \(\widehat g\).
Thus the cut-off nonlinearities are globally Lipschitz
with constant \(C_{\mathrm{cut}}\delta\).

\emph{The Lyapunov--Perron map is a contraction.}
For $(s_0,\eta_0)$ in the stable and normal coordinates, consider
\begin{align*}
y_s(\hat\tau)
&=e^{\Gamma_s\int_{T'}^{\hat\tau}\beta}s_0
+\int_{T'}^{\hat\tau}
 e^{\Gamma_s\int_s^{\hat\tau}\beta}\beta(s)P_s\widehat f\,ds,\\
y_u(\hat\tau)
&=-\int_{\hat\tau}^\infty
 e^{-\Gamma_u\int_{\hat\tau}^s\beta}
 \beta(s)P_u\widehat f\,ds,\\
\eta(\hat\tau)
&=e^{-(\hat\tau-T')}\eta_0
+\int_{T'}^{\hat\tau}
 e^{-(\hat\tau-s)}\widehat g\,ds,
\end{align*}
where the nonlinearities are evaluated along
$(y(s),\eta(s),s)$.

By the kernel bounds, the map sends the bounded continuous
functions on $[T',\infty)$ tending to zero into themselves.
Indeed, the contribution of any fixed initial time interval
vanishes as $\hat\tau\to\infty$, while the remaining tail is
controlled by the supremum of the forcing on that tail.

If two inputs have sup-distance $\Delta$, their outputs have
distance at most
\[
q\Delta,\qquad
q=C_N C_{\mathrm{cut}}\delta K_0
\le\frac1{16}<1.
\]
Thus the Lyapunov--Perron map is a contraction.

Its fixed point satisfies
\[
\|(y,\eta)\|_\infty
\le |s_0|+|\eta_0|+2C_NK_0\delta\varrho.
\]
Since the choice of $\delta$ gives
\[
2C_NK_0\delta\varrho
\le\frac{\varrho}{8C_{\mathrm{cut}}}
\le\frac{\varrho}{8},
\]
for $|s_0|+|\eta_0|\le\varrho/4$ the fixed point has size at most
$3\varrho/8<\varrho/2$.
Consequently the cutoff is inactive and the fixed point solves
the original system.

\emph{Every decaying solution is a fixed point.} A solution that stays in the $\varrho/2$-ball and
tends to zero satisfies these equations: variation of constants gives the stable and normal ones,
and on $L^u$,
\[
y_u(\hat\tau)=e^{-\Gamma_u\int_{\hat\tau}^{\bar T}\beta}y_u(\bar T)-\int_{\hat\tau}^{\bar T}e^{-\Gamma_u\int_{\hat\tau}^s\beta}\beta P_uf\,ds ;
\]
letting $\bar T\to\infty$, boundedness forces the terminal term to vanish. The decaying set is therefore
the graph of $y_u(T')=\Upsilon_{T'}(s_0,\eta_0)$, of codimension $\dim L^u=n_+$.

\emph{The graph is Lipschitz.}
The data $(s_0,\eta_0)$ enter the Lyapunov--Perron map only through
the homogeneous terms
\[
e^{\Gamma_s\int_{T'}^{\hat\tau}\beta}s_0,
\qquad
e^{-(\hat\tau-T')}\eta_0.
\]
Their difference in sup-norm is bounded by
\[
C_N\max\{|s_0-s_0'|,|\eta_0-\eta_0'|\}.
\]
The contraction estimate therefore implies that the corresponding
fixed points differ by at most
\[
\frac{C_N}{1-q}
\max\{|s_0-s_0'|,|\eta_0-\eta_0'|\}.
\]
In particular, the graph
$y_u(T')=\Upsilon_{T'}(s_0,\eta_0)$ satisfies
\[
|\Upsilon_{T'}(s_0,\eta_0)
-\Upsilon_{T'}(s_0',\eta_0')|
\le
\frac{C_N}{1-q}
\max\{|s_0-s_0'|,|\eta_0-\eta_0'|\}.
\]
Its codimension is $\dim L^u=n_+$.
This proves the claim with $\varrho/2$ in place of $\varrho$. (The graph is in fact $C^1$ by the
standard theory of invariant manifolds, but only the Lipschitz property is used below.)

\pfstep{Step 5 (near a hyperbolic profile the system has the form \eqref{eq:pd-lp}).} Set
$y=\xi-\xi_\star$ and write $G(\xi_\star+y)=\Gamma(\xi_\star)y+Q(y)$ with $Q(0)=DQ(0)=0$.
Multiplying the first equation of \eqref{eq:pf:spec:blowup} by $d\tilde\tau/d\tau=\beta$ gives, in
the time $\tau$,
\[
\frac{dy}{d\tau}=\beta\bigl\{\Gamma(\xi_\star)y+Q(y)+\mathcal R(\xi_\star+y,\eta,\tau)\bigr\},\qquad
\frac{d\eta}{d\tau}=-\eta+\mathcal E(\xi_\star+y,\eta,\tau).
\]
This is \eqref{eq:pd-lp} with
\[
f=Q+\mathcal R(\xi_\star+\cdot),\qquad g=\mathcal E(\xi_\star+\cdot).
\]
The hypotheses of Step 4 hold. To see the required derivative
bound explicitly, fix $\delta>0$ and choose $r_y>0$ so small that
\[
\sup_{|y|\le r_y}\|DQ(y)\|\le\frac{\delta}{3}.
\]
Apply Step 2 on the compact set
$K=\overline B_L(\xi_\star,r_y)$.
It gives $r_\eta>0$, $c>0$, and $C_K<\infty$ such that,
for sufficiently large $\tau$, on
$K\times\{|\eta|\le r_\eta\}$,
\[
\|D_{(\xi,\eta)}\mathcal R\|
+\|D_{(\xi,\eta)}\mathcal E\|
\le C_K\bigl(\beta^{-1}+\beta^2e^{-c\beta}\bigr)
\longrightarrow0.
\]
Here $\beta^{-1}$ controls the derivative of
$(\eps^2/t^2)\xi$, since
$\eps^2/t^2=1/(t\beta)$ and $t\ge1/2$ for large $\tau$.
The exponential term controls the derivatives of the off-$S$
contributions; the second-derivative estimate
$O(\beta^2e^{-c\beta})$ from Step 2 also gives uniform
Lipschitz bounds for these first derivatives.

Now set $\varrho_\delta=\min\{r_y,r_\eta\}$ and choose
$T_\delta$ large enough that
\[
C_K\bigl(\beta^{-1}+\beta^2e^{-c\beta}\bigr)
\le\frac{\delta}{3}
\qquad(\tau\ge T_\delta).
\]
Since
\[
f=Q+\mathcal R(\xi_\star+\cdot),
\qquad
g=\mathcal E(\xi_\star+\cdot),
\]
we obtain, on the required neighbourhood,
\[
\begin{aligned}
\|D_{(y,\eta)}f\|
+\|D_{(y,\eta)}g\|
&\le \|DQ(y)\|
+\|D\mathcal R\|+\|D\mathcal E\|\\
&\le \frac{2\delta}{3}
\le\delta.
\end{aligned}
\]
In particular, the coupling derivative satisfies
\[
\sup_{|y|,|\eta|\le\varrho_\delta}
\|D_\eta f(y,\eta,\tau)\|
\le
\sup_{K\times\{|\eta|\le r_\eta\}}
\|D_\eta\mathcal R\|
\le\frac{\delta}{3},
\qquad \tau\ge T_\delta.
\]
Moreover, Step 2 gives uniform continuity of the derivatives,
and
$f(0,0,\tau),g(0,0,\tau)\to0$.
Thus all hypotheses of Step 4 are satisfied.

Since $x-z=\beta^{-1}\xi-\eps P_Lz+\eta$, a trajectory with
$(y,\eta)\to0$ has $x_t\to z$, and the profile basin consists exactly of the initial points whose
$(y,\eta)$ tend to $0$.

\pfstep{Step 6 (part (a): $\Gamma(\xi_\star)\prec0$ $\Rightarrow$ the basin contains a nonempty open set).}
If $\Gamma(\xi_\star)\prec0$, then $n_+=0$, and by Step 4 every sufficiently small $(y,\eta)$ at
time $T$ converges to $0$. Pulling this open set back by the flow from time $0$ to $T$ and the affine
map $x\mapsto(\xi,\eta)$ gives a nonempty open set of initial points, of positive
$\pi_0$-probability.

\pfstep{Step 7 (part (b): a positive eigenvalue $\Rightarrow$ the basin is null).} If
$n_+\ge1$, every trajectory of the basin lies in the $\varrho$-ball from some integer time $T'\ge T$
on, hence on the graph of Step 4 at that time. The basin is thus contained in a countable union of
preimages of Lipschitz graphs of positive codimension. Such graphs are null by Fubini, and the
$C^1$ flow diffeomorphisms and the affine coordinate map preserve null sets.

\pfstep{Step 8 (part (c): $|G|$ is bounded below at infinity, and there are finitely many profiles).}
Let $b_j=P_La_j$ for $a_j\in S$. Since $z\in\operatorname{aff}S$,
$\operatorname{aff}\{b_j\}=P_Lz+L$, so a unit vector $v\in L$ is not constant on $\{b_j\}$, and the
set $F(v)$ of maximisers of $\langle v,b_j\rangle$ spans a proper face. Let $|\xi_n|\to\infty$ with
$\xi_n/|\xi_n|\to v$. For $a_j$ with $b_j\notin F(v)$ and $a_i$ with $b_i\in F(v)$,
\[
\log\frac{\pi_k(\xi_n)_j}{\pi_k(\xi_n)_i}=\log\frac{p_{k,j}}{p_{k,i}}
+|\xi_n|\Bigl(\Bigl\langle\frac{\xi_n}{|\xi_n|},b_j-b_i\Bigr\rangle\Bigr)\longrightarrow-\infty,
\]
because the inner product tends to $\langle v,b_j-b_i\rangle<0$; here
$\langle\xi,a_j\rangle=\langle\xi,b_j\rangle$ as $\xi\in L$. Hence the weights $\pi_k(\xi_n)$ vanish
off $F(v)$. As in the last part of the proof of Lemma~\ref{lem:signedconv}, every cluster point of
\[
P_LM(\xi_n)=\sum_kc_k\E_{\pi_k(\xi_n)}[b]
\]
lies in $\operatorname{aff}F(v)$, even with signed $c_k$ summing to one. Since $G=P_LM-P_Lz$, there
are finitely many faces, and every sequence with $|\xi_n|\to\infty$ has a subsequence along which
$\xi_n/|\xi_n|$ converges,
\begin{equation}
\liminf_{|\xi|\to\infty}|G(\xi)|\ \ge\ \min_F\dist\big(P_Lz,\operatorname{aff}F\big)=:2\delta_0>0 ,
\label{eq:pf:spec:escape}
\end{equation}
where the minimum runs over the proper faces of $\operatorname{conv}P_LS$ and is positive by
hypothesis. In particular all profiles lie in a ball. They are the zeros of the continuous map $G$,
a closed set, and each is isolated because it is hyperbolic. A bounded closed set of isolated
points is finite, so there are finitely many profiles.

\pfstep{Step 9 (part (c): along a trajectory with $x_t\to z$, $\xi$ stays bounded).} Set
\[
\Psi(\xi)=\sum_kc_k\log\sum_{a_j\in S}p_{k,j}e^{\langle\xi,a_j\rangle}-\langle\xi,z\rangle .
\]
The gradient of a log-sum-exp is the tilted mean, so
\[
\nabla_L\Psi=\sum_kc_k\E_{\pi_k(\xi)}[P_La]-P_Lz=G .
\]
Moreover $G$ is bounded, and $|\Psi(\xi)|\le C(1+|\xi|)$ because each log-sum-exp lies between
$\min_j\langle\xi,a_j\rangle+\log\min_jp_{k,j}$ and $\max_j\langle\xi,a_j\rangle$.

Take a trajectory with $x_t\to z$. By Step 3, $\mathcal R\to0$, so $d\xi/d\tilde\tau$ is bounded by
some $K_v$ after some $\tilde\tau_1$; and $\xi/\tilde\tau\to0$ because $\xi=o(\beta)$ and
$\tilde\tau\sim\beta/2$. By \eqref{eq:pf:spec:escape} there is $R_0$ with $|G|\ge\delta_0$ outside
$B_{R_0}$. Enlarging $\tilde\tau_1$, $|\mathcal R|\le\delta_0/2$ for $\tilde\tau\ge\tilde\tau_1$, and
then
\[
\frac{d}{d\tilde\tau}\Psi(\xi)=\langle G,\,G+\mathcal R\rangle\ \ge\ |G|^2-|G||\mathcal R|
\ \ge\ \tfrac12|G|^2\ \ge\ c_0:=\tfrac12\delta_0^2
\quad\text{whenever }|\xi|\ge R_0 .
\]
Let $\overline B$ be the closed ball of radius $\max\{R_0,|\xi(\tilde\tau_1)|\}$. An excursion
outside $B_{R_0}$ after $\tilde\tau_1$ that begins on $\partial B_{R_0}$, or at $\xi(\tilde\tau_1)$,
and returns to $\partial B_{R_0}$ increases $\Psi$ at rate at least $c_0$. So it lasts at most
$(\max_{\overline B}\Psi-\min_{\overline B}\Psi)/c_0$ and, at speed at most $K_v$, reaches at most a
bounded distance. If $\xi$ were unbounded it would therefore stay outside $B_{R_0}$ from some time
on, and then
\[
\Psi(\xi(\tilde\tau))\ge c_0\tilde\tau-O(1),\qquad\text{contradicting}\qquad
|\Psi(\xi)|\le C(1+|\xi|)=o(\tilde\tau).
\]
So $\xi$ is bounded.

\pfstep{Step 10 (part (c): $\xi$ converges to a profile).} Since $\xi$ is bounded,
$\mathcal R=O(\eps^2)+O(e^{-c\beta})=O(\beta^{-1})+O(e^{-c\beta})$, and
\[
\int^\infty|\mathcal R|^2\,d\tilde\tau=\int^\infty|\mathcal R|^2\beta\,d\tau
\le C\int^\infty\bigl(\beta^{-1}+\beta e^{-2c\beta}\bigr)\,d\tau<\infty .
\]
Since
\[
\frac{d}{d\tilde\tau}\Psi\ge|G|^2-|G||\mathcal R|\ge\tfrac12|G|^2-\tfrac12|\mathcal R|^2
\]
and $\Psi(\xi)$ is bounded, integration gives $\int^\infty|G(\xi)|^2\,d\tilde\tau<\infty$. As $G$ is
Lipschitz on the bounded region visited and $d\xi/d\tilde\tau$ is bounded,
$\tilde\tau\mapsto|G(\xi(\tilde\tau))|^2$ is uniformly continuous, hence $G(\xi(\tilde\tau))\to0$.
The $\omega$-limit set of $\xi$ is nonempty, compact, connected and, by continuity of $G$,
contained in the finite set of profiles (Step 8). Hence it is one profile $\xi_\star$, and the
trajectory lies in its basin.

\pfstep{Conclusion.} Steps 6 and 7 are (a) and (b). By Steps 8--10, combined with (a) and (b),
the endpoint basin of $z$ is the finite union of the profile basins, which is null if no profile is
a sink and contains an open set otherwise; this is (c).
\end{proof}

\begin{proof}[Proof of Theorem~\ref{thm:spectral}(d)]
\pfstep{Setup.} The guided label average is $\sum_kc_kv_{p_k}$ with coefficients
$(1+w)\lambda_k$ on the conditional priors and $-w$ on the uniform one. Its restricted mean and
derivative are
\[
M_w=(1+w)M_{\mathrm{av}}-wM_{\mathrm u},\qquad \Gamma_w=D_LM_w .
\]

\pfstep{Step 1 ($\xi_\star$ is a profile and $\Gamma_w(\xi_\star)=C_{\mathrm{av}}-wD$).} The
coefficients sum to one, so Theorem~\ref{thm:spectral}(a) applies with $M_w$. Then
$M_w(\xi_\star)=(1+w)z-wz=z$, so $\xi_\star$ is a profile, and
\[
\Gamma_w(\xi_\star)=(1+w)C_{\mathrm{av}}-wC_{\mathrm u}=C_{\mathrm{av}}-w\,(C_{\mathrm u}-C_{\mathrm{av}})
=C_{\mathrm{av}}-wD .
\]

\pfstep{Step 2 ($\Gamma_w(\xi_\star)\prec0$ on $L$ $\iff$ $w>w_c$).} Congruence by $D^{-1/2}$
preserves definiteness, and
\[
D^{-1/2}\Gamma_w(\xi_\star)D^{-1/2}=D^{-1/2}C_{\mathrm{av}}D^{-1/2}-wI_L .
\]
So $\Gamma_w(\xi_\star)\prec0$ on $L$ exactly when $w>w_c$. In that case $\xi_\star$ is hyperbolic,
and part (a) gives positive probability.

\pfstep{Step 3 (two atoms: $w_c=1/\sinh^2B$).} For the two atoms of
Theorem~\ref{thm:composition}, $S=\{-1,1\}$, $z=0$, $L=\R$ and $\xi=\zeta$. The restricted means
are $\tanh(\xi\pm B)$ for the two conditional priors and $\tanh\xi$ for the uniform one, so
$M_{\mathrm{av}}(0)=M_{\mathrm u}(0)=0$ and
\[
C_{\mathrm{av}}=\tfrac12\bigl(\operatorname{sech}^2B+\operatorname{sech}^2(-B)\bigr)=\operatorname{sech}^2B,
\qquad C_{\mathrm u}=1,\qquad D=1-\operatorname{sech}^2B=\tanh^2B .
\]
Hence $w_c=\operatorname{sech}^2B/\tanh^2B=1/\sinh^2B$.

\pfstep{Step 4 (regular simplex: $w_c=(1-m^2)/m^2$).} For a regular simplex of $N$ unit atoms
around $z=0$, $L$ is their span and
\[
\sum_ja_j=0,\qquad \sum_ja_ja_j^\top=\frac{N}{N-1}I_L .
\]
Take the priors $p_{k,j}\propto e^{\kappa\ind\{j=k\}}$, averaged uniformly. At $\xi=0$, using
$\sum_{j\ne k}a_j=-a_k$, the restricted mean of prior $k$ is
\[
\E_{p_k}[a]=\frac{e^\kappa a_k+\sum_{j\ne k}a_j}{e^\kappa +N-1}=\frac{e^\kappa -1}{e^\kappa +N-1}\,a_k=m\,a_k ,
\]
so $M_{\mathrm{av}}(0)=\frac mN\sum_ka_k=0=M_{\mathrm u}(0)$. Moreover
\[
\E_{p_k}[aa^\top]=\frac{(e^\kappa -1)a_ka_k^\top+\frac{N}{N-1}I_L}{e^\kappa +N-1},
\]
and averaging over $k$ with $\frac1N\sum_ka_ka_k^\top=\frac1{N-1}I_L$ gives
\begin{align*}
C_{\mathrm{av}}&=\frac1N\sum_k\Bigl(\E_{p_k}[aa^\top]-m^2a_ka_k^\top\Bigr)
=\frac{1}{e^\kappa +N-1}\Bigl(\frac{e^\kappa -1}{N-1}+\frac{N}{N-1}\Bigr)I_L-\frac{m^2}{N-1}I_L
\iclrbr=\frac{1-m^2}{N-1}\,I_L,\\
C_{\mathrm u}&=\frac1N\sum_ka_ka_k^\top=\frac1{N-1}\,I_L,\qquad D=\frac{m^2}{N-1}\,I_L .
\end{align*}
For $\kappa\ne0$, $m\ne0$ and $D\succ0$, and $w_c=(1-m^2)/m^2$.

\pfstep{Conclusion.} Steps 1 and 2 give the threshold \eqref{eq:wc-matrix} and positive
probability for $w>w_c$; Step 3 gives $w_c=1/\sinh^2B$ for two atoms, and Step 4 the value for the
regular simplex.
\end{proof}

The next remark justifies the statement of Section~\ref{sec:spectral} that nonhyperbolic profiles
are non-generic in the priors.

\begin{remark}[How restrictive the hypotheses of Theorem~\ref{thm:spectral}(c) are]
\label{rem:generic}
The face condition involves only the atoms. Since $a-z\in L$ for $a\in S$, the set
\[
P_LS=P_Lz+(S-z)
\]
is a translate of $S$, and the condition says that $z$ lies in the affine hull of no proper face of
$\operatorname{conv}S$. It holds when $|S|=2$, and whenever $z$ lies in the relative interior of
$\operatorname{conv}S$, because the affine hull of a proper face lies in a supporting hyperplane of
$\operatorname{conv}S$ within $\operatorname{aff}S$; this covers every configuration of
Section~\ref{sec:intervention-tests}.

For fixed coefficients, hyperbolicity holds for almost every prior when at least one prior with a
nonzero coefficient is allowed to vary freely on the open simplex. The measure here is Lebesgue
measure in simplex coordinates. A prescribed family of symmetric or otherwise linked priors can be
contained in an exceptional parameter set. Nonhyperbolic profiles are therefore exceptional in the
priors (in the setting of Theorem~\ref{thm:composition}(a) and~(b) they occur only at $w=w_c$, which
Theorem~\ref{thm:wc} settles in every dataset; asymmetric priors, as in Theorem~\ref{thm:composition}(c), can have them
at other strengths), although what happens at nonhyperbolic
profiles outside Theorem~\ref{thm:wc-null}, and at faces through $z$, remains open in general.
\end{remark}

\begin{proof}[Argument for the genericity claim of Remark~\ref{rem:generic}]
\pfstep{Setup.} Write the field as $\sum_{k=1}^Kc_kv_{p_k}$, $K$ fields with fixed
coefficients. Fix $a_0\in S$ and put
\[
\lambda_{k,a}=\log\bigl(p_k(a)/p_k(a_0)\bigr),\qquad a\in S\setminus\{a_0\}.
\]
The map $G(\xi;\lambda)=M(\xi)-z$ from $L\times\R^{K(|S|-1)}$ to $L$ depends on the priors only
through $\lambda$, and
\[
\frac{\partial G}{\partial\lambda_{k,a}}=c_k\,\pi_k(\xi)(a)\,\bigl(a-\E_{\pi_k(\xi)}[a]\bigr).
\]

\pfstep{Step 1 ($G$ is a submersion).} For any $k$ with $c_k\neq0$ these vectors span $L$:
together with the vector for $a_0$ they sum to zero, and their span contains every difference of
two points of $S$; these differences span $L$ because $z\in\operatorname{aff}S$.

\pfstep{Step 2 (for almost every $\lambda$ every profile is hyperbolic).} By Step 1 and the
parametric transversality theorem \citep[Ch.~2, \S3]{guillemin1974differential}, for almost every
$\lambda$ zero is a regular value of $G(\cdot;\lambda)$: every profile is hyperbolic.

\pfstep{Step 3 (varying one prior suffices).} Varying the block of one prior $p_{k_0}$ with
$c_{k_0}\ne0$ already gives a submersion (Step 1), and the log-ratio map from $\Ppos$ to that block
is a submersion. So for fixed coefficients, any fixed $p_k$ ($k\ne k_0$) and almost every
$p_{k_0}\in\Ppos$, every profile is hyperbolic; in particular $p^{\mathrm{unc}}$ may stay uniform.

\pfstep{Conclusion.} Since $\mathcal C'$ is finite, Step 3 holds at every off-support candidate
at once.
\end{proof}

\subsection{Two-atom ties}
\label{apx:pf-twoatom}

\textbf{Proof idea} (Proposition~\ref{prop:twoatom}). On the line through $a$ and $b$, $M-z=\nu F(\zeta)$
and $\Gamma=F'\nu\nu^\top$, $\nu=(a-b)/2$, so Theorem~\ref{thm:spectral}(c) turns $F'>0$ at every
profile into a null basin. At a profile, $m_k=\tanh(\zeta_\star+B(p_k))$ satisfy $\sum_kc_km_k=0$
and $F'=1-\sum_kc_km_k^2$; under (a), $\sum_kc_k(m_k-m_-)(m_k-m_+)\le0$ for the extreme values
$m_\pm$ gives $\sum_kc_km_k^2\le-m_-m_+<1$. Part (c) uses $F_w'(0)=(1+w)\operatorname{sech}^2B-w$.

\proptwoatom*
\begin{proof}
\pfstep{Setup.} Put $\nu=(a-b)/2$, so that $z=(a+b)/2$ and $L=\operatorname{span}\{\nu\}$, and
write $\xi\in L$ as $\xi=\zeta\nu/|\nu|^2$, so that $\langle\xi,\nu\rangle=\zeta$. Let $B_k=B(p_k)$
and, for $\zeta\in\R$,
\[
m_k=\tanh(\zeta+B_k),\qquad V=\sum_kc_km_k^2 .
\]

\pfstep{Step 1 (reduction: $M(\xi)-z=\nu F(\zeta)$, and $F'>0$ at every profile $\Rightarrow$ $\Pr(X_1=z)=0$).}
On $S=\{a,b\}$ the prior $p_k$ tilted by $e^{\langle\xi,\cdot\rangle}$ gives $a$ the log-odds
\[
\log\bigl(p_k(a)/p_k(b)\bigr)+\langle\xi,a-b\rangle=2(B_k+\zeta)
\]
against $b$. Hence $\E_{\pi_k(\xi)}[a]=z+\nu\tanh(\zeta+B_k)$ and
\[
M(\xi)-z=\nu\,F(\zeta),\qquad
\Gamma(\xi)=D_LM(\xi)=F'(\zeta)\,\nu\nu^\top,
\]
because $\zeta=\langle\xi,\nu\rangle$ has gradient $\nu$. Equivalently, the two-point law with
probabilities $\tfrac12(1\pm\tanh(\zeta+B_k))$ on $\{a,b\}$ has covariance
$\nu\nu^\top\operatorname{sech}^2(\zeta+B_k)$, and these add up to $\Gamma$ with the weights $c_k$.
The profiles are the zeros of $F$, a profile is hyperbolic exactly when $F'(\zeta_\star)\neq0$, and
$\Gamma$ has the sign of $F'$ on the line $L$. Priors with equal $B_k$ contribute terms with the same
$\tanh$, so grouping them, with their coefficients added, changes neither $F$ nor $\Gamma$.

Every trajectory converges by Lemma~\ref{lem:signedconv}. The face condition of
Theorem~\ref{thm:spectral}(c) holds, since the proper faces of the segment
$\operatorname{conv}P_LS$ are its endpoints and $P_Lz$ is its midpoint. Hence, once every profile
has $F'>0$, every profile is hyperbolic with a positive eigenvalue, and
Theorem~\ref{thm:spectral}(c) gives $\Pr(X_1=z)=0$.

\pfstep{Step 2 (the identity $F'=1-V$).} With $\tanh'=1-\tanh^2$ and $\sum_kc_k=1$,
\[
F'(\zeta)=\sum_kc_k(1-m_k^2)=1-V,
\]
and at a profile also $\sum_kc_km_k=F(\zeta_\star)=0$.

\pfstep{Step 3 (part (a): if the inner coefficients are nonnegative, $V<1$ at every profile).} Let $m_-$ and $m_+$ be the smallest and the
largest of the $m_k$. Since $\tanh$ increases, they belong to the priors with the smallest and the
largest $B_k$, and every other $m_k$ lies strictly between them. Set $q(x)=(x-m_-)(x-m_+)$. By the
two linear constraints of Step 2,
\[
\sum_kc_k\,q(m_k)=V-(m_-+m_+)\sum_kc_km_k+m_-m_+\sum_kc_k=V+m_-m_+ .
\]
Now $q$ vanishes at $m_\pm$ and is negative strictly between them. If every inner coefficient is
nonnegative, then $\sum_kc_kq(m_k)\le0$, and since $|m_\pm|<1$,
\[
V\le-m_-m_+<1 .
\]
Hence $F'(\zeta_\star)>0$ at every profile.

\pfstep{Step 4 (part (b): $F'(\zeta_\star)>0$ at every profile).} If $c_2\ge0$, Step 3 applies. Let $c_2<0$
and suppose $c_3\le0$; the case $c_1\le0$ follows by exchanging $a$ and $b$, which replaces $\zeta$
and every $B_k$ by their negatives and reverses the order. Then $c_1=1-c_2-c_3>1$ and $m_3<m_2<m_1$.
The constraint $\sum_kc_km_k=0$ gives
\[
c_1m_1=|c_2|\,m_2+|c_3|\,m_3\le\bigl(|c_2|+|c_3|\bigr)\,m_2=(c_1-1)\,m_2<(c_1-1)\,m_1 ,
\]
so $m_1<0$, and all three $m_k$ are negative. Substituting $c_1m_1^2=m_1(|c_2|m_2+|c_3|m_3)$,
\[
V=c_1m_1^2-|c_2|\,m_2^2-|c_3|\,m_3^2=|c_2|\,m_2(m_1-m_2)+|c_3|\,m_3(m_1-m_3)<0 ,
\]
and $F'(\zeta_\star)=1-V>1$.

\pfstep{Step 5 (part (c): the conjunction).} Here $F=F_w$ of \eqref{eq:composition-mean}. Its
zeros are $0$ and, for $w>1/\sinh^2B$, the two points $\pm \zeta_u$ with
$\cosh \zeta_u=\sqrt w\sinh B$, where $F_w$ crosses upwards. Since
\[
F_w'(0)=(1+w)\operatorname{sech}^2B-w,
\]
the profile $0$ has $F_w'<0$ exactly when $w>1/\sinh^2B$, and for $w\le1/\sinh^2B$ it is the only
profile.

\pfstep{Conclusion.} Step 2 is the identity in (a). Steps 3 and 4 give $F'>0$ at every profile
under the hypotheses of (a) and (b), so Step 1 gives $\Pr(X_1=z)=0$. Step 5 is (c).
\end{proof}

\subsection{The conjunction at the critical guidance}
\label{apx:pf-wc}

\textbf{Proof idea} (Corollary~\ref{cor:wc-exact}). Below $w_c$ the only profile, $\zeta=0$, repels and
Theorem~\ref{thm:spectral}(c) applies; above $w_c$, $F_w'(0)<0$ and Theorem~\ref{thm:spectral}(a)
applies; at $w_c$\ificlr, where $\zeta=0$ is
nonhyperbolic, a cone estimate puts the sources that reach $z$ in a null set
(Theorem~\ref{thm:wc}).\else, where it is nonhyperbolic, $F_w$ is
nondecreasing and Theorem~\ref{thm:wc} shows that the sources reaching $z$ form a null set.\fi

At $w=w_c$ the profile $0$ of the conjunction is nonhyperbolic, so Theorem~\ref{thm:spectral}
does not apply, and Theorem~\ref{thm:composition}(b) settles it only for a training set of two
atoms. We show that the midpoint has probability $0$ at $w=w_c$ inside any finite training set.

\textbf{Setting.} Let $a_i,a_j\in A$, $z=(a_i+a_j)/2$ with $\nn(z)=\{a_i,a_j\}$, and let the field be
$\sum_kc_kv_{p_k}$ with finitely many $p_k\in\Ppos$ and constants $\sum_kc_k=1$. We use the
notation of Appendix~\ref{apx:pf-handoff} for a general field of this kind: $r$, $e$, $O$,
$\alpha_{\max}$, $q=\langle x-tz,e\rangle$, the profile variable $s=r\beta q$, $B_k=B(p_k)$, the
off-pair masses $\mu_k$ and the remainder $\omega$; $F$ is \eqref{eq:tie-profile},
$L=\operatorname{span}\{e\}$ and $\eta=P_{L^\perp}(x-z)$. The proof of
Lemma~\ref{lem:handoff-profile} uses only $\sum_kc_k=1$, so its profile equation holds for this
field. $N$, $D_A$, $\delta_{\min}$ and $\Lambda$ are as in Step~2 of the proof of
Theorem~\ref{thm:spectral}; if $O=\emptyset$, then $\omega\equiv0$ and any $\delta_{\min}>0$ may be
used below. $\|\cdot\|$ is the operator norm. The \emph{conjunction} is the case in which, after
priors with equal $B_k$ are grouped, the values $B,0,-B$ with $B>0$ carry the coefficients
$\tfrac{1+w}2,-w,\tfrac{1+w}2$, $w\ge0$, whatever the priors are off $\{a_i,a_j\}$. Then $F=F_w$ of
\eqref{eq:composition-mean}, and $w_c=1/\sinh^2B$. The label-noise conjunction with a uniform
unconditional prior is of this form (Appendix~\ref{apx:pf-handoff}).

\begin{lemma}[Lipschitz bound for the off-pair remainder]
\label{lem:wc-lip}
For every $x$ and $\tau$,
\[
\|D_x\omega(x,\tau)\|\le3D_A^2\,\beta\sum_k|c_k|\mu_k(x,\tau).
\]
\end{lemma}
\begin{proof}
\pfstep{Setup.} $q_{k,l}\propto p_{k,l}\exp(-|x-ta_l|^2/2\eps^2)$ and $t/\eps^2=\beta$, so
$D_xm_{p_k}=\beta\,\Cov_k$, the covariance matrix of the posterior of $p_k$. A covariance matrix of
a law on a set of diameter at most $D_A$ has norm at most $D_A^2$.

\pfstep{Step 1 (the pair part).} Since $\nabla_xs=r\beta e$ and
$F'(s)=\sum_kc_k\operatorname{sech}^2(s+B_k)$,
\[
D_x\bigl[rF(s)e\bigr]=\beta\sum_kc_kC_{S,k},\qquad C_{S,k}=r^2\operatorname{sech}^2(s+B_k)\,ee^\top,
\]
and $C_{S,k}$ is the covariance of the posterior of $p_k$ conditioned on $\{a_i,a_j\}$, the
two-point law with mean $\bar a_k$. Hence $D_x\omega=\beta\sum_kc_k(\Cov_k-C_{S,k})$.

\pfstep{Step 2 (the off-pair part).} If $\mu_k=0$, then $\Cov_k=C_{S,k}$. Otherwise the posterior
of $p_k$ is the mixture, with weights $1-\mu_k$ and $\mu_k$, of its conditionals on
$\{a_i,a_j\}$ and on $O$, with covariances $C_{S,k}$ and $C_{O,k}$ and means that differ by a
vector $v_k$ with $|v_k|\le D_A$. So
\[
\iclrstart\Cov_k=(1-\mu_k)C_{S,k}+\mu_kC_{O,k}+\mu_k(1-\mu_k)\,v_kv_k^\top,\iclrqbr
\|\Cov_k-C_{S,k}\|\le\mu_k\bigl(\|C_{S,k}\|+\|C_{O,k}\|+|v_k|^2\bigr)\le3D_A^2\mu_k .\iclrend
\]

\pfstep{Conclusion.} Summing Step 2 over $k$ with the weights $|c_k|$ in Step 1 gives the bound.
\end{proof}

\begin{lemma}[At the critical guidance the conjunction profile is increasing]
\label{lem:wc-mono}
Let $B>0$. If $w=w_c$, then $F_w'(\zeta)>0$ for $\zeta\ne0$ and $F_w'(0)=0$, so $F_w$ is increasing
on $\R$. If $0\le w<w_c$, then $F_w'(0)=\operatorname{sech}^2B\,(1-w/w_c)>0$.
\end{lemma}
\begin{proof}
\pfstep{Setup.} At $w=w_c$, $w\sinh^2B=1$ and $\cosh^2\zeta-1=\sinh^2\zeta$, so by
\eqref{eq:composition-mean} $F_w=N_F/D_F$ with $N_F=2\tanh\zeta\sinh^2\zeta$ and
$D_F=\cosh2\zeta+\cosh2B$.

\pfstep{Step 1 ($\zeta>0$).} $N_F'=2\tanh^2\zeta+4\sinh^2\zeta$ and $D_F'=2\sinh2\zeta$. Since
$\tanh\zeta\sinh2\zeta=2\sinh^2\zeta$, $N_FD_F'=8\sinh^4\zeta$, while $\cosh2B>1$ gives
$N_F'D_F>4\sinh^2\zeta(\cosh2\zeta+1)=8\sinh^2\zeta\cosh^2\zeta>8\sinh^4\zeta$. Hence
$F_w'=(N_F'D_F-N_FD_F')/D_F^2>0$.

\pfstep{Step 2 ($\zeta\le0$).} $F_w$ is odd, so $F_w'$ is even, and $F_w'(0)=0$ because
$N_F=O(\zeta^3)$.

\pfstep{Conclusion.} Steps 1 and 2 give the case $w=w_c$. For $w<w_c$, Step~5 of the proof of
Proposition~\ref{prop:twoatom} gives
$F_w'(0)=(1+w)\operatorname{sech}^2B-w=\operatorname{sech}^2B\,(1-w\sinh^2B)$.
\end{proof}

\begin{lemma}[Pinning of the profile]
\label{lem:wc-pin}
Assume the conjunction with $0\le w\le w_c$, and take a trajectory with $x_t\to z$. Put
$C_0=Ne^{\Lambda}\sum_k|c_k|$,
\[
p(\tau)=r^2(\alpha_{\max}+1)\,C_0\,\beta e^{-\beta\delta_{\min}/8},\qquad
Q(\tau)=\int_\tau^\infty p(\sigma)\,d\sigma .
\]
There is $\tau_x$ with $|s(\tau)|\le Q(\tau)$ for $\tau\ge\tau_x$. In particular $s(\tau)\to0$.
\end{lemma}
\begin{proof}
\pfstep{Setup.} By Step~3 of the proof of Theorem~\ref{thm:spectral}, the off-pair log-odds along
the trajectory are at most $\Lambda-\beta t\delta_{\min}/2+o(\beta)$. Take $\tau_x$ with $t\ge\tfrac12$
and $o(\beta)\le\beta\delta_{\min}/8$ for $\tau\ge\tau_x$; then $\mu_k\le Ne^{\Lambda}e^{-\beta\delta_{\min}/8}$.
By Lemma~\ref{lem:handoff-profile},
\[
\frac{ds}{d\tau}=\frac st+r^2\beta F_w(s)+P,\qquad P=r\beta\langle\omega,e\rangle,\qquad
|P|\le p\quad(\tau\ge\tau_x),
\]
and $Q<\infty$ because $p$ decays doubly exponentially in $\tau$. Since $w\sinh^2B\le1$, Step~7 of
the proof of Theorem~\ref{thm:composition} gives $F_w(\zeta)\ge c_\star\min\{\zeta^3,1\}\ge0$ for
$\zeta\ge0$, with $c_\star=1/(\cosh2+\cosh2B)$, and $F_w$ is odd.

\pfstep{Step 1 (above $Q$, the profile stays away from $0$).} Suppose $s(\tau_1)>Q(\tau_1)$ for
some $\tau_1\ge\tau_x$, and set $u=s-Q$ and $\delta=u(\tau_1)>0$. On every interval
$[\tau_1,\tau_2]$ on which $s>0$, $u'=s/t+r^2\beta F_w(s)+P+p\ge0$, so $s\ge u\ge\delta$. By
continuity, $s\ge\delta$ on $[\tau_1,\infty)$.

\pfstep{Step 2 (the cubic barrier drives $s$ to order $\beta$).} For $s\ge\delta$,
$F_w(s)\ge c_\star\min\{\delta^3,1\}$. As $p/\beta\to0$, there is $\tau_2$ with
$s'\ge r^2\beta c_\star\min\{\delta^3,1\}-p\ge c_1\beta$ on $[\tau_2,\infty)$, where
$c_1=\tfrac12r^2c_\star\min\{\delta^3,1\}$. Then $s(\tau)\ge c_1\int_{\tau_2}^\tau\beta\,d\sigma$, and
$\int_0^\tau\beta\,d\sigma/\beta(\tau)\to\tfrac12$, so $\liminf q=\liminf s/(r\beta)\ge c_1/(2r)>0$.

\pfstep{Step 3 (contradiction).} $x_t\to z$ and $t\to1$ give $q=\langle x-tz,e\rangle\to0$, which
contradicts Step 2. The case $s(\tau_1)<-Q(\tau_1)$ is the mirror image, since $F_w$ is odd.

\pfstep{Conclusion.} $|s|\le Q$ on $[\tau_x,\infty)$, and $Q(\tau)\to0$.
\end{proof}

At $w=w_c$ the slope $F_w'(0)$ vanishes, but the profile equation keeps the repelling term $s/t$
from the blow-up. On the side $s>0$ it has the sign of $F_w$, so the perturbation $P$ can shift
the profile only by its integral $Q$; the cubic bound is needed because growth of $s$ at rate $1$
alone is compatible with $q=s/(r\beta)\to0$.

\begin{theorem}[Monotone profiles of a two-atom tie have null basins]
\label{thm:wc-null}
In the setting above, let $\zeta_\star\in\R$ and $\rho>0$ be such that $F$ is nondecreasing on
$[\zeta_\star-\rho,\zeta_\star+\rho]$. Then the set
\[
E(\zeta_\star)=\{x_0:\ x_t\to z\ \text{and}\ s(\tau)\to\zeta_\star\}
\]
is Lebesgue-null, so $\Pr(X_1=z,\ s\to\zeta_\star)=0$ for every absolutely continuous source.
\end{theorem}
\begin{proof}
\pfstep{Setup.} Note that $\xi=\beta P_L(x-tz)=(s/r)e$. Apply Step~2 of the proof of
Theorem~\ref{thm:spectral} to $K=\{(\zeta/r)e:|\zeta-\zeta_\star|\le\rho\}$; it gives $\tau_0$ and a
radius $r_0$ (called $r$ there) such that $\mu_k\le C_Ke^{-\beta\delta_{\min}/16}$, with
$C_K=N\exp(\Lambda+D_A\max_K|\xi|)$, whenever $\xi\in K$, $|\eta|\le r_0$ and $\tau\ge\tau_0$. For
$\tau\ge\tau_0$ put
\[
\iclrstart U_\tau=\{x:\ |s(x,\tau)-\zeta_\star|\le\rho,\ |P_{L^\perp}(x-z)|\le r_0\},\iclrqbr
\lambda(\tau)=3D_A^2\Bigl(\sum_k|c_k|\Bigr)C_K\,\beta e^{-\beta\delta_{\min}/16}>0 .\iclrend
\]
$U_\tau$ is convex, since $s$ and $P_{L^\perp}(x-z)$ are affine in $x$. By Lemma~\ref{lem:wc-lip}
and the mean value inequality on $U_\tau$,
\begin{equation}
|\omega(x,\tau)-\omega(x',\tau)|\le\lambda(\tau)\,|x-x'|\qquad(x,x'\in U_\tau).
\label{eq:wc-lip}
\end{equation}
$\lambda$ decays doubly exponentially, so we may fix an integer $N_0\ge\tau_0$ with
$\int_{N_0}^\infty\lambda\le1/15$.

\pfstep{Step 1 (decomposition).} For an integer $n\ge N_0$ let $E_n$ be the set of
$x_0\in E(\zeta_\star)$ with $x(\tau)\in U_\tau$ for all $\tau\ge n$. Every $x_0\in E(\zeta_\star)$
has $s\to\zeta_\star$ and $\eta\to0$, so $E(\zeta_\star)=\bigcup_{n\ge N_0}E_n$.

\pfstep{Step 2 (a cone at time $n$).} Fix $n\ge N_0$ and $x_0,x_0'\in E_n$ with trajectories
$x(\tau),x'(\tau)$, and write $\Delta=x-x'$, $\alpha=\langle\Delta,e\rangle$ and
$\gamma=|P_{L^\perp}\Delta|$. \emph{Claim:} $|\alpha(n)|\le\gamma(n)$. Suppose instead that
$\alpha(n)>\gamma(n)$; the case $-\alpha(n)>\gamma(n)$ follows by exchanging $x$ and $x'$. Since
$\bar m=z+rF(s)e+\omega$ (Lemma~\ref{lem:handoff-profile}) and $d\Delta/d\tau=\bar m(x)-\bar m(x')-\Delta$,
\[
\iclrstart\alpha'=r\bigl(F(s)-F(s')\bigr)+\langle\Delta\omega,e\rangle-\alpha,\iclrqbr
(P_{L^\perp}\Delta)'=P_{L^\perp}\Delta\omega-P_{L^\perp}\Delta,\qquad
|\Delta\omega|\le\lambda(|\alpha|+\gamma),\iclrend
\]
by \eqref{eq:wc-lip}, where $\Delta\omega=\omega(x)-\omega(x')$. Let $I(\tau)=\int_n^\tau\lambda$,
$\theta=e^{-7I}\in[e^{-7/15},1]\subset[\tfrac12,1]$ and $\varphi=\alpha-\theta\gamma$, so that
$\varphi(n)>0$. Suppose $\varphi$ has a first zero $\tau_1>n$. If $\gamma(\tau_1)=0$, then
$\Delta(\tau_1)=0$, and uniqueness of trajectories (Lemma~\ref{lem:signedconv}) gives
$\Delta\equiv0$, contradicting $\alpha(n)>0$. So $\gamma(\tau_1)>0$, and $\gamma$ is $C^1$ near
$\tau_1$. On $[n,\tau_1]$, $\alpha\ge\theta\gamma\ge0$, so $s-s'=r\beta\alpha\ge0$ and
$F(s)\ge F(s')$, as $F$ is nondecreasing on the window; also $|\alpha|+\gamma\le3\alpha$. Hence
$\alpha'\ge-(1+3\lambda)\alpha$ and $\gamma'\le-\gamma+3\lambda\alpha$, and at $\tau_1$, using
$\theta'=-7\lambda\theta$ and $\alpha=\theta\gamma$,
\[
\varphi'(\tau_1)\ge-(1+3\lambda)\theta\gamma+7\lambda\theta\gamma+\theta\gamma-3\lambda\theta^2\gamma
=\lambda\theta\gamma\,(4-3\theta)>0,
\]
which contradicts $\varphi>0$ on $[n,\tau_1)$ and $\varphi(\tau_1)=0$. So $\alpha>\theta\gamma\ge0$
for all $\tau\ge n$, hence $\alpha'\ge-(1+3\lambda)\alpha$ and
$e^{\tau}\alpha(\tau)\ge e^{n}\alpha(n)e^{-1/5}>0$ for $\tau\ge n$. On the other hand
$|\alpha|=|s-s'|/(r\beta)\le2\rho/(r\beta)$ and $e^\tau/\beta=e^{-\tau}/t\to0$, so
$e^\tau\alpha(\tau)\to0$. This contradiction proves the claim.

\pfstep{Step 3 (null set).} Let $\Phi_n$ be the flow map from time $0$ to $\tau=n$, a $C^1$
diffeomorphism by Lemma~\ref{lem:signedconv}. By Step 2, $P_{L^\perp}$ is injective on
$\Phi_n(E_n)$, which lies in the graph $\{y+g(y)e:\ y\in L^\perp\}$ of a $1$-Lipschitz function
$g$, defined on $P_{L^\perp}\Phi_n(E_n)$ and extended to $L^\perp$ with the same constant. Each line
parallel to $e$ meets the graph once, so the graph is Lebesgue-null by Fubini, and so is
$E_n\subseteq\Phi_n^{-1}(\text{graph})$.

\pfstep{Conclusion.} $E(\zeta_\star)$ is a countable union of null sets (Steps 1 and 3), hence
null, and an absolutely continuous source gives it probability $0$.
\end{proof}

\begin{theorem}[The conjunction at the critical guidance, in any training set]
\label{thm:wc}
Assume the conjunction with $0\le w\le w_c=1/\sinh^2B$, in particular $w=w_c$. Then the set of
initial points with $x_t\to z$ is Lebesgue-null, and $\Pr(X_1=z)=0$ under every absolutely
continuous source.
\end{theorem}
\begin{proof}
\pfstep{Setup.} Let $E$ be the set of initial points with $x_t\to z$.
\pfstep{Step 1 ($E=E(0)$).} By Lemma~\ref{lem:wc-pin}, every $x_0\in E$ has $s\to0$.
\pfstep{Step 2 ($F_w$ is nondecreasing near $0$).} On $\R$ if $w=w_c$, and near $0$ if $w<w_c$,
because $F_w'(0)>0$ (Lemma~\ref{lem:wc-mono}).
\pfstep{Conclusion.} Theorem~\ref{thm:wc-null} with $\zeta_\star=0$ gives that $E$ is null, and
$\Pr(X_1=z)=\pi_0(E)=0$.
\end{proof}

\begingroup\proofpointerfalse
\corwcexact*
\endgroup
\begin{proof}
\pfstep{Step 1 (part (a)).} For $0\le w\le w_c$ this is Theorem~\ref{thm:wc}. For $w<0$ the
coefficient $c_2=-w$ of the unconditional field is positive, so
Proposition~\ref{prop:twoatom}(b) gives $F'>0$ at every profile. By Step~1 of its proof every
profile is hyperbolic with $\Gamma=F'\nu\nu^\top$, which has a positive eigenvalue on $L$, so by
Theorem~\ref{thm:spectral}(c), whose face condition holds since $|S|=2$, and (b), the initial
points with $x_t\to z$ form a finite union of null basins.
\pfstep{Step 2 (part (b)).} For $w>w_c$, Step~5 of the proof of Proposition~\ref{prop:twoatom}
gives $F_w'(0)<0$ at the profile $0$, so $\Gamma(0)=r^2F_w'(0)\,ee^\top\prec0$ on $L$ (Step~1 of
that proof, with $\nu=re$), and Theorem~\ref{thm:spectral}(a) gives a basin of $z$ with nonempty interior.
\pfstep{Conclusion.} (c) follows from (a) and (b). Without its hypothesis, (b) gives positive
Lebesgue measure but not positive probability, since an absolutely continuous source may put no
mass on the basin.
\end{proof}

Theorem~\ref{thm:wc-null} needs $F$ nondecreasing near the profile; other nonhyperbolic profiles,
such as folds ($F=F'=0\ne F''$, which occur for asymmetric priors at their threshold guidance), are
not treated in general. In a floating-point integration of the exact field with five further atoms
around a tie in $d=2$ ($B=1$), we measure the length of the interval of initial points at $\tau_s=1$ on
a fixed line whose profile is still within $1$ of the tie at time $\tau_f$. Its two ends are found by
integrating the field backward from the lines $s(\tau_f)=\pm1$ (LSODA, relative tolerance $10^{-12}$),
along which the along-tie direction contracts, so the length is resolved however short it is. At
$w=w_c$ the length falls from $4.4\times10^{-3}$ at $\tau_f=3$ to $1.8\times10^{-7}$ at $\tau_f=8$,
by a factor of about $e^{2}$ per unit of $\tau_f$, and stays within $0.4\%$ of the length for the
isolated pair; at $0.8\,w_c$ it is $4.6\times10^{-9}$ at $\tau_f=3$ and below rounding from $\tau_f=4$;
at $1.5\,w_c$ it stays at $0.169$ for every $\tau_f$ ($0.159$ on a line offset by $0.4$ normal to the
tie). Where a forward solve can resolve the interval ($\tau_f\le6$, $w\le w_c$), forward integration
from its ends reaches $|s(\tau_f)|$ within $5\%$ of $1$. This is a floating-point check on one
configuration, not a proof, and no rate is claimed in general
(\texttt{critical\_tie\_embedded\_backward.py}).

\section{Proof for Section~\ref{sec:regular-learned}}
\label{app:regular}
\phantomsection\label{apx:pf-regular}

\ificlr\placeblock{regular}\else\propregular*\fi
In (b), initial points are prescribed at $t_0$. Its conclusion also holds for sources at time
$0$ if the earlier flow maps $\R$ homeomorphically onto $\R$ at $t_0$.
Throughout, extend $v_\theta$ to negative times by $v_\theta(x,t)=v_\theta(x,0)$ (in (b), by
$v_\theta(x,t)=v_\theta(x,t_0)$ for $t<t_0$), so that it is continuous and locally Lipschitz on an
open set and the existence, uniqueness, continuous-dependence and extension theorems apply. We
use Gr\"onwall's inequality with an integrable kernel in both time directions: if $u\ge0$ is
continuous on $[\alpha,\beta]$, $A\ge0$ and $L\ge0$ is integrable, then
\[
u(s)\le A+\int_\alpha^sLu\ \Rightarrow\ u(s)\le Ae^{\int_\alpha^sL},\qquad
u(s)\le A+\int_s^\beta Lu\ \Rightarrow\ u(s)\le Ae^{\int_s^\beta L}.
\]
The function $L$ is a supremum of continuous functions of $t$, hence lower semicontinuous and
measurable.

\begin{proof}[Proof of (a)]
\pfstep{Setup.} Let $\Phi$ be the endpoint map $x_0\mapsto X_1$ and
\[
\Lambda=\int_0^1L,\qquad V_0=\int_0^1|v_\theta(0,t)|\,dt,
\qquad\text{so that}\qquad |v_\theta(x,t)|\le|v_\theta(0,t)|+L(t)|x| .
\]

\pfstep{Step 1 (solutions exist on $[0,1)$, are bounded by $R$, and $X_1$ exists).} On the
maximal interval $[0,T^*)$ of a solution,
\[
|X_t|\le|x_0|+\int_0^t(|v_\theta(0,r)|+L|X_r|)\,dr,
\qquad\text{hence}\qquad |X_t|\le R:=(|x_0|+V_0)e^\Lambda,
\]
and the extension theorem gives $T^*=1$. For $r<t<1$,
\[
|X_t-X_r|\le\int_r^t(|v_\theta(0,\cdot)|+LR)\to0\quad\text{as }r\uparrow1,
\]
so $X_1$ exists.

\pfstep{Step 2 ($e^{-\Lambda}|x_0-y_0|\le|\Phi(x_0)-\Phi(y_0)|\le e^\Lambda|x_0-y_0|$).} For two
solutions, $d(t)=|X_t-Y_t|$ satisfies
\[
d(t)\le d(0)+\int_0^tLd,\qquad d(r)\le d(t)+\int_r^tLd\quad(r\le t).
\]
The two Gr\"onwall inequalities give $e^{-\Lambda}d(0)\le d(t)\le e^\Lambda d(0)$; let $t\uparrow1$.

\pfstep{Step 3 ($\Phi$ is onto).} Fix $z$ and $t_n\uparrow1$, and let $Y^n$ be the solution
with $Y^n_{t_n}=z$. Backward Gr\"onwall bounds $|Y^n|$ by $a=(|z|+V_0)e^\Lambda$ on its backward
interval, so $Y^n$ reaches time~$0$; let $x_n=Y^n_0$. Forward, $|Y^n_t|\le R'=(a+V_0)e^\Lambda$
uniformly in $n$, and
\[
\eta_n=\int_{t_n}^1(|v_\theta(0,\cdot)|+LR')\to0 .
\]
For $m>n$,
\[
|x_n-x_m|\le e^\Lambda|Y^n_{t_m}-Y^m_{t_m}|=e^\Lambda|Y^n_{t_m}-Y^n_{t_n}|\le e^\Lambda\eta_n,
\]
so $x_n\to x^\ast$. Since $|\Phi(x_n)-z|=|Y^n_1-Y^n_{t_n}|\le\eta_n$, continuity gives
$\Phi(x^\ast)=z$.

\pfstep{Step 4 (the endpoint law has no atom).} $X_1=\Phi(X_0)$. If $N$ is a Lebesgue-null
Borel set, $\Phi^{-1}(N)$ is Borel and, as the image of $N$ under the $e^\Lambda$-Lipschitz map
$\Phi^{-1}$, null. So
\[
\Pr(X_1\in N)=\Pr(X_0\in\Phi^{-1}(N))=0
\]
for an absolutely continuous $X_0$. Points are null sets.

\pfstep{Conclusion.} By Steps 2 and 3, $\Phi$ is a bi-Lipschitz bijection, and by Step 4 the
endpoint law is absolutely continuous and has no atom.
\end{proof}

\begin{proof}[Proof of (b)]
\pfstep{Setup.} Write $m=\hat x_1$, $M=\sup|m|$ and $h=g-\mathrm{id}$.

\pfstep{Step 1 (solutions are unique, order-preserving, global on $[t_0,1)$ and bounded).} On
compact subsets of $\R\times[t_0,1)$, $\partial_xm$ is bounded and $\eps$ is bounded below. So
$v_\theta$ is locally Lipschitz, solutions are unique, and two solutions ordered at $t_0$ remain
strictly ordered. Since $\frac{d}{dt}\frac{X_t}{\eps}=\frac{m(X_t,t)}{\eps^2}$,
\begin{equation}
X_t=\frac{\eps}{1-t_0}X_{t_0}+\eps\int_{t_0}^t\frac{m(X_r,r)}{(1-r)^2}\,dr,
\qquad |X_t|\le|X_{t_0}|+M,
\label{eq:pd-regb}
\end{equation}
so every solution exists on $[t_0,1)$ and is bounded.

\pfstep{Step 2 (every solution converges to a fixed point of $g$).} Let
$a=\liminf X_t<b=\limsup X_t$. Since $g$ has finitely many fixed points, some $c\in(a,b)$ has
$h(c)\ne0$, say $h(c)>0$. By continuity of $m(c,\cdot)$ at $t=1$ there is $t_1$ with $m(c,t)>c$ on
$[t_1,1]$. Take $t_1\le t_2<t_3$ with $X_{t_2}>c>X_{t_3}$ and
\[
\tau=\sup\{r\in[t_2,t_3]:X_r\ge c\}.
\]
Then $X_\tau=c$ and $X<c$ on $(\tau,t_3]$, so $\dot X_\tau\le0$, whereas the equation gives
$\dot X_\tau=(m(c,\tau)-c)/(1-\tau)>0$. The case $h(c)<0$ is symmetric, so $X_t\to\ell$. If
$h(\ell)=2\eta>0$, joint continuity of $m$ at $(\ell,1)$ gives $\dot X_t\ge\eta/\eps$ for $t$ near
$1$, so $X_t\to\infty$, a contradiction; likewise for $h(\ell)<0$. Hence $g(\ell)=\ell$.

\pfstep{Step 3 ($g'(z)>1$ $\Rightarrow$ at most one state at $t_0$ converges to $z$).} Suppose
solutions $X<Y$ both converge to $z$. Then $D=Y-X>0$ satisfies
\[
\dot D=D\,\frac{\partial_xm(\xi_t,t)-1}{\eps},\qquad \xi_t\ \text{between}\ X_t\ \text{and}\ Y_t .
\]
With $c_g=(g'(z)-1)/2$, continuity of $\partial_xm$ at $(z,1)$ gives $\partial_xm>1+c_g$ near
$(z,1)$. So $\frac{d}{dt}\log D\ge c_g/\eps$ for $t$ near $1$ and $D_t\to\infty$, a contradiction.

\pfstep{Step 4 ($g'(z)<1$ $\Rightarrow$ a nonempty open interval of states at $t_0$ converges to $z$).}
Choose $\delta>0$ with $h(z-\delta)>0>h(z+\delta)$ and no other fixed point in
$[z-\delta,z+\delta]$, and $t_1<1$ with
\[
m(z-\delta,t)>z-\delta,\qquad m(z+\delta,t)<z+\delta\qquad\text{on }[t_1,1].
\]
A solution in $[z-\delta,z+\delta]$ at $t_1$ cannot leave it: at a last time $\tau$ with
$X_\tau=z+\delta$ before an exit one would have $\dot X_\tau\ge0$, while the equation gives
$\dot X_\tau<0$, and symmetrically at $z-\delta$. By Step 2 it tends to $z$. The map
$F:X_{t_0}\mapsto X_{t_1}$ is continuous, and by \eqref{eq:pd-regb}
\[
F(x)\ge\frac{1-t_1}{1-t_0}x-M\to\infty\quad(x\to\infty),\qquad F(x)\to-\infty\quad(x\to-\infty),
\]
so $F$ is onto. Hence $F^{-1}((z-\delta,z+\delta))$ is a nonempty open set of states at $t_0$, all
converging to $z$; since $F$ preserves order, it is an interval.

\pfstep{Step 5 (from $t_0$ back to $0$, under linear growth).} Suppose $|v_\theta(x,t)|\le C(1+|x|)$ on $\R\times[0,t_0]$.
Gr\"onwall's inequality in both time directions bounds every solution on $[0,t_0]$, so solutions
from every $x_0$ reach $t_0$ and every state at $t_0$ is reached from some $x_0$. With uniqueness,
the map $x_0\mapsto X_{t_0}$ is a continuous, strictly increasing bijection of $\R$, hence a
homeomorphism. Preimages of single points are single points and preimages of open intervals are
open intervals.

\pfstep{Conclusion.} Steps 2--4 give the conclusions of (b) for states at $t_0$. If $|v_\theta(x,t)|\le C(1+|x|)$ on $\R\times[0,t_0]$, Step 5
transfers them to initial points at $t=0$.
\end{proof}

The hypotheses are needed. The exact field toward one atom, $(a-x)/\eps$, has
$L(t)=1/\eps$, which is not integrable, and every trajectory ends at $a$. For (b), let
$\chi$ be smooth with $\chi=0$ on $[-1,1]$ and $\chi=1$ outside $[-2,2]$, let $g$ be bounded and $C^1$ with
$g(x)=2x$ on $[-1,1]$ and finitely many fixed points, and let $m(x,t)=g(x)\chi(x/\eps)$ for
$t<1$ and $m(\cdot,1)=g$. Then $m$ is bounded and continuous on $\R\times[t_0,1]$, but
$\partial_xm(0,t)=0\ne g'(0)$, and every $x_0$ with $|x_0|\le1-t_0$ follows
$X_t=x_0\eps/(1-t_0)\to0$, although $g'(0)=2$: an input at the scale $x/\eps$ defeats
(b). An input at the scale $tx/\eps^2$ of the tie, as in Section~\ref{sec:intervention-tests}, can
do the same: take $m(x,t)=g(x)-\eps\tanh(tx/\eps^2)$.

\paragraph{A predictor with the exact threshold.} A bounded-derivative predictor can reproduce the same attraction threshold. Let
$H(x)=\tanh x+2\tanh^3x$ and take $\bar g_\varphi=H+a\tanh$ and
$g_{\mathrm{unc}}=H+(a+b)\tanh$, where $a,b>0$ and $a/b=w_c$.
Then $g_w'(0)=1+a-bw$. For these time-independent predictors, the midpoint attracts above $w_c$
and repels below it. At equality $g_w(x)-x=(5/3)x^3+O(x^5)$, so it also repels.
The exact two-atom mean varies by a fixed amount across an interval of width $O(\eps^2)$
near the tie. Matching this variation forces the spatial Lipschitz constant to grow at least as
$\eps^{-2}$ by the mean value bound. The input $\operatorname{asinh}(tx/\eps^2)$ resolves
this spatial scale.

\section{Endpoint noise}
\label{app:noise}

For a Gaussian source, label noise and fixed positive mixtures of exact fields on a common
finite support with strictly positive priors give an endpoint law supported on the atoms.
Adding independent Gaussian noise at the endpoint gives a mixture around them. For
small noise the nearest atom recovers the source location with high probability.

\begin{proposition}[Endpoint smoothing]
\label{prop:tgtnoise}
Fix $\rho\ge0$ and replace the data point by $X_1=a_I+\rho\,\upsilon$ with $\upsilon\sim\N(0,I_d)$ independent
of $(I,X_0,\omega,t)$ and redrawn every step, keeping label bandwidth $h>0$. Write
$s_t^2=\eps^2+t^2\rho^2$ and $\varphi_s$ for the $\N(0,s^2I_d)$ density. Then $\vstar$ is a
weighted average of per-atom fields with spatial weights $\varphi_{s_t}(x-ta_i)$ in place of
$\src{i}$, given in \eqref{eq:tgtfield}, and the endpoint law is
\begin{equation}
p_1(\cdot\mid y)=\sum_i p_i^{(h)}(y)\,\N(a_i,\rho^2I_d),
\qquad
\text{mean}=\bar x_h(y),\quad \Cov=\Covh(y)+\rho^2I_d.
\label{eq:tgtendpoint}
\end{equation}
For every $\rho>0$ this law is absolutely continuous, so \eqref{eq:w2floor} does not apply to it,
and $\vstar$ extends continuously to $t=1$.
\end{proposition}

\begin{proof}
\label{apx:pf-tgtnoise}
For $\rho=0$ this is Theorem~\ref{thm:endpoint}, with $\N(a_i,0)$ read as $\delta_{a_i}$; let
$\rho>0$.

\pfstep{Setup.} On $\{I=i\}$ set
\[
r:=X_t-ta_i,\qquad U=a_i+\rho\upsilon-X_0,
\]
and let $q_i:=\Pr(I=i\mid X_t=x,t,\widetilde Y=y)$.

\pfstep{Step 1 (conditional law of $X_t$ and posterior weights).} Given $I=i$,
$X_t=\eps X_0+t(a_i+\rho\upsilon)$, so
\[
r=\eps X_0+t\rho\,\upsilon\sim\N(0,s_t^2I_d),\qquad p(x\mid I=i,t)=\varphi_{s_t}(x-ta_i).
\]
Since $\widetilde Y$ is conditionally independent of $(X_0,\upsilon)$ given $I$, Bayes' rule as in the
proof of Fact~\ref{fact:exact}(c) gives
\[
q_i\propto\varphi_{s_t}(x-ta_i)\KK{i}.
\]

\pfstep{Step 2 (the exact field is \eqref{eq:tgtfield}).} The vector $(X_0,\upsilon,r)$ is
jointly Gaussian with $\Cov(X_0,r)=\eps I_d$ and $\Cov(\upsilon,r)=t\rho\,I_d$, so
\[
\E[X_0\mid r]=\frac{\eps}{s_t^2}\,r,\qquad \E[\upsilon\mid r]=\frac{t\rho}{s_t^2}\,r .
\]
With $r=x-ta_i$ on $\{X_t=x\}$, conditioning on $I$ and Fact~\ref{fact:exact}(a) give
\begin{equation}
\vstar(x,t,y)=\sum_iq_i\,\E[U\mid I=i,X_t=x,t]
=\sum_iq_i\Big[a_i+\frac{t\rho^2-\eps}{s_t^2}\,(x-ta_i)\Big].
\label{eq:tgtfield}
\end{equation}

\pfstep{Step 3 (the field is smooth up to $t=1$ and its flow is global and unique).} The minimum
of $s_t^2=\eps^2+t^2\rho^2$ over $t\in[0,1]$ is attained at $t=1/(1+\rho^2)$, so
\[
s_t^2\ge\frac{\rho^2}{1+\rho^2}>0 .
\]
Hence the weights and the coefficient in \eqref{eq:tgtfield} are smooth on $\R^d\times[0,1]$, the
field has linear growth, and its flow is global. The uniqueness argument of
Lemma~\ref{lem:wellposed}(c), which uses only local Lipschitz continuity and the absence of blow-up,
applies up to $t=1$.

\pfstep{Step 4 (the endpoint law is \eqref{eq:tgtendpoint}).} Take the coupling with
$I\sim p^{(h)}(y)$, $X_0\sim\pi_0$ and $\upsilon\sim\N(0,I_d)$ independent and $X_1=a_I+\rho\upsilon$.
The computation of Steps 1--2, with prior weights $p^{(h)}_i(y)\propto\KK{i}$, shows that the
conditional velocity is $\vstar$. As in the proof of Theorem~\ref{thm:endpoint}, the endpoint law
is therefore
\[
\law(a_I+\rho\upsilon)=\sum_ip_i^{(h)}(y)\,\N(a_i,\rho^2I_d),
\]
an absolutely continuous Gaussian mixture. Its mean is $\sum_ip_i^{(h)}(y)a_i=\bar x_h(y)$, and by
the law of total covariance
\[
\Cov(a_I+\rho\upsilon)=\E\bigl[\Cov(a_I+\rho\upsilon\mid I)\bigr]+\Cov\bigl(\E[a_I+\rho\upsilon\mid I]\bigr)
=\rho^2I_d+\Cov(a_I)=\rho^2I_d+\Covh(y).
\]

\pfstep{Conclusion.} Step 2 gives the field \eqref{eq:tgtfield}, Step 3 its continuous extension
to $t=1$, and Step 4 the absolutely continuous endpoint law \eqref{eq:tgtendpoint}.
\end{proof}

\section{Numerical protocols}
\label{app:expdetails}

Every across-seed $\pm$ is a population standard deviation (denominator $n$); at $n=5$ the
sample standard deviation is larger by $\sqrt{5/4}\approx1.12$.

\paragraph{Exact-field checks.} Table~\ref{tab:exact-checks} lists the exact-field computations that this paper reports:
the statement each concerns, what was computed, how it could have failed, and what came out. The four in its last block
could not have contradicted their statements and count as consistency checks or illustrations. The exact
values beside learned fields repeat the computations for two atoms and for the triangle. Repeats at other tolerances,
orientations and sample sizes are in Appendix~\ref{app:intervention-protocol}.

\begin{table}[p]
\caption{The exact-field computations, how each could have failed, and its outcome. All are floating-point
evaluations at a finite time, except the interval arithmetic for the sinks, and none proves its statement in general.
Probabilities are under $\pi_0$.}
\label{tab:exact-checks}
\centering\fontsize{8}{9}\selectfont\setlength{\tabcolsep}{4pt}
\begin{tabular}{@{}>{\raggedright\arraybackslash}p{0.13\textwidth}>{\raggedright\arraybackslash}p{0.315\textwidth}>{\raggedright\arraybackslash}p{0.215\textwidth}>{\raggedright\arraybackslash}p{0.285\textwidth}@{}}
\toprule
statement & computed & would have failed if & outcome\\
\midrule
Thms.~\ref{thm:endpoint}(a), \ref{thm:twofields}(a): one field, guidance & endpoints of $32768$ sources on the triangle, for one field and for guidance at $w=2.32$, classified among all candidates & a source ended off the atoms, or one field missed the frequencies of Thm.~\ref{thm:endpoint}(a) & every source ends at an atom; one field: $0.786$, $0.106$ and $0.108$, against $0.787$, $0.107$ and $0.107$ (Fig.~\ref{fig:unrolled}(a),(b))\\
\addlinespace[2pt]
Thm.~\ref{thm:endpoint}: label noise & ratio test on $768$ samples of the exact field for each of three CIFAR-10 training draws, $h=4$ and $6$, RK4 to $\eps=10^{-2}$, $10^{-3}$ and $10^{-4}$ & a sample failed the ratio test & none of them fails (Table~\ref{tab:cifar-sources})\\
\addlinespace[2pt]
Thm.~\ref{thm:posmix}: ties & sources at offsets $10^{-12}$, $10^{-8}$ and $10^{-4}$ from the tie of two averaged label fields on the line, $h=0.05$, $0.2$ and $1$, to $\eps=10^{-18}$ & a source off the tie stayed there & all end within $4\times10^{-4}$ of an atom (fixed-step RK4); adaptive DOP853 stops early in four of six runs (App.~\ref{app:intervention-protocol})\\
\addlinespace[2pt]
Thm.~\ref{thm:composition}(a),(b): two atoms & midpoint probability for $B=1,2,3$ at $w/w_c=0.5$, $0.9$ and from $1.0003$ up, and at the $1001$ points above $w_c$ of the grid of Fig.~\ref{fig:tie-mechanism}(c): stiff Radau, stopping rules from the proof, bisection & no basin above $w_c$, or a nonzero root of $F_w$ below it & $0$ below $w_c$, positive at every $w>w_c$ tried, at least $0.0010$ on the grid; divided by the formal law of App.~\ref{apx:threshold-scaling}, $0.928$ to $0.955$ at $1.3w_c$ and $0.9999$ at $1.0003w_c$ (Fig.~\ref{fig:composition}(b), Tables~\ref{tab:composition}, \ref{tab:threshold-scaling})\\
\addlinespace[2pt]
Thm.~\ref{thm:composition}(c): perturbed priors & the same at $B=2$, $w=1$ with unequal weights, log-odds, $B_u\ne0$, or all three & no basin & $0.742$, $0.781$, $0.863$ and $0.711$, against $0.891$ in the symmetric case (App.~\ref{app:intervention-protocol})\\
\addlinespace[2pt]
Rem.~\ref{rem:two-atom-reduction}: reduction to the line & the reduced equation against the field in $d=8$, for two pairs and four strengths, at $400$ random points and along $12$ trajectories each & a difference above rounding and solver error & relative error $1.6\times10^{-7}$ at the points, difference $3.2\times10^{-10}$ along the trajectories (App.~\ref{apx:pf-composition})\\
\addlinespace[2pt]
Thm.~\ref{thm:wc}: $w=w_c$ & with five further atoms in $d=2$, the length of the interval of sources with a profile within $1$ of the tie at time $\tau_f$, by backward integration & the length levelled off at $w_c$, as it does above it & at $w_c$ it falls from $4.4\times10^{-3}$ at $\tau_f=3$ to $1.8\times10^{-7}$ at $\tau_f=8$; at $1.5w_c$ it stays at $0.169$ (App.~\ref{apx:pf-wc})\\
\addlinespace[2pt]
Thm.~\ref{thm:spectral}(a), Prop.~\ref{prop:certbasin}: sinks & in interval arithmetic, $\Gamma(0)$ and a ball of sources that converge to $z$, for the eight sinks of the spectral configurations & $\Gamma(0)\prec0$ or the ball was not certified & all eight certified; the probability is at least $1.257\times10^{-39}$ (simplex, $1.1w_c$) to $1.868\times10^{-2}$ (triangle, $5w_c$) (App.~\ref{apx:certsink})\\
\addlinespace[2pt]
Thm.~\ref{thm:spectral}(a): three fields & midpoint probability at $B=1$, as for two atoms, at the $582$ points of a grid of coefficients that have a profile with $F'<0$ & no basin was found at one of them away from the boundary of their region & a basin at $564$; at the other $18$, next to the boundary, one narrower than the search spacing has probability below $0.01$ (Fig.~\ref{fig:signed}(b))\\
\addlinespace[2pt]
Table~\ref{tab:signrule}: edge midpoints & endpoints of $32768$ sources on the triangle at $1.1$, $2$, $5$ and $10w_c$, classified among all candidates & a source ended there below their threshold $1.368w_c$, none above it, or one at no candidate & every source classified; at the edge midpoints none at $1.1w_c$, then $0.409$, $0.294$ and $0.050$ (Fig.~\ref{fig:unrolled}(c), App.~\ref{app:intervention-protocol})\\
\addlinespace[2pt]
Prop.~\ref{prop:twoatom}(a): signed combinations & the profiles of $3841$ random combinations of two to five priors & a profile with $F'<0$ arose without a subtracted intermediate prior & none in the $2258$ combinations that subtract no such prior; one in $143$ of the other $1583$ (App.~\ref{app:moved-experiments})\\
\addlinespace[2pt]
Props.~\ref{prop:twoatom}(b), \ref{prop:negprompt}: negative prompts & for nine $s$ and three pairs of half log-odds, the $s_{\mathrm{neg}}$ that give a profile with $F'<0$, on a grid; midpoint probability of three recipes & these $s_{\mathrm{neg}}$ formed no single interval, or its ends missed the closed form; an opposite prompt had a basin, or the milder one none & one interval in $24$ cases, none in three, ends equal to three digits (Table~\ref{tab:negprompt}); $0$ for both opposite prompts, $0.316$ for the milder one (Fig.~\ref{fig:signed}(a))\\
\addlinespace[2pt]
Thms.~\ref{thm:hardconj}, \ref{thm:hardconj-class}, Prop.~\ref{prop:shared-tie}: hard conditioning & endpoints of $16$ random instances at five strengths against $x^\star_w$ from the dual problem, squared error along the paths; endpoints of $81$ sources on two examples with shared labels & an endpoint missed $x^\star_w$, the error exceeded the bound of Thm.~\ref{thm:hardconj}(b), or a predicted tie or virtual atom drew no source & endpoints within $2.6\times10^{-4}$ of $x^\star_w$, error at most $0.2501$ of the bound; the $81$ sources split $25$ and $56$ between the two predicted points (App.~\ref{apx:pf-hardconj})\\
\addlinespace[2pt]
Cor.~\ref{cor:handoff}: after the two-atom handoff & the full field against the two-atom field after $34$ handoffs on synthetic data, at tolerances of $10^{-2}$ and $10^{-4}$ & the difference exceeded the bound & at most $0.135$ of the bound; all $59{,}390$ stored handoffs of the CIFAR-10 pairs pass the test of the corollary (App.~\ref{apx:pf-handoff})\\
\midrule
statement & computed & cannot contradict it because & outcome\\
\midrule
Thms.~\ref{thm:posmix}, \ref{thm:twofields}: atoms only & $128$ sources in each of $200$ cells (one field, guidance and averages, $d=2$ and $8$), fixed-step RK4 to $\eps=10^{-6}$ & the scheme does not detect an attracting tie (App.~\ref{app:intervention-protocol}) & no source farther from an atom than $1\%$ of the least atom separation (Table~\ref{tab:stress})\\
\addlinespace[2pt]
Thm.~\ref{thm:spectral}: sampled basins & fraction of $2048$ sources (box: $512$) that end at $z$, for the eight sinks and six repellers or saddles & only the profile $\xi=0$ is classified, and a sample can miss a small probability & none at the repellers and saddles; $0.0015$ to $0.6777$ at six sinks, none for the simplex at $1.1$ and $2w_c$ (Table~\ref{tab:spectral})\\
\addlinespace[2pt]
Cor.~\ref{cor:wc-exact}: CIFAR-10 pairs & fraction of $512$ sources that end at the midpoint, for eight selected, twelve random and two near-duplicate pairs ($d=3072$, $B=1$) & below $w_c$ the classes use Thm.~\ref{thm:composition}(b); above it the corollary gives no size & none at $0.9w_c$; positive for every pair at $2w_c$, in all $917$ of $4096$, $309$ of $6144$ and $247$ of $1024$; uncertified (App.~\ref{app:cifar-composition})\\
\addlinespace[2pt]
Thm.~\ref{thm:composition}(b): finite cutoff & fraction of sources within $0.05$ of the midpoint at $w=0$ for $\eps=10^{-3}$, $10^{-4}$ and $10^{-5}$ & the theorem concerns the limit $\eps\to0$ & $0.3235$, $0.0331$ and $0.0033$ at $h=0.05$ ($B=400$); $0.0165$, $0.0015$ and $0.0001$ at $h=0.2$ ($B=25$) (Table~\ref{tab:finite-cutoff})\\
\bottomrule
\end{tabular}
\end{table}

\subsection{Label noise in trained networks}
\label{app:kernel-protocol}

\paragraph{Criteria.} Table~\ref{tab:criteria} gives the one definition of each replication and
leakage term that the paper uses, and the passages that use it.

\begin{table}[htb]
\caption{Replication and leakage terms. The first three concern the exact field. The others are
thresholded tests applied to trained samples, and a share reported under one of them holds at its
threshold only. Used in: sections and appendices.}
\label{tab:criteria}
\centering\small
\begin{tabular}{@{}p{0.17\linewidth}p{0.6\linewidth}p{0.17\linewidth}@{}}
\toprule
Term & Definition & Used in\\
\midrule
Copy, copy share & An output equal to a training example $a_i$; the copy share is the mass of the
endpoint law on the training examples. Under the exact field it tends to one as $t\to1$ under the
interventions that keep the endpoint law on the training set; it is zero for a regular learned
field (Proposition~\ref{prop:regular}). & \ref{sec:intro}, \ref{sec:theory}--\ref{sec:regular-learned}, \ref{par:practice}, \ificml Impact Statement\else\ificlr Ethics statement\else Broader impact statement\fi\fi\\
Leak & The sampler returns a record, a copy of it, or a point from which it can be reconstructed. &
\ref{par:practice}, \ificml Impact Statement\else\ificlr Ethics statement\else Broader impact statement\fi\fi\\
Exposure & The probability $p_i^{(h)}(y)$ that one query at $y$ returns record $i$ under the exact
field, and $1-(1-p_i^{(h)}(y))^M$ for $M$ independent queries; not the canary exposure of
\citet{carlini2019secret}. & \ref{par:practice}, \ref{app:kernel-protocol}, \ificml Impact Statement\else\ificlr Ethics statement\else Broader impact statement\fi\fi\\
Ratio test & Passed if the nearest training image is at most $\tfrac13$ as far as the second
nearest, in pixels; \citet{yoon2023memorization} call it a memorisation test. A sample that fails
it is a \emph{ratio-test failure}, which need not be new. & \ref{par:practice},
\ref{sec:intervention-tests}, \ref{app:kernel-protocol}, \ref{app:cifar-composition}, \ificml Impact Statement\else\ificlr Ethics statement\else Broader impact statement\fi\fi\\
Extraction & The criterion of \citet[Section~5.1]{carlini2023extracting}: the $\ell_2$ distance to
the nearest training image is at most $\delta$ times $0.5$ times the mean distance to the $50$
nearest; $\delta$ is calibrated on held-out images. & \ref{par:practice},
\ref{sec:intervention-tests}, \ref{app:kernel-protocol}\\
SSCD copy & The SSCD cosine~\citep{pizzi2022self} to the nearest training image is above $c$;
$c=0.5$ and $c=0.608$ flag about $5\%$ and $1\%$ of held-out images. The SSCD copy share at $c$ is
the share of samples above $c$. & \ref{par:practice}, \ref{sec:intervention-tests},
\ref{app:kernel-protocol}, \ref{app:cifar-composition}, \ificml Impact Statement\else\ificlr Ethics statement\else Broader impact statement\fi\fi\\
Pair-average statistic & The SSCD cosine to the pixel average of the nearest pair is above $c$ and
higher than to either image of the pair. & \ref{sec:intervention-tests}, \ref{app:kernel-protocol}\\
\bottomrule
\end{tabular}
\end{table}

\paragraph{Linear-Gaussian problem.} A standard Gaussian signal $x\in\R^2$ is seen through one noisy
linear measurement, $y=Ax+\eta$ ($A$ a random $1\times2$ matrix, $\eta\sim\N(0,0.1^2)$), so its
posterior is Gaussian with covariance $\Sigmapost$; each seed draws $N=200$ training pairs. We train
a velocity network (four SiLU layers of $128$ units, $64$-dimensional time embedding) for
$2\times10^5$ Adam steps of size $10^{-3}$ on batches of $256$, perturbing every training label by
$h\omega$, at $h\in\{0.01,0.05,0.1,0.5\}$. We use five seeds; a seed sets the drawn problem as well
as the network's initialisation and data order. At $20$ training conditions per seed we draw $M=1000$
samples with $100$ RK4 steps and compare their covariance trace with $\tr\Covh$ of
Theorem~\ref{thm:endpoint}, computed from the training set (\texttt{analyze\_p7\_kernel.py};
Table~\ref{tab:p7kernel}). The ratio is averaged over conditions within a seed and then over
seeds. The label-averaging pilot of Appendix~\ref{app:intervention-protocol} uses five networks of the
same architecture and training at $h=0.1$, with their own problem seeds
(Appendix~\ref{app:intervention-protocol}).

\paragraph{CIFAR-10.} A DDPM U-Net with $35.75$M parameters is trained for $60000$ iterations on
CIFAR-10 inpainting: $N=2000$ training images in $\R^{3072}$, the label of an image is its top
half ($k=1536$), pixels are scaled to $[-1,1]$, and label noise has bandwidth $h\in\{4,5,6\}$. The network has
base width $128$, channel multipliers $1,2,2,2$, two residual blocks per level and attention at resolution
$16\times16$, and is trained by Adam with learning rate $2\times10^{-4}$ and batch size $128$. At $48$ training
conditions we draw $M=256$ samples and compare their covariance trace with $\tr\Covh$
(\texttt{reeval\_exp3\_cifar\_ddpm.py}). The conditions were fixed by index, not by outcome: with the drawn images numbered from $0$ to $1999$,
they are the labels of the images $\operatorname{round}(1999j/47)$, $j=0,\dots,47$, that is
$0,43,85,\dots,1999$. The slope is the ordinary least-squares slope of the
logarithm of the generated trace on the logarithm of the reference trace across the $48$
conditions; the exact field puts it at $1$. The original run is on one draw of the $2000$ training
images; the networks were then retrained with the same configuration on three independent draws,
the first of which is the draw of the original run (\texttt{kernel\_tracking\_uncertainty.py};
Table~\ref{tab:cifar-kernel}). The failure fractions of Section~\ref{sec:intervention-tests} come
from a further retraining with the same configuration at $h=4$ and $h=6$ (three seeds each),
integrated with RK4 in $\tau=-\log(1-t)$, step $0.02$, to $\eps=10^{-4}$ from $16$ shared sources
at each of the $48$ conditions (\texttt{exp\_c\_cifar\_transfer.py}, \texttt{summarize\_s10\_cifar.py}). A sample fails the ratio test, which \citet{yoon2023memorization} call a memorisation test,
unless its nearest training image is at most $\tfrac13$ as far as the second nearest. The population
standard deviations of these fractions over the three seeds are $0.010$ and $0.006$.

\paragraph{Where the ratio-test failures lie.} Almost none of the CIFAR-10 ratio-test failures is
near a midpoint of two training images (Table~\ref{tab:cifar-offsupport}). A second pass
integrates the same six networks in $\tau$ with step $0.02$ and compares each ratio-test failure
with its $32$ nearest training images. A sample is near a target if its distance to the target is
at most $\tfrac13$ (or $\tfrac12$) of its distance to the nearest training image. The targets are
the midpoints of pairs among these images, their convex hull, and the label average (the
kernel-weighted average of all $2000$ training images, with the weights of the sample's label at
bandwidth $h$). The analysis script of the original pass was not kept, so
\texttt{paperA\_table9\_offsupport\_targets.py} recomputes every quantity from the stored samples and
each seed's own draw of $2000$ training images alone, and Table~\ref{tab:cifar-offsupport} is its
output. It reproduces all $30$ fractions of the original pass exactly, and every stored per-sample
distance (nearest and second-nearest image, nearest midpoint, nearest segment, label average) to within
$6\times10^{-4}$; the stored pair of each sample is the pair whose segment is nearest (one exception
among $4608$ samples, a tie). The original hull solver had stopped early for $63$ of the $4608$
samples; the exact one finds them up to $0.1$ nearer the hull, and no entry of the table changes.

\paragraph{A copy-detection check.} Pixel distance can call a sample new that a perceptual test
would call a copy. We therefore embedded the $768$ samples of each network and its training images
with the SSCD copy-detection descriptor \citep{pizzi2022self} ($32\times32$ images upsampled to
$224$) and count a sample as a feature-space copy when its cosine similarity to a training image
exceeds $0.5$ (\texttt{paperA\_e7\_offsupport\_sscd.py}; each seed's network is compared with its
own draw of $2000$ training images). Pooled over the three seeds, $0.715$ ($95\%$ Wilson interval
$[0.668,0.757]$) of the ratio-test failures of the second pass ($389$ of $2304$, a fraction $0.169$ against $0.168$
in the first) at $h=4$ and $0.752$ ($[0.717,0.785]$, $622$ of $2304$, $0.270$ against $0.276$) at
$h=6$ are
feature-space copies of a training image, against $0.999$ and $1.000$ of the samples that pass it;
for the samples near the hull the shares are $0.36$ and $0.33$. For $72$--$85\%$ of the ratio-test
failures (by seed) the nearest training image in feature space is an endpoint of the nearest pair
(the pair whose segment is nearest in pixels).
The pixel average of a pair is itself a feature-space copy of its nearer endpoint for $97\%$ of the
pairs, so a cosine above $0.5$ does not separate a copy of one endpoint from a blend. The share of
samples that are nearer in feature space to the pair's pixel average than to either endpoint, with
cosine to it above $0.5$, does: it is $0.170$ at both bandwidths ($[0.136,0.210]$ and $[0.143,0.202]$) for ratio-test failures,
against at most $0.001$ for those that pass it. Most ratio-test failures are thus copies of one
training image under a perceptual criterion, and about one in six has cosine above $0.5$ to a
pair average and higher than to either image. The held-out null below calibrates the copy threshold, a test
image's largest cosine to the training images, not this comparison; its non-member baseline is
given further below. It is proximity in descriptor space and does not by itself tell a composite of two
records from a blurred sample near a blurred average; it is compatible with
Table~\ref{tab:cifar-offsupport}, whose pixel criterion asks the midpoint to be within $\tfrac13$
or $\tfrac12$ of the nearest-image distance, not merely nearer than the endpoints.

\paragraph{The copy threshold.} The threshold $0.5$ was set for full-resolution photographs, not for
upsampled $32\times32$ images, so we calibrate it on held-out images and sweep it
(\texttt{paperA\_sscd\_threshold.py}). The $10000$ CIFAR-10 test images are in no training draw; their
largest cosine to a network's $2000$ training images has median $0.41$, and $5.3$--$5.6\%$ of them
(by draw) exceed $0.5$, so $0.5$ is close to the $95\%$ quantile of this null ($0.503$, pooled over
the three draws). At the $99\%$ quantile, $0.608$, the SSCD copy share of the ratio-test failures is $0.560$
($[0.511,0.609]$) at $h=4$ and $0.571$ ($[0.532,0.609]$) at $h=6$, against at least $0.998$ of the
samples that pass it, and the share nearer the pair's pixel average than either endpoint and above
the threshold is $0.082$ and $0.077$. Over the thresholds $0.3$ to $0.95$ the SSCD copy share of the ratio-test failures falls from $1.00$ to $0$
($0.82$--$0.86$ at $0.45$, $0.51$ at $0.65$, $0.22$--$0.24$ at $0.8$), and it never exceeds the
share among the samples that pass it. The statement that most ratio-test failures are feature-space copies
therefore holds for thresholds up to the $99\%$ quantile of held-out images, which flags $1\%$ of
images that are not in the training set; at stricter thresholds it does not, and exact pixel copies
begin to fail as well (at the $99.9\%$ quantile, $0.874$, only $0.79$--$0.83$ of the samples that pass it
pass).

\paragraph{The extraction criterion of \citet[Section~5.1]{carlini2023extracting}.} A sample is
an extraction of its nearest training image when its $\ell_2$ distance to that image is at most
$\delta$ times $0.5$ times its mean distance to its $50$ nearest training images. Carlini et al.\
do not state $\delta$ for CIFAR-10, so we calibrate it as the SSCD threshold, on the $10000$ test
images scored against each draw: $\delta=1.273$ flags $1\%$ of them and $\delta=0.899$ flags
$0.1\%$ (\texttt{paperA\_carlini\_criterion.py}). A sample that passes the ratio test has a
criterion value of at most $\tfrac13\cdot\tfrac{100}{49}<0.69$, because its mean distance to the
$50$ nearest images is at least $\tfrac{49}{50}$ of its distance to the second nearest, so every
such sample is an extraction at both thresholds. At $\delta=1.273$, $0.973$ ($95\%$ Wilson interval
$[0.966,0.979]$; $h=4$) and $0.963$ ($[0.954,0.970]$; $h=6$) of all $2304$ samples are extractions,
including $0.841$ and $0.862$ of the ratio-test failures. At $\delta=0.899$ the shares are $0.930$
and $0.883$ of all samples and $0.584$ and $0.566$ of the failures. Per network, the extractions at
$\delta=1.273$ reproduce $274$ to $325$ distinct training images at $h=4$ and $422$ to $460$ at
$h=6$. \citet{carlini2023extracting} report $1280$ extracted images, $2.5\%$ of CIFAR-10, among
$2^{20}$ unconditional samples of models trained on all $50000$ images. Our networks are trained on
$2000$ images and complete the top half of one, so the two shares are not comparable as rates.
Figure~\ref{fig:network-samples} shows samples of one network of this integration with both tests.

\begin{figure}[htb]
\centering
\includegraphics[width=\textwidth]{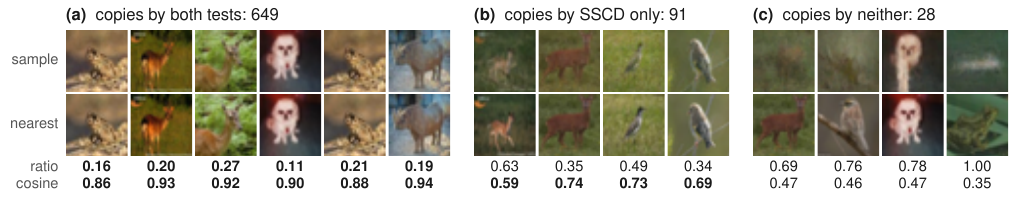}
\caption{\textbf{Most samples of a CIFAR-10 network trained with label noise are copies of training images.} One of the six networks
($h=4$, seed~$0$, second integration), the one with the most copies: $740$ of its $768$ samples ($0.964$) are copies by at least one of
the two tests, against $0.917$ to $0.953$ for the other five. Under each sample: the training image nearest in pixels; ratio: its
distance over that of the second nearest (a copy up to $\tfrac13$); cosine: the largest SSCD cosine to any training image (a copy above
$0.5$), which in three columns of (c) belongs to an image other than the one shown. Bold: a copy by that test. Each panel shows the
first such sample of each of the first training conditions that have one ($6$ of $48$, $4$ of $32$ and $4$ of $17$).}
\label{fig:network-samples}
\end{figure}

\paragraph{Non-member controls.} The $10000$ CIFAR-10 test images are in no training draw. Scored
with the same instruments against each of the three draws (\texttt{nonmember\_controls.py}), the
ratio test fails all but $1$, $0$ and $2$ of them, so failing it does not make an
image new; the test images lie farther from the training images
(median nearest distance $20.6$ to $20.7$) than the ratio-test failures ($6.5$ and $6.7$). The samples that
both fail the ratio test and are not copies make up $0.048$ ($95\%$ Wilson interval $[0.040,0.058]$; by
seed $0.036$ to $0.061$) of all $2304$ samples at $h=4$ and $0.067$ ($[0.057,0.078]$; by seed
$0.049$ to $0.083$) at $h=6$ at cosine $0.5$, and $0.074$ ($[0.064,0.086]$) and $0.116$
($[0.103,0.130]$) at $0.608$. At cosine $0.5$, $0.952$ and $0.933$ of all samples are thus copies by at least one of the
two tests. The samples of one network share sources and conditions, so the
Wilson intervals, which treat them as independent, may be too narrow; the by-seed ranges show the
spread across networks. With the pair chosen as for the samples, $14$,
$17$ and $24$ of the test images that fail the ratio test ($0.0014$ to $0.0024$) have cosine above $0.5$ to the
pair's pixel average and higher than to either endpoint, and none at $0.608$, against $0.170$ and
$0.082$ and $0.077$ of the ratio-test failures. Without the cosine floor the order reverses:
$0.455$ to $0.465$ of the test images are nearer the pair average than either endpoint, against
$0.290$ ($[0.248,0.337]$) and $0.318$ ($[0.283,0.356]$) of the ratio-test failures. Being nearer a
pair average than either image is thus common for an image far from both. At cosine $0.5$ the
contrast comes from the floor: $0.645$ and $0.641$ of the ratio-test failures clear it, against
$0.007$ to $0.008$ of the test images that fail the ratio test, and of those that clear it $0.263$
($[0.212,0.321]$) and $0.266$ ($[0.225,0.311]$) of the samples and $0.197$ to $0.300$ of the test
images are nearer the pair average than either endpoint. At $0.608$, $23$, $20$ and $19$ test images
clear the floor and none of them is nearer the pair average than either endpoint, against $0.235$ and $0.251$ of
the samples that clear it; so few test images do not support a comparison. This does not show that they are composites of two records, and the test
images are not matched to the samples in sharpness, so the baseline does not control for blur. In
pixels, no test image that fails the ratio test is near a pair midpoint at ratio $\tfrac12$, and $1$ of $29997$
is near the hull at $\tfrac13$, against $0.007$ to $0.029$ and $0.13$ to $0.37$ of the ratio-test
failures (Table~\ref{tab:cifar-offsupport}), a contrast subject to the same caveat. At the calibrated thresholds the test images' own SSCD copy share is
fixed by the calibration and is not a measurement.

\paragraph{The exact field at the same cutoff.} The networks are integrated by RK4 to
$\eps=10^{-4}$. At that cutoff the exact label-noise field at a query $y$ has the law
$\sum_ip_i^{(h)}(y)\N(ta_i,\eps^2I_d)$ of the interpolant (Step~2 of the proof of
Theorem~\ref{thm:endpoint}(a)). A sample
$x=ta_i+\eps Z$ is at distance $r=\eps|Z-a_i|$ from $a_i$. If $r<g/4$, where $g$ is the least
distance between two training images, every other image is farther than $g-r>3r$, so the sample
passes the ratio test. In the three draws $g\ge7.24$ on the $[-1,1]$ pixel scale and $|a_i|\le52$, so a
ratio-test failure needs $|Z|>1.8\times10^4$, which has probability below $e^{-10^8}$ for
$Z\sim\N(0,I_{3072})$. Truncation at $\eps=10^{-4}$ therefore explains the failure fractions
of neither integration. The runs of the first integration also integrate the exact field from the
same sources, by RK4 in
$\tau$ with step $0.005$ in double precision (within RK4's stability bound along every path): none
of its samples fails the ratio test at $\eps=10^{-4}$ for any of the six networks. Integrated with step
$0.04$, the networks' failure fractions change by at most $0.008$, and at least $0.97$ of their
samples have the same nearest training image at both steps. Discretisation thus explains little of the fractions, and
the gap is the networks' fit. Table~\ref{tab:cifar-sources} gives the counts.

\emph{Less copying need not last.} We have not tested how these fractions change with training. Where an
intervention only reweights the exact field, a reduction of copying that comes from the fit is not
guaranteed and may shrink as the fit improves.

\begin{table}[htb]
\caption{The ratio-test failures of the CIFAR-10 networks come from their fit, not from the cutoff or the
step. Failures among the $768$ samples of each network, seeds $0$, $1$ and $2$ in order, and their mean
fraction with the population standard deviation over the seeds in parentheses. The first row is the setting of
Section~\ref{sec:intervention-tests}. The next three change the step or the cutoff, and the last the field:
the exact label-noise field of each network's own training images, at the same conditions and from the same
sources.}
\label{tab:cifar-sources}
\centering\small
\begin{tabular}{@{}lllcccc@{}}
\toprule
& & & \multicolumn{2}{c}{$h=4$} & \multicolumn{2}{c}{$h=6$}\\
\cmidrule(lr){4-5}\cmidrule(l){6-7}
field & step in $\tau$ & cutoff $\eps$ & failures & fraction & failures & fraction\\
\midrule
network & $0.02$ & $10^{-4}$ & 118, 132, 136 & $0.168$ ($0.010$) & 209, 219, 209 & $0.276$ ($0.006$)\\
network & $0.04$ & $10^{-4}$ & 119, 133, 138 & $0.169$ ($0.010$) & 203, 216, 210 & $0.273$ ($0.007$)\\
network & $0.02$ & $10^{-3}$ & 118, 132, 136 & $0.168$ ($0.010$) & 208, 219, 209 & $0.276$ ($0.006$)\\
network & $0.02$ & $10^{-2}$ & 121, 133, 136 & $0.169$ ($0.008$) & 211, 222, 214 & $0.281$ ($0.006$)\\
exact & $0.005$ & $10^{-4}$, $10^{-3}$ and $10^{-2}$ & 0, 0, 0 & $0$ & 0, 0, 0 & $0$\\
\bottomrule
\end{tabular}
\end{table}

\paragraph{Per-record exposure.} For the training draw of the CIFAR-10 runs ($N=2000$, seed~$0$,
labels the top halves, pixels in $[-1,1]$) \texttt{paperA\_exposure\_per\_record.py} computes, at the
$48$ conditions above, which are chosen by index and so independently of these weights, and at all $2000$ training labels, the self-weight $p_i^{(h)}(y^i)$, the largest
weight and $n_{\mathrm{eff}}$, on a CPU
(\texttt{results/paperA\_exposure\_20261214/summary.json}). Over all $2000$ labels the median
self-weight is $0.933$ at $h=4$ and $0.151$ at $h=6$, and it is at least one half for $1678$ labels ($84\%$) at $h=4$,
$990$ ($50\%$) at $h=5$ and $349$ ($17\%$) at $h=6$, where the largest is $0.996$. As pixel noise these bandwidths are
large: $h=4$ and $h=6$ are two and three times the whole range $[-1,1]$ of a pixel. The exposure is still this high
because two labels differ in many of their $1536$ coordinates at once. With $k$ independent queries at $y^i$, record $i$ is returned at least once with probability
$1-(1-p_i^{(h)}(y^i))^k$: at the median over the $48$ conditions, $0.995$ after two queries at $h=4$ and $0.80$ after ten at $h=6$. A label $y^i$ is a vertex of the convex hull
of the labels when some $u$ has $\langle u,y^j-y^i\rangle<0$ for every $j\ne i$; the script searches
for such a $u$ by the Frank--Wolfe method on the Gram matrix of the labels and found one for each
of the $2000$ labels, the smallest normalised margin
$\min_j\langle u,y^j-y^i\rangle/(|u||y^j-y^i|)$ being $2.2\times10^{-5}$ in double precision.

\begin{table}[htb]
\caption{The CIFAR-10 ratio-test failures of networks trained with label noise are not near
equal-weight pair midpoints. This concerns label-noise sampling only, not composed sampling. The
columns use pixel-distance ratios; the copy-detection check in the text finds that most ratio-test
failures are still feature-space copies of one training image. Fail ratio test: fraction of the
$768$ samples per network at $\eps=10^{-4}$. Other columns: fraction of the ratio-test failures
near each target, at the distance ratio given; ranges over three seeds.}
\label{tab:cifar-offsupport}
\centering\small
\begin{tabular}{@{}lccccc@{}}
\toprule
$h$ & fail ratio test & pair midpoint, $\tfrac13$ & pair midpoint, $\tfrac12$ & hull, $\tfrac13$ & label average, $\tfrac13$\\
\midrule
$4$ & $0.155$--$0.177$ & $0.000$ & $0.007$--$0.029$ & $0.21$--$0.37$ & $0.000$\\
$6$ & $0.260$--$0.281$ & $0.000$--$0.005$ & $0.014$--$0.019$ & $0.13$--$0.27$ & $0.000$\\
\bottomrule
\end{tabular}
\end{table}

\begin{table}[htb]
\caption{Label noise on the linear-Gaussian problem: mean $\pm$ population standard deviation
over five seeds, $2\times10^5$ iterations. For $h\ge0.05$ the generated variance follows the
reference $\tr\Covh$ of Theorem~\ref{thm:endpoint}, not the posterior variance $\tr\Sigmapost$. This
is agreement in a second moment and does not identify the learned law. At $h=0.01$ the reference
is nearly degenerate and the per-seed ratio ranges from $0.92$ to $1.96$. That $\tr\Covh$ is close
to $\tr\Sigmapost$ near $h=0.1$ is a coincidence of this problem.}
\label{tab:p7kernel}
\centering\small
\begin{tabular}{lcccccc}
\toprule
$h$ & $\tr\Covh$ & $\tr\Sigmapost$ & generated $\tr\Cov$ & ratio to $\tr\Covh$ & ratio to $\tr\Sigmapost$ & $n_{\mathrm{eff}}$\\
\midrule
0.01 & 0.583 & 1.018 & $0.673\pm0.187$ & $1.308\pm0.376$ & 0.66 & 3.5\\
0.05 & 0.921 & 1.018 & $0.926\pm0.169$ & $1.002\pm0.050$ & 0.91 & 13.6\\
0.10 & 1.004 & 1.018 & $1.001\pm0.173$ & $0.994\pm0.039$ & 0.98 & 26.0\\
0.50 & 1.281 & 1.018 & $1.294\pm0.166$ & $1.011\pm0.022$ & 1.27 & 101.5\\
\bottomrule
\end{tabular}
\end{table}

\begin{figure}[htb]
\centering
\IfFileExists{figures/fig_kernel_tracking.pdf}{\includegraphics[width=\textwidth]{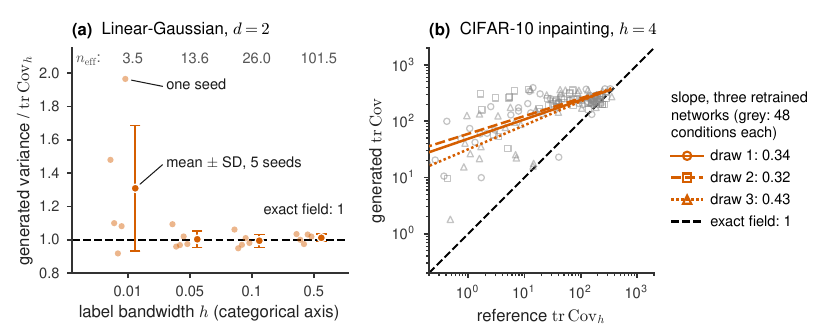}}{\fbox{kernel-tracking figure pending}}
\caption{Networks trained with label noise follow the reference $\tr\Covh$ of
Theorem~\ref{thm:endpoint} in $d=2$, not on CIFAR-10. (a) Linear-Gaussian problem, $d=2$, $N=200$: generated variance
divided by $\tr\Covh$ at each bandwidth $h$ (equally spaced), one light dot per seed and the mean $\pm$ population
standard deviation over five seeds, with the effective number of atoms $n_{\mathrm{eff}}$ above
each $h$. The dashed line at $1$ is the exact-field value. The networks follow it for $h\ge0.05$;
at $h=0.01$ the reference is nearly degenerate and the seeds disagree (Table~\ref{tab:p7kernel}).
(b) CIFAR-10 inpainting at $h=4$: generated against reference variance on log scales, one point
per condition ($48$, grey), for networks retrained on three independent draws of the training set, each
with its least-squares line. The slopes are $0.34$, $0.32$ and $0.43$, against $1$ for the exact
field (dashed). Only $h=4$ is drawn, where the reference spans the most decades;
Table~\ref{tab:cifar-kernel} gives $h=5$ and $h=6$, and at $h=6$ the reference spans less than two
decades and the slope is not determined.}
\label{fig:kernel-tracking}
\end{figure}

\begin{table}[htb]
\caption{Label noise on CIFAR-10, $48$ conditions with $M=256$ samples each. Median ratio: median
over conditions of the generated $\tr\Cov$ over $\tr\Covh$, with a $95\%$ bootstrap interval.
Slope: across-condition log--log slope of generated against reference variance, which the exact
field puts at $1$, with a standard error robust to unequal residual variance (HC3; the ordinary
least-squares values are $0.037$, $0.049$ and $0.058$). Decades: range of the reference over the
conditions. The last two columns give the slopes of networks retrained on three draws of the
training set, the first being the draw of the original run, and their mean with a $95\%$
$t$-interval over the draws.}
\label{tab:cifar-kernel}
\centering\small
\setlength{\tabcolsep}{4pt}
\begin{tabular}{cccccccc}
\toprule
& \multicolumn{5}{c}{original run, one draw of the training set} & \multicolumn{2}{c}{slope, three draws}\\
\cmidrule(lr){2-6}\cmidrule(l){7-8}
$h$ & $n_{\mathrm{eff}}$ & median ratio & slope (s.e.) & $R^2$ & decades & each & mean [$95\%$]\\
\midrule
$4$ & $2.6$ & $5.30$ \,[$2.24$, $7.45$] & $0.481$ $(0.039)$ & $0.785$ & $4.57$ & $0.34$, $0.32$, $0.43$ & $0.36$\,[$0.22$, $0.51$]\\
$5$ & $16.4$ & $1.38$ \,[$1.18$, $1.78$] & $0.349$ $(0.142)$ & $0.522$ & $2.16$ & $0.28$, $0.55$, $0.46$ & $0.43$\,[$0.09$, $0.77$]\\
$6$ & $74.9$ & $1.15$ \,[$1.08$, $1.18$] & $-0.156$ $(0.108)$ & $0.135$ & $0.74$ & $0.08$, $0.41$, $0.60$ & $0.36$\,[$-0.28$, $1.01$]\\
\bottomrule
\end{tabular}
\end{table}

\subsection{Interventions}
\label{app:intervention-protocol}

\paragraph{Phase diagram.} Figure~\ref{fig:tie-mechanism}(c) shows a $41\times39$ grid with
$\log_{10}w\in[-3,2]$ and $B\in[0.25,4]$. Each cell above the threshold is an exact-flow computation with
the stopping rules and bisection of Figure~\ref{fig:composition}; below it $P_0=0$ by
Theorem~\ref{thm:composition}(b). \texttt{make\_phase\_diagram\_figure.py} computes and draws it.

\paragraph{Exact flows in the figures.} \texttt{exact\_flow\_paths.py} integrates the flows that
\texttt{make\_exact\_flow\_figures.py} draws in Figures~\ref{fig:overview}, \ref{fig:flow-plane}
and~\ref{fig:flow-cifar} (RK4 in $\tau$, steps below the stability bound of the field).
\emph{Two atoms} (Figure~\ref{fig:overview}): $a_1=1$, $a_2=-1$, $\pi_0=\N(0,1)$ and $B=1$, so
$w_c=0.724$. The field of a prior with half log-odds $b$ of $a_1$ against $a_2$ has the posterior mean
$\tanh(\zeta+b)$. We take $b=0$ in (a) and for $v^\star_{\mathrm{unc}}$, $b=B$ in (b), for $v_p$ in (c)
and (d) and for $v_1$, and $b=-B$ for $v_q$ and $v_2$, with $w=2w_c$ in (c) and (e) and $c=-\tfrac12$ in
(d). The thin paths start at the $20$ quantiles $(k-\tfrac12)/20$ of $\pi_0$, the black one at $0.4$. The map
$x_0\mapsto x_t$ is increasing, so the paths of a grid of sources give the density of $x_t$.
The sources of two endpoints are separated by a path that ends at a repelling zero of the profile
function; followed backwards, these paths give $a_1$ the probabilities $0.5$, $0.881$, $0.995$ and
$0.026$ in (a)--(d), and in (e) $0.406$ to the midpoint, as in Table~\ref{tab:composition}, and $0.297$ to
each atom. \emph{Triangle} (Figure~\ref{fig:flow-plane}): the atoms and fields of
Figure~\ref{fig:unrolled}; each of (a)--(d) uses the same $400$ sources from $\N(0,I_2)$ (seed
$20261224$), with the endpoints classified as there, and (e)--(h) are further maps of that run. \emph{Images} (Figure~\ref{fig:flow-cifar}): the pair of training images $1578$
and $1677$ and the $512$ sources of Appendix~\ref{app:cifar-composition}, integrated in the field of all
$2000$ images; at $w_c/2$ and $2w_c$ every one of the $512$ endpoints is the one found there. The path drawn in
black and as images is that of the first source that ends at $a_i$ in (a) and (b), at $a_i$ or $a_j$ in (c) and
at $z$ in (d).

\begin{widefigure}[t]
\centering
\includegraphics[width=\textwidth]{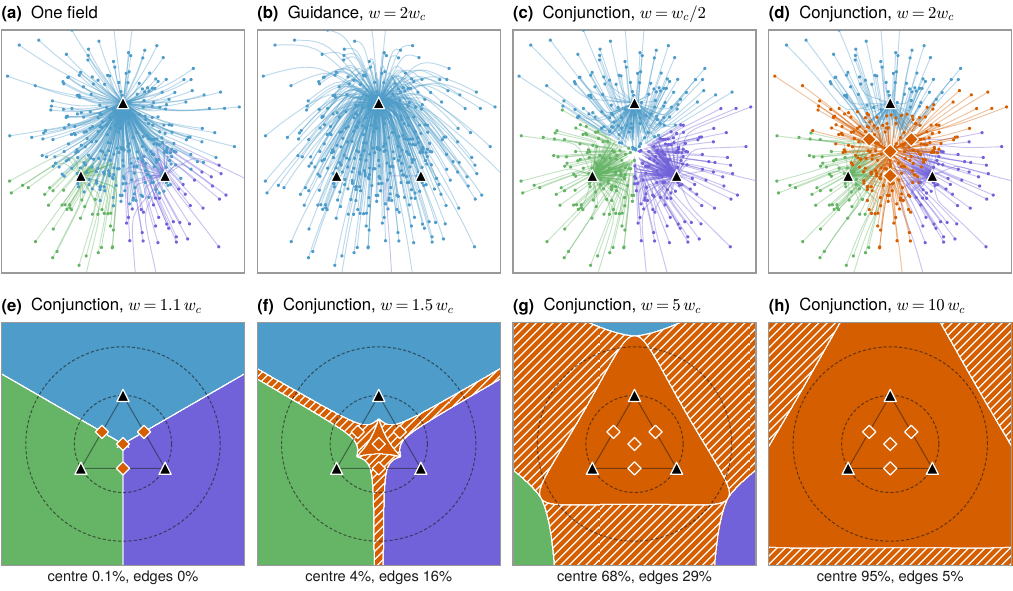}
\caption{\textbf{On the triangle, every path of one field, of guidance and of the conjunction below $w_c$ ends on a
training atom; above $w_c$ a growing share ends on blends.} (a)--(d) Paths of the same $400$ Gaussian
sources (dots), coloured by their endpoint: a training atom (triangles) or a blend (diamonds: the centre and
the edge midpoints). (e)--(h) Endpoint of every initial point, drawn as in Figure~\ref{fig:unrolled}(c),
which shows $w=2w_c$ (hatched: an edge midpoint); below: shares of $32768$ Gaussian sources. The centre
attracts for $w>w_c$, the edge midpoints for $w>1.368\,w_c$.}
\label{fig:flow-plane}
\end{widefigure}

\begin{widefigure}[t]
\centering
\includegraphics[width=\textwidth]{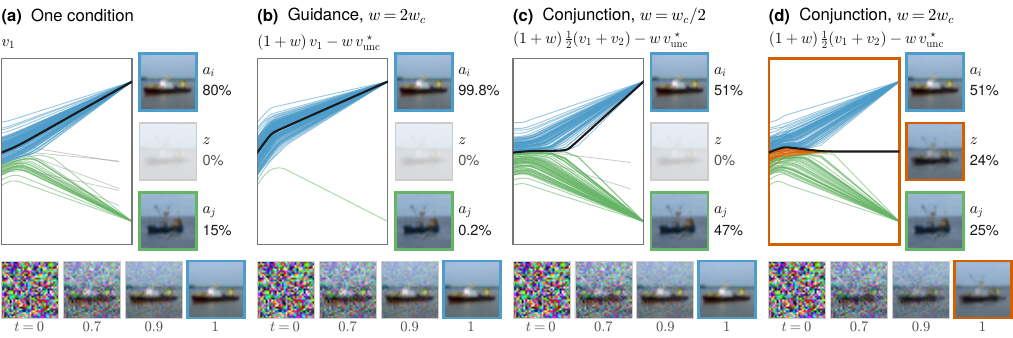}
\caption{\textbf{On CIFAR-10, the same noise ends at a training image under one condition, under guidance and under
the conjunction below $w_c$, and at the average of two training images above $w_c$.} Exact flows on
$2000$ images; $v_1$ and $v_2$ favour the images $a_i$ and $a_j$, $z$ is their midpoint, and $B=1$. Top: paths of $128$
sources from $t=0$ (left) to $t=1$ (right); height: $\langle x_t-tz,a_i-a_j\rangle/2r^2$ with
$r=|a_i-a_j|/2$, which ends at $1$, $0$ and $-1$ at $a_i$, $z$ and $a_j$; grey: paths to other images, up to
$t=0.9$. Percentages: of all $512$ sources. Bottom: the state $x_t$ on the black path.}
\label{fig:flow-cifar}
\end{widefigure}

\begin{figure}[t]
\centering
\includegraphics[width=0.98\textwidth]{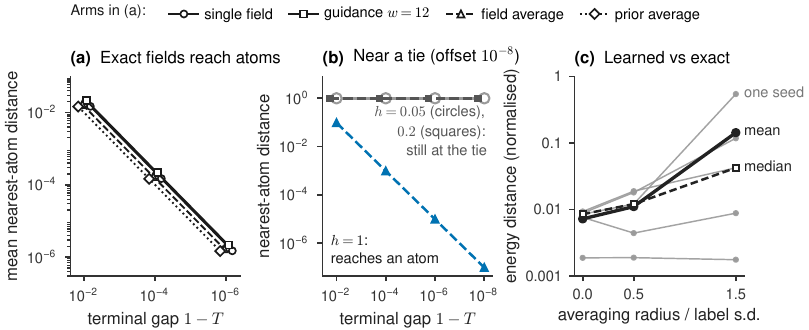}
\caption{Intervention diagnostics. (a) Mean exact-field finite-cutoff distances for $d=2$,
random atoms, $h=1$, averaged over five geometry seeds; the four arms coincide, and their markers
are offset horizontally (by factors of $1.3$) so that all show. (b) Sources at offset $10^{-8}$ from
a symmetric tie under field averaging, nearest-atom distance against the terminal gap. At $h=1$
(blue triangles) the source reaches an atom; at $h=0.05$ and
$0.2$ (grey circles and squares, the squares offset by a factor $1.8$) it is still at the tie at
the cutoff. Grey, not vermillion,
because these limits are atoms too: delayed departure at a finite cutoff does not imply an
off-support limit. (c) Learned versus exact field averages from five checkpoints: energy distance of
the learned to the exact average at fresh labels (normalised, log scale), against the averaging radius, for
each seed (grey), their mean, which one seed pulls up, and their median (dashed).}
\label{fig:intervention-validation}
\end{figure}
\begin{table}[t]
\caption{Learned versus exact label averages across five problem seeds. Energy is normalised by
the square root of the analytic posterior trace; conditions and samples are nested within
seeds, so these are descriptive values, not hypothesis tests.}
\label{tab:learned-averages}
\centering\small
\begin{tabular}{@{}rrrr@{}}
\toprule
$r/\operatorname{sd}(y)$ & Training energy & Fresh energy & Fresh seed range\\
\midrule
0 & 0.005627 & 0.007227 & 0.001876--0.009327\\
0.5 & 0.011200 & 0.011054 & 0.001887--0.018859\\
1.5 & 0.289771 & 0.143176 & 0.001758--0.544995\\
\bottomrule
\end{tabular}
\end{table}

\paragraph{Exact-field stress test.} Geometry seeds 201--205 generate $N=12$ atoms in dimensions
$2$ and $8$; the near-duplicate control moves the second atom to distance $0.02$ from the first.
For each $h\in\{0.3,1\}$ the arms are guidance at $w=0,3,12$, a uniform average of five fields at
label offsets $\{-2,-1,0,1,2\}h$, and the field of the average of their normalised priors. Each
cell uses 128 common Gaussian sources and double-precision log-time RK4 with 256 or 512 steps per
segment through the gaps $10^{-2},10^{-4},10^{-6}$. The 200 cells are nested within five geometry
seeds. Doubling the
log-time RK4 resolution leaves every atom assignment unchanged. Field and prior averages differ
in paired assignments by up to $31.25\%$, so they are distinct interventions.
Table~\ref{tab:stress} summarises the test.

\begin{table}[htb]
\caption{Exact-field stress test: wherever the theorems exclude a blend, no sample at the
terminal gap $10^{-6}$ exceeds the prespecified $1\%$ of the minimum atom separation, and field and
prior averages are distinct interventions.
Figure~\ref{fig:intervention-validation}(a) shows the finite-cutoff distances. These are
finite-time consistency checks, not a numerical proof.}
\label{tab:stress}
\centering\small
\begin{tabular}{@{}>{\raggedright\arraybackslash}p{0.52\textwidth}>{\raggedright\arraybackslash}p{0.42\textwidth}@{}}
\toprule
setting or result & value\\
\midrule
geometry seeds; dimensions; atoms & five; $d\in\{2,8\}$; $N=12$, random and near-duplicate\\
bandwidths; arms & $h\in\{0.3,1\}$; single field, guidance ($w=3,12$), label average, prior average\\
paired cells; common sources per cell; terminal gap & $200$; $128$; $10^{-6}$\\
\midrule
largest cellwise 95th percentile of the nearest-atom distance & $6.11937\times10^{-6}$\\
samples beyond the prespecified threshold of $1\%$ of the minimum atom separation & none\\
\bottomrule
\end{tabular}
\end{table}

\paragraph{Positive control.} \texttt{stress\_positive\_control.py} transcribes the oracle field and
the fixed-step RK4 of the stress test into double-precision NumPy and applies them to the guided
average of two conditional fields with log priors $(\mp B,\pm B)$ on the atoms $(-1,0)$ and
$(1,0)$, $B=1$, at $w/w_c\in\{0.9,1.1,2,10\}$, with $4096$ sources drawn from $\N(0,I_2)$ (seed
$20261121$). Each of the three segments has length $\log100=4.605$ in $\tau$, so its $256$ or $512$ equal steps are
$0.0180$ or $0.0090$. The second coordinate decays like $e^{-\tau}$, and the first follows the
one-dimensional composite of Theorem~\ref{thm:composition}, so the exact basin of the midpoint is
the interval of first coordinates found by bisection below. For each source the script compares the
fixed-step endpoint, called at the midpoint when it lies within $0.05$ of it, with membership of
the exact interval: there is no disagreement at any gap, step count or guidance strength. The
captured endpoints lie within $2.25\times10^{-17}$, $2.25\times10^{-19}$ and $2.25\times10^{-21}$ of
the midpoint along the line of the atoms, and within $0.0371$, $3.71\times10^{-4}$ and
$3.71\times10^{-6}$ across it, at the gaps $10^{-2}$, $10^{-4}$ and $10^{-6}$.

\paragraph{The stress test cannot see an attracting tie.} None of the arms above has an attracting
off-support candidate, so a scheme biased towards the atoms would pass the test as well. We therefore
gave the same fixed-step log-time RK4, with the same $256$ and $512$ steps per segment and the
same terminal gaps, the guided average of two conditional fields on the atoms $(\pm1,0)$ in $d=2$,
with $B=1$, $w/w_c\in\{0.9,1.1,2,10\}$ and $4096$ Gaussian sources. With the field coded through
the logits $-|x-ta|^2/2\eps^2$, as in the stress test, it ends at the midpoint exactly the sources
in the basin computed by the stiff integrator of the guided label averaging below, $0$, $201$, $1681$ and $4046$ of them: fractions $0$, $0.049$, $0.410$ and $0.988$,
against basin probabilities $0$, $0.050$, $0.406$ and $0.991$ under $\pi_0$. This agreement is a
rounding effect. In the last steps of the first segment the step exceeds the stability bound of
RK4 for the linearisation at the tie by a factor of about $27$ at $w=2w_c$. The captured trajectories have
already reached $|x_1|\approx10^{-17}$, where the logits no longer resolve $x_1$ and the computed
field is exactly symmetric. With the same field coded in the blow-up coordinate $\zeta=tx_1/\eps^2$,
the scheme ejects these trajectories: no source ends at the midpoint, except $0.049$ at
$w=1.1\,w_c$ with $512$ steps and the gap $10^{-2}$ only, and the $1\%$ criterion flags nothing.
Detection also depends on the coordinates. Translating both atoms by $c=(0.25,0)$ translates each
exact path by $tc$ for the same source. Among the first $256$ sources, $108$ and $252$ belong to
the midpoint basin at $2w_c$ and $10w_c$. In the logit coding, both RK4 resolutions recover all of
them at the origin and none within $0.05$ of the translated midpoint at all three cutoffs. So the
fixed-step stress test does not detect attracting ties. Its arms are consistency checks of
theorems that exclude them; where an attracting tie exists, every number we report comes from the
stiff integrator with stopping rules taken from the proofs, and the CIFAR-10 basins below are
classified in profile coordinates (Appendix~\ref{app:intervention-protocol}).

\paragraph{Ties.} In one dimension the atoms and labels are $\{-1,1\}$, with initial sources
$0,\pm10^{-12},\pm10^{-8},\pm10^{-4},\pm10^{-2}$ and $h\in\{0.05,0.2,1\}$. We compare the average of
the two exact label fields, the uniform-prior field, and the hard-conditioning average, whose field is
$-x/\eps$ and whose endpoint is $0$. A follow-up to gap $10^{-18}$ shows departure toward the
atoms for positive offsets under fixed-step refinement, but DOP853 (relative tolerance $10^{-11}$,
absolute $10^{-30}$) fails in four of six selected cases at $h=0.05,0.2$ because the required
step falls below floating-point spacing; we retain these failures.
Near the symmetric tie, sources at small offsets stay close to the midpoint until very small gaps
(Figure~\ref{fig:intervention-validation}(b)).

\paragraph{Guided label averaging.} \texttt{composition\_counterexample.py} integrates $x$ with
Radau (relative tolerance $10^{-11}$, absolute $10^{-13}$) up to $\tau=0.5$ and then
$\dot \zeta=\beta F(\zeta)+(1+\eps/t)\zeta$. Every $0.25$ units of $\tau$ it checks two stopping rules, each
forward invariant: $\zeta$ beyond $\max(0,\text{largest root of }F)$ (limit $1$) or below
$\min(0,\text{smallest root})$ (limit $-1$); or $|\zeta-\zeta_\star|\le\delta$ around a root with
$F(\zeta_\star-\delta)>0>F(\zeta_\star+\delta)$ and $\beta\min\{F(\zeta_\star-\delta),-F(\zeta_\star+\delta)\}>
(1+\eps/t)(|\zeta_\star|+\delta)$ (limit $0$). Roots are bracketed on a grid over $[-60,60]$ and refined
by Brent's method. The basin of $0$ is an interval located by bisection to relative tolerance
$10^{-12}$, and its probability is computed under $\N(0,1)$. Table~\ref{tab:composition} lists the probabilities at $w/w_c\ge1.1$ shown in Figure~\ref{fig:composition}(b), and Table~\ref{tab:threshold-scaling} the near-threshold ones. Below the threshold the stopping rule labels every source other than $0$ an atom at its first
check; just above it the computed basin probability grows linearly, as $\sqrt{2/\pi}\,(w/w_c-1)/\cosh B$ to within $0.01\%$ at $w=1.0003w_c$, a formal
law derived in Appendix~\ref{apx:threshold-scaling}.
\begin{algorithm}[htb]
\caption{Midpoint basin of guided label averaging (Theorem~\ref{thm:composition}): stiff
integration with stopping rules from the proof, and bisection}
\label{alg:stiff}
\begin{algorithmic}[1]
\Require $B$, $w$; tolerances and the switch time $\tau_{\mathrm{sw}}$, check spacing
  $\Delta\tau$, root grid and bisection tolerance as in the text
\State Bracket the roots of $F_w$ \eqref{eq:composition-mean} on a grid and refine them by Brent's
  method; let $\zeta_{\min},\zeta_{\max}$ be the smallest and largest
\Function{Limit}{$x_0$}
  \State integrate $x$ with Radau up to $\tau_{\mathrm{sw}}$; then integrate
    $\dot\zeta=\beta F_w(\zeta)+(1+\eps/t)\zeta$ in $\tau$
  \Loop\ every $\Delta\tau$ units of $\tau$ \Comment{each rule is forward invariant}
    \If{$\zeta>\max(0,\zeta_{\max})$} \Return $1$
    \ElsIf{$\zeta<\min(0,\zeta_{\min})$} \Return $-1$
    \ElsIf{$|\zeta-\zeta_\star|\le\delta$ for a root $\zeta_\star$ with
      $F_w(\zeta_\star-\delta)>0>F_w(\zeta_\star+\delta)$ and
      $\beta\min\{F_w(\zeta_\star-\delta),-F_w(\zeta_\star+\delta)\}>(1+\eps/t)(|\zeta_\star|+\delta)$}
      \State \Return $0$
    \EndIf
  \EndLoop
\EndFunction
\State Flows on the line preserve order, so $\{x_0:\textsc{Limit}(x_0)=0\}$ is an interval
  $[x_-,x_+]\ni0$
\State Find $x_+$ by bisection between a point with limit $0$ and one with limit $1$, and $x_-$
  likewise, to the bisection tolerance
\State \Return $P_0=\Pr_{\N(0,1)}\bigl([x_-,x_+]\bigr)$
\end{algorithmic}
\end{algorithm}
The numerical unstable roots agree with the closed form $\cosh \zeta_u=\sqrt w\sinh B$.
In the notation of Theorem~\ref{thm:composition}(c), with the weight $\lambda_k$ paired with $B_k$ and $w=1$ ($13.2\,w_c$ at $B=2$), the symmetric case $\lambda=(\tfrac12,\tfrac12)$, $(B_1,B_2)=(2,-2)$, $B_u=0$ has midpoint probability $0.891$ (Table~\ref{tab:composition}). Unequal weights $\lambda=(0.6,0.4)$ give $0.742$, unequal $(B_1,B_2)=(2,-1.5)$ give $0.781$, $B_u=0.3$ gives $0.863$, and $\lambda=(0.55,0.45)$, $(B_1,B_2)=(2.2,-1.8)$ and $B_u=-0.2$ together give $0.711$ (\texttt{composition\_counterexample.py}). The bisection starts from a source in the basin, found by a search outward from $x_0=0$. These perturbations keep a basin of positive probability, consistent with Theorem~\ref{thm:composition}(c), which does not predict its size.
The two-atom continuation described under ``Guided label averaging on CIFAR-10'' below, from the full-field handoff, returns a positive midpoint fraction for every
pair at $2w_c$: $917$ of $4096$ pair--source combinations ($0.224$) over the eight pairs selected
for their margin and $309$ of $6144$ ($0.050$) over the twelve random ones.

\paragraph{All blends in the spectral configurations.} We integrate the exact flow of
Theorem~\ref{thm:spectral} in four configurations whose atoms all lie on the unit sphere around
$z=0$, so that every atom is tied and \eqref{eq:pf:spec:blowup} has no off-tie term. Two are a
triangle in $d=2$ and a regular nine-vertex simplex in $d=8$, each with one conditional prior
favouring each vertex (log-weight $\kappa=2$). The other two are a rectangle in $d=2$ and a $256$-vertex box in
$d=8$ with product priors; at $w=1$ the profile $\xi=0$ is a saddle with negative $\tr\Gamma$,
where the trace test of Lemma~\ref{lem:volume} is silent. Every repelling or saddle profile ends
with no source at $z$. Every sink profile in $d=2$ keeps a stable positive fraction of the sources
($0.001$, $0.141$, $0.678$ for the triangle at $1.1,2,5\,w_c$). In $d=8$ the basins of $z$ are
smaller: $0.021$ for the simplex at $5\,w_c$ and $0.002$ (one of $512$ sources) for the box at
$w=5$, and below the sampling resolution of $1/2048$ for the simplex at $1.1$ and $2\,w_c$
(Table~\ref{tab:spectral}). These fractions count the
centre only, and on the triangle the centre is not the only blend: the edge midpoints are ties of
two atoms that attract for $w>1.368\,w_c$ and have probability $0$ at or below this value
(Section~\ref{sec:conjunction}; at the value itself by Theorem~\ref{thm:wc}, whose conjunction
allows any priors off the edge, here with $B/2$ for $B$ and $2(1+w)/3-1$ for $w$). With $32768$ sources, each classified by the candidate it
converges to (Algorithm~\ref{alg:classify}), the exact flow ends $0.131$, $0.409$ and
$0.460$ of the mass at the centre, the edge midpoints and the training atoms at $2w_c$
(Figure~\ref{fig:unrolled}c), $0.681$, $0.294$ and $0.025$ at $5w_c$, and $0.950$, $0.050$ and
$0.0001$ at $10w_c$, with standard errors at most $0.003$; at $1.1\,w_c$ no source ends at an edge
midpoint. The other configurations have further blends. On the simplex the centroid of a face with
$k$ vertices is a tie of $k$ atoms at which the other $9-k$ conditions act as the unconditional
field, and its profile $\xi=0$ attracts for $w>9/(k\,m_k^2)-1$, $m_k=(e^\kappa-1)/(e^\kappa+k-1)$: for
$w>1.407\,w_c$ at an edge and for $w$ above $0.97$ to $1.14\,w_c$ when $3\le k\le8$. With product
priors the flows of the rectangle and the box separate by axis into one-dimensional composites as
in Theorem~\ref{thm:composition}, with $B(p)=\pm2$ on the long axes and $\pm1/2$ on the short ones,
so a long axis ends at $0$ with positive probability for $w>1/\sinh^22=0.076$, also at $w=1$, where
$\xi=0$ is a saddle, and a short one for $w>1/\sinh^2(1/2)=3.68$; the centroids of the faces
spanned by such axes are blends. When every endpoint is classified by the face whose centroid it
reaches, with the integration and the numbers of sources of Table~\ref{tab:spectral}
(Appendix~\ref{app:intervention-protocol}), these other blends take $0.954$ of the mass of the
simplex at $2\,w_c$ and $0.979$ at $5\,w_c$ (and $0.002$ at $1.1\,w_c$), $0.895$ and $0.754$ of
the rectangle at $w=1$ and $5$, all at the midpoints of its long edges, and all $512$ sources of
the box at $w=1$ and $511$ of them at $w=5$. These are finite-time computations that agree with
the theorem; they do not prove it.

\paragraph{Signed combinations.} With the stiff integrator and the proof-based stopping
rules of the guided label averaging above, the midpoint has probability $0.406$ for the equal conjunction at
$B=1$, $w=2w_c$, and $0.742$ for the unequal conjunction $(c_+,c_-)=(1.2,0.8)$ at $B=2$. A positive
prompt for $a$ and a negative prompt for $b$ ($B=\pm2$) give probability $0$, both with an
unconditional base, coefficients $(3,-1,-1)$, and in the substituted form $3v_a-2v_b$. A positive
prompt for $a$ with a negative prompt that favours $a$ less ($B=2$ and $0.25$, coefficients $0.91$
and $-4$, unconditional coefficient $4.09$) gives $0.316$.

\paragraph{Negative prompts on an unconditional base.}
\label{apx:negprompt}
The recipe of Section~\ref{sec:conjunction} combines the unconditional, positive and negative
fields with coefficients $1-s+s_{\mathrm{neg}}$, $s$ and $-s_{\mathrm{neg}}$, which sum to one. With a
positive prompt favouring $a$, by Proposition~\ref{prop:twoatom}(b) it can blend $a$ and $b$ only if
$0<B(p_{\mathrm{neg}})<B(p_{\mathrm{pos}})$ and $1-s+s_{\mathrm{neg}}>0$. The next result
gives the interval of negative scales that blend in that case. Write $r_+=e^{2B(p_{\mathrm{pos}})}$ and
$r_-=e^{2B(p_{\mathrm{neg}})}$, and for $x>0$ put
\begin{align*}
g_s(x)&=\frac{h_s(x)\,(1+r_-x)}{2(r_--1)\,x\,(1+r_+x)},\qquad h_s(x)=r_+x^2+(2s-1)(r_+-1)x-1,\\
Q_s(x)&=r_-r_+^2x^4+2r_-r_+x^3+\kappa_sx^2+2r_+x+1,\qquad \kappa_s=r_+^2+r_--2s(r_+-1)(r_+-r_-).
\end{align*}

\begin{proposition}[Negative prompts blend on one bounded interval of scales]
\label{prop:negprompt}
\textbf{Setting.} The recipe
$v_{\mathrm{unc}}+s(v_{\mathrm{pos}}-v_{\mathrm{unc}})-s_{\mathrm{neg}}(v_{\mathrm{neg}}-v_{\mathrm{unc}})$
with $s,s_{\mathrm{neg}}>0$, at the midpoint $z$ of two atoms $a,b$ with $\nn(z)=\{a,b\}$, with
$B(p_{\mathrm{pos}})>B(p_{\mathrm{neg}})>0$; $g_s$ and $Q_s$ are as above.

\textbf{Conclusion.}
\begin{enumerate}[label=(\alph*),leftmargin=2em]
\item If $Q_s$ does not have two simple positive zeros, in particular if $\kappa_s\ge0$, the recipe
  has one profile for each $s_{\mathrm{neg}}$. It has $F'>0$, and $\Pr(X_1=z)=0$, except when
  $Q_s$ has a double zero $x_0>0$ and $s_{\mathrm{neg}}=g_s(x_0)$.
\item Otherwise let $x_1<x_2$ be the positive zeros of $Q_s$, and
  $I_s=\bigl(g_s(x_2),g_s(x_1)\bigr)$, a bounded open interval. For $s_{\mathrm{neg}}\in I_s$ the
  recipe has exactly three profiles, all hyperbolic, the middle one with $F'<0$, and the endpoint
  law from $\pi_0$ has an atom at $z$. For $s_{\mathrm{neg}}\notin\overline{I_s}$ it has one profile,
  with $F'>0$, and $\Pr(X_1=z)=0$. At the two endpoints of $I_s$ a profile is degenerate.
\end{enumerate}
\end{proposition}

\begin{proof}
\pfstep{Step 1 (profiles are level sets of $G$).} With the coefficients above,
\eqref{eq:tie-profile} reads $F=H+s_{\mathrm{neg}}\Delta$, where
$H(\zeta)=(1-s)\tanh\zeta+s\tanh(\zeta+B(p_{\mathrm{pos}}))$ and
\[
\Delta(\zeta)=\tanh\zeta-\tanh\bigl(\zeta+B(p_{\mathrm{neg}})\bigr)
=-\frac{\sinh B(p_{\mathrm{neg}})}{\cosh\zeta\,\cosh(\zeta+B(p_{\mathrm{neg}}))}<0 .
\]
Hence $\zeta$ is a profile exactly when $s_{\mathrm{neg}}=G(\zeta):=-H(\zeta)/\Delta(\zeta)$, and at
a profile $F'=H'+s_{\mathrm{neg}}\Delta'=H'-H\Delta'/\Delta=-\Delta G'$, which has the sign of $G'$.

\pfstep{Step 2 ($G$ in the variable $x=e^{2\zeta}$).} From
$\tanh\zeta=\frac{x-1}{x+1}$ and $\tanh(\zeta+B(p_{\mathrm{pos}}))=\frac{r_+x-1}{r_+x+1}$,
$H=h_s(x)/\bigl((1+x)(1+r_+x)\bigr)$. From $\cosh\zeta=\frac{1+x}{2\sqrt x}$,
$\cosh(\zeta+B(p_{\mathrm{neg}}))=\frac{1+r_-x}{2\sqrt{r_-x}}$ and
$\sinh B(p_{\mathrm{neg}})=\frac{r_--1}{2\sqrt{r_-}}$, Step~1 gives $G(\zeta)=g_s(x)$. Since
$dx/d\zeta=2x>0$, $G'(\zeta)$ has the sign of $g_s'(x)$. Write
$u(x)=h_s(x)(1+r_-x)=\sum_{k=0}^3u_kx^k$, with $u_0=-1$, $u_1=(2s-1)(r_+-1)-r_-$,
$u_2=r_++r_-(2s-1)(r_+-1)$, $u_3=r_-r_+$, and $v(x)=r_+x^2+x$. Then
\[
g_s'=\frac{u'v-uv'}{2(r_--1)v^2},\qquad
u'v-uv'=\sum_{k=0}^3u_k\bigl((k-2)r_+x^{k+1}+(k-1)x^k\bigr)=Q_s(x),
\]
the coefficient of $x^2$ being $u_2-r_+u_1=\kappa_s$. So $G'(\zeta)$ has the sign of $Q_s(x)$.

\pfstep{Step 3 (at most two critical points).} Every coefficient of $Q_s$ except $\kappa_s$ is
positive, so its coefficients change sign at most twice, and by Descartes' rule $Q_s$ has at most
two positive zeros, counted with multiplicity. As $Q_s(0)=1$ and $Q_s(x)\to\infty$, either
$Q_s\ge0$ on $(0,\infty)$ with at most one (double) zero, or $Q_s$ has two simple zeros
$x_1<x_2$, is negative on $(x_1,x_2)$ and positive off $[x_1,x_2]$.

\pfstep{Step 4 (shape of $g_s$ and conclusion).} Since $h_s(0)=-1$ and the numerator of $g_s$ has
degree three, $g_s(x)\to-\infty$ as $x\downarrow0$ and $g_s(x)\to\infty$ as $x\to\infty$. In the
first case of Step~3, $g_s$ increases strictly, so each $s_{\mathrm{neg}}$ has one profile, and by
Steps~1 and~2 it has $F'>0$ unless it sits at a double zero of $Q_s$. In the second case $g_s$
increases on $(0,x_1]$, decreases strictly on $[x_1,x_2]$ and increases on $[x_2,\infty)$, so
$g_s\bigl((x_1,x_2)\bigr)=I_s$. A value in $I_s$ is taken once on each of the three pieces, with
$F'>0$, $F'<0$ and $F'>0$ in turn; a value outside $\overline{I_s}$ is taken once, off
$[x_1,x_2]$, with $F'>0$; an endpoint of $I_s$ is taken at $x_1$ or $x_2$, where $F'=0$. By Step~1
of the proof of Proposition~\ref{prop:twoatom}, $\Gamma=F'\nu\nu^\top$ on $L$. A profile with
$F'<0$ is therefore a hyperbolic sink, and Theorem~\ref{thm:spectral}(a) gives the atom at $z$.
When every profile has $F'>0$, the same Step~1 gives $\Pr(X_1=z)=0$.
\end{proof}

Since $Q_s$ has positive coefficients when $\kappa_s\ge0$, no negative scale blends for
$s\le(r_+^2+r_-)/\bigl(2(r_+-1)(r_+-r_-)\bigr)$, which is $0.525$, $0.591$ and $0.505$ for the three
pairs of Table~\ref{tab:negprompt}; this matches its first row. For equal scales
$s_{\mathrm{neg}}=s$, multiplying $F$ by $(1+x)(1+r_+x)(1+r_-x)$ gives the cubic
\[
r_-r_+x^3+\bigl(2s(r_+-r_-)-r_+r_-+r_++r_-\bigr)x^2+\bigl(2s(r_+-r_-)-r_+-r_-+1\bigr)x-1,
\]
whose positive zeros are the profiles. A sink profile needs three of them, hence alternating signs,
$r_++r_--1<2s(r_+-r_-)<r_+r_--r_+-r_-$, which is impossible when $(r_+-2)(r_--2)\le3$. At
$B(p_{\mathrm{neg}})=\tfrac14$, $r_-<2$, so equal scales never blend there, at any $s>0$.

\texttt{negative\_prompt\_region.py} computes Table~\ref{tab:negprompt} without
Proposition~\ref{prop:negprompt}: it evaluates $G$ at $600001$ points of $[-30,30]$, takes the
union of its ranges over the decreasing stretches, and checks every interval with a root finder at
its middle and $2\%$ beyond each end. Every cell agrees with $g_s$ at the zeros of $Q_s$ to the
three printed digits. Equal scales $s_{\mathrm{neg}}=s$, on a grid of step $0.01$ in $[0.05,10]$,
blend only at $B(p_{\mathrm{pos}}),B(p_{\mathrm{neg}})=2,1$ and $s\in[0.97,1.06]$; they do blend for
other pairs, for instance for $s\in(1.07,5.70)$ at $3,2$. The recipe above with probability $0.316$
lies in the interval of its row.

\begin{table}[htb]
\caption{Negative scales $s_{\mathrm{neg}}$ at which the unconditional-base recipe
$v_{\mathrm{unc}}+s(v_{\mathrm{pos}}-v_{\mathrm{unc}})-s_{\mathrm{neg}}(v_{\mathrm{neg}}-v_{\mathrm{unc}})$
has a sink profile at a two-atom tie, so that the midpoint has positive probability, for three
pairs of half log-odds $B(p_{\mathrm{pos}}),B(p_{\mathrm{neg}})$. By
Proposition~\ref{prop:negprompt} each set is one open interval or empty; outside its closure the
probability is $0$, and at its endpoints a profile is degenerate. Endpoints rounded to three
digits.}
\label{tab:negprompt}
\centering\small
\begin{tabular}{@{}rlll@{}}
\toprule
$s$ & $2,\tfrac14$ & $2,1$ & $3,\tfrac12$\\
\midrule
$0.5$ & none & none & none\\
$0.91$ & $(3.41,6.06)$ & $(0.811,0.832)$ & $(1.79,14.7)$\\
$1$ & $(3.83,8.13)$ & $(0.962,1.06)$ & $(2.02,20.6)$\\
$1.5$ & $(5.90,23.3)$ & $(1.71,2.74)$ & $(3.21,63.4)$\\
$2$ & $(7.78,42.6)$ & $(2.41,4.82)$ & $(4.31,118)$\\
$3$ & $(11.3,88.3)$ & $(3.75,9.66)$ & $(6.37,247)$\\
$5$ & $(17.7,195)$ & $(6.33,20.8)$ & $(10.3,549)$\\
$7.5$ & $(25.4,343)$ & $(9.46,36.2)$ & $(14.9,968)$\\
$10$ & $(32.8,501)$ & $(12.5,52.5)$ & $(19.4,1410)$\\
\bottomrule
\end{tabular}
\end{table}

\paragraph{Finite-cutoff mass near the midpoint.}
\label{apx:finite-cutoff}\label{apx:cutoff-law}
Theorem~\ref{thm:composition}(b) gives a training atom almost surely at $w=0$ as $t\to1$; a sampler
that stops at $t=1-\eps$ leaves some sources near the tie. Take that setting with $u_0=\ell=1$, so
that $B=1/h^2$ and the profile is $F(\zeta)=\tfrac12[\tanh(\zeta+B)+\tanh(\zeta-B)]$. The flow is
odd and preserves order, so the sources within $0.05$ of the midpoint at $t=1-\eps$ form an interval
$(-x_\star,x_\star)$ of probability $2\Phi(x_\star)-1$. \texttt{finite\_cutoff\_midpoint.py} finds
$x_\star$ by bisection, integrating with Radau (relative tolerance $10^{-11}$) in $x$ up to
$\tau=\tfrac12$, then in $\zeta$, and in closed form once $|\zeta|>B+40$, where $F=\pm1$ in double
precision (Table~\ref{tab:finite-cutoff}). For $0\le\zeta<B$, $0\le F(\zeta)<e^{-2(B-\zeta)}$, so
near the tie $\dot x\approx-x$ and $\zeta=tx/\eps^2\approx x_0/\eps$ until $\beta F(\zeta)$, with
$\beta=t/\eps^2$, becomes comparable with $\zeta$, about $\log\frac1\eps-\frac12\log B$ below $B$;
the trajectory then leaves for an atom and needs the time $\log\frac1{0.95}$ to move $0.05$. This
heuristic gives $x_\star\approx(B-\log\frac1\eps+\frac12\log B)\,\eps/0.95$, within $1.4\%$ of every
computed value. To leading order in $B$, that is, for $B\gg\log\frac1\eps$, and near the tie rather than within
$0.05$ of it, this is $x_\star\approx\eps B$, and the fraction is about $2\Phi(\eps B)-1$. At the cutoffs of
Table~\ref{tab:finite-cutoff} this law is $3$--$4\%$ too low for $h=0.05$ ($B=400$), and $21\%$, $38\%$ and
$59\%$ too high for $h=0.2$ ($B=25$), where the trajectories leave earlier. For two atoms at distance $2r$ in any
dimension, the flow of Remark~\ref{rem:two-atom-reduction}(iii) depends on the time only through $rt/\eps$, so $\eps/r$
takes the place of $\eps$ and the fraction is about $2\Phi(\eps B/r)-1$,
that is, $0.68$ at $\eps B=r$. At fixed $\eps$ the fraction grows with
$B=u_0\ell/h^2$, that is, as $h$ decreases, and at fixed $h$ it vanishes as $\eps\to0$. These are
finite-time computations, not bounds. As $h\to0$ at fixed $\eps$ the priors tend to the hard ones,
and on $[0,1-\eps]$ the fields are Lipschitz in $x$ uniformly in $h$ (the posterior mean of finitely
many atoms has Jacobian $t/(1-t)^2$ times a covariance), so the flow tends to that of the hard
average $\tfrac12(v_a+v_b)$, which at $t=1-\eps$ is at $\eps x_0$ by \eqref{eq:hard-average}. Since
$\{x_0:|\eps x_0|=0.05\}$ is Gaussian-null, the fraction therefore tends to $2\Phi(0.05/\eps)-1$
by dominated convergence, essentially one.

\begin{table}[htb]
\caption{Fraction of $\N(0,1)$ sources within $0.05$ of the midpoint at the cutoff $\eps$ under
label averaging ($w=0$) on the two atoms of Theorem~\ref{thm:composition}, $u_0=\ell=1$,
$B=1/h^2$; $x_\star$ is the threshold source, and the last column is the estimate $2\Phi(B\eps)-1$.}
\label{tab:finite-cutoff}
\centering\small
\begin{tabular}{@{}rrrrrr@{}}
\toprule
$h$ & $B$ & $\eps$ & $x_\star$ & fraction & $2\Phi(B\eps)-1$\\
\midrule
$0.05$ & $400$ & $10^{-3}$ & $0.4172$ & $0.3235$ & $0.3108$\\
 & & $10^{-4}$ & $0.04146$ & $0.03307$ & $0.03191$\\
 & & $10^{-5}$ & $0.004121$ & $0.003288$ & $0.003192$\\
$0.2$ & $25$ & $10^{-3}$ & $0.02069$ & $0.01651$ & $0.01995$\\
 & & $10^{-4}$ & $0.001818$ & $0.001451$ & $0.001995$\\
 & & $10^{-5}$ & $0.0001568$ & $0.0001251$ & $0.0001995$\\
\bottomrule
\end{tabular}
\end{table}

\paragraph{Spectral criterion.} \texttt{spectral\_criterion\_check.py} draws Gaussian sources,
integrates $dx/d\tau=M(\beta x)-x$ with RK4 up to $t=1/2$, and then the exact profile equation
$d\xi/d\tilde\tau=M(\xi)+\xi/(t\beta)$, $d\tau/d\tilde\tau=1/\beta$ with an adaptive Runge--Kutta method
(relative tolerance $10^{-8}$) to $\tilde\tau=10^4$. It records the fraction of sources with $|\xi|<5$
at $\tilde\tau=10,10^2,10^3,10^4$; the fractions are unchanged from $\tilde\tau=10^2$ on except for one box
source near its basin boundary. Table~\ref{tab:spectral} gives the results. The bound $|\xi|<5$
at a finite fast time is not forward invariant by a proof, unlike the one-dimensional stopping
rules, and a source counted there could still leave. A certified trapping test and certified
lower bounds on the basin probabilities of the sink rows follow below (``A certified sink test'').
\texttt{theory\_basin\_map.py} integrates the triangle in the same two stages, with relative
tolerance $10^{-9}$, from $32768$ sources (seed $20261121$), and classifies the endpoint of every
source among all candidates (Algorithm~\ref{alg:classify}) at $\tilde\tau=10^4$: the centre when $|\xi|<5$, an edge midpoint when the
trajectory lies within $0.2$ of it and its edge profile $\langle\xi,(a_i-a_j)/2\rangle$ is bounded
by $5$, and an atom when the trajectory lies within $0.2$ of it and every posterior puts weight
above $1-10^{-6}$ on it. At $1.1$, $2$, $5$ and $10\,w_c$ every source is classified, at $2$, $5$
and $10\,w_c$ no class changes after $\tilde\tau=10^3$, and the centre fractions agree with
Table~\ref{tab:spectral} within sampling error. On the first $4096$ sources of
Table~\ref{tab:learned-composition} its centre classes coincide with those of
\texttt{learned\_composition\_2d.py}, whose classifier assigned each source ending at an edge
midpoint to one of that edge's atoms. With the configurations, sources (seed $11$) and integration
of \texttt{spectral\_criterion\_check.py}, \texttt{theory\_basin\_map.py} also classifies every
endpoint of Table~\ref{tab:spectral} by the face of atoms whose centroid it reaches: the atoms whose
weight under the uniform prior is within a factor $e^{50}$ of the largest, accepted when the
centroid has exactly these atoms as nearest atoms, the trajectory lies within $0.2$ of it and the
profile $\beta P_L(x-tz)$ on the span $L$ of the face is bounded by $5$. Every source is
classified, no class changes after $\tilde\tau=10^3$ at $2$ and $5\,w_c$ or for the rectangle and the
box, and the centre fractions equal those of Table~\ref{tab:spectral} for the rectangle and the box
and agree within sampling error for the triangle and the simplex.

\paragraph{A certified sink test.}
\label{apx:certsink}
The proxy $|\xi|<5$ is not forward invariant. For a sink profile, a ball on which $\Gamma$ is
uniformly negative definite is, once the remainders of \eqref{eq:pf:spec:blowup} are small, and this
needs only $|\mathcal R|$ and $|\mathcal E|$, not their derivatives. The notation is that of
Section~\ref{sec:spectral} and Appendix~\ref{apx:pf-spectral}: the field $\sum_kc_kv_{p_k}$ with
$p_k\in\Ppos$ and $\sum_kc_k=1$, the coordinates $\xi=\beta P_L(x-tz)$ and $\eta=P_{L^\perp}(x-z)$, the fast
time $\tilde\tau$, $G=M-z$, and $D_A$, $\delta_{\min}$, $\Lambda$ of Step~2 of the proof of
Theorem~\ref{thm:spectral}. The configurations with product priors have, in the notation of the next lemma,
$\upsilon=(2,1)$ and $b=(2,\tfrac12)$ for the rectangle, $\upsilon=(2,2,2,2,1,1,1,1)$ and
$b=(2,2,2,2,\tfrac12,\tfrac12,\tfrac12,\tfrac12)$ for the box.

\begin{lemma}[The configurations of Table~\ref{tab:spectral} have the equilibrium $\xi_\star=0$]
\label{lem:sym-equilibrium}
In each configuration of Table~\ref{tab:spectral}, $z=0$, every atom is tied ($S=\mathcal A$), and
$M(0)=0$.
\end{lemma}
\begin{proof}
\pfstep{Setup.} At $\xi=0$ each tilted prior is the prior itself, so $M(0)=\sum_kc_k\sum_jp_{k,j}a_j$.

\pfstep{Step 1 (regular simplices: the triangle, $d=2$, and the simplex, $d=8$).} The $n$ unit atoms
satisfy $\sum_ja_j=0$. The conditional prior $k$ has weights proportional to $e^\kappa$ on $a_k$ and $1$
elsewhere, so its mean is
$\frac{e^\kappa a_k+\sum_{j\neq k}a_j}{e^\kappa +n-1}=\frac{(e^\kappa -1)a_k}{e^\kappa +n-1}$. The $n$ conditionals have equal
coefficients $(1+w)/n$, so their contribution is $\frac{(1+w)(e^\kappa -1)}{n(e^\kappa +n-1)}\sum_ka_k=0$, and the uniform
prior has mean $\frac1n\sum_ja_j=0$.

\pfstep{Step 2 (products: the rectangle, $d=2$, and the box, $d=8$).} The atoms are
$a_\sigma=(\sigma\odot\upsilon)/|\upsilon|$ for $\sigma\in\{\pm1\}^d$, with half side lengths $\upsilon$. The two
conditional priors are proportional to $e^{\pm\langle\sigma,b\rangle}$; they are product measures with means
$\pm(\upsilon\odot\tanh b)/|\upsilon|$ and equal coefficients $(1+w)/2$, so they cancel, and the uniform prior
has mean $0$.

\pfstep{Conclusion.} In both cases $M(0)=0$ exactly. An interval enclosure of $M(0)$ that contains
$0$, as computed below, is only a check of the implementation.
\end{proof}

\begin{lemma}[Lipschitz bound for $\Gamma$]
\label{lem:gamma-lip}
If every atom of $S$ has $|a-z|=R_S$, then for all $\xi,\xi'\in L$,
$\|\Gamma(\xi)-\Gamma(\xi')\|\le2R_S^3\sum_k|c_k|\,|\xi-\xi'|$. For atoms on the unit sphere and the
conjunction this is $C|\xi-\xi'|$ with $C=2\sum_k|c_k|=2(1+2w)$.
\end{lemma}
\begin{proof}
\pfstep{Setup.} $\Gamma(\xi)=\sum_kc_k\Cov_{\pi_k(\xi)}(P_La)$, and $\pi_k(\xi)$ is an exponential family in
$\xi$, so the derivative of $\Cov_{\pi(\xi)}$ in the direction $\theta\in L$ is the third central moment
$\E_\pi[\langle a-\bar a,\theta\rangle(a-\bar a)(a-\bar a)^\top]$, $\bar a=\E_\pi a$.

\pfstep{Step 1 (one prior).} For a unit vector $v\in L$,
$|v^\top D\Cov[\theta]v|\le\max_a|\langle a-\bar a,\theta\rangle|\,\E_\pi\langle a-\bar a,v\rangle^2\le|\theta|\cdot2R_S\cdot R_S^2$,
because $\bar a\in\operatorname{conv}S$ and all atoms lie on the sphere of radius $R_S$ about $z$, so
$|a-\bar a|\le2R_S$, and $\E_\pi|a-\bar a|^2=R_S^2-|\bar a-z|^2\le R_S^2$.

\pfstep{Conclusion.} Summing over $k$ with $|c_k|$ and integrating along the segment from $\xi'$ to $\xi$
gives the bound; for the conjunction $\sum_k|c_k|=(1+w)+w$.
\end{proof}

\begin{proposition}[A-posteriori trapping ball]
\label{prop:certsink}
\textbf{Setting.} As in Theorem~\ref{thm:spectral}. Let $\xi_\star$ be an equilibrium profile,
$G(\xi_\star)=0$ (a hypothesis: negative definiteness of $\Gamma$ on a ball does not by itself give a
rest point in it), and let $\rho>0$, $\lambda_1>0$ with $\lambda_{\max}\Gamma(\xi)\le-\lambda_1$ on
$\bar B=\{|\xi-\xi_\star|\le\rho\}$. Let $\tau_0$, $r_\eta>0$ and nonincreasing functions
$\delta_R,\delta_E\to0$ be such that, for all $\tau\ge\tau_0$, $\xi\in\bar B$ and $|\eta|\le r_\eta$,
$|\mathcal R|\le\delta_R(\tau)$ and $|\mathcal E|\le\delta_E(\tau)$, with
$\delta_R(\tau_0)<\lambda_1\rho$ and $\delta_E(\tau_0)<r_\eta$.

\textbf{Conclusion.} Every trajectory with $|\xi(\tau_0)-\xi_\star|<\rho$ and $|\eta(\tau_0)|<r_\eta$ converges to $z$,
with $\xi\to\xi_\star$. Admissible choices, valid when $t\ge\tfrac12$, $r_\eta D_A\le\delta_{\min}/8$ and
$\eps|P_{L^\perp}z|D_A\le\delta_{\min}/16$, are
\[
\delta_R(\tau)=\frac{\eps^2}{t^2}(|\xi_\star|+\rho)+\delta_E(\tau),\qquad
\delta_E(\tau)=\Bigl(\sum_k|c_k|\Bigr)D_A\,N\,e^{\Lambda+D_A(|\xi_\star|+\rho)}\,e^{-\beta\delta_{\min}/16}.
\]
If $S=\mathcal A$, as in every configuration of Table~\ref{tab:spectral}, then $\mathcal E\equiv0$ and
$\mathcal R=(\eps^2/t^2)\xi$, and the criterion reads $|\xi(\tau_0)-\xi_\star|<\rho$ and
$\eps^2/t^2<\lambda_1\rho/(|\xi_\star|+\rho)$ at $\tau_0$; for $\xi_\star=0$, $\eps^2/t^2<\lambda_1$.
\end{proposition}
\begin{proof}
\pfstep{Setup.} By \eqref{eq:pf:spec:blowup}, $d\xi/d\tilde\tau=G(\xi)+\mathcal R$ and $d\eta/d\tau=-\eta+\mathcal E$, and
$G(\xi_\star)=0$, so $G(\xi)=\int_0^1\Gamma(\xi_\star+s(\xi-\xi_\star))(\xi-\xi_\star)\,ds$.

\pfstep{Step 1 (differential inequalities).} On the convex set $\bar B$,
$\langle\xi-\xi_\star,G(\xi)\rangle\le-\lambda_1|\xi-\xi_\star|^2$. Hence, while
$(\xi,\eta)\in\bar B\times\{|\eta|\le r_\eta\}$ and $\tau\ge\tau_0$,
\[
\frac{d}{d\tilde\tau}|\xi-\xi_\star|\le-\lambda_1|\xi-\xi_\star|+\delta_R(\tau),\qquad
\frac{d}{d\tau}|\eta|\le-|\eta|+\delta_E(\tau).
\]

\pfstep{Step 2 (invariance).} At $|\xi-\xi_\star|=\rho$ the first right side is at most
$-\lambda_1\rho+\delta_R(\tau_0)<0$, and at $|\eta|=r_\eta$ the second is at most $-r_\eta+\delta_E(\tau_0)<0$, since
the bounds are nonincreasing. So the set $\{|\xi-\xi_\star|<\rho,\ |\eta|<r_\eta\}$ is forward invariant
from $\tau_0$ on.

\pfstep{Step 3 (convergence).} By Gr\"onwall's inequality,
$|\xi-\xi_\star|\le e^{-\lambda_1(\tilde\tau-\tilde\tau_0)}\rho+\int_{\tilde\tau_0}^{\tilde\tau}e^{-\lambda_1(\tilde\tau-\sigma)}\delta_R\,d\sigma\to0$, and
likewise $\eta\to0$; then $x-z=\beta^{-1}\xi-\eps P_Lz+\eta\to0$.

\pfstep{Step 4 (the constants).} Under the stated conditions on $t$, $r_\eta$ and $\eps$, Step~2 of the
proof of Theorem~\ref{thm:spectral} bounds the off-$S$ mass of each posterior by
$Ne^{\Lambda+D_A\max_{\bar B}|\xi|}e^{-\beta\delta_{\min}/16}$, and shows that $P_L(\bar m-M(\xi))$ and $\mathcal E$ are
sums over $k$ of $c_k$ times off-$S$ contributions, each at most the off-$S$ mass times
$\max_j|a_j-\E_{\pi_k}a|\le D_A$. With $|(\eps^2/t^2)\xi|\le(\eps^2/t^2)(|\xi_\star|+\rho)$ this gives $\delta_E$
and $\delta_R$, which are nonincreasing for $t\ge\tfrac12$ ($\eps^2/t^2$ decreases, $\beta$ increases). For
$S=\mathcal A$, Step~2 of that proof gives $\mathcal E=0$ and $\mathcal R=(\eps^2/t^2)\xi$.
\end{proof}

\begin{proposition}[Certified lower bound on the basin probability]
\label{prop:certbasin}
\textbf{Setting.} $S=\mathcal A$, $z=0$, $L=\R^d$, $M(0)=0$, and $\lambda_{\max}\Gamma(\xi)\le-\lambda_1<0$ for
$|\xi|\le\rho$.

\textbf{Conclusion.} Every source with $|x_0|<\rho\sqrt{e\lambda_1}$ converges to $z$, and
\[
\Pr(X_1=z)\ge\Pr\bigl(|\N(0,I_d)|^2<e\lambda_1\rho^2\bigr).
\]
If $\Gamma(0)\preceq-\lambda_t$ and the atoms lie on the unit sphere, Lemma~\ref{lem:gamma-lip} allows
$\rho=2\lambda_t/3C$ and $\lambda_1=\lambda_t/3$.
\end{proposition}
\begin{proof}
\pfstep{Setup.} For $S=\mathcal A$, $z=0$ and $L=\R^d$, Step~2 of the proof of Theorem~\ref{thm:spectral}
gives $dx/d\tau=M(\beta x)-x$ exactly, and $M(0)=0$, so $M(\beta x)=\int_0^1\Gamma(s\beta x)\,\beta x\,ds$.

\pfstep{Step 1.} If $|\beta x|\le\rho$, then
$\langle x,M(\beta x)\rangle=\int_0^1\langle x,\Gamma(s\beta x)\beta x\rangle\,ds\le-\lambda_1\beta|x|^2$, so
$\frac{d}{d\tau}|x|\le-(1+\lambda_1\beta)|x|$.

\pfstep{Step 2.} Let $T^\ast=\sup\{\tau:|\beta x|\le\rho\text{ on }[0,\tau]\}$; $T^\ast>0$ because $\beta(0)=0$. On
$[0,T^\ast)$, $|x(\tau)|\le|x_0|e^{-\tau-\lambda_1\tilde\tau(\tau)}$ with $\tilde\tau(\tau)=\int_0^\tau\beta=\tfrac12(e^\tau-1)^2$, so, with
$y=e^\tau-1$,
\[
|\beta x|\le(e^{2\tau}-e^\tau)|x_0|e^{-\tau}e^{-\lambda_1y^2/2}=y\,e^{-\lambda_1y^2/2}|x_0|\le\frac{|x_0|}{\sqrt{e\lambda_1}}<\rho .
\]
By continuity $T^\ast=\infty$, and $|x|\le|x_0|e^{-\tau}\to0$.

\pfstep{Step 3.} If $\Gamma(0)\preceq-\lambda_t$, Lemma~\ref{lem:gamma-lip} gives
$\lambda_{\max}\Gamma(\xi)\le-\lambda_t+C|\xi|$, so $\lambda_1=\lambda_t-C\rho$ is admissible, and maximising
$\rho^2(\lambda_t-C\rho)$ gives $\rho=2\lambda_t/3C$, $\lambda_1=\lambda_t/3$.
\end{proof}

\emph{What is certified, in three layers.} (1) \emph{The centre.} $M(0)=0$ holds by
Lemma~\ref{lem:sym-equilibrium}; an interval enclosure $M(0)\ni0$ is only a cross-check. For every sink
row of Table~\ref{tab:spectral}, $\Gamma(0)\preceq-\lambda_t$ with $\lambda_t=(1-10^{-6})|\lambda_{\max}\Gamma(0)|$ is
certified by an interval Cholesky factorisation of $-(\Gamma(0)+\lambda_tI)$, with the configurations and
priors enclosed in intervals (\texttt{mpmath} interval arithmetic, outward rounding). (2) \emph{The
whole ball} $\{|\xi|\le\rho\}$, by one of two routes: analytically, by Lemma~\ref{lem:gamma-lip} with
$\rho$ and $\lambda_1$ enclosed in intervals; or, in $d=2$, by interval enclosures of $\Gamma$ over each box of
a cover of the square $[-\rho,\rho]^2$ by $24\times24$ boxes with shared edges, which allows a larger
$\rho$. Layers (1) and (2) and Proposition~\ref{prop:certbasin}, with $e\lambda_1\rho^2$ enclosed in an
interval, its lower end used, and the $\chi^2_d$ distribution function evaluated in interval
arithmetic, give the certified lower bounds
\[
\Pr(X_1=z)\ \ge\
\begin{cases}
7.415\times10^{-6},\ 2.937\times10^{-3},\ 1.868\times10^{-2} & \text{triangle, }w/w_c=1.1,\,2,\,5,\\
1.257\times10^{-39},\ 1.446\times10^{-29},\ 2.024\times10^{-25} & \text{simplex, }w/w_c=1.1,\,2,\,5,\\
4.551\times10^{-4} & \text{rectangle, }w=5,\\
7.484\times10^{-38} & \text{box, }w=5,
\end{cases}
\]
rounded down (\texttt{paperA\_certified\_sink\_cert.py}; boxes for the triangle and the rectangle, the
analytic ball otherwise). They prove that every sink basin of Table~\ref{tab:spectral} has positive
probability, including the simplex at $1.1$ and $2\,w_c$, where no sampled source lands; they come
from a ball around the single source $x_0=0$ and are not estimates of the basin size. (3)
\emph{Per source}, on floating-point trajectories and therefore not certified: a source passes at a
fast time $\tilde\tau$ when its computed profile lies within half the radius of a ball certified for
the current value of $\eps^2/t^2$ (Proposition~\ref{prop:certsink}) and an integration at a hundredfold
tighter tolerance agrees with it to within that half-radius (\texttt{paperA\_certified\_sink.py}). In
the sources and atoms of Table~\ref{tab:spectral}, every source counted by the proxy $|\xi|<5$ at
$\tilde\tau=10^3$ and $10^4$ passes the test in every sink row. At $\tilde\tau=10^2$ the proxy also counts sources
that do not yet pass (the triangle at $1.1\,w_c$, the rectangle and the box); one of the two such box
sources later leaves, as in the table. Larger simplex samples ($65{,}536$ new sources per row,
\texttt{paperA\_simplex\_sampling.py}) contain one source that passes at $2\,w_c$ (Clopper--Pearson
$95\%$ interval $[3.9\times10^{-7},8.5\times10^{-5}]$) and none at $1.1\,w_c$ (upper bound $5.6\times10^{-5}$), so these
two basins, nonempty by the certified bounds, have probability below about $10^{-4}$ at $95\%$
confidence.

\emph{One certificate in numbers} (values rounded down). For the triangle at $w=2w_c$, the interval Cholesky
factorisation certifies $\lambda_t=0.26847$. In Lemma~\ref{lem:gamma-lip}, $C=2(1+2w)\approx11.28$, so the
analytic ball has $\rho=0.015871$ and $\lambda_1=0.089491$ and gives the bound $3.064\times10^{-5}$. The cover
by boxes certifies $\lambda_1=0.13423$ on the eight times larger radius $\rho=0.12697$. Then
$e\lambda_1\rho^2=5.883\times10^{-3}$, and since $\Pr(|\N(0,I_2)|^2<u)=1-e^{-u/2}$, the bound is
$2.937\times10^{-3}$: every source with $|x_0|<\rho\sqrt{e\lambda_1}=0.0767$ converges to the centre. The
sampled fraction is $0.141$ (Table~\ref{tab:spectral}), so the certificate shows that this basin is not empty
and says little about its size.

\paragraph{Orientation of the simplex configurations.} The triangle and the simplex are written in
closed form: vertex $i$ of the regular $n$-vertex simplex is $\sqrt{n/(n-1)}\,\bigl((h_k)_i\bigr)_{k=1}^{n-1}$
over the Helmert basis $h_k=(1,\dots,1,-k,0,\dots,0)/\sqrt{k(k+1)}$ of $\mathbf 1^\perp$, so the triangle's
vertices lie at $30^\circ+120^\circ k$ (\texttt{simplex\_fixed} in \texttt{spectral\_criterion\_check.py},
the atoms of the interval computations above). No linear-algebra routine chooses the orientation, so
Table~\ref{tab:spectral} and the face masses and certified checks of this appendix are regenerated
exactly on any build. An earlier version of the table took the singular vectors of
$I-\mathbf 1\mathbf 1^\top/n$, whose singular value $1$ has multiplicity $n-1$, so its orientation
relative to the fixed sources (seed $11$) depended on the build and was not recorded; it gave
$0.1396$, $0.6865$ and $0.0186$ where the table now gives $0.1406$, $0.6777$ and $0.0205$. The
orientation matters only at the level of sampling error: over $240$ orientations of the triangle the
centre fraction at $\tilde\tau=10^4$ ranges over $[0.135,0.153]$ at $2\,w_c$ (standard deviation
$0.004$) and $[0.670,0.695]$ at $5\,w_c$, and over $32$ random rotations of the simplex over
$[0.015,0.027]$ at $5\,w_c$ and is $0$ at $2\,w_c$ for every rotation
(\texttt{paperA\_e7\_spectral\_angle\_scan.py}, \texttt{paperA\_e7\_simplex8\_rotations.py}). No reading
of the table changes.

\begin{algorithm}[htb]
\caption{Endpoint classification by candidate (\texttt{theory\_basin\_map.py})}
\label{alg:classify}
\begin{algorithmic}[1]
\Require atoms $a_1,\dots,a_N$, the field $\sum_kc_kv_{p_k}$, Gaussian sources $x_0$; radius
  $r_{\mathrm{c}}$, profile bound $\xi_{\max}$, weight threshold $1-\eta$ and final fast time
  $\tilde\tau_{\mathrm{end}}$ as in the text
\For{each source $x_0$}
  \State integrate $dx/d\tau=M(\beta x)-x$ up to $t=1/2$, then the profile equation in the fast
    time $\tilde\tau$ up to $\tilde\tau_{\mathrm{end}}$ (adaptive Runge--Kutta)
  \State $F\gets$ the atoms whose weight under the uniform prior is within a factor $e^{50}$ of
    the largest; $z_F\gets$ the centroid of $F$, $L_F\gets$ the span of $F-z_F$
  \If{$\nn(z_F)=F$ and $|x-tz_F|\le r_{\mathrm{c}}$ and \big($|F|\ge2$ and
    $|\beta P_{L_F}(x-tz_F)|\le\xi_{\max}$, or $|F|=1$ and every posterior puts weight
    $\ge1-\eta$ on $z_F$\big)}
    \State class$(x_0)\gets F$ \Comment{triangle: centre, edge midpoint or atom}
  \Else
    \State class$(x_0)\gets$ unclassified
  \EndIf
\EndFor
\State Accept the classes only if none changes after an earlier checkpoint of $\tilde\tau$
\end{algorithmic}
\end{algorithm}

\begin{table}[htb]
\caption{Numerical check of Theorem~\ref{thm:spectral}: fraction of Gaussian sources whose
profile $\xi$ stays in $\{|\xi|<5\}$ at fast time $\tilde\tau$, an estimate of $\Pr(X_1=z)$ for $z=0$
(a finite-time proxy, not itself a certified trapping test; certified lower bounds on
$\Pr(X_1=z)$ for every sink row, and a certified trapping test applied to floating-point
trajectories, are in Appendix~\ref{apx:certsink}). The simplex sinks at $1.1$ and $2\,w_c$, with
no source among $2048$, cannot separate a small basin from none and do not test
Theorem~\ref{thm:spectral}(a); the certified lower bounds, $1.257\times10^{-39}$ and
$1.446\times10^{-29}$, show that these basins are nonempty.
The class of the profile and $\tr\Gamma$ are computed from $\Gamma(0)$. For the triangle and the
simplex, $w_c=(1-m^2)/m^2$ is the threshold of Theorem~\ref{thm:spectral}(d)
($1.160$ and $4.802$ at $\kappa=2$). The rectangle and the box at $w=1$ are saddles with negative
trace. Other candidates are not counted: on the triangle the edge midpoints, ties of two atoms
whose profile attracts for $w>1.368\,w_c$, take a further $0.409$ and $0.294$ of the mass at $2$ and $5\,w_c$ ($32768$ sources); on the simplex at $2$ and $5\,w_c$ and on the rectangle and the box, centroids of other
faces take most of the mass (Appendix~\ref{app:intervention-protocol}).}
\label{tab:spectral}
\centering\small
\begin{tabular}{@{}lrrlcrrrr@{}}
\toprule
configuration & $d$ & $N$ & $w$ & profile $\xi=0$ & $\tr\Gamma$ & sources & $\tilde\tau=10^2$ & $\tilde\tau=10^4$\\
\midrule
triangle & 2 & 3 & $0.5\,w_c$ & repeller & $0.268$ & 2048 & $0.0000$ & $0.0000$\\
triangle & 2 & 3 & $0.9\,w_c$ & repeller & $0.054$ & 2048 & $0.0000$ & $0.0000$\\
triangle & 2 & 3 & $1.1\,w_c$ & sink & $-0.054$ & 2048 & $0.0015$ & $0.0015$\\
triangle & 2 & 3 & $2\,w_c$ & sink & $-0.537$ & 2048 & $0.1406$ & $0.1406$\\
triangle & 2 & 3 & $5\,w_c$ & sink & $-2.148$ & 2048 & $0.6777$ & $0.6777$\\
simplex & 8 & 9 & $0.5\,w_c$ & repeller & $0.414$ & 2048 & $0.0000$ & $0.0000$\\
simplex & 8 & 9 & $0.9\,w_c$ & repeller & $0.083$ & 2048 & $0.0000$ & $0.0000$\\
simplex & 8 & 9 & $1.1\,w_c$ & sink & $-0.083$ & 2048 & $0.0000$ & $0.0000$\\
simplex & 8 & 9 & $2\,w_c$ & sink & $-0.828$ & 2048 & $0.0000$ & $0.0000$\\
simplex & 8 & 9 & $5\,w_c$ & sink & $-3.311$ & 2048 & $0.0205$ & $0.0205$\\
rectangle & 2 & 4 & $1$ & saddle & $-0.572$ & 2048 & $0.0000$ & $0.0000$\\
rectangle & 2 & 4 & $5$ & sink & $-3.717$ & 2048 & $0.2461$ & $0.2461$\\
box & 8 & 256 & $1$ & saddle & $-0.572$ & 512 & $0.0000$ & $0.0000$\\
box & 8 & 256 & $5$ & sink & $-3.717$ & 512 & $0.0039$ & $0.0020$\\
\bottomrule
\end{tabular}
\end{table}

\begin{table}[h]
\caption{Probability under $\pi_0$ that the guided label average of
Theorem~\ref{thm:composition} ends at the non-training midpoint $0$, with threshold
$w_c=1/\sinh^2B$. The entry $0$ (at $w/w_c\in\{0.5,0.9\}$) means that only the source $x_0=0$
reaches the midpoint, as Theorem~\ref{thm:composition}(b) states; the other entries are
floating-point exact-flow computations with stopping criteria justified by the proof, and
bisection; they are not verified by interval arithmetic.}
\label{tab:composition}
\centering\small
\begin{tabular}{@{}lrrrrrrr@{}}
\toprule
& & \multicolumn{4}{c}{$w/w_c$} & \multicolumn{2}{c}{$w$}\\
\cmidrule(lr){3-6}\cmidrule(l){7-8}
$B$ & $w_c$ & $\le0.9$ & $1.1$ & $2$ & $10$ & $1$ & $3$\\
\midrule
1 & 0.7241 & 0 & 0.050 & 0.406 & 0.991 & 0.179 & 0.808\\
2 & 0.0760 & 0 & 0.021 & 0.182 & 0.809 & 0.891 & 0.999\\
3 & 0.0100 & 0 & 0.008 & 0.069 & 0.396 & 0.987 & $>0.999$\\
\bottomrule
\end{tabular}
\end{table}

\begin{table}[h]
\caption{Midpoint probability $P_0$ just above the threshold, $w=(1+\delta)\,w_c$, divided by the
formal law $\sqrt{2/\pi}\,\delta/\cosh B$ of Appendix~\ref{apx:threshold-scaling}
(\texttt{composition\_threshold\_scaling.py}, computed as for Table~\ref{tab:composition}). These
are the near-threshold points of Figure~\ref{fig:composition}(b).}
\label{tab:threshold-scaling}
\centering\small
\begin{tabular}{@{}lrrrrrrr@{}}
\toprule
& \multicolumn{7}{c}{$\delta=w/w_c-1$}\\
\cmidrule(l){2-8}
$B$ & $0.3$ & $0.1$ & $0.03$ & $0.01$ & $0.003$ & $0.001$ & $0.0003$\\
\midrule
1 & 0.9282 & 0.9753 & 0.9925 & 0.9975 & 0.9992 & 0.9997 & 0.9999\\
2 & 0.9505 & 0.9825 & 0.9946 & 0.9982 & 0.9995 & 0.9998 & 0.9999\\
3 & 0.9546 & 0.9838 & 0.9950 & 0.9983 & 0.9995 & 0.9998 & 0.9999\\
\bottomrule
\end{tabular}
\end{table}

\paragraph{Learned guided label averaging.}
\label{app:learned-composition}
\texttt{learned\_composition.py} trains on $\D=\{(-1,-1),(1,1)\}$ with Gaussian label noise
$h=1$, and \texttt{learned\_composition\_2d.py} on three atoms on the unit circle with one-hot
labels and $h=1$. One two-atom network per seed serves every $B$: trained on labels $\pm1$ with $h=1$, its conditional
fields at the labels $\pm B$ have half log-odds $\pm B$ at the midpoint. On the triangle the three conditional
fields are taken at $2e_1$, $2e_2$ and $2e_3$ for the one-hot labels $e_k$, which gives $\kappa=2$.
Table~\ref{tab:learned-protocol} collects the settings of the four networks of
Table~\ref{tab:learned-main}. Every network is an MLP of width $128$ and depth $4$, trained for $2\times10^5$
steps with batch $2048$, AdamW without weight decay, learning rate $3\times10^{-3}$ (the lowest
held-out CFM loss among $\{3\times10^{-4},10^{-3},3\times10^{-3}\}$ at $5\times10^4$ steps, one
seed), a cosine schedule, gradient clipping at~$1$ and condition dropout $0.1$, with fresh
interpolant samples at every step. The velocity network regresses $X_1-X_0$; its log-uniform
variant draws $1-t$ half uniformly and half log-uniformly on $[10^{-5},1]$ with importance weights,
so that the objective is unchanged, and its separate-unconditional variant (four seeds) replaces
dropout by a second network. The data-predicting network regresses $X_1$ with input
$\operatorname{asinh}(tx/\eps^2)$ in addition to $(x,t,y)$. The distillation network has the same
architecture but regresses the exact posterior mean at interpolant samples and at points of the
boundary layer; it is a positive control for the solver and the architecture at the tie where its
input is centred (on the triangle it also leaves the edge midpoints empty), not a model learned from
data. Composites are integrated from the first $2048$ of $16384$ shared Gaussian
sources in $\tau=-\log\eps$, first in $x$ and then in $\zeta=tx/\eps^2$, by a per-source adaptive
Rosenbrock method (ROS2) at relative tolerances $10^{-5}$ and $10^{-7}$. Occupancy is
the fraction of sources within $\delta$ of the midpoint at the gap $\eps$, reported at
$\eps=10^{-5}$, $\delta=0.05$; Table~\ref{tab:radius-cutoff} gives the radii $0.02$ and $0.1$ and the cutoffs
$10^{-4}$ and $10^{-3}$. Over every
network, seed and guidance strength of Table~\ref{tab:learned-composition} and
Appendix~\ref{apx:bottleneck-runs} (\texttt{summarize\_composite\_solver\_checks.py}), the endpoint
classes of the composite differ between the two tolerances for at most $1.32\%$ of the sources in
the two-atom runs ($B=1,2,3$) and $0.98\%$ on the triangle, and the occupancy changes by at most
$0.005$ and $0.009$. The exception is the off-tie network of Appendix~\ref{apx:bottleneck-runs} at
$w\ge2w_c$, whose classes differ for up to $53\%$ of the sources (one seed, $5w_c$) while its
occupancy stays below $0.011$ at both tolerances. Between $\eps=10^{-3}$ and $10^{-5}$ the
occupancy changes by at most $0.020$ in the two-atom runs, except at $B=3$, where the velocity
networks fail anyway (up to $0.049$), and by at most $0.055$ on the triangle, in one data-predicting
seed at $5w_c$ (from $0.680$ to $0.735$, all of it before $\eps=10^{-4}$). A fixed-step RK4
in~$\tau$, used first, is unstable once $\beta|F'|\,\Delta\tau>2.8$ and ejects the trajectories
an attracting tie holds; it gave no midpoint mass even for the positive control, and we discarded
it. The exact one-dimensional probabilities are computed as for Table~\ref{tab:composition}
(\texttt{learned\_composition\_exact.py}) and agree with its entries; on the
triangle the exact value is the fraction of the first $4096$ sources whose profile stays bounded,
$|\xi|<5$, under the profile integration of Table~\ref{tab:spectral}, that is, the fraction ending
at the centre; sources ending at an edge midpoint were assigned to one of that edge's atoms, which
leaves this fraction unchanged. \texttt{theory\_basin\_map.py} counts the learned endpoints within
$0.05$ of an edge midpoint, and those farther than $0.1$ from every atom and from the centre, in the
stored final states of the standard, the data-predicting and the distillation networks on the
triangle (Section~\ref{sec:intervention-tests}). At $B=3$, where $w_c=0.010$, the velocity networks place
mass at the midpoint at every $w$, including $w=0$, where the exact field places none, with seed
standard deviations as large as the means: an error of the learned field, not a basin of the
exact one. The label average alone, single-label guidance and guided prior averaging, whose
exact endpoints are atoms almost surely, keep the learned two-atom midpoint occupancy on average at most
$0.001$, except for the label average of the velocity networks at $B=3$ and of the velocity network
with the rescaled input at $B=2$ ($0.009\pm0.018$, Table~\ref{tab:learned-composition}). At $B=3$ and $w=0$ the exact field ends no source at the midpoint, but the velocity networks end $40$,
$437$, $0$, $13$ and $0$ of the $2048$ sources within $0.05$ of it, a mean fraction of $0.048$. The mean stays
between $0.047$ and $0.057$ at every stored strength up to $10w_c$, while the exact fraction grows from $0$ to $0.396$, so
at $B=3$ this mass does not respond to the guidance. The data-predicting network starts slightly
early ($0.014\pm0.009$ at $w=w_c$, $B=1$): its fitted tie slope changes sign at about $0.87\,w_c$
near $t=1$. The velocity
network has the smaller held-out excess risk for $t\ge0.999$ ($1.4\times10^{-7}$ against
$9.4\times10^{-7}$), yet its posterior mean misses the boundary layer at the tie: at
$\eps=10^{-5}$ its mean squared error over $|\zeta|\le3$ is $0.67$, against $0.0024$. Small loss does not
decide the endpoint without control of the field's regularity
\citep[Section~3, discussion of Assumption~3]{benton2024error}. On the triangle, the endpoints of the
standard and data-predicting networks do not all lie at training atoms either: at
$\eps=10^{-5}$ the standard network leaves $0.16\pm0.06$, $0.70\pm0.26$ and $0.79\pm0.38$ of its
sources at $2$, $5$ and $10\,w_c$ farther than $0.1$ from every atom and from the centre, and the
data-predicting network $0.16\pm0.16$ at $2w_c$.

\begin{table}[htb]
\caption{Settings of the four networks of Table~\ref{tab:learned-main}. They differ only in the input and
in what the network predicts; an entry that spans the columns holds for all four.}
\label{tab:learned-protocol}
\centering\small
\begin{tabular}{@{}>{\raggedright\arraybackslash}p{0.15\textwidth}>{\raggedright\arraybackslash}p{0.13\textwidth}>{\raggedright\arraybackslash}p{0.23\textwidth}>{\raggedright\arraybackslash}p{0.13\textwidth}>{\raggedright\arraybackslash}p{0.23\textwidth}@{}}
\toprule
& velocity & velocity, oracle & data & data, oracle\\
\midrule
input & $x$, $t$, $y$ & $x$, $t$, $y$, $\operatorname{asinh}(tx/\eps^2)$ & $x$, $t$, $y$ & $x$, $t$, $y$, $\operatorname{asinh}(tx/\eps^2)$\\
target & \multicolumn{2}{l}{velocity $X_1-X_0$} & \multicolumn{2}{l@{}}{data $X_1$; the velocity is $(\hat x_1-x)/\eps$}\\
\midrule
architecture & \multicolumn{4}{>{\raggedright\arraybackslash}p{0.78\textwidth}@{}}{MLP with four hidden layers of $128$ units, SiLU activations and a linear output; $t$ enters through a $64$-dimensional sinusoidal embedding, $y$ with a mask that marks a dropped condition}\\
data & \multicolumn{4}{>{\raggedright\arraybackslash}p{0.78\textwidth}@{}}{two atoms: $(x,y)\in\{(-1,-1),(1,1)\}$; triangle: three atoms on the unit circle in $\R^2$ with one-hot labels in $\R^3$; label noise of bandwidth $h=1$}\\
training sample & \multicolumn{4}{>{\raggedright\arraybackslash}p{0.78\textwidth}@{}}{fresh atom, source, label noise and time ($t$ uniform on $(0,1)$) for every element of every batch, so there is no fixed training-sample size: $4.1\times10^8$ draws}\\
loss & \multicolumn{4}{>{\raggedright\arraybackslash}p{0.78\textwidth}@{}}{mean squared error of the target, without a weight in $t$; condition dropped with probability $0.1$}\\
optimiser & \multicolumn{4}{>{\raggedright\arraybackslash}p{0.78\textwidth}@{}}{AdamW without weight decay, gradient norm clipped at $1$}\\
learning rate & \multicolumn{4}{>{\raggedright\arraybackslash}p{0.78\textwidth}@{}}{$3\times10^{-3}$, after a linear warm-up over $1000$ steps, with cosine decay to $1\%$ of it}\\
batch size, steps & \multicolumn{4}{>{\raggedright\arraybackslash}p{0.78\textwidth}@{}}{$2048$, $2\times10^5$}\\
seeds & \multicolumn{4}{>{\raggedright\arraybackslash}p{0.78\textwidth}@{}}{$0$ to $4$, for the initialisation and the training draws}\\
\midrule
ODE solver & \multicolumn{4}{>{\raggedright\arraybackslash}p{0.78\textwidth}@{}}{ROS2, an L-stable Rosenbrock method of order $2$, in $\tau=-\log\eps$ and double precision, with exact Jacobians, step doubling and an own step size for every source; in $x$ up to $\tau=0.5$, then in $tx/\eps^2$}\\
tolerance & \multicolumn{4}{>{\raggedright\arraybackslash}p{0.78\textwidth}@{}}{relative $10^{-5}$, absolute $10^{-9}$; at relative $10^{-7}$ the class of at most $1.32\%$ (two atoms) and $0.98\%$ (triangle) of the sources differs}\\
stopping rule & \multicolumn{4}{>{\raggedright\arraybackslash}p{0.78\textwidth}@{}}{every source is integrated to $\eps=10^{-5}$, without early stopping; states are stored at $\eps=10^{-2}$, $10^{-3}$, $10^{-4}$ and $10^{-5}$}\\
sources & \multicolumn{4}{>{\raggedright\arraybackslash}p{0.78\textwidth}@{}}{the first $2048$ of $16384$ draws from $\N(0,I_d)$ (seed $20261021$), the same for every network}\\
\bottomrule
\end{tabular}
\end{table}

\paragraph{Other radii and cutoffs.} Table~\ref{tab:radius-cutoff} repeats the rows of
Table~\ref{tab:learned-main} above $w_c$ at the
radii $\delta=0.02$ and $0.1$ and at the cutoffs $\eps=10^{-4}$ and $10^{-3}$. The rows at $w=0$ and $0.9w_c$ are not
repeated: there no count of the data predictor with the tie-centred input changes, and the largest change is that of
one velocity network at $B=3$ and $0.9w_c$, from $450$ sources within $0.05$ to $537$ within $0.1$. The exact two-atom
probabilities change by less than $10^{-7}$ between these settings. The counts of the data predictor with the
tie-centred input change by at most one source, except in seed~$0$ on the triangle, which still gains $113$
sources at $5w_c$ and $36$ at $10w_c$ between $\eps=10^{-3}$ and $10^{-5}$.

One reading depends on the radius. The velocity network of seed~$0$ ends $281$ of the $2048$ sources
($0.137$) within $0.1$ of the midpoint at $B=1$, $2w_c$, where the exact field ends $834$, and none within
$0.05$, because they gather at offsets between $-0.067$ and $-0.099$. Within $0.1$ it holds sources from
$0.5w_c$ ($4$) to $2w_c$, and none at $5w_c$ and $10w_c$. The other four seeds hold none at $B=1$ at any stored
strength, and on the triangle no velocity network holds more than two sources within $0.1$ of the centre.
The one data predictor without the tie-centred input that reaches the midpoint, seed~$3$ at $B=1$, also does so
off centre: at $2w_c$ its $849$ sources lie between $0.02$ and $0.05$ from it, and at $5w_c$ its $1803$ lie
between $0.05$ and $0.1$. With the input, the velocity network changes most at $10w_c$ on the triangle, where
seed~$1$ ends $26$ sources within $0.05$ of the centre and $1975$ within $0.1$. So at all five settings no
network type without the tie-centred input ends more than $1\%$ of its sources at the blend in more than one
seed, at $B=1$ or on the triangle.

\begin{table}[!htb]
\caption{The rows of Table~\ref{tab:learned-main} above $w_c$ at two other radii and two other cutoffs: the number of the $2048$
sources that end within $\delta$ of the target at $\eps$, for seeds $0$ to $4$ in order. The first column of
counts is the setting of Table~\ref{tab:learned-main}. In the others a dot is a seed whose count does not
change, and ``same'' stands for five such seeds. The $18$ of these $36$ learned cells that are not shown keep all
five counts at every setting. Computed from the stored
summaries and final states by \texttt{table2\_radius\_cutoff.py}.}
\label{tab:radius-cutoff}
\centering\footnotesize\setlength{\tabcolsep}{3pt}
\newcommand{\radiustable}{%
\begin{tabular}{@{}lllllll@{}}
\toprule
& & \multicolumn{3}{c}{$\eps=10^{-5}$} & \multicolumn{2}{c@{}}{$\delta=0.05$}\\
\cmidrule(lr){3-5}\cmidrule(l){6-7}
target & network & $\delta=0.05$ & $\delta=0.02$ & $\delta=0.1$ & $\eps=10^{-4}$ & $\eps=10^{-3}$\\
\midrule
$B=1$, $2w_c$ & velocity & 0,0,0,0,0 & same & 281,$\cdot$,$\cdot$,$\cdot$,$\cdot$ & same & same\\
 & velocity, oracle & 821,0,745,613,832 & same & same & $\cdot$,$\cdot$,744,$\cdot$,$\cdot$ & $\cdot$,$\cdot$,739,612,$\cdot$\\
 & data & 0,0,0,849,0 & $\cdot$,$\cdot$,$\cdot$,0,$\cdot$ & same & same & same\\
$B=1$, $5w_c$ & data & 0,0,0,0,0 & same & $\cdot$,$\cdot$,$\cdot$,1803,$\cdot$ & same & same\\
\addlinespace
$B=2$, $2w_c$ & velocity & 1,0,8,2,0 & 0,$\cdot$,3,0,$\cdot$ & 11,$\cdot$,13,3,$\cdot$ & $\cdot$,$\cdot$,$\cdot$,1,$\cdot$ & $\cdot$,$\cdot$,5,0,$\cdot$\\
 & velocity, oracle & 2,0,348,37,0 & $\cdot$,$\cdot$,347,36,$\cdot$ & $\cdot$,$\cdot$,350,$\cdot$,$\cdot$ & $\cdot$,$\cdot$,346,36,$\cdot$ & $\cdot$,$\cdot$,317,34,$\cdot$\\
\addlinespace
$B=3$, $2w_c$ & velocity & 27,461,0,9,0 & 2,451,$\cdot$,2,$\cdot$ & 32,563,1,19,1 & same & $\cdot$,456,$\cdot$,8,$\cdot$\\
 & velocity, oracle & 0,0,388,0,0 & $\cdot$,$\cdot$,387,$\cdot$,$\cdot$ & $\cdot$,$\cdot$,392,$\cdot$,14 & $\cdot$,$\cdot$,387,$\cdot$,$\cdot$ & $\cdot$,$\cdot$,382,$\cdot$,1\\
$B=3$, $5w_c$ & velocity & 29,491,0,6,0 & 3,484,$\cdot$,2,$\cdot$ & 34,623,$\cdot$,13,$\cdot$ & $\cdot$,$\cdot$,$\cdot$,5,$\cdot$ & 27,488,$\cdot$,5,$\cdot$\\
 & velocity, oracle & 0,0,446,0,0 & same & $\cdot$,$\cdot$,447,$\cdot$,11 & $\cdot$,$\cdot$,445,$\cdot$,$\cdot$ & $\cdot$,$\cdot$,440,$\cdot$,$\cdot$\\
\addlinespace
triangle, $2w_c$ & velocity & 0,0,0,0,0 & same & $\cdot$,$\cdot$,$\cdot$,$\cdot$,2 & same & same\\
 & velocity, oracle & 459,3,297,356,380 & 458,2,$\cdot$,$\cdot$,$\cdot$ & 460,$\cdot$,298,$\cdot$,381 & same & $\cdot$,$\cdot$,296,$\cdot$,$\cdot$\\
triangle, $5w_c$ & velocity, oracle & 1471,112,1406,1431,1505 & $\cdot$,111,1405,$\cdot$,$\cdot$ & $\cdot$,$\cdot$,1481,$\cdot$,$\cdot$ & same & $\cdot$,$\cdot$,1405,$\cdot$,$\cdot$\\
 & data, oracle & 1506,1404,1412,1369,1392 & $\cdot$,$\cdot$,1411,$\cdot$,$\cdot$ & same & $\cdot$,$\cdot$,1411,$\cdot$,$\cdot$ & 1393,$\cdot$,1411,$\cdot$,$\cdot$\\
triangle, $10w_c$ & velocity, oracle & 1951,26,1963,1942,1989 & $\cdot$,$\cdot$,$\cdot$,$\cdot$,1978 & $\cdot$,1975,$\cdot$,$\cdot$,$\cdot$ & $\cdot$,$\cdot$,$\cdot$,$\cdot$,1978 & $\cdot$,$\cdot$,$\cdot$,$\cdot$,1978\\
 & data, oracle & 1983,1969,1953,1979,1969 & same & same & same & 1947,$\cdot$,$\cdot$,$\cdot$,$\cdot$\\
\addlinespace
edge midpoints, $2w_c$ & velocity & 0,0,0,3,0 & $\cdot$,$\cdot$,$\cdot$,1,$\cdot$ & 1,$\cdot$,$\cdot$,$\cdot$,13 & same & same\\
edge midpoints, $5w_c$ & velocity & 0,0,0,0,0 & same & $\cdot$,$\cdot$,$\cdot$,10,$\cdot$ & same & same\\
\bottomrule
\end{tabular}}%
\ificlr\ificml\radiustable\else\resizebox{\textwidth}{!}{\radiustable}\fi\else\radiustable\fi
\end{table}

\paragraph{Which change matters.} Two ablations separate the changes, with five seeds each and
the same training and integration. \texttt{cfm\_v\_s} keeps the velocity output and its loss and
adds only the input $\operatorname{asinh}(tx/\eps^2)$; \texttt{cfm\_x} predicts the data with the
data loss and has no extra input (rows ``rescaled input'' and ``data, plain input'' of
Table~\ref{tab:learned-composition}). With the input, a velocity network reproduces the exact
probabilities when it succeeds, but not in every seed: at $B=1$ all five seeds give
$0.877$--$0.885$ at $5w_c$ and four give $0.299$--$0.406$ at $2w_c$ while one gives $0$; at $B=2$
four seeds match at $10w_c$ and two at $5w_c$; at $B=3$ it fails as the velocity network does.
On the triangle four of five seeds match the exact probabilities at the centre ($0.687$--$0.735$ against
$0.673$ at $5w_c$, $0.948$--$0.971$ against $0.952$ at $10w_c$) and one fails
($0.055$ and $0.013$).
Without the input, the data-predicting network places less than $0.001$ of its sources at the
midpoint at $w\ge5w_c$ for every $B$ and seed, and none at any $w$ on the triangle; at $B=1$ and $2w_c$ one seed places $0.415$ and the
others none. Its endpoints are then fixed points of its prediction at $t=1$, which
Proposition~\ref{prop:regular}(b) describes for a bounded prediction, although the trained network
is not clipped. In these runs the blend needs the rescaled input in all but that seed, and the data
parametrisation makes it reliable across seeds at $B=1,2$ and on the triangle; at $B=3$ one of five
seeds places no source at the midpoint at $2$ and $5\,w_c$.

\paragraph{Tie-centring and a label bottleneck.}
\label{apx:bottleneck-runs}
On the triangle, further data-predicting networks, three seeds each, use the loss and training of
the rescaled-input network (\texttt{server\_bottleneck\_2d\_cpu.sh}). \texttt{cfm\_x\_o} receives the
rescaled input centred at $(0.3,0.2)$ instead of the tie $z=0$. Its label average places no source
at the midpoint at any guidance strength in any seed, against $0.133$ for the exact field at $2w_c$
and $0.952$ at $10w_c$, and at $w\le2w_c$ at least $0.96$ of its sources end within $0.05$ of an
atom. In these runs the composition is learned only by a network told where the tie is, and only
at that tie: the data-predicting network told the centre leaves the edge midpoints empty
(Section~\ref{sec:intervention-tests}). A
variant with one rescaled input centred at each vertex (\texttt{cfm\_x\_a}) could not be
evaluated: its learned composite is so stiff that the two solver tolerances disagree on the
endpoint class of $4\%$ and $27\%$ of the sources already at $w=0$, and in one seed the tight solver
did not finish; we stopped these runs.

\texttt{cfm\_x\_sq} sees its noised label only through the cell $\arg\max_k y_k$, a bottleneck as in
Proposition~\ref{prop:bottleneck}. The cell priors favour their vertex with $\kappa_Q=1.2413$, so
$w_c(\kappa_Q)=3.926$, and its guidance strengths are in units of $w_c(\kappa_Q)$. Averaging its field over
labels averages the three cell fields, and the learned composite follows the exact composite of
those fields at the centre at $5$ and $10\,w_c(\kappa_Q)$, though not in every seed at $2w_c(\kappa_Q)$ (its
edge midpoints, which attract for $w>1.001\,w_c(\kappa_Q)$, are not counted): $0.718$, $0.817$ and
$0.747$ against $0.757$ at $5w_c(\kappa_Q)$, $0.983$ to $0.989$ against $0.972$ at $10w_c(\kappa_Q)$, and
$0.135$, $0.226$ and $0$ against $0.179$ at $2w_c(\kappa_Q)$. Single-label
guidance places no source at the midpoint at $w\le2w_c(\kappa_Q)$ in any seed, as
Proposition~\ref{prop:bottleneck}(b) states for the exact field, but only $0.14$ to $0.64$ of the
sources end within $0.05$ of an atom at $2w_c(\kappa_Q)$. At $10w_c(\kappa_Q)\approx39$, where guidance
amplifies the learning error most, one seed places $0.92$ of its sources at the midpoint and the
other two end at neither the atoms nor the midpoint (at most $0.013$ at an atom). These are errors
of the learned field, whose exact endpoints are atoms almost surely.

\paragraph{Guided label averaging on CIFAR-10.}
\label{app:cifar-composition}
\texttt{cifar\_composition\_exact.py} applies the composite of Theorem~\ref{thm:composition} to the
CIFAR-10 inpainting problem ($N=2000$ training images in $\R^{3072}$, the draw of seed~$0$, labels their top
halves, $k=1536$), averaging the exact conditional fields at the labels $y^i,y^j$ of a pair and guiding
against the unconditional one. The label bandwidth is set to $h=|y^i-y^j|/2$, so that $B=1$ and
$w_c=0.724$. We use eight pairs whose midpoint $z=(a_i+a_j)/2$ is farther than
$\sqrt{5.2}\,r$, $r=|a_i-a_j|/2$, from every other training image, and $512$ Gaussian sources (seed $20261105$) shared across all pairs and strengths. Of the $81$ mutual-nearest-neighbour pairs among the $2000$ images, all have no other
image within $r$ of their midpoint, as Theorem~\ref{thm:spectral}(c) requires, and these eight
are the ones with the largest margin. Their images lie at $0.54$ to $0.90$ times the median
nearest-neighbour distance of the $2000$ images: similar but distinct images
(Figure~\ref{fig:cifar-composition}a). So that the selection does not decide the result, we also
ran twelve of the other $73$ pairs, drawn at random (seed $20261108$,
\texttt{cifar\_mutual\_pairs.py}), at $w/w_c\in\{0.9,1.1,2,5\}$; every one of the $81$ pairs has
margin at least $3.2$. For these twelve pairs, $41$ of $6144$ pair--source combinations reach the midpoint at $1.1w_c$,
$309$ at $2w_c$ and $874$ at $5w_c$; one additional source remains unresolved at $5w_c$.
On a single random pair the fraction ranges from $0$ to $0.016$ at $1.1w_c$, from $0.006$ to $0.102$
at $2w_c$ and from $0.057$ to $0.330$ at $5w_c$.

We follow each source in the full $2000$-atom field using the embedded Bogacki--Shampine
method with relative tolerance $10^{-6}$ and absolute tolerance $10^{-9}$. Once all three posterior distributions give the
pair mass above $1-10^{-12}$, we approximate the remaining field by the two-atom field.
If all three concentrate on the same single atom first, we retain that atom assignment.
Both rules are justified a posteriori (``A bound after the two-atom handoff'' below). After the
handoff, the profile variable of the full field differs from that of the two-atom field by at most
the envelope $\Delta$ of Proposition~\ref{prop:handoff}, which is driven by
$r^2\beta K_c(\alpha_{\max}+1)\theta e^{-\int r^2\beta\hat\kappa}$, with $\theta=\mathrm{tol}/(1-\mathrm{tol})$ for the
handoff tolerance $\mathrm{tol}=10^{-12}$ (or $10^{-9}$ in the sensitivity runs) and $\hat\kappa$
computed from the distances of the other images to the midpoint. Every stored pair handoff passes
the post-handoff test of Corollary~\ref{cor:handoff} with the class of the replay, so no source lies
within the bound of the basin boundary; this is a floating-point evaluation on the stored
trajectories, not a certification of the exact ones. The single-atom rule is a theorem once
$(1+2w)\theta D_\star<d_\star/2$ (Proposition~\ref{prop:retention}), which every archived atom decision
satisfies with ratio at most $2.7\times10^{-7}$.
Write $q$ for displacement from the moving midpoint $tz$ along the unit pair axis and
$\lambda=rt/\eps$. Then $\zeta=\lambda q/\eps$ obeys
$d\zeta/d\lambda=\zeta/\lambda+\lambda F_w(\zeta)$. By symmetry we can follow $|\zeta|$.
Above threshold, crossing the outer positive root gives escape. At a fixed wall $a>0$
inside that root, $a+\lambda^2 F_w(a)<0$ keeps the trajectory inside $[-a,a]$
at later times; bounded $\zeta$ implies convergence to the midpoint.
When neither test decides at handoff we integrate to a barrier event and compare two
relative tolerances, $10^{-8}$ and $10^{-10}$. A failed or conflicting integration
leaves the source unresolved. Below threshold the reduced model assigns every nonzero
projection to a pair atom by Theorem~\ref{thm:composition}(b), a theorem about the two-atom field,
not the full one. The bandwidth is tuned per pair to give $B=1$; with one global bandwidth, $B$
would vary across pairs with the distance of their labels, and we have not computed that
configuration.

For the eight selected pairs, out of $4096$ pair--source combinations per strength, the midpoint counts are
$109$, $917$, $2075$ and $2608$ at $w/w_c=1.1,2,5,10$, respectively.
Thus the measured fraction increases from $0.224$ at $2w_c$ to $0.637$ at $10w_c$; at $2w_c$ it is
$0.035$ to $0.354$ on a single pair.
Across the selected, random and sensitivity runs, independent backward integration
from an inner trapping wall and an outer escape root agrees with the forward classifier
on each supercritical pair handoff. Of the $95{,}232$ source decisions compared,
$59{,}390$ reached a pair handoff (including subcritical cases); the remainder
retain their full-field decisions. The same-source classes also
agree across all eight pairs when the full-field handoff tolerance is changed to $10^{-9}$
or its relative integration tolerance to $10^{-8}$ at the tested strengths
$w/w_c=0.9,1.1,2,5,10$. These comparisons reuse stored full-field states. We also reran the full field for
three sources at three strengths on pair 1104/1984 and for three further
source--strength combinations near the estimated basin boundary. At handoff
tolerance $10^{-14}$ and integration tolerances $10^{-8}$ (relative) and $10^{-11}$
(absolute), all twelve assignments agree with the replay. The archived runs start at
$\tau=10^{-4}$ with the unevolved Gaussian source. Starting at $\tau=0$ instead preserves
all three near-boundary assignments. Other atoms still
have positive mass at a finite handoff.

With exactly two nearest atoms at each midpoint, the restricted profile is the
symmetric one: below $w_c$ it repels, and above $w_c$ it attracts with a basin
of positive probability (Theorem~\ref{thm:spectral}). At $w=w_c$ the profile is
nonhyperbolic, and Theorem~\ref{thm:wc} gives the midpoint probability $0$ also in
the full CIFAR field.
The midpoints are blends of two training images, not training images. Outputs are under \texttt{results/\iclrallow cifar\_composition\_replay/};
\texttt{make\_theory\_cifar\_composition\_figure.py} draws Figure~\ref{fig:cifar-composition}.

\paragraph{Pairs under class labels.} Under hard class labels the conjunction of two classes blends an image $a$ of one
and an image $b$ of the other at every $w\ge0$ if they are the only nearest images to their midpoint
(Proposition~\ref{prop:shared-tie}), that is, if $\langle x-a,x-b\rangle>0$ for every other image $x$.
\texttt{cifar\_midpoint\_pairs.py} tests this for the $2000$ images of seed~$0$ and their CIFAR-10 classes, in integer
arithmetic on the pixel values. It holds for $494{,}279$ of the $1{,}799{,}514$ pairs from different classes ($27\%$),
every image being in at least $17$ of them, and for $565{,}381$ of all $1{,}999{,}000$ pairs ($28\%$).

\emph{Where the sources end.} \texttt{cifar\_class\_conjunction.py} follows the exact field of this conjunction, with
the uniform prior on each class, from $24$ sources of $\N(0,I_{3072})$ for each of the $45$ pairs of classes (seed
$20261226$, the same sources at every $w$). At $w=0$ all $1080$ sources end at the midpoint of one image of each
class. At $w=1$ (the product form), $2$ and $6.5$ (guidance scales $3$ and $7.5$), $1011$, $994$ and $998$ of them do
($94\%$, $92\%$ and $92\%$), and at least $19$ of the $24$ for each pair of classes. The others end within $0.38\,r$ of
such a midpoint $z$, at the point $x^\star_w\ne z$ that Theorem~\ref{thm:hardconj} gives for $z$: $a$, $b$ and one to
four further images are nearest to it and equally far, and the further images have negative weights in it. No source ends
at a training image: every endpoint is at distance at least $6.5$ from all of them (pixels in $[-1,1]$), and the ratio
test flags none. A source is assigned once a bound as in the proof of Theorem~\ref{thm:hardconj} shows that the
posterior of each class stays on one image and the unconditional one on a fixed set of images, which happens for every
source. These are floating-point computations, not certificates; at relative tolerance $10^{-10}$ instead of $10^{-8}$
every source keeps its endpoint. The lower row of Figure~\ref{fig:composition}(c) shows
where the first source of the first and of the last pair of classes ends at $w=0$. No other image is as near to these two midpoints, so
both have positive probability at every $w\ge0$ (Proposition~\ref{prop:shared-tie}).

\emph{Filters on typical blends.} \texttt{cifar\_blend\_filters.py} applies both filters to blends that were not
selected: the midpoints of the twelve random pairs, those of $2000$ pairs drawn at random from the $494{,}279$ above,
and the endpoints just described. The ratio test flags none of them. Table~\ref{tab:blend-filters} gives the share
that SSCD flags. The threshold that flags $1\%$ of held-out images misses $70\%$ of the midpoints of the $2000$ pairs
and $61\%$ to $68\%$ of the endpoints, though it misses none of the eight selected midpoints. The one that flags
$0.1\%$ misses all but two of these $6320$ blends. The cosine $0.5$ used for the networks flags $84\%$ to $90\%$ of
them, and $6\%$ of held-out images. These rates are for one descriptor on $32\times32$ images.

\begin{table}[htb]
\caption{How often the SSCD copy filter flags blends of the $2000$ CIFAR-10 images. It flags an image whose largest
cosine to a training image is above $c$. The value $c=0.5$ is the threshold used for the networks
(Section~\ref{sec:intervention-tests}); $c=0.608$ and $c=0.874$ flag $1\%$ and $0.1\%$ of held-out images, pooled over
three draws of the training set. The last row is the $10000$ CIFAR-10 test images against the draw used here. The
median is that of the largest cosine.}
\label{tab:blend-filters}
\centering\small
\begin{tabular}{@{}lrcccc@{}}
\toprule
& & & \multicolumn{3}{c@{}}{flagged at}\\
\cmidrule(l){4-6}
blends & number & median & $c=0.5$ & $c=0.608$ & $c=0.874$\\
\midrule
midpoints, eight selected pairs & $8$ & $0.73$ & $8$ of $8$ & $8$ of $8$ & $1$ of $8$\\
midpoints, twelve random pairs & $12$ & $0.62$ & $12$ of $12$ & $7$ of $12$ & $0$ of $12$\\
midpoints, random pairs from different classes & $2000$ & $0.57$ & $84\%$ & $30\%$ & $0\%$\\
\addlinespace
endpoints for two classes, $w=0$ & $1080$ & $0.59$ & $90\%$ & $39\%$ & $0.1\%$\\
endpoints for two classes, $w=1$ & $1080$ & $0.57$ & $87\%$ & $33\%$ & $0\%$\\
endpoints for two classes, $w=2$ & $1080$ & $0.57$ & $87\%$ & $32\%$ & $0.1\%$\\
endpoints for two classes, $w=6.5$ & $1080$ & $0.57$ & $87\%$ & $34\%$ & $0\%$\\
\midrule
held-out images & $10000$ & $0.41$ & $5.6\%$ & $1.1\%$ & $0.1\%$\\
\bottomrule
\end{tabular}
\end{table}

\paragraph{A near-duplicate pair.} No two of the $2000$ images are near-duplicates: the largest
cosine between two of them under the SSCD descriptor of Appendix~\ref{app:kernel-protocol} is
$0.805$. So that a blend is plainly a copy, \texttt{cifar\_neardup\_composition.py} takes the two
pairs of CIFAR-10 training images with the largest SSCD cosine among those with exactly one image
in the draw, at cosine $0.960$ and $0.932$ and pixel distance $7.22$ and $8.18$, and adds the other
image to the draw ($N=2001$, one instance per pair). In each instance the pair is a mutual
nearest-neighbour pair, and every other image is farther than $4.7\,r$ from its midpoint.
With the bandwidth set to give $B=1$, the same $512$ sources and the settings above, no source ends
at the midpoint below $w_c$, and at $w/w_c=1.1,2,5,10$ the midpoint fractions are $0.037$,
$0.125$, $0.107$ and $0.086$ for the first pair and $0.039$, $0.357$, $0.869$ and $0.992$ for the
second; every other source ends at one of the two images, and none is unresolved. Every source
reaches a pair handoff, and every handoff passes the test of the next paragraph with the solver's
class (\texttt{neardup\_handoff\_bound.py}); on the first pair the tighter tolerances ($10^{-8}$
relative, $10^{-11}$ absolute) give every source the same class at $w/w_c=0.9,1.1,2,5$. The
midpoint has SSCD cosine $0.98$ to both images of the first pair and $0.948$ and $0.962$ to those
of the second, and at most $0.49$ to every other training image, so the descriptor calls it a copy
of both at cosine $0.5$ and at the $95\%$, $99\%$ and $99.9\%$ quantiles of
Appendix~\ref{app:kernel-protocol} (at $0.95$, the top of the sweep there, the second pair's
midpoint is a copy of one image only); the ratio test fails it, since its two
nearest images are equidistant. At cosine $0.5$ and at the $99\%$ quantile the descriptor does not
single out near-duplicates: it also calls the midpoints of six of the eight selected pairs copies
of both images, though their cosine to the farther image is at most $0.81$, against $0.948$ and
$0.98$ here; at the $99.9\%$ quantile it calls none of them a copy of both. A filter for copies is
stricter, since one close training image is enough: the largest cosines of these eight midpoints to a
training image range from $0.619$ to $0.894$, so on this descriptor it withholds all eight at cosine $0.5$
and at the $99\%$ quantile, and one at the $99.9\%$ quantile. The ratio test flags none of them.
Blends that were not selected pass the SSCD filter more often (Table~\ref{tab:blend-filters}).
The SSCD cosines were computed on a GPU, except those of the blends in Table~\ref{tab:blend-filters}; computed on a CPU, as
these were, their third decimal can differ, which can also reorder pairs whose cosines differ by less than $0.001$.

\paragraph{A bound after the two-atom handoff.}
\label{apx:pf-handoff}
We bound how far the profile of the full field can drift from that of the two-atom field after the
handoff. \emph{Notation.} For a pair $(i,j)$ let $z=(a_i+a_j)/2$, $r=|a_i-a_j|/2$, $e=(a_i-a_j)/2r$,
$S=\{i,j\}$ and $O=\{l:l\neq i,j\}$; assume $\nn(z)=\{a_i,a_j\}$, that is, $\rho_l:=|a_l-z|/r>1$ for $l\in O$
(for every CIFAR-10 pair $\rho_l^2\ge3.2$, the margin above). Put $\alpha_l=\langle a_l-z,e\rangle/r$,
$\alpha_{\max}=\max_O|\alpha_l|$ and $\rho_{\max}=\max_O\rho_l$. The priors are the label-noise priors $p_1,p_2$ at
$y^i,y^j$ (bandwidth $h$, $B=|y^i-y^j|^2/4h^2$) and the uniform prior $p_3$, with coefficients
$c=(\tfrac{1+w}2,\tfrac{1+w}2,-w)$, $w\ge0$, and half log-odds $B_1=B$, $B_2=-B$, $B_3=0$ for $a_i$ against
$a_j$. The profile variable is $s=r\beta q$ with $q=\langle x-tz,e\rangle$, the $\zeta$ of the text above;
$F=F_w$ of \eqref{eq:composition-mean}, and $s_u=\operatorname{arccosh}\sqrt{w/w_c}$ for $w>w_c$. Write
$E_a=-|x-ta|^2/2\eps^2$, $q_{k,l}$ for the posterior weights of $p_k$, $\mu_k=\sum_{l\in O}q_{k,l}$ for its off-pair
mass, and
\[
\iclrstart R^u=\sum_{l\in O}\frac{e^{E_{a_l}}}{e^{E_{a_i}}+e^{E_{a_j}}}=\frac{\mu_3}{1-\mu_3},\qquad K_c=(1+w)e^{2B}+w,\iclrqbr
\chi(\sigma)=\min_{l\in O}\Bigl[\tfrac12(\rho_l^2-1)-F(\sigma)\bigl(\alpha_l-\tanh\sigma\bigr)\Bigr].\iclrend
\]
The handoff rule gives $\mu_k<\mathrm{tol}$ for all three posteriors, so $R^u<\theta:=\mathrm{tol}/(1-\mathrm{tol})$ at the
handoff.

\begin{lemma}[Logit dynamics]
\label{lem:logit-dynamics}
Let $\tau>0$. Along any trajectory of $\dot x=\bar m-x$, for atoms $a,a_l$ and any point $z$, put $u=x-tz$,
$b=a-z$, $b_l=a_l-z$, $\delta=|b_l|^2-|b|^2$ and $L=E_{a_l}-E_a$. Then
\[
L=\beta\langle u,a_l-a\rangle-\tfrac{\beta t}{2}\delta,\qquad
\frac{dL}{d\tau}=\frac Lt-\beta\Bigl(\frac\delta2-\langle\bar m-z,\,a_l-a\rangle\Bigr).
\]
\end{lemma}
\begin{proof}
\pfstep{Step 1.} Since $\frac{d}{d\tau}(x-ta)=\bar m-x-\eps a$ and $\frac{d}{d\tau}\eps^{-2}=2\eps^{-2}$,
\[
\frac{d}{d\tau}\frac{|x-ta|^2}{2\eps^2}=\frac{\langle x-ta,\bar m-x-\eps a\rangle}{\eps^2}+\frac{|x-ta|^2}{\eps^2}
=\frac{\langle x-ta,\bar m-a\rangle}{\eps^2}.
\]
\pfstep{Step 2.} With $x-ta=u-tb$, $\bar m-a=M-b$ and $M=\bar m-z$,
$\langle u-tb,M-b\rangle-\langle u-tb_l,M-b_l\rangle=\langle u,b_l-b\rangle+t\langle M,b_l-b\rangle-t\delta$, so
$\dot L=\eps^{-2}[\langle u,b_l-b\rangle+t\langle M,b_l-b\rangle-t\delta]$.
\pfstep{Conclusion.} $|u-tb_l|^2-|u-tb|^2=-2t\langle u,b_l-b\rangle+t^2\delta$ and $t/\eps^2=\beta$ give the formula
for $L$, hence $\eps^{-2}\langle u,b_l-b\rangle=L/t+\beta\delta/2$; substituting in Step 2 proves the claim, as
$b_l-b=a_l-a$.
\end{proof}

\begin{lemma}[Exact profile equation with remainder]
\label{lem:handoff-profile}
Along every trajectory, for $\tau>0$,
\[
\iclrstart\frac{ds}{d\tau}=\frac st+r^2\beta F(s)+r\beta\langle\omega,e\rangle,\iclrqbr
\omega=\bar m-z-rF(s)e=\sum_kc_k\sum_{l\in O}q_{k,l}(a_l-\bar a_k),\quad \bar a_k=z+r\tanh(s+B_k)e,\iclrend
\]
with $|\langle\omega,e\rangle|\le r(\alpha_{\max}+1)\sum_k|c_k|\mu_k$ and $|\omega|\le r(\rho_{\max}+1)\sum_k|c_k|\mu_k$.
\end{lemma}
\begin{proof}
\pfstep{Setup.} By Step~1 of the proof of Theorem~\ref{thm:spectral} \eqref{eq:pd-logit}, the posterior of
$p_k$ conditioned on $S$ is the two-atom posterior with log-odds
$\log(p_{k,i}/p_{k,j})+2r\beta q=2B_k+2s$, so its mean is $\bar a_k$.
\pfstep{Step 1.} By the decomposition in Step~2 of that proof, $m_{p_k}=(1-\mu_k)\bar a_k+\sum_{l\in O}q_{k,l}a_l$,
hence $\bar m=\sum_kc_k\bar a_k+\omega$, and $\sum_kc_k\bar a_k=z+rF(s)e$ because $\sum_kc_k=1$.
\pfstep{Step 2.} $\dot q=\langle\bar m-x-\eps z,e\rangle=\langle\bar m-z,e\rangle-q$ and $\dot\beta=\beta(1+t)/t$ give
$\dot s=r\beta q/t+r\beta\langle\bar m-z,e\rangle$, which is the equation.
\pfstep{Step 3.} $|\langle a_l-\bar a_k,e\rangle|\le r(|\alpha_l|+1)$ and $|a_l-\bar a_k|\le r(\rho_l+1)$.
\end{proof}

\begin{lemma}[Prior comparison]
\label{lem:handoff-prior}
Let $p_1,p_2$ be the Gaussian label-noise priors at the queries $y^i,y^j$, so that $p_{1,l}\le p_{1,i}$ and
$p_{2,l}\le p_{2,j}$ for every $l$ and $p_{1,i}/p_{1,j}=p_{2,j}/p_{2,i}=e^{2B}$, and let $p_3$ be uniform. Then
$\mu_k\le e^{2B}R^u$ for $k=1,2$, $\mu_3\le R^u$, and $\sum_k|c_k|\mu_k\le K_cR^u$. The lemma uses this
structure and does not hold for arbitrary priors.
\end{lemma}
\begin{proof}
$\frac{q_{k,l}}{q_{k,i}+q_{k,j}}=\frac{p_{k,l}e^{E_{a_l}}}{p_{k,i}e^{E_{a_i}}+p_{k,j}e^{E_{a_j}}}\le\frac{p_{k,l}}{\min(p_{k,i},p_{k,j})}\,
\frac{e^{E_{a_l}}}{e^{E_{a_i}}+e^{E_{a_j}}}$. For $k=1$, $p_{1,l}\le p_{1,i}$, as the kernel is maximal at $y^i$, and
$\min(p_{1,i},p_{1,j})=e^{-2B}p_{1,i}$; $k=2$ is symmetric and $k=3$ uniform. Sum over $l\in O$ and use
$\mu_k\le\sum_{l\in O}q_{k,l}/(q_{k,i}+q_{k,j})$.
\end{proof}

\begin{lemma}[Off-pair odds]
\label{lem:handoff-odds}
For $l\in O$ and $\tau>0$ let $\Lambda_l=E_{a_l}-\log(e^{E_{a_i}}+e^{E_{a_j}})$ and
$\kappa_l=\tfrac12(|a_l-z|^2-r^2)-\langle\bar m-z,a_l-\bar a_3\rangle$. Then
$\dot\Lambda_l=(\Lambda_l+H)/t-\beta\kappa_l$, with $H\in[0,\log2]$ the entropy of the uniform pair-conditional
posterior; whenever $R^u\le\tfrac12$, $\dot R^u\le-\beta(\min_l\kappa_l)R^u$; and
$\min_l\kappa_l\ge r^2[\chi(s)-K_c(\rho_{\max}+1)^2R^u]$.
\end{lemma}
\begin{proof}
\pfstep{Step 1.} $\dot\Lambda_l=\sum_{a\in\{a_i,a_j\}}\varrho_a\dot L_{l,a}$ with $L_{l,a}=E_{a_l}-E_a$ and
$\varrho$ the uniform pair-conditional weights. Lemma~\ref{lem:logit-dynamics} with the midpoint $z$, where
$\delta=|a_l-z|^2-r^2$ for both $a$, gives
$\dot\Lambda_l=\frac1t\sum_a\varrho_aL_{l,a}-\beta\bigl(\frac\delta2-\langle\bar m-z,a_l-\bar a_3\rangle\bigr)$, since
$\sum_a\varrho_aa=\bar a_3$; and $\sum_a\varrho_aL_{l,a}=\Lambda_l+H$ because $L_{l,a}-\Lambda_l=-\log\varrho_a$.
\pfstep{Step 2.} $\dot R^u=\sum_le^{\Lambda_l}\dot\Lambda_l$. If $R^u\le\tfrac12$, every
$\Lambda_l\le\log R^u\le-\log2\le-H$, so the first term is $\le0$, and $\dot R^u\le-\beta(\min_l\kappa_l)R^u$.
\pfstep{Step 3.} With $\bar m-z=rF(s)e+\omega$ and $\langle e,a_l-\bar a_3\rangle=r(\alpha_l-\tanh s)$,
$\kappa_l/r^2=\tfrac12(\rho_l^2-1)-F(s)(\alpha_l-\tanh s)-\langle\omega,a_l-\bar a_3\rangle/r^2$, and
Lemmas~\ref{lem:handoff-profile} and~\ref{lem:handoff-prior} bound the last term by
$K_c(\rho_{\max}+1)^2R^u$.
\end{proof}

\begin{proposition}[Post-handoff comparison]
\label{prop:handoff}
\textbf{Setting.} Let $\tau_h$ be a time with $R^u(\tau_h)\le\theta$, let $\hat s$ solve the two-atom equation
$d\hat s/d\tau=\hat s/t+r^2\beta F(\hat s)$ with $\hat s(\tau_h)=s(\tau_h)$, and fix $T<\infty$ and two envelope
functions of $(\tau,\Delta,\bar R)$: $\Phi(\tau,\Delta)\ge\sup\{F'(\sigma):|\sigma-\hat s(\tau)|\le\Delta\}$, locally
Lipschitz and nondecreasing in $\Delta$ (for instance $F'(\hat s)+\|F''\|_\infty\Delta$), and
$\hat\kappa(\tau,\Delta,\bar R)\le\inf\{\chi(\sigma):|\sigma-\hat s(\tau)|\le\Delta\}-K_c(\rho_{\max}+1)^2\bar R$,
nonincreasing in $\Delta$ and in $\bar R$, Borel measurable and bounded on bounded sets (it need not be
continuous). Fix $\epsilon_0>0$ and \emph{assume} that an absolutely continuous solution
$(\Delta,\bar R)$ on $[\tau_h,T]$ of the integrated equations
\[
\Delta'=\Bigl(\tfrac1t+r^2\beta\,\Phi(\tau,\Delta)\Bigr)\Delta+r^2\beta K_c(\alpha_{\max}+1)\bar R,\qquad\Delta(\tau_h)=\epsilon_0,
\]
\[
\bar R'=-r^2\beta\,\hat\kappa(\tau,\Delta,\bar R)\,\bar R,\qquad\bar R(\tau_h)=\theta+\epsilon_0,
\]
exists (existence is not claimed for a discontinuous $\hat\kappa$; in practice the numerically
integrated envelope is used), with $\bar R\le\tfrac12$ on $[\tau_h,T]$.

\textbf{Conclusion.} $|s-\hat s|<\Delta$ and $R^u<\bar R$ on $[\tau_h,T]$. If $\hat\kappa\ge\kappa_0>0$ along the
envelope, the drift injected by the neglected off-pair field is at most
$K_c(\alpha_{\max}+1)(\theta+\epsilon_0)/\kappa_0$ in units of $s$, amplified only by the rate
$1/t+r^2\beta F'$ of the two-atom dynamics.
\end{proposition}
\begin{proof}
\pfstep{Setup.} Along the envelope put $\phi(\tau)=\Phi(\tau,\Delta(\tau))$ and
$k(\tau)=\hat\kappa(\tau,\Delta(\tau),\bar R(\tau))$. They are Borel, as compositions of Borel functions with the
continuous map $\tau\mapsto(\tau,\Delta(\tau),\bar R(\tau))$, and bounded on $[\tau_h,T]$, because $\Delta$ and $\bar R$
are bounded there; and $(\Delta,\bar R)$ solves the linear system with these coefficients. Let $T^\ast$ be
the supremum of the $\tau\le T$ such that $|s-\hat s|<\Delta$ and $R^u<\bar R$ on $[\tau_h,\tau]$. Both hold at
$\tau_h$, since $\epsilon_0>0$ and $R^u(\tau_h)\le\theta<\theta+\epsilon_0$, and all four functions are continuous, so
$T^\ast>\tau_h$.

\pfstep{Step 1 (the off-pair odds).} On $[\tau_h,T^\ast)$, $|s-\hat s|\le\Delta$ and $R^u\le\bar R\le\tfrac12$, so
Lemma~\ref{lem:handoff-odds} and the definition of $\hat\kappa$ give $\min_l\kappa_l\ge r^2k(\tau)$ and
$\dot R^u\le-r^2\beta kR^u$, while $\dot{\bar R}=-r^2\beta k\bar R$. Hence $R^u/\bar R$ is nonincreasing and
$R^u\le\frac{\theta}{\theta+\epsilon_0}\bar R<\bar R$ on $[\tau_h,T^\ast)$.

\pfstep{Step 2 (the profile).} With $\vartheta=s-\hat s$, Lemmas~\ref{lem:handoff-profile} and
\ref{lem:handoff-prior} and the mean value theorem, $F(s)-F(\hat s)=F'(\sigma)\vartheta$ with
$|\sigma-\hat s|<\Delta$, so that $\operatorname{sign}(\vartheta)(F(s)-F(\hat s))\le\phi|\vartheta|$, give for the
upper Dini derivative
$D^+|\vartheta|\le(\frac1t+r^2\beta\phi)|\vartheta|+r^2\beta K_c(\alpha_{\max}+1)R^u$. With
$\upsilon=\Delta-|\vartheta|$,
$D_+\upsilon\ge(\frac1t+r^2\beta\phi)\upsilon+r^2\beta K_c(\alpha_{\max}+1)(\bar R-R^u)\ge(\frac1t+r^2\beta\phi)\upsilon$
and $\upsilon(\tau_h)=\epsilon_0>0$. Gr\"onwall's inequality for Dini derivatives gives
$\upsilon(\tau)\ge\epsilon_0\exp\int_{\tau_h}^\tau(\frac1t+r^2\beta\phi)\,d\tau'>0$; the exponent is finite because
$\phi$, $1/t$ and $\beta$ are bounded on $[\tau_h,T]$, $\tau_h>0$.

\pfstep{Step 3 (continuation).} If $T^\ast<T$, both strict inequalities hold on $[\tau_h,T^\ast]$ with
margins bounded below ($\upsilon\ge\epsilon_0e^{-C'}$ for a constant $C'$, and
$\bar R-R^u\ge\frac{\epsilon_0}{\theta+\epsilon_0}\bar R$ with $\bar R$ bounded below on the compact interval), so by
continuity they hold slightly beyond $T^\ast$, contradicting its maximality. Hence $T^\ast=T$.

\pfstep{Conclusion.} The last statement follows from $\bar R\le(\theta+\epsilon_0)e^{-\kappa_0r^2(\tilde\tau-\tilde\tau_h)}$ and
$\int r^2\beta\bar R\,d\tau\le(\theta+\epsilon_0)/\kappa_0$ when $k\ge\kappa_0$.
\end{proof}
The envelope starts strictly above the data, so no limit $\epsilon_0\to0$ is taken: such a limit
would need continuity of $\hat\kappa$, which the tabulated lower bound used below does not have.

\begin{corollary}[Robust classification]
\label{cor:handoff}
Under the hypotheses of Proposition~\ref{prop:handoff}, at a time $\tau_1\in[\tau_h,T]$:
\begin{enumerate}[label=(\roman*),leftmargin=2em]
\item if $a:=|\hat s|+\Delta<s_u$, $a/t+r^2\beta F(a)+r^2\beta K_c(\alpha_{\max}+1)\bar R<0$ and
  $\inf_{|\sigma|\le a}\chi(\sigma)>K_c(\rho_{\max}+1)^2\bar R$, the full trajectory converges to the midpoint $z$;
\item if $\sigma_0:=|\hat s|-\Delta>s_u$ (or $>0$ when $w\le w_c$),
  $\inf_{\sigma\ge\sigma_0}F(\sigma)>K_c(\alpha_{\max}+1)\bar R$ and
  $\inf_{\pm\sigma\ge\sigma_0}\chi(\sigma)>K_c(\rho_{\max}+1)^2\bar R$, with the sign of $\hat s$, the full trajectory
  converges to $a_i$ if $\hat s>0$ and to $a_j$ if $\hat s<0$.
\end{enumerate}
\end{corollary}
\begin{proof}
\pfstep{Part (i).} From $\tau_1$ on, while $|s|\le a$ and $R^u\le\bar R(\tau_1)$,
$\min_l\kappa_l\ge r^2\kappa_0$ with $\kappa_0:=\inf_{|\sigma|\le a}\chi-K_c(\rho_{\max}+1)^2\bar R(\tau_1)>0$, so $R^u$
decreases (Lemma~\ref{lem:handoff-odds}). At $|s|=a$, by oddness of $F$,
$\frac{d|s|}{d\tau}\le\frac at+r^2\beta\bigl(F(a)+K_c(\alpha_{\max}+1)\bar R(\tau_1)\bigr)$; the bracket is negative
and the right side decreases in $\tau$ ($1/t$ decreases, $\beta$ increases), so $|s|\le a$ at all later
times. Then $R^u\le\bar R(\tau_1)e^{-\kappa_0r^2(\tilde\tau-\tilde\tau_1)}\to0$ and $q=s/(r\beta)\to0$;
$\eta=P^\perp(x-z)$, $P^\perp=I-ee^\top$, obeys $\dot\eta=-\eta+P^\perp\omega$ with $|\omega|\to0$, so $\eta\to0$; and
$x-z=qe+\eta-\eps\langle z,e\rangle e\to0$.

\pfstep{Part (ii).} Take $\hat s>0$. While $s\ge\sigma_0$ and $R^u\le\bar R(\tau_1)$,
$\dot s\ge r^2\beta(F(s)-K_c(\alpha_{\max}+1)R^u)\ge r^2\beta c_1$ with
$c_1:=\inf_{\sigma\ge\sigma_0}F-K_c(\alpha_{\max}+1)\bar R(\tau_1)>0$, and $R^u$ decreases as in (i). So $s$ increases
and $s\ge\sigma_0+c_1r^2(\tilde\tau-\tilde\tau_1)\to\infty$. Then $\dot q=rF(s)+\langle\omega,e\rangle-q$ with $F(s)\to1$
and $\omega\to0$ gives $q\to r$, and $\eta\to0$, so $x\to z+re=a_i$.
\end{proof}

\begin{proposition}[Single-atom retention]
\label{prop:retention}
\textbf{Setting.} A field $\sum_kc_kv_{p_k}$ with $\sum_kc_k=1$, all posteriors on the same atoms, priors
otherwise arbitrary with $p_{k,\star}>0$, one of them uniform. Suppose that at some time every posterior
puts mass above $1-\mathrm{tol}$ on the same atom $a_\star$, with $\mathrm{tol}<\tfrac12$, and
\[
\Bigl(\sum_k|c_k|\Bigr)\frac{\mathrm{tol}}{1-\mathrm{tol}}\,D_\star<\frac{d_\star}2,\qquad
d_\star=\min_{j\neq\star}|a_j-a_\star|,\quad D_\star=\max_j|a_j-a_\star| .
\]
\textbf{Conclusion.} $x_t\to a_\star$.
\end{proposition}
\begin{proof}
\pfstep{Setup.} $\Lambda^{(k)}_j:=\log(q_{k,j}/q_{k,\star})=\log(p_{k,j}/p_{k,\star})+L_{j,\star}$ with
$L_{j,\star}=E_{a_j}-E_{a_\star}$, so the prior enters only as a constant and $\dot\Lambda^{(k)}_j=\dot L_{j,\star}$.
Lemma~\ref{lem:logit-dynamics} with $z=a=a_\star$, where $\delta=|a_j-a_\star|^2$, gives
$\dot L_{j,\star}=L_{j,\star}/t-\beta \kappa'_j$ with $\kappa'_j=\tfrac12|a_j-a_\star|^2-\langle\bar m-a_\star,a_j-a_\star\rangle$. Put
$\theta=\mathrm{tol}/(1-\mathrm{tol})$.

\pfstep{Step 1 (start).} For the uniform prior, $e^{L_{j,\star}}=q_{u,j}/q_{u,\star}<\theta<1$, so $L_{j,\star}<0$ for every
$j\neq\star$ at that time. (For a family without a uniform prior, add the hypothesis
$|x-ta_\star|<|x-ta_j|$ for $j\neq\star$ at that time.)

\pfstep{Step 2 (bootstrap).} While every $\kappa'_j>0$ and every $L_{j,\star}\le0$, every $L_{j,\star}$ and every
$\Lambda^{(k)}_j$ decreases, so $\sum_{j\neq\star}e^{\Lambda^{(k)}_j}$ stays below its initial value, which is below
$\theta$; the off-$a_\star$ mass $\mu'_k=1-q_{k,\star}$ is at most that sum, and
\[
|\bar m-a_\star|=\Bigl|\sum_kc_k\sum_{j\neq\star}q_{k,j}(a_j-a_\star)\Bigr|\le\sum_k|c_k|\mu'_kD_\star<\Bigl(\sum_k|c_k|\Bigr)\theta D_\star<\frac{d_\star}2,
\]
so $\kappa'_j\ge|a_j-a_\star|\bigl(\tfrac12|a_j-a_\star|-|\bar m-a_\star|\bigr)>0$. The strict inequalities persist,
hence hold for all later times.

\pfstep{Conclusion.} $\kappa'_j\ge d_\star\bigl(\tfrac{d_\star}2-(\sum_k|c_k|)\theta D_\star\bigr)>0$ uniformly, so
$\Lambda^{(k)}_j\to-\infty$, $\bar m\to a_\star$, and, from $\dot x=\bar m-x$, $x\to a_\star$.
\end{proof}

\emph{Checks.} On synthetic data (\texttt{paperA\_handoff\_bound\_check.py}: $d=4$, $N=7$, $B=1$,
$w/w_c\in\{0.5,2,5\}$, $12$ random training sets, full field integrated with Radau at relative tolerance
$10^{-12}$, handoff at the deliberately large tolerances $10^{-2}$ or $10^{-4}$ so that the effect is
measurable), $34$ cases reached a handoff, and at every stored output time (up to $211$ per case)
$|s-\hat s|\le\Delta$ and $R^u\le\bar R$ held, with $\max|s-\hat s|/\Delta=0.135$ and $\max R^u/\bar R=0.93$. On
CIFAR-10, \texttt{paperA\_handoff\_bound.py} rebuilds the instance of $2000$ images (the pair radii,
margins and label distances agree with all $20$ archived pairs to below $5\times10^{-14}$), computes
$\rho_l$ and $\alpha_l$ for every pair, reads every archived handoff, integrates $(\hat s,\Delta,\log\bar R)$ from
$(\epsilon_0,\theta+\epsilon_0)$ with $\epsilon_0=10^{-12}$ (LSODA, relative tolerance $10^{-10}$), with
$\Phi=F'(\hat s)+\sup|F''|\Delta$ and $\hat\kappa$ from a cell table of $\chi$ (the minimum over atoms is concave in
$F$, so its minimum over an interval of $F$ is attained at an endpoint), and applies
Corollary~\ref{cor:handoff}. Every one of the $59{,}390$ stored pair handoffs ($20{,}464$ selected,
$6{,}683$ random, $9{,}244$ and $9{,}390$ in the handoff- and integration-tolerance sensitivity runs and
$6{,}749$ and $6{,}860$ in their large-$w$ runs) passes the post-handoff test with the class of the
replay ($19{,}129$ midpoint, $40{,}261$ atom), and the largest $\Delta$ at the decision time is
$3.05\times10^{-5}$ in units of $s$. For the
single-atom rule, $(1+2w)\theta D_\star/(d_\star/2)\le2.7\times10^{-7}$ for every archived first-stage atom decision
(worst case: handoff tolerance $10^{-9}$, largest $w$). So every stored handoff passes the post-handoff
test. This is not a certification of the exact trajectories: the handoff states come from a
floating-point integration of the full field at relative tolerance $10^{-6}$, whose error is not bounded,
and the envelope and the tests are evaluated in floating point, not in interval arithmetic.

\begin{figure}[htb]
\centering
\includegraphics[width=\textwidth]{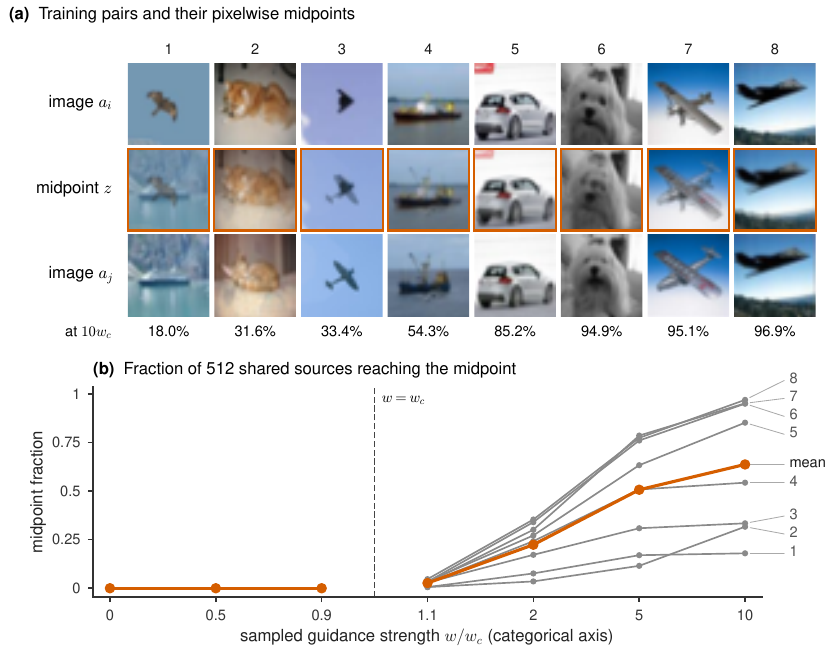}
\caption{On eight selected CIFAR-10 pairs ($N=2000$, $d=3072$, $B=1$), exact guided label
averaging sends no source to the midpoint below $w_c$ and a positive fraction for every pair from
$2w_c$ on. (a) Each column shows two training images and their pixelwise midpoint (framed).
The percentage below each column is the fraction reaching that midpoint at $10w_c$;
the columns are ordered by this fraction. (b) Each thin curve follows one pair across
sampled strengths, equally spaced on the horizontal axis, and ends at the number of its column. The thick curve is their mean.
Each pair uses the same $512$ Gaussian sources. The dashed line marks $w_c$, where
no measurement was taken. At the sampled strengths below $w_c$, the reduced classifier
assigns every nonzero projection to an atom.}
\label{fig:cifar-composition}
\end{figure}

\begin{table}[htb]
\caption{Midpoint occupancy of learned guided label averages, mean $\pm$ population standard
deviation over seeds, at $\eps=10^{-5}$, $\delta=0.05$, from $2048$ shared sources; exact
rows give the exact probability of the midpoint (computed as for Table~\ref{tab:composition} by
\texttt{learned\_composition\_exact.py}; triangle: fraction
of the first $4096$ sources ending at the centre, $0.138$, $0.681$ and $0.951$ on the $2048$
sources of the networks at $2$, $5$ and $10\,w_c$). The exact triangle composite ends a further
$0.426$, $0.306$ and $0.048$ of these $4096$ sources at the edge midpoints, which the occupancies
do not count (Section~\ref{sec:intervention-tests}). The triangle grid has no $w=w_c$.}
\label{tab:learned-composition}
\centering\footnotesize\setlength{\tabcolsep}{3.5pt}
\newcommand{\lctable}{%
\begin{tabular}{@{}llrrrrrr@{}}
\toprule
& & \multicolumn{6}{c}{$w/w_c$}\\
\cmidrule(l){3-8}
& network & $0$ & $1$ & $1.1$ & $2$ & $5$ & $10$\\
\midrule
$B=1$ & exact & $0.000$ & $0.000$ & $0.050$ & $0.406$ & $0.878$ & $0.991$\\
 & velocity CFM & $0.000\pm0.000$ & $0.000\pm0.000$ & $0.000\pm0.000$ & $0.000\pm0.000$ & $0.000\pm0.000$ & $0.000\pm0.000$\\
 & \quad log-uniform $1-t$ & $0.000\pm0.000$ & $0.000\pm0.000$ & $0.000\pm0.000$ & $0.000\pm0.000$ & $0.000\pm0.000$ & $0.000\pm0.000$\\
 & \quad separate unconditional & $0.000\pm0.000$ & $0.000\pm0.000$ & $0.000\pm0.000$ & $0.000\pm0.000$ & $0.000\pm0.000$ & $0.000\pm0.000$\\
 & \quad rescaled input & $0.000\pm0.000$ & $0.012\pm0.014$ & $0.023\pm0.026$ & $0.294\pm0.152$ & $0.881\pm0.003$ & $0.991\pm0.000$\\
 & data, plain input & $0.000\pm0.000$ & $0.001\pm0.003$ & $0.003\pm0.005$ & $0.083\pm0.166$ & $0.000\pm0.000$ & $0.000\pm0.000$\\
 & data, rescaled input & $0.000\pm0.000$ & $0.014\pm0.009$ & $0.054\pm0.004$ & $0.401\pm0.006$ & $0.878\pm0.001$ & $0.991\pm0.000$\\
 & distillation (control) & $0.000\pm0.000$ & $0.000\pm0.000$ & $0.049\pm0.000$ & $0.407\pm0.000$ & $0.878\pm0.000$ & $0.991\pm0.000$\\
\midrule
$B=2$ & exact & $0.000$ & $0.000$ & $0.021$ & $0.182$ & $0.532$ & $0.809$\\
 & velocity CFM & $0.001\pm0.001$ & $0.001\pm0.002$ & $0.001\pm0.002$ & $0.001\pm0.001$ & $0.001\pm0.001$ & $0.000\pm0.000$\\
 & \quad log-uniform $1-t$ & $0.000\pm0.000$ & $0.000\pm0.000$ & $0.000\pm0.000$ & $0.000\pm0.000$ & $0.000\pm0.000$ & $0.000\pm0.000$\\
 & \quad separate unconditional & $0.000\pm0.000$ & $0.004\pm0.006$ & $0.002\pm0.003$ & $0.002\pm0.003$ & $0.000\pm0.001$ & $0.000\pm0.000$\\
 & \quad rescaled input & $0.009\pm0.018$ & $0.019\pm0.035$ & $0.021\pm0.038$ & $0.038\pm0.066$ & $0.212\pm0.259$ & $0.646\pm0.323$\\
 & data, plain input & $0.000\pm0.001$ & $0.000\pm0.000$ & $0.000\pm0.000$ & $0.000\pm0.000$ & $0.000\pm0.000$ & $0.000\pm0.000$\\
 & data, rescaled input & $0.000\pm0.000$ & $0.004\pm0.007$ & $0.020\pm0.015$ & $0.177\pm0.007$ & $0.530\pm0.004$ & $0.808\pm0.003$\\
 & distillation (control) & $0.000\pm0.000$ & $0.000\pm0.000$ & $0.018\pm0.001$ & $0.179\pm0.000$ & $0.535\pm0.000$ & $0.809\pm0.000$\\
\midrule
$B=3$ & exact & $0.000$ & $0.000$ & $0.008$ & $0.069$ & $0.221$ & $0.396$\\
 & velocity CFM & $0.048\pm0.083$ & $0.048\pm0.086$ & $0.048\pm0.086$ & $0.049\pm0.088$ & $0.051\pm0.094$ & $0.056\pm0.104$\\
 & \quad log-uniform $1-t$ & $0.023\pm0.045$ & $0.023\pm0.046$ & $0.022\pm0.045$ & $0.020\pm0.040$ & $0.009\pm0.019$ & $0.001\pm0.001$\\
 & \quad separate unconditional & $0.081\pm0.137$ & $0.085\pm0.147$ & $0.085\pm0.147$ & $0.090\pm0.154$ & $0.105\pm0.181$ & $0.126\pm0.219$\\
 & \quad rescaled input & $0.034\pm0.067$ & $0.036\pm0.072$ & $0.037\pm0.073$ & $0.038\pm0.076$ & $0.044\pm0.087$ & $0.061\pm0.121$\\
 & data, plain input & $0.000\pm0.000$ & $0.000\pm0.000$ & $0.000\pm0.000$ & $0.000\pm0.000$ & $0.000\pm0.000$ & $0.000\pm0.000$\\
 & data, rescaled input & $0.000\pm0.000$ & $0.010\pm0.013$ & $0.013\pm0.016$ & $0.056\pm0.030$ & $0.167\pm0.084$ & $0.378\pm0.009$\\
 & distillation (control) & $0.000\pm0.000$ & $0.000\pm0.000$ & $0.008\pm0.000$ & $0.066\pm0.000$ & $0.217\pm0.000$ & $0.395\pm0.000$\\
\midrule
triangle & exact & $0.000$ & -- & $0.002$ & $0.133$ & $0.673$ & $0.952$\\
 & velocity CFM & $0.000\pm0.000$ & -- & $0.000\pm0.000$ & $0.000\pm0.000$ & $0.000\pm0.000$ & $0.000\pm0.000$\\
 & \quad rescaled input & $0.000\pm0.000$ & -- & $0.015\pm0.011$ & $0.146\pm0.077$ & $0.579\pm0.262$ & $0.769\pm0.378$\\
 & data, plain input & $0.000\pm0.000$ & -- & $0.000\pm0.000$ & $0.000\pm0.000$ & $0.000\pm0.000$ & $0.000\pm0.000$\\
 & data, rescaled input & $0.000\pm0.000$ & -- & $0.001\pm0.002$ & $0.143\pm0.004$ & $0.692\pm0.023$ & $0.962\pm0.005$\\
 & distillation (control) & $0.002\pm0.005$ & -- & $0.007\pm0.011$ & $0.140\pm0.004$ & $0.699\pm0.037$ & $0.961\pm0.012$\\
\bottomrule
\end{tabular}}
\ificlr\resizebox{\textwidth}{!}{\lctable}\else\lctable\fi
\end{table}

\begin{table}[htb]
\caption{Table~\ref{tab:learned-main} per seed: the number of the $2048$ sources that end within
$0.05$ of the target at $\eps=10^{-5}$, for seeds $0$ to $4$ in order. The sources are the first
$2048$ of $16384$ Gaussian draws with seed $20261021$, the same in every seed and column; the
edge-midpoint rows count sources within $0.05$ of any of the three edge midpoints. ``Exact'' counts
the same sources under the exact field: for two atoms, those inside its interval at
$\eps=10^{-5}$ and $\delta=0.05$; for the triangle, those of the first $2048$ of the $4096$ sources
of the exact column of Table~\ref{tab:learned-main} that end at the centre. --: not counted. The rows at $w=0$ and
$0.9w_c$ are controls: there the exact field ends no source at the target. As
fractions of $2048$, these counts have binomial standard errors of at most $0.011$. In the rows for
$B\in\{1,2\}$ and the triangle at $2w_c$, the data predictor with the tie-centred input ends within
$24$ sources ($0.012$) of the exact count in every seed. Over every stored guidance strength
($w/w_c$ from $0$ to $10$, a finer grid than Table~\ref{tab:learned-composition}) it stays within $59$
sources ($0.029$) of it in every seed at $B\in\{1,2\}$, and on the triangle within $35$ ($0.018$)
except in seed~$0$ at $5w_c$ ($112$ above, one below at $\eps=10^{-3}$;
Appendix~\ref{app:learned-composition}). At $B=3$ seeds $1$ to $4$ stay within $72$ ($0.036$), but
seeds $1$ and $4$ leave the midpoint empty just above $w_c$, where the exact count is at most $72$,
and seed~$0$ leaves it empty up to $5w_c$. The velocity network given the same input comes this
close only in some seeds and at some guidance strengths. Computed from the stored summaries and
final states by \texttt{table2\_per\_seed.py}, which reproduces every learned entry of
Table~\ref{tab:learned-main}, regenerates the one-dimensional sources, checks them against the
stored end states and lists every difference.}
\label{tab:learned-perseed}
\centering\footnotesize\setlength{\tabcolsep}{3pt}
\newcommand{\perseedtable}{%
\begin{tabular}{@{}lllllll@{}}
\toprule
target & $w$ & exact & velocity & velocity, oracle & data & data, oracle\\
\midrule
two atoms, $B=1$: midpoint & $0$ & 0 & 0,0,0,0,0 & 0,0,1,0,0 & 0,0,0,0,0 & 0,0,0,0,0\\
 & $0.9w_c$ & 0 & 0,0,0,0,0 & 2,0,44,0,26 & 0,0,0,12,0 & 0,0,0,0,0\\
 & $2w_c$ & 834 & 0,0,0,0,0 & 821,0,745,613,832 & 0,0,0,849,0 & 812,816,843,826,810\\
 & $5w_c$ & 1798 & 0,0,0,0,0 & 1797,1799,1804,1804,1813 & 0,0,0,0,0 & 1796,1797,1801,1803,1797\\
two atoms, $B=2$: midpoint & $0$ & 0 & 0,0,7,1,0 & 0,0,93,4,0 & 0,0,0,3,0 & 0,0,0,0,0\\
 & $0.9w_c$ & 0 & 0,0,5,0,0 & 0,0,169,10,2 & 0,0,0,2,0 & 0,0,0,12,0\\
 & $2w_c$ & 366 & 1,0,8,2,0 & 2,0,348,37,0 & 0,0,0,0,0 & 384,344,361,373,351\\
two atoms, $B=3$: midpoint & $0$ & 0 & 40,437,0,13,0 & 1,0,346,1,0 & 0,0,0,0,0 & 0,0,0,0,0\\
 & $0.9w_c$ & 0 & 27,450,0,15,0 & 0,0,364,0,3 & 0,0,0,0,0 & 0,0,0,50,0\\
 & $2w_c$ & 136 & 27,461,0,9,0 & 0,0,388,0,0 & 0,0,0,0,0 & 0,116,159,176,118\\
 & $5w_c$ & 443 & 29,491,0,6,0 & 0,0,446,0,0 & 0,0,0,0,0 & 0,412,421,441,437\\
triangle, $\kappa=2$: centre & $0$ & 0 & 0,0,0,0,0 & 0,0,0,0,0 & 0,0,0,0,0 & 0,0,0,0,0\\
 & $0.9w_c$ & 0 & 0,0,0,0,0 & 19,0,10,32,0 & 0,0,0,0,0 & 0,0,0,0,0\\
 & $2w_c$ & 283 & 0,0,0,0,0 & 459,3,297,356,380 & 0,0,0,0,0 & 297,301,301,278,291\\
 & $5w_c$ & 1394 & 0,0,0,0,0 & 1471,112,1406,1431,1505 & 0,0,0,0,0 & 1506,1404,1412,1369,1392\\
 & $10w_c$ & 1948 & 0,0,0,0,0 & 1951,26,1963,1942,1989 & 0,0,0,0,0 & 1983,1969,1953,1979,1969\\
triangle: edge midpoints & $0$ & -- & 0,0,0,0,0 & -- & -- & 0,0,0,0,0\\
 & $0.9w_c$ & -- & 0,0,0,0,0 & -- & -- & 0,0,0,0,0\\
 & $2w_c$ & -- & 0,0,0,3,0 & -- & -- & 0,0,0,0,0\\
 & $5w_c$ & -- & 0,0,0,0,0 & -- & -- & 0,0,0,0,0\\
\bottomrule
\end{tabular}}%
\ificlr\ificml\perseedtable\else\resizebox{\textwidth}{!}{\perseedtable}\fi\else\perseedtable\fi
\end{table}

\paragraph{Learned guided label averaging in $d=8$ and $d=32$ (anecdote).} No network reaches the
exact midpoint probability in either dimension (Table~\ref{tab:learned-composition-nd}). The grid is
incomplete, so we report it as an anecdote and draw no conclusion from it in the main text. The training
set has the two atoms $\pm u$ for a random unit vector $u$, with $B=\ell=h=1$, so
$w_c=1/\sinh^21=0.724$; by Remark~\ref{rem:two-atom-reduction} the exact flow is the
one-dimensional composite of Theorem~\ref{thm:composition} along $u$. The networks are MLPs of width $256$ trained as above for $2\times10^5$
steps with batch $2048$, learning rate $3\times10^{-3}$ and condition dropout $0.1$: the velocity
network and a data-predicting network (\texttt{cfm\_x\_a}) whose extra inputs
$\operatorname{asinh}(t(x\mp u)/\eps^2)$ are centred at the two atoms, not at the tie, as for the
variant of the same name on the triangle. The tie-centred data predictor of this grid,
\texttt{cfm\_x\_s} with the input $\operatorname{asinh}(tx/\eps^2)$, finished in no run. These runs
therefore do not contradict the result in $d\le2$ that the input centred at the tie recovers the
basin; they do not test it. The script that ran this grid was not kept. Its replacement,
\texttt{paperA\_e7\_learned\_composition\_nd.py}, rebuilt from the one- and two-dimensional scripts,
is the script for this grid: it reproduces the atoms, the sources and the exact midpoint fractions of
the table bit for bit and the archived training losses to within $0.6\%$ (another PyTorch version), and
the table is computed from the archived runs by \texttt{paperA\_e7\_summarize\_nd.py}, which reproduces
every entry. Composites are integrated from $1024$
shared Gaussian sources by the same ROS2 method at relative tolerances $10^{-5}$ and $10^{-7}$, and
occupancies are read at $\eps=10^{-5}$ and $\delta=0.05$. Of the $27$ planned runs, $10$ finished:
every run in $d=128$ ran out of GPU memory, and the others stopped with sources the solver had not
finished. In five of the finished runs (all three velocity seeds in $d=8$, one data-predicting
seed in each dimension) some trajectories leave the unit ball by orders of magnitude at
$\eps=10^{-5}$.

\begin{table}[htb]
\caption{In $d=8$ and $d=32$ no learned network reaches the midpoint basin (an incomplete grid:
$10$ of $27$ planned runs finished; none in $d=128$; in five finished runs some trajectories
leave the unit ball by orders of magnitude). Exact rows: midpoint
probability under the sources. Learned rows: largest midpoint occupancy over the finished seeds at
$\eps=10^{-5}$, $\delta=0.05$; in parentheses, the range over seeds of the fraction of sources
within $\delta$ of neither an atom nor the midpoint.}
\label{tab:learned-composition-nd}
\centering\small
\begin{tabular}{@{}llcccc@{}}
\toprule
Field & $d$ & seeds & $2w_c$ & $5w_c$ & $10w_c$\\
\midrule
exact & $8$ & -- & $0.400$ & $0.879$ & $0.997$\\
exact & $32$ & -- & $0.404$ & $0.862$ & $0.988$\\
\addlinespace
velocity & $8$ & 0, 1, 2 & $0.000$ \,($0.01$--$0.33$) & $0.000$ \,($0.00$--$0.26$) & $0.000$ \,($0.00$--$0.61$)\\
velocity & $32$ & 0, 1, 2 & $0.000$ \,($0.00$--$0.00$) & $0.000$ \,($0.00$--$0.18$) & $\le0.001$ \,($0.00$--$0.99$)\\
data (\texttt{cfm\_x\_a}) & $8$ & 0, 1 & $0.000$ \,($0.21$--$0.29$) & $\le0.001$ \,($0.16$--$0.73$) & $0.000$ \,($0.03$--$0.33$)\\
data (\texttt{cfm\_x\_a}) & $32$ & 0, 2 & $\le0.002$ \,($0.03$--$0.59$) & $0.000$ \,($0.01$--$0.48$) & $0.000$ \,($0.31$--$0.88$)\\
\bottomrule
\end{tabular}
\end{table}

\FloatBarrier
\paragraph{Learned label averages.} We reuse five $h=0.1$, 200k-step networks of the linear-Gaussian problem (Appendix~\ref{app:kernel-protocol}) and average
their predictions at $y-r,y,y+r$, with $r$ scaled by the training-label standard deviation, at
two training and two fresh queries per seed with 128 paired sources. Against the exact average of
the same three fields at $T=0.999$ (Table~\ref{tab:learned-averages}), wider averaging increases
the mean discrepancy, although not on every seed: exact atomicity does not transfer automatically
to a network. The biased energy statistic has no null subtraction or equivalence threshold.
 The five networks have problem seeds 1001--1005, $h=0.1$ and
$2\times10^5$ training steps. For each, the first and last training labels and two fresh queries
are evaluated at three radii $r/\operatorname{sd}(y)\in\{0,0.5,1.5\}$, giving 60 model--query cells.
The network keeps its float32 time embedding and uses original-time RK4 with 400/800 steps to
$T=0.999$; the exact average uses double-precision log-time RK4 with 768/1536 steps to the same
cutoff. The normalised biased energy V-statistic uses 128 generated and reference samples,
averaged over queries within each seed and then over seeds. At fresh queries the mean
nearest-atom distances are $0.0573$, $0.0916$, $0.1106$ for the network and $0.00183$,
$0.00328$, $0.00479$ for the exact average.

\paragraph{Sensitivity.} Table~\ref{tab:sensitivity} collects the factors varied in the experiments
of Section~\ref{sec:intervention-tests} and this appendix, the values tried and their effect; every number is one
reported in the cited item.

\begin{widetable}[t]
\caption{Sensitivity of the experimental conclusions. Each row varies one factor with the others
fixed; the numbers are those of the cited items, collected here.}
\label{tab:sensitivity}
\centering\small
\begin{tabular}{@{}>{\raggedright\arraybackslash}p{0.19\textwidth}>{\raggedright\arraybackslash}p{0.25\textwidth}>{\raggedright\arraybackslash}p{0.345\textwidth}>{\raggedright\arraybackslash}p{0.14\textwidth}@{}}
\toprule
factor varied & values tried & effect & source\\
\midrule
\multicolumn{4}{@{}l}{\emph{Exact field: guided label average of Theorem~\ref{thm:composition}}}\\
separation $B$ & $1,2,3$; $w/w_c$ from $0.5$ to $10$ & midpoint probability $0$ for $w\le0.9\,w_c$ and positive above $w_c$; near $w_c$ every $B$ follows $\sqrt{2/\pi}\,(w/w_c-1)/\cosh B$ & Fig.~\ref{fig:composition}(b), Tables~\ref{tab:composition}, \ref{tab:threshold-scaling}\\
priors, weights, unconditional log-odds ($B=2$, $w=1$) & $\lambda=(0.6,0.4)$; $(B_1,B_2)=(2,-1.5)$; $B_u=0.3$; all three perturbed, with $\lambda=(0.55,0.45)$, $(B_1,B_2)=(2.2,-1.8)$, $B_u=-0.2$ & the basin stays open: $0.742$, $0.781$, $0.863$, $0.711$ (symmetric: $0.891$) & App.~\ref{app:intervention-protocol}\\
CIFAR-10 pair choice ($B=1$) & eight largest-margin pairs; twelve random mutual-nearest-neighbour pairs & positive at $2w_c$ for every pair; $0.224$ and $0.050$ of the pair--source combinations & App.~\ref{app:cifar-composition}\\
CIFAR-10 tolerances & handoff $10^{-12}\to10^{-9}$; relative integration $10^{-6}\to10^{-8}$ & same class for every source of the eight pairs at $w/w_c\in\{0.9,1.1,2,5,10\}$ & App.~\ref{app:cifar-composition}\\
fixed-step check (no conjunction) & log-time RK4 resolution doubled & every atom assignment unchanged & App.~\ref{app:intervention-protocol}\\
\midrule
\multicolumn{4}{@{}l}{\emph{Learned fields ($d\le2$, three to five seeds)}}\\
network input & standard; $\operatorname{asinh}(tx/\eps^2)$ centred at the tie; centred elsewhere & a blend is reproduced in more than one seed only with the input centred at the tie & Table~\ref{tab:learned-main}, App.~\ref{apx:bottleneck-runs}\\
parametrisation, with that input & velocity; data predictor & data predictor within $0.029$ of the exact fraction in every seed at $B\le2$; velocity only in some seeds and at some strengths & Table~\ref{tab:learned-perseed}\\
separation $B$, with that input & $1,2$; $3$ & at $B=3$ four of five seeds within $0.036$; two of them leave the midpoint empty just above $w_c$, where the exact fraction is at most $0.036$ & Table~\ref{tab:learned-perseed}\\
training at $B=1$, standard input & log-uniform $1-t$; separate unconditional network & the midpoint is still missed & Table~\ref{tab:learned-composition}\\
radius $\delta$ and cutoff $\eps$ & $\delta=0.02$, $0.05$, $0.1$; $\eps=10^{-3}$, $10^{-4}$, $10^{-5}$ & data predictor with that input: at most one source, except in one triangle seed at $\eps=10^{-3}$ ($113$ and $36$ fewer); standard velocity network at $B=1$, $2w_c$: one seed ends $281$ of $2048$ sources within $0.1$, none within $0.05$ & Table~\ref{tab:radius-cutoff}\\
\midrule
\multicolumn{4}{@{}l}{\emph{Label-noise reference}}\\
bandwidth $h$ ($d=2$) & $0.01$, $0.05$, $0.1$, $0.5$ & generated over reference variance $0.994$ to $1.011$ for $h\ge0.05$; at $h=0.01$ per-seed $0.92$ to $1.96$, undecided & Table~\ref{tab:p7kernel}\\
CIFAR-10 training draw ($h=4$) & three draws & log--log slope $0.32$ to $0.43$ (exact field: $1$) & Table~\ref{tab:cifar-kernel}\\
CIFAR-10 network step & doubled & ratio-test failure fractions move by at most $0.008$ & App.~\ref{app:kernel-protocol}\\
\bottomrule
\end{tabular}
\end{widetable}
\FloatBarrier

\begingroup\raggedright
\paragraph{Artifacts.} Every \texttt{results/} path in this paper is the same relative path in the
\ifdefined\coderepo repository \coderepo. A few raw arrays are left out for size and are rebuilt
by the scripts named in this paper.\else
supplementary archive, whose README lists the folders and the few raw arrays left out for size, each
with the script that rebuilds it.\fi{} Raw arrays and per-cell outputs are under
\texttt{results/\iclrallow novelty\_interventions\_20261016/} and
\texttt{results/\iclrallow theory\_composition\_20261019/}, the positive control under
\texttt{results/\iclrallow stress\_positive\_control\_20261125/} (both field codings); the endpoint laws on the triangle of
Figure~\ref{fig:unrolled} and Section~\ref{sec:intervention-tests} and the learned edge counts are under
\texttt{results/\iclrallow theory\_basin\_map\_20261121/}; Table~\ref{tab:spectral}, the face masses of
its configurations and the per-source certified checks are under
\texttt{results/\iclrallow theory\_spectral\_20261206/}; Table~\ref{tab:cifar-offsupport} is under
\texttt{results/\iclrallow paperA\_table9\_20261206/} and the copy-threshold calibration under
\texttt{results/\iclrallow paperA\_sscd\_threshold\_20261206/}, the non-member controls under
\texttt{results/\iclrallow nonmember\_controls\_20261210/} and the near-duplicate pairs under
\texttt{results/\iclrallow cifar\_composition\_neardup\_20261210/}; the learned composition is under
\texttt{results/\iclrallow learned\_composition\_20261021/} and
\texttt{results/\iclrallow learned\_composition\_2d\_20261021/}, in $d=8$ and $d=32$ under
\texttt{results/\iclrallow learned\_composition\_nd\_20261125/}, the counts of
Table~\ref{tab:radius-cutoff} under \texttt{results/\iclrallow paperA\_rev\_20261223/}, and the targets of the CIFAR-10 ratio-test failures under \texttt{results/\iclrallow cifar\_offatom\_midpoints\_20261125/}; the backward solves at
$w=w_c$ of Appendix~\ref{apx:pf-wc} are under \texttt{results/\iclrallow paperA\_proofs\_20261203/\iclrallow wc\_case/}, with
Figure~\ref{fig:learned-composition} and Table~\ref{tab:learned-composition} drawn by
\texttt{make\_learned\_composition\_figure.py}. An independent recomputation checked all 984
primary metric rows and 84 refinement rows of the stress and tie tests.\par\endgroup

\end{document}

%% file: math_commands.tex
\newcommand{\R}{\mathbb{R}}
\newcommand{\E}{\mathbb{E}}
\newcommand{\Var}{\operatorname{Var}}
\newcommand{\Cov}{\operatorname{Cov}}
\newcommand{\tr}{\operatorname{tr}}
\newcommand{\N}{\mathcal{N}}
\newcommand{\D}{\mathcal{D}}
\newcommand{\dist}{\operatorname{dist}}
\newcommand{\supp}{\operatorname{supp}}
\newcommand{\law}{\mathrm{Law}}
\newcommand{\ind}{\mathbf{1}}
\newcommand{\eps}{\varepsilon}

\newcommand{\Sigmapost}{\Sigma_{\mathrm{post}}}
\newcommand{\Xhat}{\widehat{\Sigma}_X}
\newcommand{\rhohat}{\widehat{\rho}}
\newcommand{\vstar}{v_h^\star}

\newcommand{\Covh}{\operatorname{Cov}_h}
\newcommand{\nn}{\operatorname{nn}}
\newcommand{\Ppos}{\mathcal{P}_N^{+}}

\newcommand{\KK}[1]{K_h(y-y^{#1})}

\newcommand{\src}[1]{\pi_0\!\Big(\frac{x-ta_{#1}}{\eps}\Big)}

\providecommand{\ifproofpointer}{\iftrue}
\newcommand{\proofin}[1]{\ifproofpointer\hfill\textnormal{\footnotesize[Proof: Appendix~\ref{#1}]}\fi}

%% file: authors.tex
  \begin{icmlauthorlist}
    \icmlauthor{Khoi Tran}{equal,fpt}
    \icmlauthor{Minh-Khang Tran}{equal,ntnu}
    \icmlauthor{Minh-Hieu Duong}{viettel}
  \end{icmlauthorlist}
  \icmlaffiliation{fpt}{FPT Smart Cloud, Hanoi, Vietnam}
  \icmlaffiliation{ntnu}{Norwegian University of Science and Technology (NTNU), Gj{\o}vik, Norway}
  \icmlaffiliation{viettel}{Viettel Networks, Hanoi, Vietnam}
  \icmlcorrespondingauthor{Khoi Tran}{khoiminhtran681@gmail.com}
  \icmlcorrespondingauthor{Minh-Khang Tran}{khangtm99@gmail.com}
  \icmlcorrespondingauthor{Minh-Hieu Duong}{hieudm257.work@gmail.com}
\gdef\coderepo{\url{https://github.com/KhoiTrant68/cfm-collapse}}

%% file: figures/tikz/spectral_basins.tex
\providecommand{\figsf}{\fontfamily{qhv}\selectfont}
\definecolor{sbblue}{HTML}{0072B2}
\definecolor{sbverm}{HTML}{D55E00}
\definecolor{sbgray}{HTML}{5A5A5A}
\definecolor{sbink}{HTML}{1A1A1A}

\begin{tikzpicture}[
    font=\figsf\footnotesize,
    text=sbink,
    >={Stealth[length=1.8mm,width=1.4mm]},
    x={(0.9cm,0cm)}, y={(0.45cm,0.4cm)}, z={(0cm,0.8cm)},
    plane/.style={draw=sbgray!55, fill=sbblue!6, line width=0.5pt},
    flow/.style={draw=sbgray, line width=0.55pt,
      postaction={decorate}, decoration={markings,
        mark=at position 0.55 with {\arrow{Stealth[length=1.6mm,width=1.3mm]}}}},
    normal/.style={->, draw=sbgray, line width=0.7pt},
    basin/.style={draw=sbverm, line width=1.5pt},
    prof/.style={circle, fill=black, inner sep=0pt, minimum size=1.6mm},
    title/.style={anchor=north west, inner sep=0pt, align=left},
    head/.style={anchor=south, inner sep=1pt, align=center},
    proflab/.style={inner sep=1pt, fill=sbblue!6, fill opacity=0.9, text opacity=1,
      rounded corners=1pt},
  ]
  \def\ax{1.55}  %
  \def\ay{1.35}  %
  \def\dx{4.62}  %

  \newcommand{\plane}{%
    \draw[plane] (-\ax,-\ay,0) -- (\ax,-\ay,0) -- (\ax,\ay,0) -- (-\ax,\ay,0) -- cycle;
    \draw[normal] (1.2,0.9,1.0) -- (1.2,0.9,0.12)
      node[pos=0.35, anchor=west, inner sep=2pt, text=sbgray] {decays};
  }
  \newcommand{\clipplane}{\clip (-\ax,-\ay,0) -- (\ax,-\ay,0) -- (\ax,\ay,0) -- (-\ax,\ay,0) -- cycle;}
  \newcommand{\sbcap}[4]{%
    \node[anchor=north, inner sep=0pt, align=center] at (0cm,-1.05cm)
      {\textbf{#1}\ #2\\#3\\[1pt]#4};
  }

  \begin{scope}
    \fill[sbverm, opacity=0.16] (0,0,0) ellipse (1.15cm and 0.85cm);
    \draw[sbverm, line width=0.6pt, dashed] (0,0,0) ellipse (1.15cm and 0.85cm);
    \plane
    \fill[sbverm, opacity=0.18] (0,0,0) ellipse (1.15cm and 0.4cm);
    \begin{scope}
      \clipplane
      \foreach \a/\b in {1.5/1.2, 1.5/-1.2, -1.5/1.2, -1.5/-1.2, 0.6/1.3, -0.6/-1.3, 1.5/0.4,
                         -1.5/-0.4}
        \draw[flow] plot[domain=0:3, samples=40, variable=\t]
          ({\a*exp(-\t)}, {\b*exp(-2*\t)}, 0);
    \end{scope}
    \node[prof] at (0,0,0) {};
    \node[anchor=north, inner sep=2pt] at (0.05,-0.05,0) {$\xi_\star$};
    \node[head] at (0,0,1.4) {basin: an open set (codim 0)};
    \draw[->, sbgray, line width=0.5pt] (-\ax-0.15,-\ay,-0.3) -- (-\ax+0.45,-\ay,-0.3)
      node[anchor=west, inner sep=1pt] {$L$};
    \draw[->, sbgray, line width=0.5pt] (-\ax-0.15,-\ay,-0.3) -- (-\ax-0.15,-\ay,0.5)
      node[anchor=south, inner sep=1pt] {$L^\perp$};
    \sbcap{(a)}{Sink}{$\Gamma(\xi_\star)\prec0$}{\textcolor{sbverm}{$\to$ blend}: $\Pr(X_1=z)>0$}
  \end{scope}

  \begin{scope}[shift={(\dx,0,0)}]
    \fill[sbverm!18] (-1.25,0,-0.7) -- (1.25,0,-0.7) -- (1.25,0,0) -- (-1.25,0,0) -- cycle;
    \draw[sbverm!70, line width=0.5pt] (-1.25,0,0) -- (-1.25,0,-0.7) -- (1.25,0,-0.7) -- (1.25,0,0);
    \plane
    \fill[sbverm, opacity=0.2] (-1.25,0,0) -- (1.25,0,0) -- (1.25,0,0.9) -- (-1.25,0,0.9) -- cycle;
    \foreach \q in {-0.9,-0.45,0.45,0.9}
      \draw[sbverm!55, line width=0.4pt] (\q,0,0) -- (\q,0,0.9);
    \draw[sbverm!80, line width=0.6pt] (-1.25,0,0) -- (-1.25,0,0.9) -- (1.25,0,0.9) -- (1.25,0,0);
    \begin{scope}
      \clipplane
      \foreach \a/\b in {1.5/0.12, 1.5/-0.12, -1.5/0.12, -1.5/-0.12, 1.5/0.4, -1.5/-0.4,
                         1.5/-0.4, -1.5/0.4}
        \draw[flow] plot[domain=0:2.6, samples=40, variable=\t]
          ({\a*exp(-\t)}, {\b*exp(\t)}, 0);
    \end{scope}
    \draw[basin] (-\ax,0,0) -- (\ax,0,0);
    \draw[basin, ->] (-\ax,0,0) -- (-0.55,0,0);
    \draw[basin, ->] (\ax,0,0) -- (0.55,0,0);
    \node[prof] at (0,0,0) {};
    \node[proflab, anchor=north west] at (0.1,-0.14,0) {$\xi_\star$};
    \node[head] at (0,0,1.4) {basin: a surface (codim 1)};
    \sbcap{(b)}{Saddle}{one eigenvalue $>0$}{basin of this profile is null}
  \end{scope}

  \begin{scope}[shift={(2*\dx,0,0)}]
    \plane
    \begin{scope}
      \clipplane
      \foreach \a/\b in {0.08/0.002, -0.08/-0.002, 0.07/0.006, -0.07/-0.006, 0.07/-0.006,
                         -0.07/0.006, 0.05/0.012, -0.05/-0.012, 0.05/-0.012, -0.05/0.012,
                         0.015/0.02, -0.015/-0.02, 0.015/-0.02, -0.015/0.02}
        \draw[flow] plot[domain=0:3.4, samples=40, variable=\t]
          ({\a*exp(\t)}, {\b*exp(2*\t)}, 0);
    \end{scope}
    \draw[basin, dash pattern=on 2pt off 1.5pt, line width=1.2pt] (0,0,-0.9) -- (0,0,0);
    \draw[basin] (0,0,0) -- (0,0,1.1);
    \node[prof, fill=sbverm] at (0,0,0) {};
    \node[proflab, anchor=north west] at (0.12,-0.08,0) {$\xi_\star$};
    \node[head] at (0,0,1.4) {basin: a line (codim 2)};
    \sbcap{(c)}{Repeller}{two eigenvalues $>0$}{basin of this profile is null}
  \end{scope}
\end{tikzpicture}